\def\ARXIV{1}
\documentclass{article}
\usepackage[T1]{fontenc}

\usepackage{microtype}
\usepackage{graphicx}
\usepackage{subcaption}
\usepackage{booktabs}
\usepackage{longtable}
\usepackage{hyperref}

\ifdefined\ARXIV
\usepackage[preprint]{icml2026}
\else
\usepackage{icml2026}
\fi

\usepackage{amsmath}
\usepackage{amssymb}
\usepackage{mathtools}
\usepackage{amsthm}
\usepackage[capitalize,noabbrev]{cleveref}
\usepackage{algorithm}
\usepackage{algorithmic}
\usepackage{tikz}
\usetikzlibrary{arrows.meta,positioning,shapes.geometric,fit,calc}

\newcommand{\aiBest}{+0.25}
\newcommand{\aiBestCI}{[$-$0.42, +0.52]}
\newcommand{\aiBestName}{M2 @ S27}

\newcommand{\aiWorst}{$-$2.79}
\newcommand{\anFCross}{+25.0}
\newcommand{\anFCrossN}{84}
\newcommand{\anFGateAcc}{72.0}
\newcommand{\anFGateRand}{+6.9}
\newcommand{\anFGateRandCI}{[+2.0, +11.8]}
\newcommand{\anFGateTime}{0.34}
\newcommand{\anFRefAcc}{71.1}
\newcommand{\anFRefGateAcc}{74.5}
\newcommand{\anFRefGateCI}{[0.0, +6.7]}
\newcommand{\anFRefGateDiff}{+3.4}
\newcommand{\anFRefGateTime}{0.36}
\newcommand{\anFRefT}{+10.7}
\newcommand{\anFRefTCI}{[+4.6, +17.1]}
\newcommand{\anFRefTime}{0.047}
\newcommand{\anFZERef}{+4.0}
\newcommand{\anFZERefCI}{[$-$4.7, +12.0]}
\newcommand{\anGCrossRef}{51.1}
\newcommand{\anGCrossRfour}{50.4}
\newcommand{\anGCrossTwelve}{48.9}
\newcommand{\anGSeven}{+1.59}
\newcommand{\anGSevenCI}{[$-$0.50, +3.82]}
\newcommand{\anGShare}{85}
\newcommand{\anGThree}{+0.99}
\newcommand{\anGThreeCI}{[$-$1.34, +3.49]}
\newcommand{\anZEAloneEight}{224}
\newcommand{\anZEAloneFour}{100}
\newcommand{\anZEAloneX}{160}
\newcommand{\attBlurTwoDocVQA}{+0.004}
\newcommand{\attBlurTwoInfoVQA}{+0.013}
\newcommand{\attBlurTwoTextVQA}{+0.009}
\newcommand{\attCostHi}{0.21}
\newcommand{\attCostLo}{0.16}

\newcommand{\aurocDocVQAAtt}{0.927}
\newcommand{\aurocDocVQAConf}{0.850}
\newcommand{\aurocInfoVQAAtt}{0.927}
\newcommand{\aurocInfoVQAConf}{0.869}
\newcommand{\aurocTextVQAAtt}{0.938}
\newcommand{\aurocTextVQAConf}{0.856}
\newcommand{\beHrHi}{5.53}
\newcommand{\beHrLo}{1.05}
\newcommand{\beHrOverHi}{7.5}
\newcommand{\beHrOverLo}{1.2}
\newcommand{\beOneMpBelow}{7}
\newcommand{\beOneMpGrossHi}{11.2}
\newcommand{\beOneMpGrossLo}{3.6}
\newcommand{\beOneMpHiBelow}{0.93}
\newcommand{\beOneMpLo}{0.41}
\newcommand{\beOneMpOverHi}{13.6}
\newcommand{\beOneMpOverLo}{5.7}
\newcommand{\beTbGross}{$-$1.4}
\newcommand{\beXlrs}{0.78}
\newcommand{\beXlrsGross}{+0.9}

\newcommand{\bonfThresh}{0.0014}

\newcommand{\cOneChartQA}{+0.013}
\newcommand{\cOneChartQACI}{[+0.006, +0.021]}

\newcommand{\cOneDocVQA}{+0.060}

\newcommand{\cOneInfoVQA}{+0.048}

\newcommand{\cOneIvDocVQA}{+0.067}
\newcommand{\cOneIvInfoVQA}{+0.039}

\newcommand{\cOneTextVQA}{+0.051}
\newcommand{\cOneTextVQACI}{[+0.041, +0.062]}

\newcommand{\cTwoChartQA}{$-$0.08}
\newcommand{\cTwoInfoVQA}{+2.15}
\newcommand{\cTwoIv}{+0.21}
\newcommand{\cTwoIvCI}{[+0.05, +0.37]}
\newcommand{\cTwoP}{0.029}
\newcommand{\cTwoPooled}{+0.74}
\newcommand{\cTwoPooledCI}{[+0.49, +0.95]}
\newcommand{\cTwoThree}{+0.36}
\newcommand{\cTwoThreeCI}{[+0.08, +0.63]}
\newcommand{\capOurs}{3.2}
\newcommand{\capTheirs}{12.8}

\newcommand{\cbCOneCISeven}{[$-$1.5, +2.1]}
\newcommand{\cbCOneCIThree}{[$-$0.6, +2.4]}
\newcommand{\cbCOneHiSeven}{+1.2}
\newcommand{\cbCOneHiThree}{+1.7}
\newcommand{\cbCOneLoSeven}{$-$0.6}
\newcommand{\cbCOneLoThree}{+0.7}
\newcommand{\cbCOneSeven}{+0.3}
\newcommand{\cbCOneThree}{+0.9}
\newcommand{\cbCTwoCISeven}{[+3.3, +8.5]}
\newcommand{\cbCTwoCIThree}{[+0.4, +5.0]}
\newcommand{\cbCTwoSeven}{+5.8}
\newcommand{\cbCTwoThree}{+2.7}
\newcommand{\cbCTwoTimeSeven}{17}
\newcommand{\cbCTwoTimeThree}{13}

\newcommand{\cbShareSeven}{0.44}
\newcommand{\cbShareThree}{0.42}

\newcommand{\cellAzSevenVstar}{74.9}

\newcommand{\cellAzThreeFour}{64.2}

\newcommand{\cellCzeroSevenVstar}{78.1}

\newcommand{\cellTpSevenFour}{66.4}

\newcommand{\cellXzeroSevenFour}{67.0}
\newcommand{\cellXzeroSevenVstar}{75.4}

\newcommand{\cellXzeroThreeFour}{64.6}

\newcommand{\clAllPos}{all four}
\newcommand{\clHi}{+0.036}
\newcommand{\clLo}{+0.014}

\newcommand{\cmGemCorr}{+0.002}
\newcommand{\cmGemCorrCI}{[$-$0.022, +0.026]}
\newcommand{\cmGemHead}{7.3}
\newcommand{\cmGemLift}{2.2}
\newcommand{\cmGemLiftRnd}{0.9}
\newcommand{\cmGemSpec}{+0.134}

\newcommand{\cmIvlCorr}{+0.025}

\newcommand{\cmIvlHead}{8.6}
\newcommand{\cmIvlSpec}{+0.260}

\newcommand{\cmQwenHead}{17.9}
\newcommand{\cmQwenSpec}{+0.284}

\newcommand{\cnBrokeAgree}{15.6}
\newcommand{\cnCostHi}{1.41}
\newcommand{\cnCostLo}{1.14}
\newcommand{\cnDevGain}{+11.4}
\newcommand{\cnFixAgree}{49.5}
\newcommand{\cnTestCI}{[$-$4.9, +0.6]}
\newcommand{\cnTestDelta}{$-$2.2}

\newcommand{\confOneCellsN}{15}
\newcommand{\confOneCellsPos}{15}
\newcommand{\confOneGainMax}{+0.033}
\newcommand{\confOnePooledIv}{+0.046}

\newcommand{\confOnePooledSeven}{+0.056}
\newcommand{\confOnePooledSevenCI}{[+0.050, +0.061]}
\newcommand{\confOnePooledThree}{+0.047}

\newcommand{\contHi}{0.072}
\newcommand{\contLo}{0.044}

\newcommand{\costSensCI}{[$-$0.99, $-$0.50]}
\newcommand{\costSensChartQA}{$-$1.82}
\newcommand{\costSensDelta}{$-$0.72}
\newcommand{\costSensDocVQA}{$-$0.31}
\newcommand{\costSensEThree}{$-$1.75}
\newcommand{\costSensEThreeCI}{[$-$3.46, $-$0.37]}
\newcommand{\costSensInfoVQA}{$-$0.68}

\newcommand{\costSensTextVQA}{$-$0.06}
\newcommand{\covAttCI}{[$-$0.030, +0.083]}
\newcommand{\covAttDelta}{+0.030}
\newcommand{\covAttShare}{77}

\newcommand{\covN}{1{,}771}
\newcommand{\covNAll}{3{,}499}
\newcommand{\covPOneCov}{0.75}
\newcommand{\covPOneMiss}{0.55}

\newcommand{\covRndShare}{9}

\newcommand{\cropCostHi}{0.97}
\newcommand{\cropCostLo}{0.65}
\newcommand{\cropVoiWorse}{4}
\newcommand{\ctAzCI}{[$-$0.8, +1.6]}
\newcommand{\ctAzDelta}{+0.4}

\newcommand{\ctAzMs}{0.46}

\newcommand{\ctRandCI}{[+0.1, +2.0]}
\newcommand{\ctRandDelta}{+1.1}

\newcommand{\ctTFourCI}{[$-$0.8, +0.4]}
\newcommand{\ctTFourDelta}{$-$0.2}

\newcommand{\ctXzeroCI}{[$-$0.1, +1.9]}
\newcommand{\ctXzeroDelta}{+0.8}

\newcommand{\dOneDocVQA}{+0.044}
\newcommand{\dOneHolmMax}{0.0011}
\newcommand{\dOneInfoVQA}{+0.056}
\newcommand{\dOneTextVQA}{+0.061}
\newcommand{\dThreeDocVQA}{+0.33}
\newcommand{\dThreeInfoVQA}{+0.30}
\newcommand{\dThreeTextVQA}{+0.29}
\newcommand{\detHi}{0.020}
\newcommand{\detLo}{0.004}
\newcommand{\dmCrossEight}{+1.8}
\newcommand{\dmCrossEightCI}{[$-$6.2, +9.8]}
\newcommand{\dmCrossEightH}{0.0}

\newcommand{\dmCrossFour}{+6.2}
\newcommand{\dmCrossFourCI}{[+0.0, +13.6]}
\newcommand{\dmCrossFourH}{5.8}

\newcommand{\dmFocusBest}{0.66}
\newcommand{\dmFocusBestCI}{[0.56, 0.75]}
\newcommand{\dmFocusGate}{0.63}
\newcommand{\dmGateVsAlways}{$-$0.4}
\newcommand{\dmGateVsAlwaysCI}{[$-$1.9, +1.0]}
\newcommand{\dmHelp}{329}
\newcommand{\dmHurt}{122}
\newcommand{\dmRuleH}{4.25}

\newcommand{\dmRuleLoo}{5}
\newcommand{\dmRuleN}{9}
\newcommand{\dmRuleOneIn}{8}
\newcommand{\dmRuleOneLoo}{7}
\newcommand{\dmRuleRef}{70.9}
\newcommand{\dmSingleEight}{+19.2}
\newcommand{\dmSingleEightCI}{[+10.0, +29.3]}
\newcommand{\dmSingleEightH}{14.8}
\newcommand{\dmSingleEightRef}{+4.5}
\newcommand{\dmSingleFour}{+21.0}
\newcommand{\dmSingleFourCI}{[+13.5, +29.5]}
\newcommand{\dmSingleFourH}{13.5}
\newcommand{\dmSingleFourRef}{+7.5}
\newcommand{\dmVsAttr}{+12.2}
\newcommand{\dmVsAttrCI}{[+5.2, +19.1]}

\newcommand{\dmVsRel}{+5.3}
\newcommand{\dmVsRelCI}{[$-$5.3, +17.1]}

\newcommand{\docvqaPruneHalf}{80.8\%}

\newcommand{\docvqaVtHalf}{91.1\%}

\newcommand{\eOneCIChartQA}{[+0.014, +0.057]}

\newcommand{\eOneCtlGainMax}{+0.014}
\newcommand{\eOneDeltaChartQA}{+0.035}

\newcommand{\eOneNItems}{500}
\newcommand{\eOneP}{0.0001}
\newcommand{\eOnePooled}{+0.051}
\newcommand{\eOnePooledCI}{[+0.039, +0.062]}
\newcommand{\eOneTemp}{0.96}

\newcommand{\eThreeBestDocVQA}{VisionZip}

\newcommand{\eThreeCI}{[$-$2.11, +0.87]}
\newcommand{\eThreeDelta}{$-$0.42}
\newcommand{\eThreeDeltaChartQA}{$-$0.20}
\newcommand{\eThreeDeltaDocVQA}{+0.25}
\newcommand{\eThreeDeltaInfoVQA}{+0.41}
\newcommand{\eThreeDeltaTextVQA}{$-$2.14}

\newcommand{\eThreeFloorCostHi}{0.35}
\newcommand{\eThreeFloorCostLo}{0.28}
\newcommand{\eThreeLowBaseCostHi}{0.34}
\newcommand{\eThreeLowBaseCostLo}{0.27}

\newcommand{\eThreeLowCI}{[+3.0, +7.7]}
\newcommand{\eThreeLowChartQA}{+6.2}
\newcommand{\eThreeLowDocVQA}{+10.0}
\newcommand{\eThreeLowInfoVQA}{+10.8}
\newcommand{\eThreeLowPooled}{+5.4}
\newcommand{\eThreeLowTextVQA}{$-$5.2}

\newcommand{\eThreeP}{0.78}
\newcommand{\eThreePruneFlopHi}{0.59}
\newcommand{\eThreePruneFlopLo}{0.52}

\newcommand{\eThreeVoiCostChart}{0.59}
\newcommand{\eThreeVoiCostHi}{0.59}
\newcommand{\eThreeVoiCostLo}{0.49}

\newcommand{\eTwoDOneDocVQA}{+0.072}
\newcommand{\eTwoDOneInfoVQA}{+0.056}
\newcommand{\eTwoDOneTextVQA}{+0.045}

\newcommand{\eTwoDThreeDocVQA}{+0.32}
\newcommand{\eTwoDThreeInfoVQA}{+0.21}
\newcommand{\eTwoDThreeTextVQA}{+0.26}
\newcommand{\eTwoHolmMax}{0.0007}
\newcommand{\eTwoN}{1{,}000}

\newcommand{\fOneAz}{0.46}
\newcommand{\fOneProbe}{0.38}
\newcommand{\fOneRfour}{0.30}
\newcommand{\famFailN}{22}
\newcommand{\famNoP}{S18, S51}
\newcommand{\famNoPN}{2}

\newcommand{\famPendTxt}{}
\newcommand{\famSurvive}{S16, S17, S18b, S21c, E1, E2, S43, S44, S47, S48, S57, S66}
\newcommand{\famSurviveN}{12}
\newcommand{\fcN}{404}
\newcommand{\fcNPer}{400}
\newcommand{\fcNeedHi}{660}
\newcommand{\fcNeedLo}{500}
\newcommand{\fcPowerOne}{0.25}
\newcommand{\fcPowerTwo}{0.62}
\newcommand{\fcRule}{0.70}
\newcommand{\fcSE}{1.03}
\newcommand{\fillRndDocVQA}{$-$0.008}
\newcommand{\fillRndInfoVQA}{$-$0.009}
\newcommand{\fillRndTextVQA}{$-$0.006}

\newcommand{\frMsSubT}{908}

\newcommand{\frN}{1{,}008}
\newcommand{\frNZE}{208}
\newcommand{\frShareAll}{38}
\newcommand{\frShareSub}{30}
\newcommand{\frShareSubCI}{[5, 78]}

\newcommand{\frSubZE}{75.1}
\newcommand{\frTwelveCI}{[$-$0.8, +6.4]}
\newcommand{\frTwelveDiff}{+2.8}
\newcommand{\frTwelveOverRef}{+0.7}
\newcommand{\frTwelveOverRefX}{4.5}
\newcommand{\frTwelveX}{10}
\newcommand{\frZECI}{[+4.8, +24.0]}
\newcommand{\frZEDiff}{+14.6}
\newcommand{\frZEx}{41}
\newcommand{\fusedBlocks}{26}
\newcommand{\fusedChartCostFastV}{0.72}
\newcommand{\fusedChartTargetFastV}{0.56}
\newcommand{\fusedCostHalfChartQA}{0.60}

\newcommand{\fusedFOne}{+0.18}
\newcommand{\fusedFOneCI}{[$-$0.47, +0.77]}

\newcommand{\fusedFOneHolm}{0.58}

\newcommand{\fusedFOneP}{0.29}

\newcommand{\fusedFTwo}{$-$0.05}
\newcommand{\fusedFTwoCI}{[$-$1.68, +1.18]}
\newcommand{\fusedFTwoChartQA}{+1.6}
\newcommand{\fusedFTwoDocVQA}{+0.8}
\newcommand{\fusedFTwoHolm}{0.60}
\newcommand{\fusedFTwoInfoVQA}{$-$0.4}
\newcommand{\fusedFTwoP}{0.60}
\newcommand{\fusedFTwoTextVQA}{$-$2.2}
\newcommand{\fusedVabcHiChartQA}{+5.8}
\newcommand{\fusedVabcHiDocVQA}{+5.3}
\newcommand{\fusedVabcHiInfoVQA}{+3.2}
\newcommand{\fusedVabcHiTextVQA}{$-$1.1}
\newcommand{\fusedVabcLoChartQA}{+4.4}
\newcommand{\fusedVabcLoDocVQA}{+1.2}
\newcommand{\fusedVabcLoInfoVQA}{+0.5}
\newcommand{\fusedVabcLoTextVQA}{$-$3.4}
\newcommand{\fusedZoomAgreeHi}{97}
\newcommand{\fusedZoomAgreeLo}{90}

\newcommand{\gOneEst}{$-$19.8}

\newcommand{\gOneThreeBHolm}{0.0012}

\newcommand{\gTwoEst}{$-$13.7}

\newcommand{\gTwoPHolm}{1.000}

\newcommand{\gapSameEight}{$-$1.6}
\newcommand{\gapSameFour}{$-$0.6}
\newcommand{\gapSameThree}{$-$0.2}
\newcommand{\gapSameVstar}{+1.6}
\newcommand{\gapSevenAvg}{$-$3.6}
\newcommand{\gapSevenEight}{$-$2.6}
\newcommand{\gapSevenFour}{$-$4.6}

\newcommand{\gapSevenVstar}{$-$3.7}

\newcommand{\gapTabFour}{$-$4.9}

\newcommand{\gcPb}{$-$3.3}
\newcommand{\gcPbCI}{[$-$5.1, $-$1.5]}

\newcommand{\gfFOneHolm}{0.0004}
\newcommand{\gfFTwoHolm}{0.069}
\newcommand{\gfHit}{0.53}
\newcommand{\gfHitCur}{0.17}
\newcommand{\gfMOneAuc}{0.816}
\newcommand{\gfMOneAucCrop}{0.795}
\newcommand{\gfMOneHolm}{0.33}

\newcommand{\gmKone}{45.2}
\newcommand{\gmKtwo}{43.8}
\newcommand{\gmKtwoCost}{2.02}

\newcommand{\gmOne}{+0.007}
\newcommand{\gmOneCI}{[$-$0.038, +0.053]}
\newcommand{\gmOneHolm}{1.00}
\newcommand{\gmPs}{45.4}
\newcommand{\gmRef}{45.7}
\newcommand{\gmRfour}{42.8}
\newcommand{\gmRnd}{43.9}
\newcommand{\gmThree}{$-$1.84}
\newcommand{\gmThreeCI}{[$-$4.52, +0.89]}
\newcommand{\gmThreeHolm}{1.00}
\newcommand{\gmTwo}{$-$1.60}
\newcommand{\gmTwoCI}{[$-$4.45, +1.22]}
\newcommand{\gmTwoHolm}{1.00}

\newcommand{\grCorr}{+0.031}

\newcommand{\grHeadVsRule}{+0.017}
\newcommand{\grPan}{93}
\newcommand{\grR}{+0.039}
\newcommand{\grRCI}{[+0.024, +0.054]}

\newcommand{\grRN}{2{,}100}

\newcommand{\gtF}{+0.002}
\newcommand{\gtFAgree}{+0.031}
\newcommand{\gtFAgreeCI}{[+0.015, +0.048]}
\newcommand{\gtFCI}{[$-$0.023, +0.026]}
\newcommand{\gtFDoc}{$-$0.056}

\newcommand{\gtFP}{0.44}
\newcommand{\gtH}{4.60}
\newcommand{\gtHFourK}{$-$0.75}
\newcommand{\gtHThr}{5}
\newcommand{\gtHVstar}{9.95}
\newcommand{\gtKone}{50.6}
\newcommand{\gtKtwo}{51.8}
\newcommand{\gtKtwoCost}{2.26}
\newcommand{\gtN}{991}
\newcommand{\gtOne}{+0.010}
\newcommand{\gtOneCI}{[$-$0.042, +0.061]}
\newcommand{\gtOneHolm}{1.00}
\newcommand{\gtPs}{52.9}
\newcommand{\gtRef}{52.7}
\newcommand{\gtRfour}{48.1}
\newcommand{\gtRnd}{49.4}
\newcommand{\gtThree}{$-$0.98}
\newcommand{\gtThreeCI}{[$-$5.13, +3.14]}
\newcommand{\gtThreeFourK}{+0.12}
\newcommand{\gtThreeHolm}{1.00}
\newcommand{\gtThreeVstar}{$-$2.09}
\newcommand{\gtTwo}{$-$1.16}
\newcommand{\gtTwoCI}{[$-$5.25, +3.04]}
\newcommand{\gtTwoHolm}{1.00}
\newcommand{\gvAccCzero}{56.4}

\newcommand{\gvAccOracle}{60.9}
\newcommand{\gvAccRand}{56.0}

\newcommand{\gvAccRfour}{55.3}
\newcommand{\gvAccTFour}{57.1}
\newcommand{\gvAccZoom}{56.7}

\newcommand{\gvDRand}{+1.2}
\newcommand{\gvDRandCI}{[$-$0.1, +2.5]}

\newcommand{\gvEscCzeroBudget}{93}

\newcommand{\gvHead}{+3.8}
\newcommand{\gvHeadCI}{[+2.4, +5.3]}

\newcommand{\gvHiB}{0.50}
\newcommand{\gvHiDCzero}{$-$0.1}
\newcommand{\gvHiDCzeroCI}{[$-$0.3, +0.0]}

\newcommand{\gvHiDRand}{+0.3}
\newcommand{\gvHiDRandCI}{[$-$0.3, +0.9]}

\newcommand{\gvLoB}{0.40}
\newcommand{\gvLoDCzero}{+2.8}
\newcommand{\gvLoDCzeroCI}{[+1.2, +4.5]}

\newcommand{\gvLoDRand}{+2.5}
\newcommand{\gvLoDRandCI}{[+0.9, +4.2]}
\newcommand{\gvLoDRandP}{0.004}

\newcommand{\gvN}{1{,}008}
\newcommand{\gvNBoot}{10{,}000}
\newcommand{\gvQ}{46}
\newcommand{\gvRandTimeQ}{93}

\newcommand{\hOneCI}{[+0.1, +4.0]}
\newcommand{\hOneDelta}{+1.9}

\newcommand{\hOnePHolm}{0.101}
\newcommand{\hOneVerdict}{does not pass}
\newcommand{\hThreeABudHi}{+3.0}
\newcommand{\hThreeABudLo}{+3.1}
\newcommand{\hThreeABudMid}{+3.3}
\newcommand{\hThreeACI}{[+1.7, +4.7]}
\newcommand{\hThreeADelta}{+3.1}
\newcommand{\hThreeAEight}{+2.3}
\newcommand{\hThreeAFour}{+4.0}

\newcommand{\hThreeAPHolm}{$<$0.001}
\newcommand{\hThreeAVerdict}{passes}

\newcommand{\hThreeBCI}{[+0.2, +3.5]}
\newcommand{\hThreeBDelta}{+1.8}

\newcommand{\hThreeBP}{0.034}
\newcommand{\hThreeBPHolm}{0.101}
\newcommand{\hThreeBVerdict}{does not pass}

\newcommand{\hThreeBVstarBuds}{$-$0.4/$-$1.9/$-$1.9}

\newcommand{\hTwoCI}{[$-$0.7, +3.1]}
\newcommand{\hTwoDelta}{+1.2}
\newcommand{\hTwoP}{0.147}
\newcommand{\hTwoPHolm}{0.147}
\newcommand{\hTwoVerdict}{does not pass}
\newcommand{\hcA}{$-$0.38}
\newcommand{\hcACI}{[$-$0.89, +0.11]}

\newcommand{\hcB}{$-$0.36}
\newcommand{\hcC}{$-$0.24}
\newcommand{\hcCCI}{[$-$1.42, +0.84]}
\newcommand{\hcCp}{0.69}
\newcommand{\hcHolmOne}{1.00}
\newcommand{\hcImg}{968}
\newcommand{\hcN}{1{,}500}
\newcommand{\hcTA}{$-$0.58}
\newcommand{\hcTB}{$-$0.58}
\newcommand{\hcTC}{$-$2.06}

\newcommand{\hrGainHi}{4}
\newcommand{\hrGainLo}{2}

\newcommand{\hrLwAlwaysEightK}{73.9\%}
\newcommand{\hrLwAlwaysFourK}{76.5\%}

\newcommand{\hrOneNative}{$-$4.96}
\newcommand{\hrOneVoi}{$-$1.26}
\newcommand{\hrOneVoiCI}{[$-$2.99, +0.48]}

\newcommand{\hrRefFourK}{70.9\%}

\newcommand{\hrTwoCI}{[1.04, 1.14]}
\newcommand{\hrTwoMs}{1.087}

\newcommand{\hrVoiHiFourK}{70.1\%}

\newcommand{\hrVoiLoEightK}{64.0\%}
\newcommand{\hrVoiLoFourK}{68.0\%}

\newcommand{\hrVtLoEightK}{57.1\%}

\newcommand{\hybBest}{+0.34}
\newcommand{\hybBestCI}{[$-$0.96, +1.29]}
\newcommand{\hybBestCost}{0.60}
\newcommand{\hybNPol}{12}
\newcommand{\itCZeroHi}{26}
\newcommand{\itCZeroLo}{15}
\newcommand{\itCapMP}{2.4}
\newcommand{\itDevC}{0.749}
\newcommand{\itDevCI}{[+20.9, +26.5]}
\newcommand{\itDevDelta}{+23.6}
\newcommand{\itDevImg}{259}
\newcommand{\itDevN}{510}
\newcommand{\itDevX}{0.887}

\newcommand{\itLogitGap}{5.6}
\newcommand{\itQCZeroHi}{5}
\newcommand{\itQCZeroLo}{1}
\newcommand{\itTestC}{0.794}
\newcommand{\itTestCI}{[+2.4, +5.0]}
\newcommand{\itTestDelta}{+3.7}
\newcommand{\itTestImg}{260}
\newcommand{\itTestN}{1{,}280}
\newcommand{\itTestP}{0.20}
\newcommand{\itTestX}{0.825}
\newcommand{\itThumb}{53}
\newcommand{\itTileCap}{12}
\newcommand{\itValHi}{0.975}
\newcommand{\itValLo}{0.965}

\newcommand{\ivM}{+0.056}
\newcommand{\ivMCI}{[+0.040, +0.072]}
\newcommand{\ivMDocVQA}{+0.098}
\newcommand{\ivMHolm}{0.0004}
\newcommand{\ivMInfoVQA}{+0.063}
\newcommand{\ivMN}{1{,}200}
\newcommand{\ivMTextVQA}{+0.006}
\newcommand{\ivTextVQACI}{[+0.010, +0.029]}
\newcommand{\ivTextVQADelta}{+0.019}
\newcommand{\ivTextVQAp}{0.56}
\newcommand{\kOneDevChartQA}{+0.001}
\newcommand{\kOneDevDocVQA}{+0.007}
\newcommand{\kOneDevInfoVQA}{+0.022}
\newcommand{\kOneDevPass}{1}
\newcommand{\kOneDevTextVQA}{+0.018}
\newcommand{\koAlways}{79.7}
\newcommand{\koAuroc}{0.43}
\newcommand{\koAurocCI}{[0.25, 0.64]}
\newcommand{\koCzero}{0.56}
\newcommand{\koGate}{68.2}
\newcommand{\koGateDelta}{$-$11.5}
\newcommand{\koGateDeltaCI}{[$-$19.6, $-$4.7]}
\newcommand{\koHelp}{68}
\newcommand{\koHurt}{15}
\newcommand{\koMs}{85}
\newcommand{\koN}{296}
\newcommand{\koNTau}{119}
\newcommand{\koNTauRnd}{1}
\newcommand{\koTau}{40.2}
\newcommand{\koTauHelp}{39.7}
\newcommand{\koTauHurt}{53.3}
\newcommand{\koTauRnd}{0.3}
\newcommand{\koThr}{0.72}
\newcommand{\latEZeroHalf}{1.29}

\newcommand{\latFusedAbove}{16}
\newcommand{\latFusedCells}{16}
\newcommand{\latFusedHalf}{1.27}
\newcommand{\latFusedHi}{1.73}

\newcommand{\latPruneHi}{0.95}
\newcommand{\latPruneLo}{0.90}
\newcommand{\latRefMsHi}{524}
\newcommand{\latRefMsLo}{258}
\newcommand{\latVtHalf}{1.06}
\newcommand{\latVtHi}{1.37}

\newcommand{\locFourHi}{+0.021}
\newcommand{\locFourLo}{$-$0.014}
\newcommand{\locHi}{0.046}
\newcommand{\locLo}{0.024}
\newcommand{\locShareHi}{89}
\newcommand{\locShareLo}{63}
\newcommand{\lookBCI}{[$-$2.3, +3.0]}
\newcommand{\lookBDelta}{+0.4}
\newcommand{\lookBP}{0.40}
\newcommand{\lookHOneDelta}{+1.2}
\newcommand{\lookHOneP}{0.28}
\newcommand{\lookIntCI}{[+1.0, +4.6]}
\newcommand{\lookIntDelta}{+2.8}
\newcommand{\lookIntP}{0.0065}
\newcommand{\lrCCost}{0.55}
\newcommand{\lrCMs}{1.18}

\newcommand{\lrVtMs}{0.78}
\newcommand{\ltKtwoDev}{0.74}
\newcommand{\ltKtwoTest}{0.76}
\newcommand{\ltSaveDev}{0.20}
\newcommand{\ltSaveKv}{0.06}
\newcommand{\ltSaveTest}{0.28}
\newcommand{\ltShareCpu}{13}
\newcommand{\ltShareCpuTest}{23}
\newcommand{\ltShareCropVit}{21}

\newcommand{\ltShareZoomLlm}{18}
\newcommand{\mAgree}{100}
\newcommand{\mAnchHi}{1.04}
\newcommand{\mAnchLo}{0.91}
\newcommand{\mFam}{36}
\newcommand{\mMIDAXHi}{0.55}

\newcommand{\mMIDBXLo}{0.40}

\newcommand{\mOneCI}{[+1.2, +5.0]}
\newcommand{\mOneDelta}{+3.1}
\newcommand{\mOnePHolm}{0.0036}

\newcommand{\mTwoCI}{[+2.7, +6.5]}
\newcommand{\mTwoDelta}{+4.6}
\newcommand{\mTwoPHolm}{0.0004}

\newcommand{\mdSevenMIDAOverR}{+1.5}
\newcommand{\mdSevenMIDBOverR}{$-$0.4}

\newcommand{\mdThreeMIDAOverR}{+2.6}
\newcommand{\mdThreeMIDBOverR}{+1.8}

\newcommand{\msVoiIvHi}{1.63}
\newcommand{\msVoiIvLo}{0.70}

\newcommand{\msVoiThreeHi}{1.79}
\newcommand{\msVoiThreeLo}{1.04}

\newcommand{\nLedger}{81}
\newcommand{\npAC}{69.3}

\newcommand{\npACx}{0.60}
\newcommand{\npAZ}{63.0}
\newcommand{\npAZx}{0.46}
\newcommand{\npDFv}{$-$2.5}
\newcommand{\npDFvCI}{[$-$9.0, +4.0]}
\newcommand{\npDTFour}{+4.2}
\newcommand{\npDTFourCI}{[+1.0, +7.6]}
\newcommand{\npFv}{70.7}
\newcommand{\npFvx}{0.87}
\newcommand{\npN}{360}
\newcommand{\npNEight}{144}
\newcommand{\npNFour}{216}
\newcommand{\npRFour}{60.6}
\newcommand{\npRef}{71.4}
\newcommand{\npTC}{68.2}
\newcommand{\npTFour}{64.0}
\newcommand{\npTFourx}{0.43}
\newcommand{\pCOneHolm}{$<$0.001}

\newcommand{\pDevAtt}{71.6}
\newcommand{\pDevAttMs}{1.37}
\newcommand{\pDevCasc}{+1.04}

\newcommand{\pDevCascP}{0.26}
\newcommand{\pDevCrop}{73.7}

\newcommand{\pDevCropMs}{0.75}

\newcommand{\pDevCropScaleHr}{1.39--1.41}

\newcommand{\pDevRef}{70.8}

\newcommand{\pOneChartQA}{+0.067}
\newcommand{\pOneDocVQA}{+0.344}
\newcommand{\pOneInfoVQA}{+0.266}
\newcommand{\pOneTextVQA}{+0.190}

\newcommand{\pTAttChg}{57}
\newcommand{\pTAttGain}{22}
\newcommand{\pTAttLost}{18}
\newcommand{\pTChg}{177}

\newcommand{\pTCropMs}{0.76}
\newcommand{\pTCropScale}{1.40}
\newcommand{\pTGain}{44}

\newcommand{\pTLost}{65}
\newcommand{\pTN}{539}
\newcommand{\pTOne}{$-$2.72}
\newcommand{\pTOneCI}{[$-$5.84, $-$0.06]}

\newcommand{\pTThree}{$-$6.12}
\newcommand{\pTThreeCI}{[$-$10.07, $-$2.06]}

\newcommand{\pTTwo}{$-$5.07}
\newcommand{\pTTwoCI}{[$-$9.11, $-$1.66]}

\newcommand{\pbFreeFused}{+1.7}

\newcommand{\pbFreeSixteen}{+1.9}

\newcommand{\pbKTime}{0.73}
\newcommand{\pbKTok}{0.45}
\newcommand{\pbKstarFused}{0.5}
\newcommand{\pbKstarHrSeven}{1}
\newcommand{\pbKstarHrThree}{1}
\newcommand{\pbKstarSixteen}{0.25}
\newcommand{\pruneMinSeven}{0.68}
\newcommand{\pruneMinThree}{0.80}

\newcommand{\ptBTwo}{passes}

\newcommand{\ptCrAccRfour}{50.4}

\newcommand{\ptCrAccTFour}{48.8}

\newcommand{\ptCrAccZoom}{48.3}

\newcommand{\ptCrBroken}{34}
\newcommand{\ptCrClusters}{158}

\newcommand{\ptCrEsc}{352}
\newcommand{\ptCrFixed}{22}

\newcommand{\ptCrN}{720}
\newcommand{\ptCrShare}{71}

\newcommand{\ptDominated}{none}

\newcommand{\ptHoneFastvP}{1.000}

\newcommand{\ptHoneHi}{+1.6}

\newcommand{\ptHoneLo}{$-$0.1}

\newcommand{\ptHoneTimeHi}{0.52}
\newcommand{\ptHoneTimeLo}{0.42}

\newcommand{\ptHtwoAbsHi}{2.0}
\newcommand{\ptHtwoAbsLo}{1.5}

\newcommand{\ptHtwoHi}{$-$1.5}

\newcommand{\ptHtwoLo}{$-$2.0}

\newcommand{\ptHtwoTimeHi}{0.48}
\newcommand{\ptHtwoTimeLo}{0.39}

\newcommand{\ptN}{1{,}008}
\newcommand{\ptNBoot}{10{,}000}

\newcommand{\ptSiAccRfour}{67.4}

\newcommand{\ptSiAccTFour}{78.1}

\newcommand{\ptSiBroken}{3}
\newcommand{\ptSiClusters}{67}

\newcommand{\ptSiDPruneHi}{+1.7}
\newcommand{\ptSiDPruneLo}{$-$1.4}
\newcommand{\ptSiDRef}{$-$0.7}
\newcommand{\ptSiDRefCI}{[$-$4.8, +3.4]}

\newcommand{\ptSiDRfour}{+10.8}
\newcommand{\ptSiDRfourCI}{[+5.7, +16.4]}
\newcommand{\ptSiDRfourP}{$<$0.001}

\newcommand{\ptSiEsc}{108}
\newcommand{\ptSiFixed}{34}

\newcommand{\ptSiMsTFour}{889}
\newcommand{\ptSiN}{288}
\newcommand{\ptSiShare}{29}
\newcommand{\ptSiXTFour}{0.40}

\newcommand{\pvBest}{+0.05}
\newcommand{\pvBestCI}{[$-$0.62, +0.33]}
\newcommand{\pvBestName}{PV-C1 on 1-MP, S27 (fused)}
\newcommand{\pvNScopes}{22}
\newcommand{\qNNeg}{11}
\newcommand{\qNPos}{2}
\newcommand{\qNegHi}{0.36}

\newcommand{\qPosHi}{9.85}
\newcommand{\qPosLo}{1.73}

\newcommand{\qSep}{(0.42, 1.35)}
\newcommand{\qcA}{+2.3}
\newcommand{\qcACI}{[+0.2, +4.4]}
\newcommand{\qcAP}{0.035}
\newcommand{\qcASeven}{+3.9}
\newcommand{\qcATwo}{+0.7}

\newcommand{\qcCropXSeven}{0.58}
\newcommand{\qcCropXTwo}{0.42}
\newcommand{\qcS}{+0.036}
\newcommand{\qcSCI}{[+0.019, +0.053]}
\newcommand{\qcSP}{0.0004}
\newcommand{\qcVstarCropSeven}{46.4}
\newcommand{\qcVstarRSeven}{56.8}
\newcommand{\qcZoomGainSeven}{+2.0}
\newcommand{\qcZoomGainTwo}{+2.0}
\newcommand{\qsCI}{[+0.041, +0.089]}
\newcommand{\qsDelta}{+0.065}
\newcommand{\qsImg}{351}
\newcommand{\qsN}{1{,}213}
\newcommand{\qsP}{0.0001}
\newcommand{\qsSevenC}{0.636}
\newcommand{\qsSevenCS}{0.717}
\newcommand{\qsSevenD}{+0.081}
\newcommand{\qsTwoC}{0.711}
\newcommand{\qsTwoCS}{0.759}
\newcommand{\qsTwoD}{+0.048}
\newcommand{\qvAzSevenEight}{63.6}
\newcommand{\qvAzSevenFour}{64.9}
\newcommand{\qvAzSevenV}{54.5}
\newcommand{\qvCos}{0.13}
\newcommand{\qvImgDev}{168}
\newcommand{\qvImgTest}{351}

\newcommand{\qvPowerTwo}{0.66}
\newcommand{\qvQOneCI}{[$-$2.2, +2.4]}
\newcommand{\qvQOneDelta}{+0.19}
\newcommand{\qvQOneP}{0.47}
\newcommand{\qvQOneSevenD}{+0.26}
\newcommand{\qvQOneTwoD}{+0.12}
\newcommand{\qvQTwoDiff}{$-$0.044}
\newcommand{\qvQTwoSeven}{0.668 vs.\ 0.747}
\newcommand{\qvQTwoTwo}{0.768 vs.\ 0.777}
\newcommand{\qvRefSevenV}{78.8}
\newcommand{\qvRqSevenEight}{57.2}
\newcommand{\qvRqSevenFour}{67.3}
\newcommand{\qvRqSevenV}{50.0}

\newcommand{\rTwoSevenWorstExcess}{+1.3}
\newcommand{\rTwoVoiFive}{11}
\newcommand{\rTwoVoiTwo}{8}
\newcommand{\rTwoVtFive}{8}
\newcommand{\rTwoVtTwo}{10}

\newcommand{\rawXAtt}{0.408}

\newcommand{\rawXLow}{0.400}
\newcommand{\rawXRef}{0.431}
\newcommand{\rawXRnd}{0.405}
\newcommand{\rcEFour}{$-$0.057}

\newcommand{\rcEOne}{$-$0.021}

\newcommand{\rcEThree}{$-$0.007}

\newcommand{\rcETwo}{$-$0.009}

\newcommand{\rcSensEFour}{$-$0.044}
\newcommand{\rcSensEFourCI}{[$-$0.064, $-$0.024]}
\newcommand{\rcSensEOne}{$-$0.020}
\newcommand{\rcSensEOneCI}{[$-$0.024, $-$0.016]}
\newcommand{\rcSensEThree}{$-$0.003}
\newcommand{\rcSensEThreeCI}{[$-$0.006, +0.000]}
\newcommand{\rcSensETwo}{$-$0.009}
\newcommand{\rcSensETwoCI}{[$-$0.013, $-$0.006]}
\newcommand{\rcTFourMinHi}{24}
\newcommand{\rcTFourMinLo}{19}
\newcommand{\rcValidityHi}{0.905}
\newcommand{\rcValidityLo}{0.79}
\newcommand{\refSameFour}{62.8}
\newcommand{\rhAccHit}{81.2}
\newcommand{\rhAccKtwo}{79.1}
\newcommand{\rhAccMiss}{57.1}

\newcommand{\rhAdj}{$-$0.7}
\newcommand{\rhAdjCI}{[$-$2.6, +0.9]}
\newcommand{\rhAdjKtwo}{+0.4}
\newcommand{\rhAdjKtwoCI}{[$-$3.6, +4.3]}
\newcommand{\rhAtt}{89.0}

\newcommand{\rhKone}{64.9}
\newcommand{\rhKtwo}{74.9}
\newcommand{\rhMedTarget}{0.08}
\newcommand{\rhNaive}{+2.6}
\newcommand{\rhNaiveKtwo}{+7.0}
\newcommand{\rhRegion}{13}
\newcommand{\rhRel}{80.1}
\newcommand{\rhRepGain}{+13.6}
\newcommand{\rhRepGainCI}{[+7.9, +19.4]}
\newcommand{\rhRepMean}{68.1}
\newcommand{\rhRepRel}{81.7}
\newcommand{\rhRnd}{11.0}
\newcommand{\rhTbAdj}{+0.3}
\newcommand{\rhTbAtt}{41.5}

\newcommand{\rhTbRnd}{1.5}
\newcommand{\rhoDocVQA}{$-$0.90}
\newcommand{\rhoInfoVQA}{$-$0.70}
\newcommand{\rhoTextVQA}{$-$1.00}

\newcommand{\rsLoPoolCI}{[+0.7, +5.5]}
\newcommand{\rsLoPoolDelta}{+3.0}

\newcommand{\rzCISeven}{[+17.1, +20.3]}
\newcommand{\rzCIThree}{[+17.1, +20.8]}

\newcommand{\rzCZeroNoPassHi}{182}
\newcommand{\rzCZeroNoPassLo}{116}
\newcommand{\rzCostDiff}{0}

\newcommand{\rzDeltaSeven}{+18.7}
\newcommand{\rzDeltaThree}{+18.9}
\newcommand{\rzDiagAcc}{1 / 5 / 10 / 20 / 30 / 50}
\newcommand{\rzDiagErr}{0 / 0 / 0 / 0.057 / 0.091 / 0.224}
\newcommand{\rzDiagN}{3 / 17 / 34 / 70 / 99 / 147}
\newcommand{\rzFirstN}{3}

\newcommand{\rzNImg}{519}
\newcommand{\rzNItems}{1{,}791}
\newcommand{\rzNSplits}{200}
\newcommand{\rzPHolm}{0.0002}
\newcommand{\rzRatio}{8}
\newcommand{\rzRegDelta}{0.0}
\newcommand{\rzRegNoPass}{200}
\newcommand{\rzRegP}{1}
\newcommand{\rzSensSeven}{+29.3}
\newcommand{\rzSensThree}{+23.7}
\newcommand{\rzShareHi}{33}
\newcommand{\rzShareLo}{12}
\newcommand{\rzValAllHi}{0.84}
\newcommand{\rzValAllLo}{0.74}
\newcommand{\rzValHi}{0.97}
\newcommand{\rzValLo}{0.855}
\newcommand{\rzValThreeLast}{0.855}
\newcommand{\rzXMinDelta}{+17.0}
\newcommand{\sbA}{$-$0.008}
\newcommand{\sbACI}{[$-$0.032, +0.013]}
\newcommand{\sbAHolm}{0.78}
\newcommand{\sbB}{+0.025}
\newcommand{\sbBCI}{[+0.015, +0.036]}
\newcommand{\sbBChartQA}{$-$0.002}
\newcommand{\sbBDocVQA}{+0.029}
\newcommand{\sbBHolm}{0.0004}
\newcommand{\sbBInfoVQA}{+0.025}
\newcommand{\sbBTextVQA}{+0.048}
\newcommand{\sbC}{+0.031}
\newcommand{\sbCCI}{[+0.019, +0.040]}
\newcommand{\sbCHolm}{0.0004}
\newcommand{\sbD}{+0.024}
\newcommand{\sbDCI}{[+0.012, +0.037]}

\newcommand{\sbN}{1{,}800}
\newcommand{\sbPTrueCorrBeat}{2}
\newcommand{\sbPTrueWin}{4}
\newcommand{\selNCells}{9}
\newcommand{\selNPass}{2}
\newcommand{\simAccRangePts}{0.04}

\newcommand{\simCOneEmb}{+0.029}
\newcommand{\simCOneInd}{+0.043}

\newcommand{\softSOne}{$-$0.004}
\newcommand{\softSOneCI}{[$-$0.0048, $-$0.0024]}
\newcommand{\softSOneIv}{$-$0.002}
\newcommand{\softSOneThree}{$-$0.002}
\newcommand{\softSTwo}{+0.0001}
\newcommand{\softSTwoCI}{[$-$0.0001, +0.0003]}
\newcommand{\spCI}{[$-$1.3, +3.5]}
\newcommand{\spDiff}{+1.1}

\newcommand{\spN}{1{,}008}
\newcommand{\spP}{0.225}
\newcommand{\spQEight}{0.70}
\newcommand{\spQEightPred}{5.4}
\newcommand{\spQFour}{1.87}
\newcommand{\spQFourPred}{2.9}
\newcommand{\spRefCI}{[$-$7.2, $-$1.3]}
\newcommand{\spRefCost}{0.40}
\newcommand{\spRefDiff}{$-$4.3}
\newcommand{\spSetEight}{+0.4}
\newcommand{\spSetFour}{+3.0}
\newcommand{\spXEight}{+0.065}
\newcommand{\spXFour}{+0.136}

\newcommand{\svIncMax}{+0.66}
\newcommand{\svNetMax}{$-$0.16}
\newcommand{\svPermHi}{+0.73}
\newcommand{\svPermLo}{+0.30}
\newcommand{\sxAZeroMin}{100}
\newcommand{\sxCZeroPSeven}{0.0037}
\newcommand{\sxCZeroPThree}{0.0003}
\newcommand{\sxCZeroSeven}{+2.33}
\newcommand{\sxCZeroThree}{+2.18}
\newcommand{\sxDHi}{1.15}
\newcommand{\sxDLo}{0.96}
\newcommand{\sxDevAFiveSeven}{+0.03}
\newcommand{\sxDevCISeven}{[+0.9, +3.6]}
\newcommand{\sxDevCIThree}{[$-$0.4, +2.1]}

\newcommand{\sxDevDSeven}{+2.3}
\newcommand{\sxDevDThree}{+0.9}
\newcommand{\sxDevPSeven}{0.002}
\newcommand{\sxDevRatioSeven}{1.77}
\newcommand{\sxDevRatioThree}{1.67}
\newcommand{\sxDevRows}{511}

\newcommand{\sxRescueAttDev}{30}

\newcommand{\sxRescueVoiDev}{42}

\newcommand{\sxTestRows}{1{,}280}
\newcommand{\sxVOneCI}{[$-$0.25, +1.35]}
\newcommand{\sxVOneDelta}{+0.55}
\newcommand{\sxVOneP}{0.126}
\newcommand{\sxVOnePHolm}{0.126}
\newcommand{\sxVTwoCI}{[+0.09, +2.59]}
\newcommand{\sxVTwoDelta}{+1.31}
\newcommand{\sxVTwoP}{0.039}
\newcommand{\sxVTwoPHolm}{0.078}
\newcommand{\szEstHi}{1.56}
\newcommand{\szEstLo}{1.31}
\newcommand{\szMeasHi}{1.96}
\newcommand{\szMeasLo}{1.66}
\newcommand{\szcCqGlobal}{+0.007}
\newcommand{\szcCqGlobalCI}{[$-$0.003, +0.016]}

\newcommand{\szcCqPRef}{0.40}

\newcommand{\szcOthPRefHi}{0.69}
\newcommand{\szcOthPRefLo}{0.53}
\newcommand{\tfBrokenCut}{83}

\newcommand{\tfFixedKept}{56}

\newcommand{\tkCrop}{2{,}962}
\newcommand{\tkCropCtx}{1{,}942}

\newcommand{\tkRef}{4{,}037}
\newcommand{\tkZoom}{1{,}539}

\newcommand{\tpACallMax}{5}
\newcommand{\tpACallMin}{0}

\newcommand{\tpAMsThree}{0.42}

\newcommand{\tpBMsThree}{0.44}
\newcommand{\tpRecHi}{6.5}
\newcommand{\tpRecLo}{4.2}
\newcommand{\tpVstarDelta}{+1.8}
\newcommand{\tpVstarFour}{+0.0}
\newcommand{\tpVstarSix}{+4.2}

\newcommand{\tsDocProbeLo}{72}

\newcommand{\tsHrProbeHi}{38}

\newcommand{\vdAucConfHRSeven}{0.70}

\newcommand{\vdAucDcalHRSeven}{0.92}

\newcommand{\vdAucStabHRSeven}{0.84}

\newcommand{\vdAucVoiHRSeven}{0.56}

\newcommand{\vdHeadSix}{12.9}
\newcommand{\vdHeadTB}{2.5}
\newcommand{\vdHeadTwSev}{13.1}
\newcommand{\vdHeadXL}{3.1}

\newcommand{\vdOverSix}{$-$3.1}

\newcommand{\vdOverTwSev}{$-$1.2}

\newcommand{\vdRankSix}{+2.4}

\newcommand{\vdRankTwSev}{+1.6}

\newcommand{\vdResidMax}{0.2}
\newcommand{\vdSelectHRSeven}{$-$1.3}

\newcommand{\vdSelectSix}{$-$1.2}

\newcommand{\vdSelectTwSev}{$-$1.7}

\newcommand{\vdZgtRefTB}{3.5}

\newcommand{\vdZgtRefXL}{5.3}

\newcommand{\vdZltRefTB}{7.4}

\newcommand{\vdZltRefXL}{7.6}
\newcommand{\vdZoomgainHRSeven}{+4.9}

\newcommand{\vdZoomgainSix}{+3.5}

\newcommand{\vfAZeroSame}{98.8}
\newcommand{\vfBlocksSame}{23}
\newcommand{\vfETwo}{1.50}
\newcommand{\vfETwoLo}{1.48}
\newcommand{\vfEZero}{1.64}
\newcommand{\vfFinalSame}{98.4}
\newcommand{\vfPct}{8}
\newcommand{\vstarAzSeven}{74.9}
\newcommand{\vstarRefSeven}{78.5}
\newcommand{\vvAHr}{+1.48}

\newcommand{\vvAThree}{+0.77}
\newcommand{\vvAThreeCI}{[+0.01, +1.54]}
\newcommand{\vvBHr}{+1.77}
\newcommand{\vvBSixteen}{$-$0.37}

\newcommand{\vvCEightK}{+2.71}
\newcommand{\vvCFourK}{+3.21}
\newcommand{\vvCHr}{+1.91}
\newcommand{\vvCHrCI}{[+0.47, +3.06]}

\newcommand{\vvCSixteen}{$-$1.90}
\newcommand{\vvCThree}{+1.94}
\newcommand{\vvCThreeCI}{[+0.63, +3.04]}
\newcommand{\vvCThreeEightK}{+2.75}
\newcommand{\vvCThreeFourK}{+1.33}
\newcommand{\vvCThreeVstar}{+1.75}
\newcommand{\vvCVstar}{$-$0.17}
\newcommand{\vvHolmA}{0.037}
\newcommand{\vvHolmB}{0.037}
\newcommand{\vvHolmC}{0.005}

\newcommand{\xcatComRea}{$-$6.9}
\newcommand{\xcatCou}{$-$10.4}
\newcommand{\xcatLanUse}{$-$2.1}

\newcommand{\xcatObjPro}{$-$6.9}
\newcommand{\xcatObjSpa}{$-$4.0}

\newcommand{\xfDiff}{+0.132}

\newcommand{\xfHDiff}{+0.012}
\newcommand{\xfHP}{0.08}
\newcommand{\xfHolm}{0.0002}

\newcommand{\xfN}{1{,}008}
\newcommand{\xfRatioEight}{0.48}
\newcommand{\xfRatioFour}{0.50}

\newcommand{\zbAccRef}{48.7}
\newcommand{\zbAccRq}{41.3}
\newcommand{\zbAccZoom}{48.0}
\newcommand{\zbCAuroc}{0.66}
\newcommand{\zbDeltaA}{$-$2.1}
\newcommand{\zbDeltaB}{+0.7}
\newcommand{\zbDeltaC}{+0.7}
\newcommand{\zbErrors}{88}
\newcommand{\zbHeadroom}{7.3}
\newcommand{\zbHeadroomHi}{12.8}
\newcommand{\zbHeadroomLo}{2.0}
\newcommand{\zbImgs}{148}
\newcommand{\zbIvlAtt}{48.7}
\newcommand{\zbIvlRecovery}{82}
\newcommand{\zbIvlRef}{50.0}
\newcommand{\zbIvlRefOverRq}{1.8}
\newcommand{\zbIvlRq}{42.7}
\newcommand{\zbMPmed}{3.4}
\newcommand{\zbMcq}{620}
\newcommand{\zbMcqMP}{554}
\newcommand{\zbMsProbe}{1030}
\newcommand{\zbMsRef}{2748}
\newcommand{\zbMsRq}{805}
\newcommand{\zbMsZoom}{1247}
\newcommand{\zbN}{150}
\newcommand{\zbQwenRefOverRq}{3.4}
\newcommand{\zbRecovery}{91}
\newcommand{\zbSpeed}{2.67}
\newcommand{\zbXAuroc}{0.70}

\newcommand{\ziAccTLo}{57.7}

\newcommand{\ziAlways}{56.9}
\newcommand{\ziAlwaysCost}{0.52}
\newcommand{\ziCI}{[+0.9, +5.8]}
\newcommand{\ziCostTHi}{0.50}
\newcommand{\ziCostTLo}{0.40}

\newcommand{\ziDiff}{+3.3}

\newcommand{\ziGainMax}{+2.5}

\newcommand{\ziGainMin}{+1.7}
\newcommand{\ziKOneCI}{[+0.5, +5.4]}
\newcommand{\ziKOneDiff}{+2.9}
\newcommand{\ziKOneP}{0.022}
\newcommand{\ziN}{1{,}008}
\newcommand{\ziP}{0.011}
\newcommand{\ziRef}{59.0}

\newcommand{\ziRefDiffHi}{$-$2.1}
\newcommand{\ziRefDiffLo}{$-$1.3}

\newcommand{\ziRfour}{55.3}
\newcommand{\ziRfourCost}{0.29}
\newcommand{\ziZoomHiHi}{91}
\newcommand{\ziZoomHiLo}{85}
\newcommand{\ziZoomLoHi}{26}
\newcommand{\ziZoomLoLo}{19}

\newcommand{\voi}{\textsc{VOI}}
\newcommand{\fullpass}{\textsc{full}}

\newcommand{\rnd}{\textsc{rnd}}

\icmltitlerunning{Look Again, Then Trust}

\begin{document}
\raggedbottom
\ifdefined\ARXIV\hypersetup{pdfsubject={arXiv preprint}}\else\hypersetup{pdfsubject={Under review (anonymous submission)}}\fi
\twocolumn[
  \icmltitle{Look Again, Then Trust:\\
  Question-Conditioned Zooming for Low-Resolution VLM Inference}
  \icmlsetsymbol{equal}{*}
  \ifdefined\ARXIV
  \begin{icmlauthorlist}
    \icmlauthor{Tan N. Do}{hcmut}
    \icmlauthor{Tu A. Nguyen}{hcmut}
    \icmlauthor{Lan V. Truong}{hcmut}
  \end{icmlauthorlist}
  \icmlaffiliation{hcmut}{Faculty of Computer Science and Engineering, Ho Chi Minh City University of Technology (HCMUT), Vietnam National University Ho Chi Minh City (VNU-HCM), Vietnam. Emails: Tan N. Do \textless{}tan.dongoc@hcmut.edu.vn\textgreater{}, Tu A. Nguyen \textless{}tu.nguyendevwork@hcmut.edu.vn\textgreater{}, Lan V. Truong \textless{}lantv@hcmut.edu.vn\textgreater{}}
  \icmlcorrespondingauthor{Lan V. Truong}{lantv@hcmut.edu.vn}
  \else
  \begin{icmlauthorlist}
    \icmlauthor{Anonymous Authors}{anon}
  \end{icmlauthorlist}
  \icmlaffiliation{anon}{Anonymous Institution}
  \icmlcorrespondingauthor{Anonymous}{anonymous@example.com}
  \fi

  \icmlkeywords{vision-language models, visual zooming, uncertainty, adaptive resolution}

  \vskip 0.3in

  \begin{abstract}
Vision-language models (VLMs) spend most of their inference cost on visual tokens, so a natural strategy is to answer from a low-resolution view and look harder only when needed. We study a training-free way of looking harder, \emph{question-conditioned visual zooming}: the question-to-image attention already computed in the low-resolution pass selects a region, and the full-resolution tokens of that region are appended to the \emph{same} KV cache, at about 0.45$\times$ the full-image time and with no new detail beyond it. It is the cheapest way to look again: at matched measured time it is on par with a ViCrop-style crop that re-encodes the region (planned, descriptive: +0.9 / +0.3 points on Qwen2.5-VL-3B / 7B, margin $-1$), and the crop is more accurate, even than the full image, only with more time.
Our main finding concerns what this second look reveals. \textbf{Second-look stability}, whether the answer survives the zoom, predicts whether the low-resolution answer agrees with full-image inference better than confidence (pre-registered on six models of four families, with exceptions; on Qwen2-VL beyond confidence only), and better than an equally large random zoom, re-prompting, sampling consistency, P(True) or semantic entropy where tested. Erasing the region's pixels removes the advantage (Qwen), but most of it survives a re-read at low-resolution detail: what matters is re-reading the region the question attends to, more than added detail. A one-prefill teacher-forced score of the first answer, X$_0$, is stronger still on the value label.
As an action, the zoom pays on images far above the full-image cap: on V* and HR-Bench 4K/8K it beats uniformly raising the resolution at matched measured time on Qwen2.5-VL-3B and -7B (registered), and, with a gate, beats a confidence cascade on one of two models (3B: \hThreeADelta{} points, Holm $p$ \hThreeAPHolm, \rsLoPoolDelta{} on rows never used for design; 7B same sign, not significant). The gain comes mostly from the zoom itself; the gate adds little over always zooming (\ctAzDelta{} points). We report where zooming does not pay ($\approx$1-MP documents, near-cap images, and an encoder with global attention, Qwen2-VL, where the zoom and a re-encoded crop both give small gains) and list every registered test, failures included.
\end{abstract}
]

\printAffiliationsAndNotice{}

\begin{figure*}[!t]
\centering
\resizebox{\textwidth}{!}{\begin{tikzpicture}[
  font=\footnotesize,
  box/.style={draw, rounded corners=2pt, minimum height=1.05cm, align=center, inner sep=3pt, fill=blue!6},
  zoom/.style={box, fill=orange!14},
  dec/.style={draw, diamond, aspect=2.2, inner sep=1pt, align=center, fill=gray!10},
  outn/.style={draw, rounded corners=2pt, minimum height=0.6cm, align=center, fill=green!10, inner sep=3pt},
  full/.style={box, fill=red!8},
  arr/.style={-{Stealth[length=4pt]}, thick},
  lab/.style={font=\footnotesize, inner sep=1pt}
]
\node[box] (in) {image $I$\\ question $q$};
\node[box, right=0.55cm of in] (low) {\textbf{1. low-res pass}\\ $I\!\downarrow\!2$ per side\\ $\Rightarrow a_0,\ c_0$};
\node[zoom, right=0.6cm of low] (pr) {\textbf{2. cheap probe}\\ append \emph{half} of the attended\\ full-image tokens to the same KV;\\ teacher-force $a_0$ $\Rightarrow X_0$\\ (one prefill, no decoding)};
\node[dec, right=0.55cm of pr] (d0) {$X_0\ge t$?};
\node[zoom, right=0.7cm of d0] (zm) {\textbf{3. zoom}\\ append all attended tokens\\ to the same KV, decode\\ $\Rightarrow a_1$ (and $s=\mathbf 1[a_1{=}a_0]$)};
\node[dec, right=0.55cm of zm] (d1) {$a_1{=}a_0$\\ or $c_1\ge u$?};
\node[outn, right=0.6cm of d1] (o1) {return $a_1$\\ (trust)};
\node[outn, below=0.5cm of d0] (o0) {return $a_0$};
\node[full, below=0.5cm of d1] (fl) {\textbf{4. full image (REF)}};
\node[outn, right=0.6cm of fl] (oR) {return $a_{\mathrm{REF}}$};
\draw[arr] (in) -- (low);
\draw[arr] (low) -- (pr);
\draw[arr] (pr) -- (d0);
\draw[arr] (d0) -- node[lab, above] {no} (zm);
\draw[arr] (zm) -- (d1);
\draw[arr] (d1) -- node[lab, above] {yes} (o1);
\draw[arr] (d1) -- node[lab, right] {no} (fl);
\draw[arr] (fl) -- (oR);
\draw[arr] (d0) -- node[lab, right] {yes} (o0);
\node[lab, below=0.05cm of low, text=gray!70!black] {time $\approx\fOneRfour$};
\node[lab, below=0.12cm of pr, text=gray!70!black] {through the probe $\approx\fOneProbe$};
\node[lab, above=0.1cm of zm, text=gray!70!black] {through the zoom $\approx\fOneAz$ (without probe)};
\node[lab, below=0.08cm of fl, text=gray!70!black] {$+1.00$ (rarely; only unstable and unsure)};
\end{tikzpicture}}
\caption{\textbf{Question-conditioned zooming: look again, then trust.} The method is the zoom (steps 1 and 3, the zoom applied to every item is ``always zoom''); the X$_0$ threshold in step 2 and the fallback in step 4 form an optional gate. (1)~A low-resolution pass gives $a_0$ and confidence $c_0$; (2)~attention ranks token blocks, half of the top blocks' full-image tokens are appended to the same KV cache and $a_0$ is scored by teacher forcing ($X_0$); (3)~if $X_0$ is low, all attended tokens are appended, $a_1$ is decoded and returned (trust) if the zoom is stable ($a_1=a_0$) or confident ($c_1\ge u$); otherwise (4)~the full image (REF) is run and its answer is returned. T4, the ablation, is this pipeline without branch~4. Times are means on the benchmark-table runs as fractions of the full-image mean time on HR-Bench 4K/8K (Qwen2.5-VL-3B, batch 1, L4); details in \cref{app:limitsfull}.}
\label{fig:pipeline}
\end{figure*}
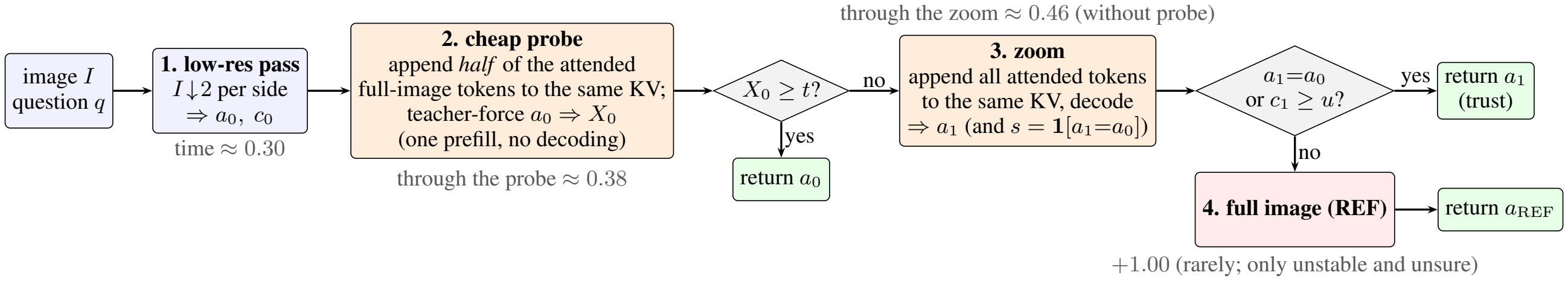

\section{Introduction}\label{sec:intro}
Large VLMs spend most of their inference cost on visual tokens. A natural policy answers from a cheap, low-resolution view and spends more only on questions that need it. The usual way to spend more is to escalate: re-run the model on the full image when the first answer looks uncertain. We study a cheaper and more targeted alternative, \emph{question-conditioned visual zooming}. The low-resolution pass already tells us where the question looked: its question-to-image attention. We take the full-resolution tokens of the most-attended region and append them to the \emph{same} KV cache, so the model looks again at the region the question is about without re-encoding or re-reading the whole image (\cref{fig:pipeline}).

The second look is both an action and a measurement. As a measurement it asks whether the first answer \emph{survives} the zoom. Confidence describes the evidence the model has; it need not reflect small print, a distant object or a table cell that downscaling erased. Second-look stability instead tests the answer against the evidence it was missing. Here, to \emph{trust} an answer means to rank it among those that agree with full-image inference: a ranking, not a guarantee. Three research questions organise the paper.

\textbf{RQ1, the insight: does second-look stability predict agreement with full-image inference beyond confidence?}
\emph{Yes, with exceptions: across six models it ranks agreement better than confidence, random zoom and four other uncertainty signals (registered), even on Qwen2-VL, where looking again gains little accuracy; it needs the region's content; a one-prefill teacher-forced score X$_0$ is stronger still} (\cref{sec:rq1}).

\textbf{RQ2, the action: what does question-conditioned zooming buy at matched measured time?}
\emph{On V* and HR-Bench 4K/8K it beats uniformly raising the resolution on both Qwen2.5-VL models (registered) and a confidence cascade on 3B (registered; 7B same sign, not significant), \gapSameThree{} (3B) and \gapSevenAvg{} points (7B) from the full image on the same items. Most of the gain comes from the zoom itself; the adaptive gate adds little, and no policy buys a calibrated-risk saving} (\cref{sec:rq2}).

\textbf{RQ3, scope: when does it hold?}
\emph{The signal holds across models and text-rich benchmarks except ChartQA. The zoom pays only on images far above the full-image cap, with an encoder whose local features survive encoding a region alone; it does not pay on Qwen2-VL or $\approx$1-MP documents} (\cref{sec:rq3,sec:when}).

\paragraph{Notation.} \emph{REF}: the full-image pass. \emph{R4}: the low-resolution pass (half the side, about a quarter of the tokens), giving $a_0$ and its confidence $c_0$. \emph{ATT}: the full-image tokens of the most-attended blocks, appended to the same KV cache; \emph{RND}: as many tokens in random blocks. \emph{X$_0$}: the teacher-forced score of $a_0$ after ATT tokens. \emph{T4+} (the gated policy): probe with X$_0$, zoom if doubtful, and run REF only for a zoom answer that is unstable ($a_1\neq a_0$) and unsure ($c_1<u$); \emph{T4}: the ablation without that branch. \emph{Always zoom}: the zoom on every item, no probe. \emph{Reading guide.} Hypothesis labels are local to a study: H1--H3 belong to the benchmark table (S57), M1--M2 to the mid-resolution test (S59). Study numbers (S16--S67) appear only in parentheses and key the ledger (\cref{app:ledger}); the main claims are in \cref{tab:core}.
\paragraph{Contributions.} (1)~\emph{Question-conditioned zooming into the same KV cache} (\cref{sec:method}): a training-free second look that reuses the low-resolution prefill's own attention to choose the region and appends only that region's full-resolution tokens, at under half of a full-image pass on V* and HR-Bench. (2)~\emph{Second-look stability as a predictor of agreement with full-image inference} (RQ1), our main insight: registered evidence that stability under the attended zoom, and its one-prefill version X$_0$, rank the low-resolution answer beyond confidence, random zoom, re-prompting, sampling, P(True) and semantic entropy, with an erasure test showing that it needs the region's content. (3)~\emph{The zoom as an action at matched measured time} (RQ2): it beats single-pass mid-resolution on both Qwen2.5-VL models and the confidence cascade on 3B (registered), and is on par with a ViCrop-style crop at matched time (planned comparison, both models). We do \emph{not} claim the adaptive gate as a contribution: it adds little over always zooming, its gain over the cascade is registered on one model, and it buys no calibrated-risk saving. (4)~\emph{Scope, with negative results} (RQ3): where zooming does not pay, and a ledger of every candidate we ran (\cref{app:ledger}).

\section{Related Work}\label{sec:related}
\paragraph{Multi-pass inference and token pruning.} The closest cascade is the risk-controlled two-stage design of~\citet{tan2026confidence}: answer from pruned tokens, re-answer low-confidence items with all tokens. Ours differs in what is re-supplied (only the attended region's tokens, in the same KV cache; the full image only for the rare answer that stays unstable and unsure) and in the first stage (a low-resolution view, in the spirit of VisionThink~\citep{yang2025visionthink} but training-free). Single-pass pruning (FastV~\citep{chen2024fastv}, VisionZip~\citep{visionzip2024}, SparseVLM~\citep{sparsevlm}, PyramidDrop~\citep{pyramiddrop}, DivPrune~\citep{divprune2025}, CDPruner~\citep{cdpruner2025}) removes tokens at a fixed ratio; we re-implement the first three (\cref{app:e3impl}). Conformal risk control~\citep{angelopoulos2022crc} and Learn-then-Test~\citep{angelopoulos2021ltt} calibrate acceptance; we use the latter in \cref{sec:risk}.

\paragraph{Zooming for accuracy.} Many methods use a second look to improve accuracy at much higher cost: attention-guided cropping (ViCrop~\citep{zhang2025vicrop}), tree search (ZoomEye~\citep{shen2024zoomeye}; about \frZEx$\times$ T4's time amortised over four option rotations, \anZEAloneX$\times$ standalone, in our measurements), a confidence-gated crop (LookWise~\citep{lookwise2026}), visual search (V*~\citep{wu2023vstar}), MCTS with an external expert (DyFo~\citep{dyfo2025}), multi-region aggregation (RegionFocus~\citep{regionfocus2025}), training-free hierarchical decoupling (HiDe~\citep{hide2025}) and RL-trained ``thinking with images'' (DeepEyes~\citep{zheng2025deepeyes}, Mini-o3~\citep{mini-o3}). Q-Zoom~\citep{qzoom2026} and Glance-ETD~\citep{glanceetd2026} are trained, and ViRGo~\citep{virgo2026} trains a router. LazyMCoT~\citep{lazymcot2026} routes by the conformally calibrated uncertainty of the initial prediction; X$_0$ instead scores that prediction after evidence is appended. We append the region to the same KV cache; \citet{kvreuse2026} reuse the visual KV cache across overlapping crops.

\paragraph{What is new relative to cropping and multi-pass inference.} Four differences; (i)--(iii) are design differences and (iv) is what we test. (i)~\emph{Where to look comes from the cheap pass itself}: the region is chosen by the question-to-image attention of the low-resolution prefill, with no extra pass, search or training (unlike the search- and training-based methods above). (ii)~\emph{The second look is incremental}: only the region's full-resolution tokens are appended to the same KV cache, so nothing is re-encoded or re-prefilled; attention-guided cropping such as ViCrop instead re-encodes a crop and re-reads the whole input, and cascades and VisionThink re-run the full image. This makes the look cheaper, not more accurate: the zoom prefills \tkZoom{} visual tokens against \tkCrop{} for a ViCrop-style crop, and at matched time the two are on par (\cref{sec:main57}). (iii)~\emph{The second look is used as a measurement, not only as an action}: cropping methods report the accuracy of the zoomed answer, and LookWise and confidence-gated cascades decide from the first answer's uncertainty, whereas we show that whether the answer \emph{survives} the zoom predicts agreement with full-image inference beyond confidence and other uncertainty signals, with random-zoom and erasure controls. (iv)~\emph{Comparisons are at matched measured time}: against a confidence cascade and against uniformly raising the resolution, with the full image as reference, rather than accuracy at higher cost.

\paragraph{Uncertainty for VLMs.} The nearest ideas are perturbation or sampling consistency~\citep{wang2023selfconsistency,selfconsistencyvlm}, verbalised self-evaluation (P(True);~\citealp{kadavath2022know}) and semantic entropy~\citep{kuhn2023semantic}; CIM~\citep{cim2026} skips high resolution when an epistemic-uncertainty percentile is low. VL-Uncertainty~\citep{vluncertainty2024} needs several decodes per item; VAUQ~\citep{vauq2026} removes salient regions, whereas our probe adds evidence in one prefill. Our second look is an \emph{intervention}, so random zoom and same-pixel re-prompting serve as controls.

\section{Method}\label{sec:method}
\paragraph{Question-conditioned zoom (the second look).} A VLM answers question $q$ about image $I$. The \emph{full-image pass} (REF) encodes $I$ into $N$ visual tokens. In the \emph{low-resolution pass} (R4), $I$ is resized by $1/2$ per side ($\approx N/4$ tokens) with position ids (M-RoPE for Qwen) kept in the original frame; InternVL uses fewer tiles instead (\cref{app:impl}).
Greedy decoding gives $a_0$ and the sequence confidence $c_0$. \emph{Attended zoom} (ATT) reads question-to-image attention from this prefill (layers $[8,20)$ of 28 for 7B, same relative depth for 3B), ranks $4{\times}4$ token blocks and appends the full-image tokens of the top blocks (a budget of $2\lceil N/16\rceil$ tokens) to the same KV cache. \emph{Random zoom} (RND) uses as many tokens in random blocks. \textbf{The zoom tokens are a subset of the REF token grid} (the image after the processor's pixel cap, $\le$1.0\,MP for text-rich benchmarks and $\le$\capOurs\,MP for high-resolution data), so the zoom never adds detail beyond REF.

\paragraph{Two scores.} \emph{Stability} is $s=\mathbf 1[a_1=a_0]$ after decoding $a_1$ from the appended tokens; the signal test scores each item by $c_0+s$ ($c_0$ orders items within the stable and unstable groups), and the registered label is agreement with the full-image answer, $\mathbf 1[a_0=a_{\fullpass}]$.
The \emph{teacher-forced score} X$_0$ appends the same kind of tokens $z$ and the re-read question but \emph{scores} $a_0$ instead of decoding: $X_0=\tfrac1{|a_0|}\sum_{t}\log p_\theta(a_{0,t}\mid \mathrm{KV}_{\mathrm{R4}},z,q,a_{0,<t})$, one prefill and no decoding. Variants append all selected blocks (about 520 tokens) or their upper half (HALF; a first-rectangle variant is in \cref{app:maindetail}). For X$_0$ the label is the \emph{value} label $v=\mathbf 1[a_{\fullpass}\text{ right},\,a_0\text{ wrong}]$, the case in which more pixels would help.

\paragraph{T4 (ablation): probe, then zoom if doubtful.} Run R4; run the HALF probe to get X$_0$; if X$_0\ge t$ return $a_0$; otherwise append all attended tokens, decode $a_1$ and return it (\cref{fig:pipeline}, branches 1--3). T4 never runs REF.
\textbf{Cost} is the measured, synchronised wall-clock time of every pass of the item (attention read, probe, zoom, and REF when called) divided by the full-image time, batch 1 on one L4; shared work is not subtracted and nothing is reused. The \emph{confidence cascade} $c_0\to$REF runs R4 and then REF if $c_0<t$; X$_0\to$REF and FastV-25$\to$REF are the same with X$_0$, or with a 25\%-token FastV first pass and its own confidence, as gate. Latency is never inferred from token counts.

\paragraph{T4+ (gated policy): look again, then trust; else the full image.} T4+ runs R4 and the HALF probe and zooms when X$_0<t_r$, $r$ the share of items sent to the zoom. If the zoom answer differs from the first ($a_1\neq a_0$, \emph{unstable}) and the zoom's confidence $c_1$ is below $u_q$, T4+ returns the REF answer; a stable item never calls REF. Thresholds are quantiles taken on the other half of the images ($t_r$ of X$_0$; $u_q$ of $c_1$ over escalated unstable items), with no labels. The operating point $(r,q)$ on a grid of $21\times5=105$ points ($q=0$ is T4) is chosen for a time budget $B$ by 2-fold image cross-fit: on one half pick the most accurate point whose mean time is at most $B\times$ the REF mean time (if none fits, the cheapest point, flagged), apply it to the other half, and swap.
\textbf{Matched-time comparison.} A comparator is a curve of cross-fitted operating points (escalation rates $0,0.05,\dots,1$); its accuracy at a time $x$ is the piecewise-linear interpolation in mean ms, i.e.\ time-sharing between two operating points. For T4+ the curve is read at T4+'s \emph{realised} mean time, not at $B$; for T4 (H1, H2) both curves are read at $B$. A time below a curve's cheapest point is not evaluable and counts as a failure ($p=1$).

\section{Protocol}\label{sec:protocol}
\textbf{Status tags.} \emph{Registered}: hypothesis, threshold and statistic frozen in version control before the test outputs were read, Holm-corrected inside its study. \emph{Pilot}: dev data and a go/no-go rule. \emph{Exploratory}: offline analysis on data already seen, criterion fixed before computation. \emph{Descriptive}: stored outputs, no test, no multiplicity correction.
\textbf{Splits and statistics.} Benchmarks are split into dev and test by image cluster ($\approx30\%$ of images in dev); dev is used for design, calibration and thresholds. The benchmark table (S57) is the exception: it runs the full benchmarks and fits every threshold and operating point by 2-fold image cross-fit, without the labels of the half it is applied to. Tests are one-sided image-cluster bootstraps (10{,}000 resamples, seed 42) with Holm correction~\citep{holm1979} inside a study for family-wise control, which is stricter inference than the norm in this literature (\cref{app:plans}); CIs are image-cluster bootstrap intervals (95\% unless marked CI90).
\textbf{Multiplicity and reuse.} Across all \mFam{} registered families (\cref{tab:families}), a Bonferroni line is \bonfThresh; \famSurviveN{} families have their claims below it, \famFailN{} do not, \famNoPN{} are decided by rules without a $p$\famPendTxt. S62 and S64 stopped before any test read and are not families. Among those not below it is the T4-ablation test (S49, $p=\ziP$), one registered confirmation on one model. Test items are reused and later hypotheses were chosen knowing earlier results, so agreement between studies is not independent replication.
\textbf{Disclosed looks and item reuse.} T4+ was specified after an unplanned read of 351 Qwen2.5-VL-3B S57 outputs (excluded from H3a, included in M1), and 984 of H3a's 1{,}440 items were used earlier to choose $B$ and the zoom action (full list: \cref{app:looks}).
\begin{table*}[!t]
\caption{\textbf{Confirmatory core} (registered results only; $n$: test or fresh items; Holm $p$ within each study). ``$<$ line'': Holm $p$ below the study-wide Bonferroni line \bonfThresh{} ($=0.05/\mFam$ families, \cref{tab:families}). H-rows: Holm $m=4$, only H3a holds. M-rows: Holm $m=2$, registered after the 3B benchmark-table read; both hold, M2 below the line. S57/S59 $p$-values are conditional on the cross-fitted thresholds and operating points. Last column: ledger key (\cref{app:ledger}).}
\label{tab:core}
\centering\footnotesize
\setlength{\tabcolsep}{6pt}
\begin{tabular}{llllcl}
\toprule
Claim & Model & $n$ & Holm $p$ & $<$ line & Ledger\\
\midrule
Attended $>$ random-zoom stability & Qwen-7B & 1{,}951--3{,}839/bench. & \pCOneHolm & yes & S16\\
Erasing the region removes it & Qwen-7B & 1{,}000/bench. & $\le$\dOneHolmMax & yes & S21c\\
Attended stab.\ $>$ best other signal (fresh items) & Qwen-3B & \sbN{} fresh & \sbCHolm & yes & S43\\
X$_0$ $>$ stability, value label (fresh items) & Qwen-3B & \xfN{} fresh & \xfHolm & yes & S47\\
T4 $>$ $c_0\to$REF, matched time (first 3B test) & Qwen-3B & \ziN{} fresh & \ziP & no & S49\\
T4 $>$ $c_0\to$REF, matched time (7B test) & Qwen-7B & \spN{} & \spP & no & S50\\
Stab.\ $>$ confidence, held-out (S64 test) & Qwen2-VL-7B/2B & 2$\times$\qsN & \qsP & yes & S66\\
Crop helps; crop stab.\ $>$ conf.\ (held-out) & Qwen2-VL-7B/2B & 2$\times$\qsN & \qcAP, \qcSP & no, yes & S67\\
\textbf{H3a:} T4+ $>$ $c_0\to$REF, matched time & Qwen-3B & 1{,}440$^\ast$ & \hThreeAPHolm & yes & S57\\
H1: T4 $>$ $c_0\to$REF, matched time & Qwen-3B & 1{,}791 & \hOnePHolm & no & S57\\
H2 (T4), H3b (T4+) $>$ $c_0\to$REF, matched time & Qwen-7B & 1{,}791 & \hTwoPHolm, \hThreeBPHolm & no & S57\\
\textbf{M1:} T4+ $>$ single-pass mid-res, matched time & Qwen-3B & 1{,}791 & \mOnePHolm & no & S59\\
\textbf{M2:} T4+ $>$ single-pass mid-res, matched time & Qwen-7B & 1{,}791 & \mTwoPHolm & yes & S59\\
\bottomrule
\end{tabular}
\\[1pt]{\footnotesize $^\ast$Items whose S57 outputs had not been read; 984 of them had been run in earlier studies and used to choose $B$ and the zoom action.}
\end{table*}
\textbf{Models, data, hardware.} Qwen2.5-VL-7B-Instruct, Qwen2.5-VL-3B-Instruct, InternVL3-8B and Gemma-3-4B-it~\citep{qwen25vl,internvl3,gemma3}, pinned revisions, bf16, batch 1, one greedy run per item. Text-rich benchmarks: TextVQA, DocVQA, ChartQA, InfoVQA, GQA~\citep{singh2019textvqa,mathew2021docvqa,masry2022chartqa,mathew2022infographicvqa,hudson2019gqa}; high resolution: V*~\citep{wu2023vstar} and HR-Bench 4K/8K~\citep{hrbench}. Each HR-Bench set is 200 questions in four option rotations (800 items) on 177 (4K) and 151 (8K) images; the bootstrap resamples images, so rotations stay together (4K images are crops of 8K ones: \cref{sec:limits}). Later studies ran on L4 GPUs, earlier ones on A100 or L4 (one type per cell; \cref{app:impl,app:compute}).

\section{RQ1: Does Second-Look Stability Predict Agreement with Full-Image Inference?}\label{sec:rq1}
\emph{Takeaway: yes, beyond confidence. Confidence alone leaves a gap that the stability of the answer under the question-conditioned zoom fills, and filling it needs the region's content.}
\subsection{Confidence alone}\label{sec:conf}
Confidence is a useful but incomplete ranker of which low-resolution answers agree with the full image: for 7B its AUROC is \aurocTextVQAConf{} (TextVQA), \aurocDocVQAConf{} (DocVQA) and \aurocInfoVQAConf{} (InfoVQA; \cref{tab:signal}). It is weaker still when the first pass has discarded tokens: in a cascade whose first pass keeps $N/4$ pruned tokens (the shape of~\citealp{tan2026confidence}), the same gate trails the low-resolution first pass at matched token cost in all twelve (model, benchmark) cells, e.g.\ 7B DocVQA \docvqaPruneHalf{} against \docvqaVtHalf{} (descriptive; \cref{app:algo}). The rest of the paper therefore starts from the low-resolution pass.

\subsection{Stability under an attended second look}\label{sec:signal}
\begin{table*}[!t]
\caption{\textbf{Does attended-zoom stability carry information that confidence does not?} Test AUROC for agreement with the full-image answer; $\Delta$ = ATT $-$ RND (attended minus random zoom stability, both added to conf$_0$) with 95\% image-cluster CI, and ``pass'' is the pre-registered rule.
$^\dagger$GQA is descriptive; full notes in \cref{app:limitsfull}.}
\label{tab:signal}
\centering\footnotesize
\begin{tabular}{llccccl}
\toprule
Model & Benchmark & conf$_0$ & +RND & +ATT & $\Delta$ (ATT$-$RND) [95\% CI] & Rule\\
\midrule
Qwen2.5-VL-7B & TextVQA & 0.856 & 0.888 & 0.938 & +0.051 [+0.041, +0.062] & pass \\
 & DocVQA & 0.850 & 0.867 & 0.927 & +0.060 [+0.050, +0.070] & pass \\
 & ChartQA & 0.913 & 0.921 & 0.935 & +0.013 [+0.006, +0.021] & below margin \\
 & InfoVQA & 0.869 & 0.879 & 0.927 & +0.048 [+0.037, +0.060] & pass \\
 & GQA$^\dagger$ & 0.869 & 0.885 & 0.913 & +0.028 [+0.019, +0.037] & desc. \\
\midrule
Qwen2.5-VL-3B & TextVQA & 0.865 & 0.886 & 0.925 & +0.039 [+0.028, +0.051] & pass \\
 & DocVQA & 0.863 & 0.883 & 0.935 & +0.052 [+0.040, +0.065] & pass \\
 & ChartQA & 0.907 & 0.916 & 0.918 & +0.002 [$-$0.006, +0.010] & below margin \\
 & InfoVQA & 0.855 & 0.863 & 0.898 & +0.034 [+0.021, +0.048] & pass \\
 & GQA$^\dagger$ & 0.821 & 0.841 & 0.877 & +0.035 [+0.022, +0.048] & desc. \\
\midrule
InternVL3-8B & TextVQA & 0.908 & 0.914 & 0.933 & +0.019 [+0.010, +0.029] & below margin \\
 & DocVQA & 0.806 & 0.837 & 0.905 & +0.067 [+0.051, +0.085] & pass \\
 & ChartQA & 0.931 & 0.934 & 0.937 & +0.002 [$-$0.007, +0.013] & below margin \\
 & InfoVQA & 0.815 & 0.826 & 0.865 & +0.039 [+0.025, +0.054] & pass \\
 & GQA$^\dagger$ & 0.863 & 0.876 & 0.898 & +0.022 [+0.005, +0.041] & desc. \\
\bottomrule
\end{tabular}
\end{table*}

\textbf{Claim.} Stability under attended zoom ranks items by agreement with the full-image answer better than stability under an equally large random zoom. Random zoom helps too, so the registered contrast is attended minus random.
\textbf{Evidence.} The registered rule passes for Qwen2.5-VL-7B (S16, Holm $p$ \pCOneHolm; DocVQA \cOneDocVQA, TextVQA \cOneTextVQA, InfoVQA \cOneInfoVQA) and for Qwen2.5-VL-3B (\cref{tab:signal}). On 7B, re-prompting with the same pixels and sampling add at most \eOneCtlGainMax{} AUROC to confidence, while attended stability exceeds the best control by \eOnePooled{} \eOnePooledCI{} (registered, E1; \cref{app:signal}).
\textbf{Against other uncertainty signals (registered, fresh items).} Attended stability exceeds the best of P(True), semantic entropy (five samples), re-prompting and sampling consistency by \sbC{} \sbCCI{} AUROC for agreement with the full-image answer (Holm $p=\sbCHolm$; \cref{tab:hc}). On the \emph{correctness} label the P(True) variant matches or exceeds it on \sbPTrueCorrBeat{} of 4 benchmarks (descriptive), so the signal complements confidence rather than replacing it; on V*/HR-Bench, $c_0+s$ ranks correctness above $c_0$ on \clAllPos{} models with a stability arm (\clLo{} to \clHi{} AUROC, descriptive). On selective risk for that label, adding attended stability to confidence lowers the risk--coverage area on all three models (descriptive; \cref{tab:selrisk}).

\subsection{Mechanism: it needs the region's content}\label{sec:mech}
\textbf{Evidence (registered).} With token count, positions and region fixed, erasing the pixels (blur or a mean-colour \textsc{fill}) removes the advantage over random zoom: on 7B the drop is \dOneTextVQA{} (TextVQA), \dOneDocVQA{} (DocVQA) and \dOneInfoVQA{} (InfoVQA), Holm $p\le\dOneHolmMax$ (\cref{fig:dose}, appendix); the 3B pattern is in \cref{app:signal}. A dev pilot agrees: hiding the attended low-resolution tokens changes the first answer in \koTau\% of items against \koTauRnd\% for random blocks.
\textbf{What it does not show.} Most of the advantage is already present when the region is re-presented at low-resolution detail (\locShareLo--\locShareHi\%, an upper bound, descriptive), so we do not claim that restored high-resolution detail carries it.

\subsection{A cheaper, stronger score: teacher-forced X$_0$}\label{sec:x0}
\begin{table}[!t]
\caption{\textbf{The teacher-forced score X$_0$ against stability $s$} (AUROC for the value label, Qwen2.5-VL-3B; CI90). HALF appends the upper half of the selected blocks (the first-rectangle variant K1 is in \cref{app:maindetail}); the last column is probe time relative to the stability probe (registered limit 0.60); full notes in \cref{app:limitsfull}.}
\label{tab:x0}
\centering\scriptsize
\setlength{\tabcolsep}{2.5pt}
\resizebox{\columnwidth}{!}{\begin{tabular}{llcccc}
\toprule
Study & Variant (tokens) & X0 & $s$ & $\Delta$ [CI90] & Probe time\\
\midrule
Dev pilot (HR-4K, TextVQA) & full (520 tok.) & 0.838 & 0.736 & +0.102 [+0.055, +0.152] & 0.78 / 0.53 \\
Dev pilot (HR-8K, V*) & HALF (267) & 0.827 & 0.748 & +0.079 [+0.033, +0.127] & 0.50 / 0.52 \\
\textbf{Registered} (fresh HR-4K, HR-8K) & \textbf{HALF} & \textbf{0.781} & 0.649 & \textbf{+0.132} [+0.080, +0.184] & 0.50 / 0.48 \\
\bottomrule
\end{tabular}}
\end{table}

\textbf{Evidence (registered, \xfN{} fresh rows, 3B).} Scoring the first answer after half of the attended tokens beats stability on the value label by \xfDiff{} AUROC (Holm $p=\xfHolm$) at \xfRatioFour{} and \xfRatioEight{} of the probe time, inside the registered limit of 0.60 (\cref{tab:x0}). Teacher forcing keeps information that the one-bit stability discards.
\textbf{Answer to RQ1.} Yes: second-look stability under the question-conditioned zoom predicts agreement with full-image inference beyond confidence and the other signals we tested, its advantage depends on the region's content under erasure (Qwen models only), and X$_0$ is its cheapest realisation. \emph{Where it fails:} ChartQA, for every model (7B \cOneChartQA).

\section{RQ2: What Does the Zoom Buy at Matched Time?}\label{sec:rq2}
\emph{Takeaway: on V* and HR-Bench 4K/8K, accuracy at equal measured time, from the zoom action itself; the adaptive gate is secondary. Not a lower cost at a calibrated risk, and nothing in time on $\approx$1-MP documents.}
\subsection{A cheap second look at matched time}\label{sec:main57}\label{sec:equalcost}
The registered benchmark table (S57; \cref{tab:main57}) runs V* and HR-Bench 4K/8K in full with Qwen2.5-VL-3B and -7B and compares every policy at measured mean time on one L4. T4 was frozen before any benchmark-table number; T4+ was added after the disclosed look of \cref{sec:protocol}. Four hypotheses compare a policy with $c_0\to$REF at matched mean time, averaged over $B\in\{0.40,0.50,0.60\}\times$REF and benchmarks, Holm $m=4$: H1/H2 for the ungated T4 and H3a/H3b for T4+, on 3B/7B (H3a excludes 351 items read earlier).
\begin{table*}[!t]
\caption{\textbf{Main benchmark table (S57).} Accuracy (\%) on V*, HR-Bench 4K and 8K (full benchmarks) and mean time as a share of the full-image mean time (ms/REF; mean of the three benchmarks' ratios), batch 1, one L4. Cascade, gate and T4 rows are each policy's cross-fitted curve read at $0.50\times$REF mean time (so ms/REF is 0.50); n/e: below the curve's cheapest point (not evaluable). T4+ is at the operating point chosen for $B=0.50$; its realised ms/REF can be lower, and H3a/H3b read the $c_0\to$REF curve at that realised time. $^\dagger$\,3B V* items were read before T4+ was specified (descriptive); $^\ddagger$\,3B HR-4K without rows 160--319 (640 items); REF on these same 640 items is \refSameFour, so T4+ is \gapSameFour{} points from REF there, not the \gapTabFour{} a reading against the 800-item REF row suggests (gap to REF on the same items: 3B V*/HR-4K/HR-8K \gapSameVstar/\gapSameFour/\gapSameEight, 7B \gapSevenVstar/\gapSevenFour/\gapSevenEight). H1/H2: T4 $-$ $c_0\to$REF, H3a/H3b: T4+ $-$ $c_0\to$REF, each averaged over $B\in\{0.40,0.50,0.60\}$ and benchmarks; Holm $m=4$; points, CI90.}
\label{tab:main57}
\centering\footnotesize
\resizebox{\textwidth}{!}{\begin{tabular}{lcccccccc}
\toprule
 & \multicolumn{4}{c}{Qwen2.5-VL-3B} & \multicolumn{4}{c}{Qwen2.5-VL-7B}\\
\cmidrule(lr){2-5}\cmidrule(lr){6-9}
Policy & V* & HR-4K & HR-8K & ms/REF & V* & HR-4K & HR-8K & ms/REF\\
\midrule
Full image (REF) & 70.2 & 67.1 & 59.5 & 1.00 & 78.5 & 71.0 & 64.1 & 1.00 \\
Low resolution only (R4) & 64.4 & 60.9 & 55.1 & 0.30 & 69.1 & 61.3 & 57.2 & 0.30 \\
FastV, 25\% & 69.1 & 65.9 & 57.8 & 0.81 & 78.5 & 67.6 & 61.8 & 0.70 \\
FastV, 50\% & 70.2 & 66.4 & 59.4 & 0.86 & 80.1 & 71.5 & 63.2 & 0.79 \\
VisionZip, 25\% & 72.8 & 64.6 & 60.2 & 1.00 & 80.6 & 69.2 & 62.4 & 0.84 \\
VisionZip, 50\% & 72.8 & 66.2 & 59.8 & 1.06 & 80.6 & 72.0 & 63.6 & 0.94 \\
SparseVLM, 25\% & 69.6 & 64.1 & 58.5 & 0.80 & 80.6 & 70.1 & 62.9 & 0.68 \\
SparseVLM, 50\% & 70.7 & 66.6 & 59.6 & 0.86 & 81.7 & 71.1 & 65.0 & 0.78 \\
Always zoom & 71.2 & 64.2 & 57.4 & 0.45 & 74.9 & 66.4 & 62.4 & 0.45 \\
\midrule
Confidence cascade $c_0\to$REF & 69.8 & 61.4 & 55.5 & 0.50 & 78.1 & 64.6 & 58.1 & 0.50 \\
X$_0\to$REF cascade & 70.4 & 64.6 & 57.2 & 0.50 & 75.4 & 67.0 & 61.9 & 0.50 \\
FastV-25$\to$REF cascade & n/e & n/e & n/e & --- & n/e & n/e & n/e & --- \\
Random gate (zoom) & 71.2 & 64.2 & 57.4 & 0.50 & 74.9 & 66.4 & 62.4 & 0.50 \\
T4 (probe, then zoom) & 71.2 & 64.2 & 57.4 & 0.50 & 74.9 & 66.4 & 62.4 & 0.50 \\
\textbf{T4+ (look again, then trust)} & 71.7$^\dagger$ & 62.2$^\ddagger$ & 57.9 & 0.42 & 74.9 & 66.4 & 61.5 & 0.44 \\
\midrule
H1 / H2: T4 $-$ $c_0\to$REF & \multicolumn{4}{c}{\scriptsize $\Delta=$ \hOneDelta{} \hOneCI, Holm $p=$ \hOnePHolm: \hOneVerdict{}} & \multicolumn{4}{c}{\scriptsize $\Delta=$ \hTwoDelta{} \hTwoCI, Holm $p=$ \hTwoPHolm: \hTwoVerdict{}}\\
H3a / H3b: T4+ $-$ $c_0\to$REF & \multicolumn{4}{c}{\scriptsize $\Delta=$ \hThreeADelta{} \hThreeACI, Holm $p=$ \hThreeAPHolm: \hThreeAVerdict{}} & \multicolumn{4}{c}{\scriptsize $\Delta=$ \hThreeBDelta{} \hThreeBCI, Holm $p=$ \hThreeBPHolm: \hThreeBVerdict{}}\\
\bottomrule
\end{tabular}}
\end{table*}

\begin{figure*}[!t]
\centering
\IfFileExists{figures/main57_curves.pdf}{\includegraphics[width=0.6\textwidth]{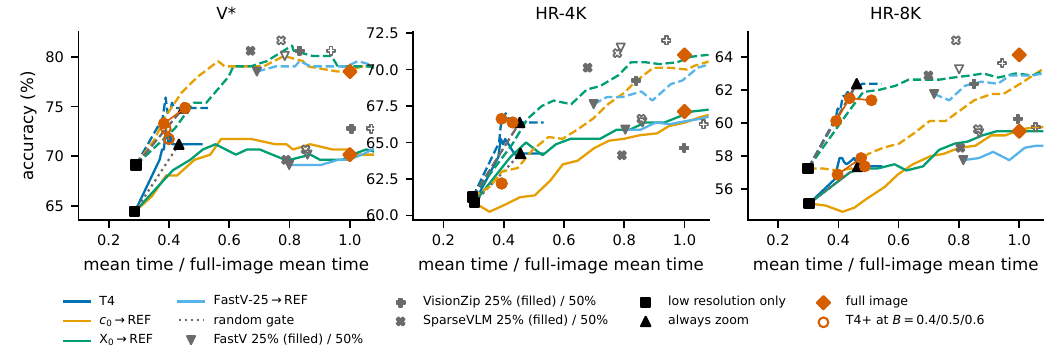}}{\fbox{\parbox{0.6\textwidth}{\centering\vspace{1.2em}\textcolor{gray}{pending: no benchmark-table artifact}\vspace{1.2em}}}}
\caption{\textbf{Accuracy against mean time (Pareto view).} Accuracy against measured mean time as a share of the full-image mean time, one panel per benchmark, Qwen2.5-VL-3B (solid) and 7B (dashed): T4, the cascades $c_0\to$REF, X$_0\to$REF and FastV-25$\to$REF, and a random gate (curves over escalation rates $0,0.05,\dots,1$, thresholds cross-fitted by image); T4+ at its operating points for $B=0.4,0.5,0.6$ (hollow: 3B V* items read before T4+ was specified; on HR-4K, T4+ excludes rows 160--319); fixed points for R4, always zoom, pruning at 25\%/50\% and REF.}
\label{fig:main57}
\end{figure*}
\textbf{The zoom family at matched time (descriptive).} Between 0.4 and 0.5 of the full-image time (\cref{fig:main57}) always zooming, T4 and T4+ are above the $c_0\to$REF cascade on HR-Bench for both models and on 3B V* (exceptions: 7B V*, and X$_0\to$REF on HR-4K); no pruning method has an operating point there (\cref{app:looks}).
\textbf{H3a (registered, 3B).} T4+ beats the confidence cascade at matched measured time by \hThreeADelta{} points (CI90 \hThreeACI; per budget \hThreeABudLo/\hThreeABudMid/\hThreeABudHi) on HR-4K without rows 160--319 plus HR-8K, Holm $p$ \hThreeAPHolm{} (conditional on the cross-fitted thresholds and operating points), below the study-wide line; descriptively \hThreeAFour{} on HR-4K and \hThreeAEight{} on HR-8K. On rows never used for design the pooled difference is \rsLoPoolDelta{} (CI90 \rsLoPoolCI; \cref{tab:rowsplit}).
\textbf{On 7B (H3b)} the gain is \hThreeBDelta{} points (CI90 \hThreeBCI), the same sign, but Holm $p=\hThreeBPHolm$: it \hThreeBVerdict. Both models gain \hrGainLo{} to \hrGainHi{} points on HR-Bench (descriptive); on V* the cascade leads (\cref{sec:limits}). The ungated ablation T4 passes on neither model (H1 \hOneDelta, H2 \hTwoDelta{} points; \cref{tab:main57}), so only H3a holds.
\textbf{The gate is secondary.} On these budgets it adds little: on 3B T4+ minus T4 at matched time is \ctTFourDelta{} points (CI90 \ctTFourCI), T4+ calls REF on \tpACallMin--\tpACallMax\% of items, and against always zooming at its own cost T4+ is \ctAzDelta{} points (CI90 \ctAzCI). The gate matters only below the always-zoom cost (\cref{app:gate}).
\textbf{Not a uniform increase in resolution (registered after the 3B benchmark-table read, before the 7B read).} S59 times single passes at 1.61 and 1.32 MP (\mMIDBXLo--\mMIDAXHi$\times$REF time), joins them with R4 and REF into a single-pass curve and reads T4+ minus that curve at T4+'s own mean time ($B\in\{0.4,0.5\}$; Holm $m=2$; \cref{tab:midres}). M1 (3B) is \mOneDelta{} points (CI90 \mOneCI, Holm $p=\mOnePHolm$, above the study-wide line), M2 (7B) \mTwoDelta{} (CI90 \mTwoCI, Holm $p=\mTwoPHolm$, below it): both hold. Mid-resolution single passes are at most marginally better than, and sometimes worse than, R4 (3B \mdThreeMIDBOverR/\mdThreeMIDAOverR{} points, 7B \mdSevenMIDBOverR/\mdSevenMIDAOverR), so the gain comes from re-reading the attended blocks, not from a uniform increase in resolution.
\textbf{Versus re-encoding a crop (planned, descriptive): on par at matched time, more accurate with more time.} A ViCrop-style crop re-encodes attended rectangles of the original image in a fresh prefill (\cref{tab:cropbase}). At T4+'s own time (\cbShareThree{} and \cbShareSeven$\times$REF) T4+ is on par with the crop's time-sharing frontier: \cbCOneThree{} (CI90 \cbCOneCIThree) on 3B and \cbCOneSeven{} (\cbCOneCISeven) on 7B, our pre-written ``on par'' case (margin $-1.0$ point, which both lower CI bounds cross; seen benchmarks). Always cropping is \cbCTwoThree{} / \cbCTwoSeven{} points more accurate than T4+, at about \cbCTwoTimeThree{} / \cbCTwoTimeSeven{} more points of REF time (unrounded), and even beats REF, because it reads pixels beyond REF's cap (\cref{app:cropbase}). The single passes ran on a Modal L4 (amendment 9.1; \cref{app:plans}).
\textbf{Where it applies (descriptive).} Savings exist only when REF is expensive (4K--8K images); on $\approx$1-MP documents T4+ loses to the confidence cascade (\cref{app:t4scope}).

\subsection{Risk: what cannot and what can be certified}\label{sec:risk}
Can the zoom lower the cost of a cascade calibrated to keep the risk of deviating from REF below $\varepsilon$ (Learn-then-Test,~\citealp{angelopoulos2021ltt})? Six registered tests say no (\cref{app:risk}): a one-stage confidence gate reaches the same risk at lower cost.
\textbf{Certified trust (exploratory).} Whether X$_0$ can certify the trust decision itself is open: a post hoc read on Qwen2.5-VL certifies about \rzRatio$\times$ confidence's share of items, and the registered InternVL3-8B test is positive but below its margin (\cref{app:cert,app:internvl}).
\textbf{Answer to RQ2.} On V* and HR-Bench 4K/8K question-conditioned zooming buys accuracy at matched measured time, and the gain comes from the zoom action itself: it beats a uniformly higher single-pass resolution on both models (M1, M2) and the confidence cascade on 3B (H3a; on 7B the same sign, not significant), while the X$_0$ gate adds only \ctAzDelta{} points over always zooming. It is not lossless: on the same items T4+ is \gapSameThree{} points from REF on 3B at \tpAMsThree$\times$REF time and \gapSevenAvg{} on 7B at \tpBMsThree$\times$. It buys no calibrated-risk saving, nothing in time on $\approx$1-MP documents, and a ViCrop-style crop matches it at equal time but is more accurate when given more time (S65).

\section{RQ3: Does It Generalise?}\label{sec:rq3}
\emph{Takeaway: second-look stability generalises across six models with exceptions (ChartQA). The zoom as an action is narrower: it pays on images far above the full-image cap with an encoder whose local features survive encoding a region alone, which suggests three conditions (\cref{sec:when}).}
\subsection{The signal across models and benchmarks}\label{sec:xmodel}
\begin{table}[!t]
\caption{\textbf{The signal on fresh items, by model.} $\Delta$AUROC of conf$_0$+$s_{\mathrm{ATT}}$ over conf$_0$+$s_{\mathrm{RND}}$ (95\% image-cluster CI), on items no earlier study had run (Qwen-3B: \sbN{} items, four benchmarks; InternVL3-8B: \ivMN{}, three; Gemma-3-4B: \grRN{}, three). Agreement label (registered) and correctness label ($a_0$ is right; descriptive for InternVL and Gemma). Last two columns: REF$-$R4 accuracy gap (points) and ATT$-$RND difference in the rate at which a wrong $a_0$ flips (descriptive). Study details in \cref{app:maindetail}.}
\label{tab:xmodel}
\centering\scriptsize
\setlength{\tabcolsep}{2.5pt}
\resizebox{\columnwidth}{!}{\begin{tabular}{lcccc}
\toprule
Model & Agreement label & Correctness label & Gap & Flip$|$wrong\\
\midrule
Qwen2.5-VL-3B & \textbf{+0.025} [+0.015, +0.036] & +0.024 [+0.012, +0.037] & 17.9 & +0.284 \\
InternVL3-8B & \textbf{+0.056} [+0.040, +0.072] & +0.025 [+0.003, +0.049] & 8.6 & +0.260 \\
Gemma-3-4B & \textbf{+0.039} [+0.024, +0.054] & +0.031 [+0.016, +0.047] & 7.3 & +0.134 \\
\bottomrule
\end{tabular}}
\end{table}

\textbf{Scope first.} The signal is registered on TextVQA, DocVQA and InfoVQA for Qwen2.5-VL-7B (S16), Qwen2.5-VL-3B (S17, S43) and InternVL3-8B (S44; it misses the TextVQA margin, \ivTextVQADelta), and for Gemma-3-4B (S48, replicating a post hoc finding after two failed replications). ChartQA fails for every model (\sbBChartQA{} on fresh 3B items). The erasure tests are Qwen-only.
\textbf{Evidence.} On items no earlier study had run, attended stability beats random-zoom stability on Qwen2.5-VL-3B (\sbB), InternVL3-8B (\ivM, Holm $p=\ivMHolm$) and Gemma-3-4B (\grR; all registered; \cref{tab:xmodel}). \textbf{Qwen2-VL (S66).} Where the cheap zoom gains little (below), stability still adds \qsDelta{} AUROC to confidence on held-out images (CI90 \qsCI, $p=\qsP$; \cref{app:qwen2vl}).
\subsection{The policy across models}\label{sec:policymodels}
On 7B, H3b has the same sign but fails Holm (\hThreeBDelta{} points, $p=\hThreeBPHolm$), as do H2 and S50; M2 passes (\cref{app:limitsfull}). \textbf{Other families.} On InternVL3-8B the certificate's gain misses its registered margin (\cref{sec:risk}); on Qwen2-VL both dev gates of the policy stop (S64, \cref{app:qwen2vl}).

\subsection{When does looking again pay? (post hoc)}\label{sec:when}
The negative and null results suggest three conditions for the cheap zoom, given after the results, with no claim of predictive validity. (a)~\emph{The image is far above the full-image cap.} The gains are on HR-Bench and V*; none on $\approx$1-MP documents (descriptive, \cref{app:scopeq}) or near-cap ZoomBench images (pilot, \cref{app:zoombench}). (b)~\emph{For the cheap KV-appended zoom, the encoder's local features must survive encoding a region alone.} Qwen2-VL's ViT attends globally (a region encoded alone has median cosine \qvCos{} to the same region in the full image); on held-out rows its KV zoom gains only \qcZoomGainSeven{} / \qcZoomGainTwo{} points (descriptive) and S64's policy stopped at dev; a re-encoded crop gains about as much (S67, \qcA{} points, Holm $p=\qcAP$, above the study-wide line), while the stability of either still adds to confidence (S66, S67). (c)~\emph{The full image is expensive relative to the low pass.} InternVL3 caps REF at \itTileCap{} tiles (about \itCapMP\,MP), so REF costs \zbIvlRefOverRq$\times$ R4 in the ZoomBench pilot against \zbQwenRefOverRq$\times$ for Qwen2.5-VL-7B (descriptive), leaving a cascade little to save. Each rests on one or two models.

\section{Limitations}\label{sec:limits}
\textbf{Cropping is the stronger action at higher cost.} A ViCrop-style crop is on par with T4+ at matched time but more accurate, even than REF, when given more time (a planned but descriptive comparison on seen benchmarks); we claim the zoom as the cheapest second look, not the most accurate.
\textbf{The gate is not a contribution.} We report T4+ because it is the policy we registered, but its adaptive gate adds little over always zooming at the registered budgets and its gain over the cascade is registered on one model; we make no claim that the gate generalises.
\textbf{Policy evidence is narrow.} H3a rests on HR-Bench 4K/8K on one model (V* was read before T4+ was specified), whose 4K images are crops of its 8K images and whose items are 200 questions in four rotations per set; 984 H3a items were used earlier for design. On 7B the gain does not pass Holm (H3b $p=\hThreeBPHolm$). Every benchmark-table and mid-resolution CI and $p$ is conditional on the cross-fitted thresholds (\cref{app:limitsfull}).
\textbf{Benchmarks and timing.} Registered policy evidence is on V* and HR-Bench 4K/8K only; on MME-RealWorld-Lite, TreeBench, XLRS-Bench and a ZoomBench pilot it is absent or negative (\cref{app:zoombench,app:limitsfull}). Timing is batch-1 L4 wall-clock of our own implementations.
\textbf{No fresh confirmation.} The HR-Bench policy results rest on about \fcNPer{} independent questions per model; a planned ZoomBench confirmation was stopped by its power check (\cref{app:fresh}).
\textbf{Stable-but-wrong answers.} T4+ trusts an answer that is wrong at low resolution and stays wrong under the zoom. On 7B V* the cascade is ahead at every budget (\hThreeBVstarBuds{} points at $B=0.4/0.5/0.6$), where the full image (\vstarRefSeven\%) beats always zooming (\vstarAzSeven\%).
\textbf{Post hoc labels.} The conditions of \cref{sec:when} and the S61 certificate are post hoc; registered extensions beyond Qwen2.5-VL did not confirm the policy side (S63, S64), only the signal and a re-encoded crop (S66, S67; S66's hypothesis was chosen after a dev read).
\textbf{Signal.} It fails on ChartQA; the erasure tests are Qwen-only; most of its advantage survives a zoom that adds no detail; the registered label is agreement with REF (on correctness the gain is smaller, descriptive). Short-answer VQA and multiple choice only; one greedy run per item (\cref{app:limitsfull}).

\section{Conclusion}\label{sec:concl}
Question-conditioned zooming appends the attended region's tokens to the low-resolution KV cache. Its main value is diagnostic: whether the answer survives this second look predicts agreement with full-image inference beyond confidence, on six models (RQ1). As an action it beats a uniformly higher resolution at matched time and is on par with a re-encoded crop, which is more accurate at higher cost; a gate adds little (RQ2). The action needs images far above the full-image cap and an encoder with local features; the signal does not (RQ3, post hoc).

\section*{Impact Statement}
This work studies when a vision-language model's low-resolution answer can be trusted and how to look again cheaply. A policy of this kind trades accuracy against the full image for time (the gated policy T4+ is \gapSameThree{} (3B) and \gapSevenAvg{} points (7B) from the full image on the same items; the ungated T4 was \spRefDiff{} points below it in an earlier 7B test, S50), so where an unnoticed reading error has serious consequences (e.g.\ medical or financial documents) it needs a separate check; our registered risk-control attempts did not reach a calibrated saving, and the post hoc certificate covers trusted answers only. We used public benchmarks only and collected no personal data. We are aware of no other specific societal consequence.
\ifdefined\ARXIV\else
\section*{AI Disclosure Statement}
The research questions, the main ideas and all decisions about which studies to run and what to claim are the authors'. The authors used generative AI tools (large language model coding and writing assistants) as assistants in four ways. (1)~\emph{Code}: to write and debug portions of the experimental, timing and analysis code; all such code was reviewed by the authors and covered by unit tests on CPU before any GPU run, and every reported number is produced by committed scripts from stored run outputs. (2)~\emph{Experimental design}: to draft candidate hypotheses, analysis plans and power checks; the authors decided which studies to run, and every registered plan was frozen in version control before its test outputs were read, so AI suggestions entered as proposals, not as evidence. (3)~\emph{Writing}: to draft and edit portions of the manuscript and to check consistency between the text and the generated tables; all text was reviewed and approved by the authors, and numbers in the text are macros generated from the result artifacts. (4)~\emph{Literature search}: to locate related work, which the authors checked against the original papers. The authors take full responsibility for the content of the paper.

\fi
\bibliography{references}
\bibliographystyle{icml2026}

\newpage
\appendix
\crefalias{section}{appendix}\crefalias{subsection}{appendix}
\onecolumn
\section{What the Earlier Cascades Did Not Buy: negative results}\label{sec:negative}
Details of the earlier study are in \cref{app:old}; every row is in \cref{app:ledger}.
\textbf{Cascades that fall back to the full image.} The calibrated VOI cascade passed only under a cost proxy that omitted the attention prefill; with every pass counted it was \costSensDelta{} points (S16) and the registered full-cost confirmation failed (S27: \fusedFOne{} \fusedFOneCI). The stop-at-zoom and native-crop variants that looked good on seen HR-Bench/V* failed registered tests on new images (S30 \hcC{} points, phase-4 locked test \pTOne). The break-even identity of S38 explains why: the zoom's price outweighs its gain on 1-MP images.
\textbf{Closed directions (descriptive ceilings).} The cascade on 1-MP text-rich images has no room at appreciable cost (S41: even a free probe adds \pbFreeSixteen{}/\pbFreeFused{} points). A two-view consensus override that fixes $a_0$ looked strong on dev (\cnDevGain{} points) and lost on held-out images (\cnTestDelta{} \cnTestCI), and the other consensus rules cost \cnCostLo--\cnCostHi$\times$ the full image. A random second view adds nothing beyond a permutation control (net gain at most \svNetMax{} points). Gates that predict \emph{before} the zoom whether it will hurt (focus features, the knockout) did not separate helping from harming zooms. Equal token cost is not equal time at batch 1.
\textbf{A multi-object zoom (analysis G; exploratory, seen data).} \anGShare\% of T4's errors are multi-object questions, on which no stored view is much better than R4 (3B: R4 \anGCrossRfour\%, full image \anGCrossRef\%, REF12 \anGCrossTwelve\%). The buildable gain of routing them to the full image with a label-free keyword rule is \anGThree{} \anGThreeCI{} points on 3B and \anGSeven{} \anGSevenCI{} on 7B; the rule fixed beforehand (stop below $+1$ point) stopped it, and every CI contains 0.

\subsection{Risk-controlled cost: details of the four registered tests (S58) and the harm loss (S58b)}\label{app:risk}
\begin{table*}[!t]
\caption{\textbf{Cost at a Learn-then-Test-calibrated risk of deviating from the full-image answer} (registered, Holm $m{=}4$). Learn-then-Test (Hoeffding--Bentkus, $\delta=0.1$) sets each policy's threshold on a calibration half; $T$ is the cost of the cheapest opponent minus the challenger's, averaged over (benchmark, $\varepsilon$) cells (positive: challenger cheaper; margin 0.02, RC4 0.03), 95\% image-cluster CI. DocVQA: mean over its cells. Valid.: smallest share of random splits whose test risk is $\le\varepsilon$ (nominal 0.90). Study S58; $\varepsilon\in\{2,5,10\}\%$ on documents, $\{5,10,15\}\%$ on HR-Bench.}
\label{tab:risk}
\centering\footnotesize
\setlength{\tabcolsep}{2.5pt}
\resizebox{\textwidth}{!}{\begin{tabular}{llllcccc}
\toprule
 & Model & Challenger vs.\ opponent & $T$ [CI95] & DocVQA & Cheaper in & Valid. & Holm $p$\\
\midrule
RC1 & Qwen2.5-VL-7B & VOI vs.\ cheapest of $c_0\to$REF and two prune cascades & \textbf{$-$0.021} [$-$0.025, $-$0.016] & +0.032 & 33\% & 0.82 & 1.00 \\
RC2 & Qwen2.5-VL-3B & VOI vs.\ same three & \textbf{$-$0.009} [$-$0.013, $-$0.005] & +0.025 & 17\% & 0.82 & 1.00 \\
RC3 & InternVL3-8B & VOI vs.\ same three & \textbf{$-$0.007} [$-$0.012, $-$0.002] & +0.039 & 17\% & 0.82 & 1.00 \\
RC4 & Qwen2.5-VL-3B, HR-Bench & X$_0\to$REF vs.\ $c_0\to$REF & \textbf{$-$0.057} [$-$0.084, $-$0.032] & -- & 0\% & 0.79 & 1.00 \\
\bottomrule
\end{tabular}}
\end{table*}

\begin{table}[!t]
\caption{\textbf{Calibrated cost under the harm loss.} Learn-then-Test on $h=\mathbf 1[\text{policy wrong and full image right}]$, T4+ against the confidence cascade, $\varepsilon\in\{0.02,0.05,0.10\}$, $\delta=0.10$. $T$: cost saved against the cascade at the same $\varepsilon$, in points of full-image time (registered margin 3); Holm $m=2$ over HG1 and HG2 (study S58b), a family separate from S57 and S58. $V_{\min}$: smallest share of splits whose test risk is within $\varepsilon$ over cells and $\varepsilon$ (nominal 0.90). Fallbacks and full-image floors count splits (cells $\times\ \varepsilon\ \times$ 200 splits). The loss was chosen after the deviation-loss tests (\cref{tab:risk}) had failed.}
\label{tab:riskharm}
\centering\scriptsize
\setlength{\tabcolsep}{2.5pt}
\resizebox{\columnwidth}{!}{\begin{tabular}{llcccccc}
\toprule
 & Model & $T$ [CI90] & raw $p$ & Holm $p$ & $V_{\min}$ & Fallbacks & Floors\\
\midrule
HG1 & Qwen2.5-VL-3B & $-$19.8 [$-$22.2, $-$17.4] & 1.000 & 1.000 & 0.93 & 1082/1200 & 0/1200\\
HG2 & Qwen2.5-VL-7B & $-$13.7 [$-$15.3, $-$12.0] & 1.000 & 1.000 & 0.95 & 1682/1800 & 0/1800\\
\bottomrule
\end{tabular}}
\end{table}

S58. Plan and results: registered before any number was computed (\cref{app:ledger}); CPU only, stored outputs. \textbf{Setting.} For each (model, benchmark, $\varepsilon$) cell and each policy, the acceptance threshold is chosen by Learn-then-Test with Hoeffding--Bentkus $p$-values at $\delta=0.1$ on one half of the images and applied to the other half, over 200 random image-level splits; the risk is the rate of returning an answer different from the full-image answer, and a policy that cannot certify $\varepsilon$ falls back to the full image (cost 1). Documents use the grid $\varepsilon\in\{2,5,10\}\%$ (margin 0.02, proxy cost units), HR-Bench $\{5,10,15\}\%$ (margin 0.03, fraction of REF time). \textbf{Result.} \cref{tab:risk}: RC1--RC4 estimates \rcEOne, \rcETwo, \rcEThree{} and \rcEFour, every Holm-adjusted $p$ equal to 1; no test meets its margin. \textbf{Sensitivity.} Keeping one question per image gives the same direction (RC1 \rcSensEOne{} \rcSensEOneCI, RC2 \rcSensETwo{} \rcSensETwoCI, RC3 \rcSensEThree{} \rcSensEThreeCI, RC4 \rcSensEFour{} \rcSensEFourCI). \textbf{Where VOI is cheaper.} Only on DocVQA, in all three models at $\varepsilon\in\{5,10\}\%$; it is costlier on TextVQA and ChartQA, and on InfoVQA at $\varepsilon\le5\%$ every policy is pushed back to the full image. At $\varepsilon=2\%$ every cascade costs 0.77--1.0 of the full image, so a tight guarantee removes most of the saving. \textbf{T4 (descriptive).} The smallest achievable deviation from REF is \rcTFourMinLo\% on HR-4K and \rcTFourMinHi\% on HR-8K; no threshold certifies $\varepsilon\le15\%$, because T4 answers differently from REF by construction. \textbf{Validity.} The share of splits whose test risk is within $\varepsilon$ is \rcValidityLo--\rcValidityHi{} for the six policies, below the nominal 0.90 in 1 to 7 of 12 cells depending on the policy, most likely because questions of one image are not independent.

\subsection{A second model: the S50 policy test}\label{app:s50}
\textbf{A second model (S50; registered, $m=1$).} The same test on Qwen2.5-VL-7B (the same \spN{} HR-Bench 4K/8K rows) gives T4 $-$ confidence cascade $=$ \spDiff{} points (CI90 \spCI, $p=\spP$): \emph{not significant}, so the S49 gain is not replicated on 7B (by set: HR-4K \spSetFour, HR-8K about \spSetEight). On 7B, T4 is \spRefDiff{} points below the full image (CI90 \spRefCI, excluding 0) at \spRefCost{} of its time (descriptive). The X$_0$ signal does replicate on 7B (X$_0-s$ AUROC \spXFour{} on HR-4K and \spXEight{} on HR-8K; descriptive), so the signal travels but the policy gain over a cascade does not.

\subsection{Where zooming pays: the scope index}\label{app:scopeq}
\begin{table}[!t]
\caption{\textbf{Where zooming pays: the scope index $Q$} (descriptive; computed on data that had been seen; not a registered result).
ZH = accuracy of the zoom answer minus the low-resolution answer, REF$-$R4 = full image minus low resolution (points);
$Q=\dfrac{\mathrm{ZH}/c_{\mathrm{zoom}}}{(\mathrm{REF}-\mathrm{R4})/(1-c_{\mathrm{R4}})}$, the accuracy a zoom buys per unit of time relative to what the confidence cascade buys. $Q\ge1$ predicts that probe-then-zoom beats the cascade.
The two measured positives have $Q=\qPosLo$ and $\qPosHi$; all \qNNeg{} negatives are at most $\qNegHi$, so any threshold in $\qSep$ separates the \qNPos{}+\qNNeg{} calibration pairs; $\theta=1$ was not fitted.
Rows marked \emph{predicted} or \emph{marginal} were not run with the final policy, except 7B HR-Bench 4K/8K, which S50 then tested prospectively (\cref{app:scopeq}; its re-measured $Q$ values are in the text, and the confirmation failed). $^\ast$Negatives from the same data with the confidence-only variant of the policy or the zoom answer below the full image, not the final policy.
Costs outside S49 are estimated from stored timings.}
\label{tab:scope}
\centering\scriptsize
\setlength{\tabcolsep}{2.5pt}
\resizebox{\columnwidth}{!}{\begin{tabular}{lrccll}
\toprule
Setting & $n$ & ZH & REF$-$R4 & $Q$ & Outcome\\
\midrule
3B, HR-Bench 4K / 8K (S49) & 1{,}008 & 3.0 to 3.8 & 1.2 to 5.4 & 1.73 to 9.85 & \textbf{positive} (S49) \\
3B, text/document/chart/infographic & 1{,}800 & 5.5 to 9.9 & 12.8 to 25.9 & 0.07 to 0.36 & negative$^\ast$ \\
7B, same four benchmarks & 15{,}650 & 5.2 to 12.2 & 7.9 to 21.4 & 0.15 to 0.30 & negative$^\ast$ \\
7B, remote sensing / TreeBench & 2{,}444 & $-$1.5 to 0.8 & 2.2 to 3.1 & $-$0.46 to 0.24 & $\approx0$ / negative$^\ast$ \\
7B, HR-Bench 4K / 8K, V* & 1{,}791 & 8.9 to 9.5 & 7.4 to 9.6 & 3.40 to 4.15 & \emph{predicted positive}; S50: not confirmed \\
7B, MME-RealWorld-Lite & 1{,}919 & 4.5 & 7.1 & 1.29 & \emph{marginal} \\
3B / 7B, GQA & 8{,}590 & 0.2 to 1.4 & 1.9 to 2.4 & 0.02 to 0.12 & \emph{predicted negative} \\
\bottomrule
\end{tabular}}
\end{table}

\textbf{Scope: where zooming pays (descriptive; seen data).} Zoom headroom alone does not separate the positive from the negative settings, since text-rich benchmarks have large headroom and still lose. What decides it is price. The cascade buys the full-vs-low gap at the price of the full image for the doubtful items; the policy buys the zoom gain at the zoom's price. The index $Q$ of \cref{tab:scope} is the ratio of the two. With the measured costs of R4 and zoom ($\approx$0.30 and 0.22 of the full-image time on HR-Bench), $Q$ is $\qPosLo$ and $\qPosHi$ for the two measured positives and at most $\qNegHi$ for all \qNNeg{} negatives (some proxies for the final policy), so the cut $Q=1$ separates all \qNPos{}+\qNNeg{} measured pairs. This is a description of where zooming paid in these settings; $\theta=1$ was not fitted, one positive family is not a law, and we do not offer $Q$ as a rule that predicts other settings. S50 recorded two predictions from the index before the 7B runs, and we report them as registered. P$-$ (3B, DocVQA: no gain over the cascade) was correct. P$+$ (7B, HR-Bench: a gain) was wrong. Re-measured on the new rows, $Q$ is \spQFour{} for HR-4K (predicted \spQFourPred) and \spQEight{} for HR-8K (predicted \spQEightPred, on the other side of 1); read after the fact, $Q\ge1$ still orders the two sets (descriptive, post hoc), but the values estimated from older data were not reliable. The registered outcome is ``one correct, one wrong''. We therefore claim no predictive use of $Q$: it explains, after measurement, why zooming paid on HR-Bench and not on text-rich sets, and its inputs must be measured on the target data.

\subsection{The signal as a gate for expensive search, and the cap caveat}\label{app:gatecav}
\textbf{The signal as a gate for expensive search (analysis F; exploratory, seen data, unregistered grid).} About three quarters of ZoomEye's gain over T4 is resolution that the 3.2-MP full image already has: REF $-$ T4 is \anFRefT{} \anFRefTCI{} and ZoomEye $-$ REF is \anFZERef{} \anFZERefCI{} (CI containing 0); the gap sits on multi-object questions (\anFCross{} points, $n=\anFCrossN$). Escalating the 30\% of rows with the lowest X$_0$ from T4 to ZoomEye reaches \anFGateAcc\% at \anFGateTime{} of ZoomEye's (amortised) time, \anFGateRand{} \anFGateRandCI{} over escalating random rows, so the doubt signal ranks rows for costly search better than chance (\cref{app:cascadeze}). It is not a free lunch: the full image alone (\anFRefAcc\% at \anFRefTime{} of ZoomEye's time) dominates T4 as a first stage, and escalating from it with the confidence gate gives \anFRefGateAcc\% at \anFRefGateTime{} (\anFRefGateDiff{} \anFRefGateCI{} over the full image alone).

\textbf{Protocol caveat.} Our main full-image reference is capped at \capOurs\,MP, while the public code of ZoomEye and HiDe uses \capTheirs\,MP. The 12.8-MP reference (REF12) adds only \frTwelveOverRef{} points over the 3.2-MP one at \frTwelveOverRefX$\times$ the time, so the cap is not why our absolute accuracies are lower than published ones; we did not run HiDe.

\subsection{Exploratory pilots: ZoomBench and a T4++ design}\label{app:zoombench}
\textbf{Status: EXPLORATORY, not registered.} Both pilots below were run after the registered results, on a budget cap, with decision rules written before the run but no hypothesis test and no Holm family; nothing here is a reported score or a claim of the paper (ledger rows ZB and T4pp, \cref{app:ledger}).

\textbf{ZoomBench pilot.} ZoomBench~\citep{zoombench2026} (845 rows) has \zbMcq{} multiple-choice questions, \zbMcqMP{} of them on images of at least 3\,MP (median \zbMPmed\,MP, so the 3.2-MP full-image reference REF is nearly the native image). We took \zbN{} of these questions at random (seed 42; \zbImgs{} images) and ran Qwen2.5-VL-7B on L4, batch 1. REF reaches \zbAccRef\% at \zbMsRef\,ms, the low-resolution pass R4 \zbAccRq\% at \zbMsRq\,ms (\zbMsProbe\,ms with the X$_0$ probe), and the always-on attended zoom \zbAccZoom\% at \zbMsZoom\,ms, so the zoom recovers \zbRecovery\% of the REF$-$R4 gap (headroom \zbHeadroom{} points, CI90 [\zbHeadroomLo, \zbHeadroomHi]; the recovery interval is very wide). The pre-written GO rule for a registered follow-up (headroom $\ge5$ points; zoom recovers $\ge40\%$; REF at least twice the time of R4 plus probe, here \zbSpeed$\times$) was met. On the \zbErrors{} R4 errors, X$_0$ has AUROC \zbXAuroc{} against \zbCAuroc{} for confidence $c_0$. The policy comparison does not repeat the HR-Bench result: T4+ minus the $c_0\to$REF cascade at matched measured time is \zbDeltaA{}, \zbDeltaB{} and \zbDeltaC{} points at $B=0.4$, $0.5$ and $0.6$ (2-fold image-cluster cross-fit as in S57; $n=\zbN$, intervals not interpretable), no sign of a win. InternVL3-8B (no X$_0$ probe in its runner, so only the zoom can be checked; its REF is its own 12-tile, $\approx$2.4-MP canvas) gives REF \zbIvlRef\%, R4 \zbIvlRq\%, and the attended zoom \zbIvlAtt\% (\zbIvlRecovery\% recovered). \emph{Reading:} the value of the cheap attended zoom replicates on a second high-resolution benchmark, and the gate's added value over the confidence cascade does not, consistent with the HR-Bench finding of \cref{sec:main57}.

\textbf{T4++ design pilot (seen data, CPU, stored runs).} Three gate variants (A, B, C) were compared with T4+ on HR-Bench and V* (both models) under a rule written before the numbers: no HR-Bench loss beyond 0.5 point and a 7B V* gain of at least 1.0 point. Variant B passes formally (7B V* \tpVstarDelta{} points). The gain is carried by $B=0.6$ (\tpVstarSix{} points there; \tpVstarFour{} at $B=0.4$), and the room is small: items that are stable but wrong after the zoom and that REF answers correctly are only \tpRecLo--\tpRecHi\% of items per cell, which caps what any repair of the gate can recover. B was not adopted; it would need its own registered test on fresh data.

\subsection{Probe-chosen zoom regions (S60): a registered test that fails}\label{app:voisearch}
\begin{table}[!h]
\caption{\textbf{Probe-chosen zoom regions (S60).} T5m: $X_0$ scores four candidate rectangles in one batched prefill, the two with the lowest $X_0$ are zoomed, and the gate is the minimum $X_0$ ($x_{0,\min}$); differences in accuracy points at matched measured time against T4+ ($B\in\{0.4,0.5\}$; costs normalised for the session factor, amendment 9.1). The pre-written dev GO rule failed on its cost criterion and the test was read anyway (amendment 9.4). Both registered tests fail Holm.}
\label{tab:voisearch}
\centering\footnotesize
\begin{tabular}{lcc}
\toprule
 & Qwen2.5-VL-3B & Qwen2.5-VL-7B\\
\midrule
\multicolumn{3}{l}{\emph{Dev (V*, HR-4K rows 0--319; 511 rows; exploratory)}}\\
T5m $-$ T4+ at matched time (CI90) & +0.9 [$-$0.4, +2.1] & +2.3 [+0.9, +3.6]\\
Probe cost / HALF-probe cost (limit 1.5) & \textbf{1.67} & \textbf{1.77}\\
Wrong-$a_0$ items fixed by the zoom: VOI / attention & 40\% / 29\% & 44\% / 32\%\\
\midrule
\multicolumn{3}{l}{\emph{Held-out test (HR-4K rows 320--799, HR-8K; 1{,}280 rows; registered, Holm $m{=}2$)}}\\
\textbf{V1 / V2:} T5m $-$ T4+, mean over $B$ (CI90) & +0.55 [$-$0.25, +1.35] & +1.31 [+0.09, +2.59]\\
Raw $p$ / Holm $p$ & 0.126 / 0.126 & 0.039 / 0.078\\
Per budget $B=0.4$ / $0.5$ & 0.0 / +1.1 & 0.0 / +2.6\\
At $B=0.5$: HR-4K / HR-8K & +1.0 / +1.1 & +3.7 / +1.5\\
\emph{Descriptive:} T5m $-$ $c_0\to$REF (one-sided $p$) & +2.18 (0.0003) & +2.33 (0.0037)\\
\emph{Descriptive:} wrong-$a_0$ items fixed: VOI / attention & 23\% / 15\% & 31\% / 22\%\\
\bottomrule
\end{tabular}
\end{table}

\textbf{Method.} After the low-resolution pass (R4: $a_0$, $c_0$, block scores), T5 takes $K=4$ disjoint rectangles from the attention block scores (the first grown from the highest-scoring block; together they hold as many zoom tokens as the attended zoom), encodes them once, and scores $a_0$ after each rectangle by teacher forcing, in \emph{one} batched prefill over four copies of the cache. The two rectangles with the lowest X$_0$ are appended and $a_1$, $c_1$ decoded. T5 reuses T4+'s machinery (the $21\times5$ grid, the REF branch for $a_1\neq a_0$ and $c_1<u$, 2-fold image cross-fit, $B\in\{0.4,0.5\}$) and is compared with T4+ at the same measured mean time. Two gates were registered, and only these: T5a (the first rectangle's X$_0$) and T5m (the lowest of the four, $x_{0,\min}$). The runs are on a Modal L4 (amendment 9.2); T4+ and REF times are the Colab times of S57, and probe and zoom times are multiplied by a per-cell session factor ($\sxDLo$--$\sxDHi$; amendment 9.1). The first-pass answer $a_0$ reproduces S57's on \sxAZeroMin\% of items in every cell (the rule required 99\%).
\textbf{Dev (V* and HR-4K rows 0--319, \sxDevRows{} rows; exploratory).} The pre-written GO rule had four criteria. (1) 7B T5 $-$ T4+ at least $+1.5$ points: T5m \sxDevDSeven{} (CI90 \sxDevCISeven, raw $p=\sxDevPSeven$; passes). (2) 3B not worse: \sxDevDThree{} (CI90 \sxDevCIThree; passes). (3) Probe cost at most $1.5\times$ that of the HALF probe: \sxDevRatioThree{} (3B) and \sxDevRatioSeven{} (7B); \textbf{fails}. (4) Mechanism, direction only: on wrong-$a_0$ items the T5 zoom fixes \sxRescueVoiDev\% against \sxRescueAttDev\% for the attended zoom (passes). The variant was chosen on 7B: T5a gives \sxDevAFiveSeven{} points there, so the gain is the $x_{0,\min}$ gate's. At $B=0.4$ T5 escalates no item, since R4 plus the probe already exceeds $0.4\times$REF; the whole effect sits at $B=0.5$.
\textbf{Deviation (amendment 9.4, after the dev read and before any test number).} The rule says STOP. The test was run anyway, by the authors' decision: the matched-time comparison already charges the probe's cost, and criterion 3 is an extra cost guard, not a condition for the test to be valid. Nothing else changed (variant, $K$, grid, budgets, rows, V1/V2, Holm). The artifact records \texttt{dev\_go = false} and \texttt{override\_stop = 9.4}. \textbf{Interim look (9.5).} We looked at the raw 7B test result while the 3B part was still running (no correction applied, nothing changed); the registered read is the full two-model read, and the two models ran at different code pins with identical T5 code.
\textbf{Test (HR-4K rows 320--799 and HR-8K, \sxTestRows{} rows; one read).} V1 (3B) is \sxVOneDelta{} points (CI90 \sxVOneCI, raw $p=\sxVOneP$) and V2 (7B) \sxVTwoDelta{} (CI90 \sxVTwoCI, raw $p=\sxVTwoP$, Holm $p=\sxVTwoPHolm$); Holm $m=2$ in its own family, so both fail. The written reading applies: probe-chosen regions add a point or two at matched time but do not pass the registered test. \emph{Descriptive, not an S60 hypothesis:} T5m minus the $c_0\to$REF cascade at matched time is \sxCZeroThree{} (3B, $p=\sxCZeroPThree$) and \sxCZeroSeven{} points (7B, $p=\sxCZeroPSeven$). All rows were read in S57, so the test is held out only relative to S60's design, not new data.

\subsection{Certified trust (S61): the registered read fails, the corrected read is post hoc}\label{app:cert}
\begin{table}[!t]
\caption{\textbf{Certified trust (S61; post hoc).} Share of test items whose first answer $a_0$ is trusted with a certified error rate $\le\varepsilon$ among trusted answers ($\delta=0.1$; LTT, Hoeffding--Bentkus, fixed-sequence over the acceptance rate, started at the first grid point able to reject, amendment 9.2; one question per image in calibration; mean over 200 image splits; V*, HR-4K, HR-8K pooled), and validity: share of splits whose test error among trusted answers is $\le\varepsilon$ (nominal 0.90; bold: below it). Last column: splits in which no threshold certifies $c_0$.}
\label{tab:cert}
\centering\scriptsize
\setlength{\tabcolsep}{3.5pt}
\begin{tabular}{llcccccc}
\toprule
Model & $\varepsilon$ & \multicolumn{2}{c}{Coverage (\%)} & \multicolumn{2}{c}{Validity} & $c_0$: none\\
 & & $X_0$ & $c_0$ & $X_0$ & $c_0$ & (of 200)\\
\midrule
Qwen2.5-VL-3B & 0.10 & 12 & 1 & 0.97 & 0.90 & 161 \\
 & 0.15 & 20 & 2 & 0.915 & 0.97 & 119 \\
 & 0.20 & 33 & 5 & \textbf{0.855} & 0.99 & 116 \\
\midrule
Qwen2.5-VL-7B & 0.10 & 15 & 1 & 0.965 & 1.00 & 182 \\
 & 0.15 & 21 & 2 & 0.96 & 1.00 & 169 \\
 & 0.20 & 29 & 5 & 0.925 & 1.00 & 147 \\
\bottomrule
\end{tabular}
\end{table}

\textbf{Why, and what it is.} RQ2 asks for lower cost at a kept risk. S58 (deviation from REF) and S58b (harm) failed; S61 certifies the decision the title names, trusting $a_0$ when X$_0$ agrees. The loss was chosen \emph{after} S58 and S58b failed, so it supplements RQ2 and does not replace S58; all three are reported, S58 first. The data were read in earlier studies.
\textbf{Method.} Each selector (X$_0$; $c_0$ as the opponent) is turned into a quantile on the calibration half and $a_0$ is trusted when the score is at least $\lambda$. The grid is the acceptance rate from 1\% to 100\% in 100 steps. For each $\lambda$ with $n_\lambda$ accepted calibration items of which $k_\lambda$ are wrong, a Hoeffding--Bentkus $p$-value tests $H_0$: selective risk $>\varepsilon$; $\lambda$ runs through a fixed sequence from the strictest to the loosest, and the chosen $\lambda$ is the loosest that is still rejected (most coverage; none means coverage 0). The error is against the label (\texttt{score\_a0}), not REF. Calibration keeps one random question per image, because HR-Bench's four rotations are dependent (all items is a sensitivity); the test half uses every item. The \rzNSplits{} splits are 50/50 by image, shared by X$_0$ and $c_0$, $\delta=0.1$, $\varepsilon\in\{0.10,0.15,0.20\}$, on \rzNItems{} items of \rzNImg{} images per model (V*, HR-4K, HR-8K pooled; a benchmark alone has too few images at small $\varepsilon$; HR-4K images are crops of HR-8K ones, so clusters may be dependent). $\Delta$Cov is the mean over items of the cross-fitted difference of the two selectors' trust indicators, averaged over $\varepsilon$; the one-sided image-cluster bootstrap (10{,}000 resamples, seed 42) tests $\Delta$Cov $>0.03$; Holm $m=2$ over R1 (3B) and R2 (7B), a family separate from S57--S60.
\textbf{Registered read (fails by construction).} $\Delta$Cov $=\rzRegDelta$ and $p=\rzRegP$ for both models; no threshold passes in \rzRegNoPass{} of \rzNSplits{} splits for every selector and $\varepsilon$ (one item per image). The cause is a design error of the plan, independent of the data: the sequence starts at the 1\% threshold, where about \rzFirstN{} calibration items are accepted and even zero errors give a $p$-value near $(1-\varepsilon)^n>\delta$. A diagnostic on one split (3B, X$_0$) was seen before the fix: at acceptance rates \rzDiagAcc\% there were $n=\rzDiagN$ accepted items with error rates \rzDiagErr.
\textbf{Post hoc read (amendment 9.2; not a registered pass).} The sequence starts at the first $\lambda$ whose $p$-value with zero errors is at most $\delta$, a choice that uses accepted counts and never labels, so Learn-then-Test remains valid. Everything else is unchanged; the artifact records \texttt{start\_feasible = true}. R1 and R2 then hold by the rule of the plan: $\Delta$Cov \rzDeltaThree{} (CI90 \rzCIThree) and \rzDeltaSeven{} points (CI90 \rzCISeven), Holm $p=\rzPHolm$, which is below the study-wide line but is not counted in it (\cref{tab:families}). Coverage and validity are in \cref{tab:cert}: for $c_0$ no threshold certifies in \rzCZeroNoPassLo--\rzCZeroNoPassHi{} of \rzNSplits{} splits (coverage 0 there, included in the mean). X$_0$'s validity is \rzValLo--\rzValHi, below the nominal 0.90 for 3B at $\varepsilon=0.20$ (\rzValThreeLast). \textbf{Sensitivity:} calibrating on every item raises $\Delta$Cov to \rzSensThree{} (3B) and \rzSensSeven{} points (7B) but lowers X$_0$'s validity to \rzValAllLo--\rzValAllHi, as expected from dependent rotations. The lowest-score gate of S60 ($x_{0,\min}$) certifies about as much as X$_0$ (descriptive; its $\Delta$Cov against $c_0$ averages \rzXMinDelta{} points).
\textbf{Cost.} The pipeline ``trust if certified, else T4+ at $B=0.5$'' has the accuracy and mean time of T4+ (difference \rzCostDiff{} up to floating-point error), because the certified items are ones T4+ already returns at the first look; they are \rzShareLo--\rzShareHi\% of items. The certificate attaches a guarantee to an existing trust decision and saves nothing. \textbf{Limits.} The guarantee covers only the trusted answers: the rest go on to T4+ with none. It holds for the splits of these seen data and is not a calibrated bound for a new distribution.

\subsection{Fresh-data confirmation (S62): stopped by its power rule}\label{app:fresh}
S62 was planned (2 Dec, before any run of it) as one clean confirmation: T4+ minus the $c_0\to$REF cascade at matched mean time, $B=0.5$ only, pooled over 3B and 7B, on \fcN{} ZoomBench multiple-choice questions of at least 3\,MP that no earlier study had run (the 554 eligible minus the 150 of the pilot; one question per image, no rotations), thresholds cross-fitted on those data as in S57, one-sided image-cluster bootstrap at $\alpha=0.05$, one hypothesis and no Holm. We disclosed beforehand that ZoomBench's images are near REF's 3.2-MP cap, which is unfavourable to the zoom, and that the pilot (\cref{app:zoombench}) gave \zbDeltaA/\zbDeltaB/\zbDeltaC{} points at $B=0.4/0.5/0.6$, so a pass was judged unlikely.
\textbf{Step 0 (CPU, no GPU).} The rule: run only if the power at $\Delta=2.0$ points is at least \fcRule. The standard error of the pooled difference was estimated from the variance of the per-question T4+ $-$ cascade differences on S57's HR-Bench rows, one rotation per question (\fcNPer{} questions per model), scaled to \fcN{} questions: \fcSE{} points. This uses seen data only for the variance, not the effect. Power (one-sided $\alpha=0.05$) is \fcPowerTwo{} at $\Delta=2.0$ (the size of the HR-Bench gain: 3B \hThreeADelta{}, 7B \hThreeBDelta{}) and \fcPowerOne{} at $\Delta=1.0$ (near-cap images). The rule says STOP, and no GPU was used; no test was run and the study is not a family. A first version of the script forgot to convert fractions to points and printed power 1.0; this was fixed before the final result was read, and the artifact is the corrected one. By the same normal approximation the stored SE implies about \fcNeedLo{} questions for power 0.70 and \fcNeedHi{} for 0.80 at $\Delta=2.0$ (our scaling, not an artifact field), more than the unused ZoomBench questions and, to our knowledge, more than any other high-resolution benchmark offers.

\subsection{Certified trust on InternVL3-8B (S63): a registered test that fails}\label{app:internvl}
\begin{table}[!t]
\caption{\textbf{Certified trust on InternVL3-8B (S63).} Same procedure and columns as \cref{tab:cert}: share of items whose first answer is trusted with certified error $\le\varepsilon$ ($\delta=0.1$, 200 image splits, one question per image in calibration, feasible start), and validity (nominal 0.90). Dev: V* and HR-4K rows 0--319 (a pilot, GO rule met; the rows, not a random split). Test: HR-4K rows 320--799 and HR-8K, one registered read; R3 asks $\Delta$Cov $>3$ points: +3.7 (CI90 [+2.4, +5.0], $p=0.20$), it fails.}
\label{tab:cert63}
\centering\scriptsize
\setlength{\tabcolsep}{3.5pt}
\begin{tabular}{llcccccc}
\toprule
Rows & $\varepsilon$ & \multicolumn{2}{c}{Coverage (\%)} & \multicolumn{2}{c}{Validity} & $c_0$: none\\
 & & $X_0$ & $c_0$ & $X_0$ & $c_0$ & (of 200)\\
\midrule
Dev (259 images) & 0.10 & 23 & 11 & 0.975 & 0.945 & 109 \\
 & 0.15 & 37 & 13 & 0.94 & 0.95 & 96 \\
 & 0.20 & 51 & 16 & 0.945 & 0.96 & 96 \\
\midrule
Test (260 images) & 0.10 & 19 & 15 & 0.975 & 0.965 & 65 \\
 & 0.15 & 23 & 20 & 0.97 & 0.965 & 22 \\
 & 0.20 & 30 & 26 & 0.97 & 0.975 & 7 \\
\bottomrule
\end{tabular}
\end{table}

\textbf{Design.} S63 applies the S61 procedure (feasible-start fixed sequence over the acceptance rate, one question per image in calibration, 200 image splits, $\varepsilon\in\{0.10,0.15,0.20\}$, $\delta=0.1$; \cref{app:cert}) to InternVL3-8B on V* and HR-Bench. The plan (2 Dec, commit accbe08) was written before any InternVL3 output on these sets had been seen. R4 is InternVL's low pass (2--4 tiles plus a thumbnail) and REF its tile grid capped at \itTileCap{} tiles plus the thumbnail (a canvas of about \itCapMP\,MP); $X_0$ is scored after the attended blocks as for Qwen. \textbf{Smoke (descriptive; all four pre-written rules met).} The thumbnail takes \itThumb\% of the question-to-image attention and the median eager/SDPA logit gap is \itLogitGap{} (it affects only which blocks are chosen: $a_0$ and $X_0$ use SDPA). These smoke figures are hand-entered from the plan record, not generated from an artifact.
\textbf{Dev pilot (V* and HR-4K rows 0--319; the first rows of the sets, not a random split).} \itDevN{} items, \itDevImg{} images. The pre-written GO rule (AUROC of $X_0$ at least that of $c_0$ plus 0.02, and $\Delta$Cov at least 5 points with a CI90 above 0) is met: AUROC \itDevX{} against \itDevC, $\Delta$Cov \itDevDelta{} points (CI90 \itDevCI).
\textbf{Registered test (HR-4K rows 320--799 and HR-8K; \itTestN{} items, \itTestImg{} images; one read).} R3 asks whether $X_0$ certifies more than 3 points more coverage than $c_0$ ($m=1$). $\Delta$Cov is \itTestDelta{} points (CI90 \itTestCI, $p=\itTestP$), so R3 \textbf{fails}: $X_0$ certifies more than $c_0$ (the CI90 excludes 0) but not beyond the registered margin. Validity is \itValLo--\itValHi{} for both selectors, above the nominal 0.90. AUROC for a wrong $a_0$ is \itTestX{} for $X_0$ against \itTestC{} for $c_0$.
\textbf{Reading.} InternVL's confidence is much more informative than Qwen's: $c_0$ certifies \itCZeroLo--\itCZeroHi\% of the test items, against \itQCZeroLo--\itQCZeroHi\% on Qwen2.5-VL (\cref{tab:cert}). The dev rows were not representative: the dev advantage (\itDevDelta{} points) is six times the test one. Dev and test also differ in benchmark mix (V* only in dev, HR-8K only in test), so the gap mixes row and benchmark effects. The design lesson is that a pilot on the first rows of a set is a weak guide to held-out rows. \textbf{Cost.} InternVL's full image is cheap: REF takes \zbIvlRefOverRq$\times$ the R4 time in the ZoomBench pilot (descriptive, \cref{app:zoombench}), against \zbQwenRefOverRq$\times$ for Qwen2.5-VL-7B, so a cost cascade has little room on this model. \textbf{Technical notes.} A status poll hung and the chain was stopped by hand; all 8 shards were present. The report was run on a directory holding only the test shards, because it refuses a directory that also holds dev shards. \textbf{Counting.} S63 is one registered family (R3, Holm $m=1$) that failed (\cref{tab:families}).

\textbf{The signal on the held-out rows (S66, registered).} After reading S64's dev rows, where the combined score $c_0+s$ (S16's definition, $s=\mathbf 1[a_1=a_0]$ under the KV-appended zoom) ranked agreement with REF above confidence (descriptive: 7B 0.776 vs.\ 0.738, 2B 0.757 vs.\ 0.737), we registered one hypothesis on S64's unread test rows (plan 3555df7): H66, the mean over the two models of AUROC($c_0+s$)$-$AUROC($c_0$) is above 0, one-sided image-cluster bootstrap (10{,}000, seed 42, images shared by the models), $m=1$. It holds: \qsDelta{} (CI90 \qsCI, $p=\qsP$, the floor of the replicates) on \qsN{} items and \qsImg{} images per model; 7B \qsSevenC{}$\to$\qsSevenCS, 2B \qsTwoC{}$\to$\qsTwoCS. Qwen2-VL has no random-zoom arm, so this is ``stability beyond confidence'' (as S43), not ``attended beyond random''. Even where the region's tokens are out of distribution for the decoder and always zooming gains little, whether the answer survives the second look still predicts agreement with full-image inference.

\textbf{A re-encoded crop on the held-out rows (S67, registered).} Plan 3f5d912, written before any crop run on Qwen2-VL, ran R4 and the S65 crop arm on S64's test rows (REF and $a_0$ from S64's stored rows; the new R4 matches S64's on every item) and tested, Holm $m=2$: A67, always crop minus R4 accuracy $>0$, and S67, AUROC($c_0+s_{\text{crop}}$)$-$AUROC($c_0$) $>0$ with $s_{\text{crop}}=\mathbf 1[a_{\text{crop}}=a_0]$. Both hold: A67 \qcA{} points (CI90 \qcACI, Holm $p=\qcAP$; 7B \qcASeven, 2B \qcATwo), S67 \qcS{} (CI90 \qcSCI, Holm $p=\qcSP$). Descriptively, on the same rows the KV-appended zoom gains \qcZoomGainSeven{} (7B) and \qcZoomGainTwo{} points (2B) over R4, so S64's dev finding that it does not help is weaker on held-out rows; the crop costs \qcCropXSeven{} (7B) and \qcCropXTwo$\times$ (2B) of S64's REF time, crop stability adds less than zoom stability (S66), and on 7B V* the crop hurts (\qcVstarCropSeven\% vs.\ \qcVstarRSeven\% for R4). A67's $p$ is above the study-wide line.

\subsection{The ViCrop-style crop baseline on the full benchmarks (S65)}\label{app:cropbase}
\begin{table}[!t]
\caption{\textbf{Gated zoom versus a ViCrop-style crop on the full V*/HR-Bench (S65; planned, descriptive).} Accuracy (\%) and mean time as a share of the same run's REF time, equal weight over V*, HR-4K (3B: registered cell) and HR-8K; one L4. The crop cuts up to two attended rectangles from the original image (1{,}024 tokens) and re-encodes them with the low-resolution image in a fresh prefill; T4+ uses the benchmark table's cross-fitted operating points. Visual tokens prefilled per item: R4 1{,}020, zoom 1{,}539, crop 2{,}962, REF 4{,}037.}
\label{tab:cropbase}
\centering\footnotesize
\begin{tabular}{lcccc}
\toprule
 & \multicolumn{2}{c}{Qwen2.5-VL-3B} & \multicolumn{2}{c}{Qwen2.5-VL-7B}\\
Policy & Acc. & Time & Acc. & Time\\
\midrule
R4 (low-resolution pass) & 59.5 & 0.30 & 62.5 & 0.30 \\
Always zoom (KV-appended) & 63.3 & 0.45 & 67.9 & 0.45 \\
T4+ ($B=0.5$, gated zoom) & 63.9 & 0.42 & 67.6 & 0.44 \\
T4+ with the crop as its action & 65.2 & 0.45 & 69.4 & 0.48 \\
Always crop (re-encoded, ViCrop-style) & 66.6 & 0.56 & 73.4 & 0.61 \\
REF (full image) & 64.2 & 1.00 & 71.2 & 1.00 \\
\bottomrule
\end{tabular}
\end{table}

\textbf{Design.} After the S54 pilot and a mock review asked for a crop baseline at matched time, plan 8810837 fixed, before any run, five descriptive comparisons and a wording rule: C1, T4+ at $B=0.5$ minus the crop frontier \{R4, always crop, REF\} read at T4+'s realised time, per model (``on par'' if $\ge-1.0$ point on both models); C2, always crop minus T4+; C3, the time each side needs to reach the crop's accuracy; C4, always crop against always zoom; C5, T4+ with the crop as its action. Each model ran REF, R4, always zoom and the crop arm in one process per item on one Modal L4 (1{,}791 items per model, $a_0$ identical to S57 on every item); T4+ uses the benchmark table's rows and operating points. Time is the mean as a share of the same run's REF mean; image-cluster bootstrap CI90 (10{,}000, seed 42). It is not a registered family.
\textbf{Result.} C1 is \cbCOneThree{} (CI90 \cbCOneCIThree) on 3B and \cbCOneSeven{} (\cbCOneCISeven) on 7B; over $B\in\{0.4,0.5,0.6\}$ it ranges \cbCOneLoThree{} to \cbCOneHiThree{} (3B) and \cbCOneLoSeven{} to \cbCOneHiSeven{} (7B): on par. C2: always cropping is \cbCTwoThree{} (CI90 \cbCTwoCIThree) and \cbCTwoSeven{} (\cbCTwoCISeven) points more accurate than T4+, at \cbCTwoTimeThree{} and \cbCTwoTimeSeven{} more points of REF time (from unrounded means); no zoom policy reaches the crop's accuracy (C3). The crop prefills \tkCrop{} visual tokens on average (it re-reads the low-resolution image and adds about 920 crop tokens; \tkCropCtx{} are in context at decoding), the zoom \tkZoom, REF \tkRef. The crop beats REF on both models because its pixels come from the original image, above REF's \capOurs-MP cap; the KV-appended zoom never exceeds REF's detail. The benchmarks were used in earlier studies, so this is a comparison, not a confirmation.

\subsection{Crop and re-encode versus the KV-appended zoom (S54, exploratory pilot)}\label{app:croppilot}
\textbf{Design.} S54 (plan 30 Nov, before any run) replaces T4's zoom by phase~4's crop arm on HR-Bench 4K/8K rows 296--799 of Qwen2.5-VL-3B (rows S53 had already seen): up to two rectangles around the attended blocks are cut from the \emph{original} image, encoded at native resolution within 1{,}024 tokens, and given as a second image with the low-resolution image and the question in a fresh prefill (ViCrop-like; a prompt line says the second image is a zoomed-in view). T4-crop keeps T4's X$_0$ gate, thresholds and budget ($B=0.45$) unchanged and uses the crop answer where T4 would zoom. Its pre-written rule: GO iff T4-crop gains $\ge2$ points over T4, $\ge1$ point over FastV-50, and its median time is $\le0.6\times$ FastV-50's.
\textbf{Run and read.} The Colab VM was lost after 5 of 14 shards: \npN{} items (\npNFour{} HR-4K, \npNEight{} HR-8K) on one L4, missing items excluded and counted. The outputs were read once, on 3 Dec, after a mock review asked for a crop baseline; nothing was tuned.
\textbf{Result: STOP.} T4-crop gains \npDTFour{} points over T4 (CI90 \npDTFourCI) but trails FastV-50 by \npDFv{} (CI90 \npDFvCI), so the second condition fails. Descriptively (4K and 8K weighted equally; mean time as a share of REF's): R4 \npRFour\%, T4 \npTFour\% (\npTFourx), always zoom \npAZ\% (\npAZx), always crop \npAC\% (\npACx), T4-crop \npTC\%, FastV-50 \npFv\% (\npFvx), REF \npRef\%. Re-encoding a crop is therefore a more accurate second look than appending REF-grid tokens, at about 0.14$\times$ more time; it gives the model native-resolution pixels of the region and its own image slot, whereas the KV-appended zoom never adds detail beyond REF (\cref{sec:method}). These rows were seen before, the pilot is partial and on one model, and no matched-time curve was fitted: it bounds the paper's claims rather than adding one (superseded by the full matched-time comparison S65, \cref{app:cropbase}).

\subsection{Qwen2-VL on V*/HR-Bench (S64): both dev gates stop}\label{app:qwen2vl}
\begin{table}[!t]
\caption{\textbf{Qwen2-VL on the dev images (S64; the test side was never read).} Accuracy (\%) of R4, always zoom, T4+ ($B=0.5$, cross-fitted) and REF, and AUROC of $X_0$ and $c_0$ for a wrong $a_0$ (the Q2 criterion). Q1: T4+ minus the $c_0\to$REF cascade at matched time, mean over the six cells, +0.19 points (CI90 [$-$2.2, +2.4], one-sided $p=0.47$) against a GO threshold of $+1.0$. Q2: mean AUROC difference $-$0.044 against $+0.02$. Both STOP.}
\label{tab:qv64}
\centering\scriptsize
\setlength{\tabcolsep}{3pt}
\begin{tabular}{llccccccc}
\toprule
Model & Bench. & $n$ & R4 & Always zoom & T4+ & REF & AUROC $X_0$ & AUROC $c_0$\\
\midrule
Qwen2-VL-7B & V* & 66 & 50.0 & 54.5 & 59.1 & 78.8 & 0.736 & 0.758 \\
 & HR-4K & 248 & 67.3 & 64.9 & 70.2 & 66.9 & 0.657 & 0.746 \\
 & HR-8K & 264 & 57.2 & 63.6 & 61.4 & 68.2 & 0.646 & 0.781 \\
\midrule
Qwen2-VL-2B & V* & 66 & 50.0 & 50.0 & 53.0 & 69.7 & 0.675 & 0.669 \\
 & HR-4K & 248 & 56.0 & 52.8 & 56.9 & 61.7 & 0.779 & 0.773 \\
 & HR-8K & 264 & 47.0 & 53.4 & 52.7 & 56.1 & 0.777 & 0.797 \\
\bottomrule
\end{tabular}
\end{table}

\textbf{Design.} S64 runs Qwen2-VL-7B and -2B, never run before in this work, on V* and HR-Bench 4K/8K with a random 30/70 split by image (sha256 of the image key; \qvImgDev{} dev and \qvImgTest{} test images). Q1: T4+ minus the $c_0\to$REF cascade at matched time, $B=0.5$, pooled over both models and three benchmarks, $m=1$. Q2: the certificate (as in S61). Each had a pre-written dev GO rule (Q1: $\ge+1.0$ point; Q2: AUROC of $X_0$ minus that of $c_0$ at least $0.02$), and the test side was to be read once, only for a hypothesis that passed its dev rule. Plan commit 23168eb. \textbf{Amendments (both before any accuracy was read).} 9.1 (93e0962): the smoke check on the token ratio became ``REF tokens over R4 tokens $\ge3$'', because the plan's ratio referred to a different arm and R4 has a quarter of the pixels. 9.2 (ff69675): the verdict code read a field that does not exist and was fixed to read the REF time as S57 does; the check that the probe's first-token argmax equals R4's greedy token became descriptive, since the probe argmax is taken with the zoom appended (3 of 8 V* items change their first letter).
\textbf{Dev result.} Q1 is \qvQOneDelta{} points (CI90 \qvQOneCI, one-sided $p=\qvQOneP$; 7B \qvQOneSevenD, 2B \qvQOneTwoD) against $+1.0$: \textbf{STOP} (the power of the test at $\Delta=2$ would have been \qvPowerTwo). Q2 is \qvQTwoDiff{} AUROC (7B \qvQTwoSeven, 2B \qvQTwoTwo{} for $X_0$ against $c_0$) against $+0.02$: \textbf{STOP}. The test side was not read. S64 is therefore not counted as a family: no confirmatory read happened, as for S21 (dev rule failed) and S62.
\textbf{Why (descriptive, dev; an explanation, not a tested mechanism).} Qwen2-VL's ViT attends globally, with no windowed layers. On the 7B HR-4K smoke audit, a region encoded alone has median cosine \qvCos{} to the same region inside the full image (minimum $-0.11$, relative $L_2$ distance 2.28), so the appended zoom tokens fall outside the distribution of the cache they join. Qwen2.5-VL's windowed ViT keeps local features stable. Always zooming is accordingly mixed (\cref{tab:qv64}): 7B V* \qvAzSevenV{} against \qvRqSevenV{} for R4 and \qvRefSevenV{} for REF, HR-4K \qvAzSevenFour{} against \qvRqSevenFour, HR-8K \qvAzSevenEight{} against \qvRqSevenEight. The mixed HR-8K gain shows that the zoom is not useless on this model; it shows that the gate cannot exploit it. The cheap KV-cache zoom therefore seems to require an encoder whose local features survive encoding a region alone; no ablation isolates this (for instance, Qwen2.5-VL with a globally attended region), so it remains a hypothesis. The cosine is hand-entered from the plan record (smoke, 7B HR-4K).

\section{Limitations in full}\label{app:limitsfull}
\textbf{Positioning of the policy (T4+, S57).} T4+ is a cascade, not an accuracy method: its registered gain is over a confidence cascade at matched time on Qwen2.5-VL-3B (H3a), on HR-Bench 4K/8K only (V* was read before T4+ was specified). On 7B, H3b (\hThreeBDelta{} points, Holm $p=\hThreeBPHolm$) and H2 do not pass, and HG2 fails (\cref{tab:riskharm}). \emph{Descriptive, post hoc:} restricted to the two T4+ hypotheses ($m=2$, chosen after seeing the $p$-values, so not a registered result), H3b's raw $p$ \hThreeBP{} would fall below its Holm threshold 0.05. At the registered budgets T4+ is within noise of T4 and of always zooming (\cref{tab:rowsplit}), and its REF branch is called on few items. A 12.8-MP full image and ZoomEye are more accurate than T4 at \frTwelveX$\times$ and \frZEx$\times$ its time (S51).
\textbf{Bootstrap scope.} Every CI and $p$ of S57 and S59 resamples images (item outcomes) with the cross-fitted thresholds, operating points and decisions held fixed; it does not re-run the cross-fit or the $(r,q)$ selection, so the intervals and $p$-values are conditional on the cross-fitted thresholds and operating points, and H3a's $p$ is likely optimistic. HR-4K and HR-8K share source images, so the two benchmarks are not independent replications.
\textbf{Item reuse.} The H3a items are items whose S57 outputs had not been read; 984 of them had been run in S47/S49/S53 and used to choose the budget and the zoom action, and a descriptive T4+ analysis of their S53 run preceded the registered read. On rows 0--295, never used for design, the H3a-style difference is \rsLoPoolDelta{} (CI90 \rsLoPoolCI; descriptive). H3b's 7B rows overlap earlier 7B runs (S22, S29, S50).
\textbf{One data family.} HR-Bench sets are 200 questions in four option rotations, on 177 (4K) and 151 (8K) images, and the 4K images are crops of the 8K ones, so the two sets are not independent; the image-cluster bootstrap keeps rotations together but not the 4K/8K dependence. MME-RealWorld-Lite and TreeBench were dropped from S57 before any S57 number because earlier results were unfavourable to the zoom (S25, S30); on XLRS-Bench, a locked test, the zoom failed.
\textbf{Historic policy results (T4, S49/S50).} T4's gain over a confidence cascade was registered on 3B (S49) and not replicated on 7B (S50: \spDiff{}, CI \spCI); on 7B it is \spRefDiff{} points below the full image. The scope index is descriptive; one of its two registered predictions (S50) failed.
\textbf{Cap and baselines.} ZoomEye ran on a frozen subset of \frNZE{} rows (8 rows of 8K excluded for memory), so its intervals are wide (CI90 \frZECI{} for the gap to T4); HiDe~\citep{hide2025} and other training-free zoom methods were not run, and ZoomEye's timing is amortised over four rotations (about \anZEAloneX$\times$ T4 when run alone). Analyses F and G are exploratory, on data already seen.
\textbf{Timing.} Times are batch-1 wall-clock on one L4 GPU type with our own implementations, and shared work between probe and zoom is not subtracted; other hardware or batching will shift the break-even.
\textbf{Label and models.} The registered label is agreement with the full-image answer. On correctness, stability alone is weaker than confidence and complementary to it; the correctness-label test on Gemma (S45) failed, and the Gemma replication (S48) is the replication of a post-hoc finding. InternVL's TextVQA contrast failed in S16 and is near zero on fresh items. Three of the four models share a Qwen2.5 language model; the interventional tests cover two Qwen models only. ChartQA is an unexplained exception for every model. Qwen-3B fresh items (S43) come from train splits of the benchmarks, which the model may have seen.
\textbf{Mechanism.} Most of the signal survives a zoom that adds no detail, so we cannot attribute it to restored high-resolution evidence; the knockout rests on one dev pilot.
\textbf{Calibration and reuse.} A conformal-style bound held on test in only \rTwoVoiTwo/15 cells at risk 0.02 (R2), so we speak of calibrated acceptance, not a guarantee (the post hoc certificate of S61 covers trusted answers only, \cref{app:cert}). S16--S40 reuse test items; the S49 policy test is read on the S47 rows, whose thresholds were cross-fitted.
\textbf{Evidence scope.} Short-answer VQA and multiple-choice only, one greedy run per item.
\textbf{Caption notes.} \emph{Figure~\ref{fig:pipeline}:} the low-resolution pass halves the image per side ($\approx N/4$ visual tokens, positions in the original frame); the question-to-image attention ranks $4{\times}4$ token blocks; the stability $s=\mathbf 1[a_1{=}a_0]$ and the zoom confidence $c_1$ come from decoding $a_1$ from the full set of attended tokens; the full-image branch runs only when $s=0$ and $c_1<u$; times count every pass; the zoom tokens come from the full-image token grid and so never contain more detail than the full-image pass; the times are S57 means over HR-Bench 4K and 8K (R4; R4 plus the HALF probe, estimated from T4's 5\%-escalation point; R4 plus the zoom without probe). \emph{Figure~\ref{fig:dose}:} 1{,}000 items per benchmark, study S21c, 95\% image-cluster CI; little is lost at blur$\div2$, which carries only low-resolution detail. \emph{Figure~\ref{fig:policy}:} policy test (S49), HR-Bench 4K and 8K at equal weight; the test itself uses cross-fitted thresholds. \emph{Table~\ref{tab:signal}:} test AUROC for agreement with the full-image answer from confidence alone, plus random-zoom stability, plus attended-zoom stability; ``pass'' is the registered rule ($\Delta\ge0.02$, Holm $p<0.05$); InternVL TextVQA ($+0.019$) fails the rule that requires TextVQA; GQA is outside the rule; 7B uses the full test side, 3B and InternVL the first 2{,}000 test items per benchmark; $n$ and Holm $p$ are in \cref{tab:signal_full}. \emph{Table~\ref{tab:x0}:} Qwen2.5-VL-3B, BF16, L4, batch 1; value label ``the full-image answer is right and $a_0$ is wrong''; equal weight over data sets; 90\% image-cluster CI; the last column is the median probe time as a fraction of the decoding stability probe (S42: HR-4K / TextVQA; S46: HR-8K / V*; S47: HR-4K / HR-8K), registered limit 0.60; S42 and S46 are dev pilots, S47 is registered on fresh rows (Holm $m{=}2$, H2 met). \emph{Table~\ref{tab:policy}:} 3.2\,MP cap, L4, batch 1; thresholds cross-fitted by image; differences computed before rounding; anchors: low-resolution only \ziRfour\% at \ziRfourCost, always zoom \ziAlways\% at \ziAlwaysCost, full image \ziRef\% at 1. \emph{Table~\ref{tab:gatevalue}:} pruning-comparison rows, computed after S53; every row returns $a_0$ or $a_1$ of the same \gvN{} rows (4K and 8K equal weight); $d=$ T4 $-$ row with CI90 and one-sided $p$ (image-cluster bootstrap, \gvNBoot{} resamples); random gates use the exact expectation at T4's escalation rate and ``same time'' lets a probe-free random gate spend T4's mean time; the oracle uses the label and bounds any gate at that count (its CI is that of the bound only); no multiplicity correction and nothing here is registered; a random gate's median is a median of expectations.

\section{Study-level detail of the main results, and the gate analysis}\label{app:maindetail}
This appendix gives the secondary tables and the study-level wording (study numbers, Holm families, status) of the main-text results.
\subsection{Secondary tables}
\begin{table*}[!t]
\caption{\textbf{T4+ against a single pass at a mid resolution, at matched latency (S59, registered).} Accuracy (\%) on all items of V*, HR-4K and HR-8K (1{,}791 per model) and mean time as a share of the full-image mean time (ms/REF; mean of the three benchmarks' ratios), batch 1, one L4. MID\_A and MID\_B are REF with its pixel cap lowered to 50\% and 41\% of REF's. T4+ is at its frozen S57 operating points. M1/M2: T4+ minus the single-pass curve R4$\to$MID\_B$\to$MID\_A$\to$REF read at T4+'s own mean time, averaged over $B\in\{0.4,0.5\}$ and benchmarks; one-sided image-cluster bootstrap, Holm $m=2$; points, CI90. Single-pass times were measured on a Modal L4, T4+ and REF times on a Colab L4 (\cref{app:plans}).}
\label{tab:midres}
\centering\footnotesize
\resizebox{\textwidth}{!}{\begin{tabular}{lcccccccc}
\toprule
 & \multicolumn{4}{c}{Qwen2.5-VL-3B} & \multicolumn{4}{c}{Qwen2.5-VL-7B}\\
\cmidrule(lr){2-5}\cmidrule(lr){6-9}
Policy & V* & HR-4K & HR-8K & ms/REF & V* & HR-4K & HR-8K & ms/REF\\
\midrule
R4 (low resolution, $\frac14$ pixels) & 64.4 & 60.9 & 55.1 & 0.30 & 69.1 & 61.3 & 57.2 & 0.30\\
MID\_B, 1.32 MP single pass & 66.5 & 64.9 & 54.5 & 0.41 & 68.1 & 62.5 & 55.9 & 0.43\\
MID\_A, 1.61 MP single pass & 71.2 & 62.4 & 54.5 & 0.50 & 68.6 & 65.8 & 57.6 & 0.51\\
REF (full image) & 70.2 & 67.1 & 59.5 & 1.00 & 78.5 & 71.0 & 64.1 & 1.00\\
\midrule
\textbf{T4+}, $B=0.4$ & 72.8 & 65.2 & 56.9 & 0.39 & 73.3 & 66.6 & 60.1 & 0.39\\
\textbf{T4+}, $B=0.5$ & 71.7 & 64.8 & 57.9 & 0.44 & 74.9 & 66.4 & 61.5 & 0.44\\
\midrule
M1 / M2: T4+ $-$ single-pass curve & \multicolumn{4}{c}{\scriptsize $\Delta=$ \mOneDelta{} \mOneCI, Holm $p=\mOnePHolm$} & \multicolumn{4}{c}{\scriptsize $\Delta=$ \mTwoDelta{} \mTwoCI, Holm $p=\mTwoPHolm$}\\
\bottomrule
\end{tabular}}
\end{table*}

\begin{table}[h]
\caption{\textbf{T4+ by HR-Bench row block, and against the other second-look policies (descriptive; Qwen2.5-VL-3B, S57 outputs).} Top: the H3a statistic (T4+ $-$ $c_0\to$REF at T4+'s realised mean time, mean over $B\in\{0.4,0.5,0.6\}$) re-run separately on the H3a items of rows 0--295, which were never used to choose $B$ or the zoom action and had not been run with this model before S57, and of rows 296--799, which S47/S49/S53 had run and which were used for those choices; each part is re-fitted on its own items, so the parts do not average to the registered value, and an image can have questions in both blocks. Bottom: on the registered H3a items, T4+ minus each comparator, read at T4+'s realised mean time (``matched'', piecewise-linear in ms; below a curve's cheapest point it is not evaluable, n/e) or at the comparator's own cost. Points, CI90 image-cluster bootstrap, one-sided $p$, no multiplicity correction.}
\label{tab:rowsplit}
\centering\footnotesize
\begin{tabular}{lllrrrcc}
\toprule
Block & Benchmark & Rows & Items & Images & $\Delta$ & CI90 & $p$\\
\midrule
rows 0--295 & both (equal weight) &  & 456 & 86 & +3.0 & [+0.7, +5.5] & 0.012\\
rows 0--295 & HR-4K & 0--159 & 160 & 31 & +4.9 & [+1.6, +8.9] & 0.002\\
rows 0--295 & HR-8K & 0--295 & 296 & 55 & +1.0 & [$-$1.8, +4.1] & 0.265\\
\midrule
rows 296--799 & both (equal weight) &  & 984 & 218 & +3.6 & [+2.0, +5.3] & $<$0.001\\
rows 296--799 & HR-4K & 320--799 & 480 & 109 & +4.3 & [+1.9, +6.9] & $<$0.001\\
rows 296--799 & HR-8K & 296--799 & 504 & 109 & +2.9 & [+0.9, +5.1] & 0.006\\
\bottomrule
\end{tabular}

\vspace{0.6em}
\begin{tabular}{llccc}
\toprule
T4+ minus & Read at & $\Delta$ & CI90 & $p$\\
\midrule
Random gate (zoom; $r=1$ is always zoom) & matched & +1.1 & [+0.1, +2.0] & 0.030\\
Always zoom (no probe, 0.46$\times$REF) & own cost & +0.4 & [$-$0.8, +1.6] & ---\\
T4 (no full-image branch) & matched & $-$0.2 & [$-$0.8, +0.4] & ---\\
X$_0\to$REF cascade & matched & +0.8 & [$-$0.1, +1.9] & 0.084\\
FastV-25$\to$REF cascade (cheapest point 0.80$\times$REF) & matched & n/e & n/e & ---\\
\bottomrule
\end{tabular}
\end{table}

\begingroup\setlength{\columnwidth}{0.6\textwidth}\begin{table}[!t]
\caption{\textbf{The T4 ablation (probe, then zoom if doubtful) vs.\ a confidence cascade at matched measured time} (S49, registered; Qwen2.5-VL-3B, HR-Bench 4K and 8K, \ziN{} fresh rows). Accuracy (\%) and time as a fraction of the full-image time; mean difference over budgets $\ziDiff$ points, CI90 $\ziCI$, $p=\ziP$; full notes in \cref{app:limitsfull}.}
\label{tab:policy}
\centering\scriptsize
\setlength{\tabcolsep}{2.5pt}
\resizebox{\columnwidth}{!}{\begin{tabular}{lcccc}
\toprule
Budget & Cascade (time) & Probe-then-zoom (time) & $\Delta$ vs.\ cascade & vs.\ full image [CI90]\\
\midrule
0.40 & 54.0 (0.40) & \textbf{57.7} (0.40) & +3.8 & $-$1.3 [$-$4.3, +1.8] \\
0.45 & 54.1 (0.47) & \textbf{56.9} (0.45) & +2.9 & $-$2.1 [$-$5.4, +1.1] \\
0.50 & 53.8 (0.51) & \textbf{56.9} (0.50) & +3.2 & $-$2.1 [$-$5.3, +1.2] \\
\bottomrule
\end{tabular}}
\end{table}
\endgroup
\begin{table}[h]
\caption{\textbf{X$_0$ with the first-rectangle variant K1} (moved from the main text; AUROC for the value label, Qwen2.5-VL-3B; CI90). K1 appends the first rectangle of the selected blocks; the last column is probe time relative to the stability probe.}
\label{tab:x0k1}
\centering\scriptsize
\setlength{\tabcolsep}{2.5pt}
\begin{tabular}{llcccc}
\toprule
Study & Variant (tokens) & X0 & $s$ & $\Delta$ [CI90] & Probe time\\
\midrule
Dev pilot (HR-8K, V*) & K1 (124) & 0.796 & 0.748 & +0.047 [$-$0.013, +0.111] & 0.35 / 0.37 \\
Registered fresh rows (descr.) & K1 & 0.746 & 0.649 & +0.098 [+0.030, +0.167] & 0.38 / 0.34 \\
\bottomrule
\end{tabular}
\end{table}

\begin{table}[!t]
\caption{\textbf{Attended stability against other uncertainty signals on fresh items} (S43; Qwen2.5-VL-3B; AUROC for ``low-resolution answer = full-image answer''). Each column adds one signal to the confidence conf$_0$ (P(True): self-evaluation forward pass; SE: semantic entropy over five samples; re-prompt: same pixels; sampling: consistency of five samples; RND/ATT: stability under random/attended zoom). Last column: ATT minus the best of the columns conf$_0$ to sampling. Registered pooled contrast (equal weight, Holm $m{=}4$): \sbC{} \sbCCI{}.}
\label{tab:hc}
\centering\scriptsize
\setlength{\tabcolsep}{2.5pt}
\resizebox{\columnwidth}{!}{\begin{tabular}{lccccccc|c}
\toprule
Benchmark & conf$_0$ & +P(True) & +SE & +re-prompt & +sampling & +RND & +ATT & $\Delta$\\
\midrule
TextVQA & 0.827 & 0.836 & 0.847 & 0.825 & 0.847 & 0.852 & \textbf{0.900} & +0.053 \\
DocVQA & 0.920 & 0.926 & 0.926 & 0.917 & 0.922 & 0.931 & \textbf{0.961} & +0.034 \\
ChartQA & 0.896 & 0.897 & 0.894 & 0.896 & 0.894 & 0.918 & \textbf{0.915} & +0.018 \\
InfoVQA & 0.882 & 0.898 & 0.884 & 0.882 & 0.884 & 0.890 & \textbf{0.915} & +0.018 \\
\bottomrule
\end{tabular}}
\end{table}

\begin{table}[!t]
\caption{\textbf{Against full-resolution baselines (S51; registered B2; Qwen2.5-VL-3B, L4, batch 1).} Accuracy (\%) on the \frN{} HR-Bench 4K/8K rows (equal weight) and on the frozen ZoomEye subset (\frNZE{} rows); median wall-clock per item and its ratio to T4. REF: 3.2-MP cap; REF12: 12.8-MP cap (ZoomEye's own cap).
ZoomEye ran the official code with its defaults on the subset only; 8 rows (2 groups) of 8K ran out of memory on the 24-GB GPU and are excluded and counted.
$^\dagger$\,ZoomEye's time is the group time divided by four, because it shares one search over the four option rotations; a standalone question takes a median of about \anZEAloneFour\,s (4K) and \anZEAloneEight\,s (8K), about \anZEAloneX$\times$ T4. Medians and ratios of the other rows are over all rows; the ZoomEye ratio is to T4's median on the subset (\frMsSubT\,ms).
Registered B2 (no method has accuracy $\ge$ T4 $+1$ pt with CI90 above 0 \emph{and} median time $\le$ T4's): passes.}
\label{tab:fullres}
\centering\scriptsize
\setlength{\tabcolsep}{3pt}
\resizebox{\columnwidth}{!}{\begin{tabular}{lcccc}
\toprule
Method & Acc.\ all rows & Acc.\ subset & Median ms & $\times$ T4\\
\midrule
R4 & 55.3 & 56.3 & 636 & 0.64 \\
VT-free & 54.1 & 61.6 & 674 & 0.68 \\
\textbf{T4 (probe-then-zoom)} & 56.9 & 60.5 & 992 & 1 \\
REF & 59.0 & 71.1 & 2{,}196 & 2.2 \\
REF12 & 59.7 & 70.3 & 9{,}947 & 10 \\
ZoomEye-3B & -- & 75.1 & 37{,}587$^\dagger$ & 41$^\dagger$ \\
\bottomrule
\end{tabular}}
\end{table}

\begin{table*}[!t]
\caption{\textbf{S53 by HR-Bench's official categories (descriptive, post hoc: the categories were chosen after S53 was read; Qwen2.5-VL-3B, L4, batch 1).} Accuracy (\%) and median ms per item on the single-instance (FSP; \ptSiN{} rows, \ptSiClusters{} images) and cross-instance (FCP; \ptCrN{} rows, \ptCrClusters{} images) questions of the \ptN{} rows of \cref{tab:prunet4}. $d=$ T4 $-$ method in points with CI90 (image-cluster bootstrap, \ptNBoot{} resamples, 4K and 8K equal weight, T4 as in S53). No multiplicity correction and no registered threshold: the table reads the registered S53 run, it does not test it. Always zoom has no time of its own in this run.}
\label{tab:prunet4split}
\centering\footnotesize
\setlength{\tabcolsep}{4pt}
\begin{tabular}{lcccccc}
\toprule
 & \multicolumn{3}{c}{Single-instance (FSP)} & \multicolumn{3}{c}{Cross-instance (FCP)}\\
\cmidrule(lr){2-4}\cmidrule(lr){5-7}
Method & Acc. & ms & $d$ [CI90] & Acc. & ms & $d$ [CI90]\\
\midrule
R4 (low resolution) & 67.4 & 681 & +10.8 [+5.7, +16.4] & 50.4 & 685 & $-$1.7 [$-$4.1, +0.7] \\
Always zoom & 77.8 & -- & -- & 48.3 & -- & -- \\
\textbf{T4} & 78.1 & 889 & -- & 48.8 & 955 & -- \\
Full image (REF) & 78.8 & 2{,}250 & $-$0.7 [$-$4.8, +3.4] & 51.1 & 2{,}246 & $-$2.4 [$-$6.5, +1.8] \\
\midrule
FastV 25\% & 79.5 & 1{,}828 & $-$1.4 [$-$5.8, +2.8] & 47.2 & 1{,}807 & +1.5 [$-$2.9, +6.0] \\
VisionZip 25\% & 76.4 & 2{,}246 & +1.7 [$-$2.9, +6.6] & 49.6 & 2{,}223 & $-$0.8 [$-$5.0, +3.2] \\
SparseVLM 25\% & 78.5 & 1{,}804 & $-$0.3 [$-$5.1, +4.5] & 46.4 & 1{,}785 & +2.4 [$-$1.6, +6.4] \\
FastV 50\% & 79.5 & 1{,}945 & $-$1.4 [$-$5.4, +2.6] & 50.6 & 1{,}939 & $-$1.8 [$-$6.2, +2.5] \\
VisionZip 50\% & 79.2 & 2{,}372 & $-$1.0 [$-$5.1, +3.2] & 51.1 & 2{,}367 & $-$2.4 [$-$6.6, +1.8] \\
SparseVLM 50\% & 78.8 & 1{,}936 & $-$0.7 [$-$4.8, +3.4] & 50.6 & 1{,}929 & $-$1.8 [$-$6.2, +2.6] \\
\bottomrule
\end{tabular}
\end{table*}

\begin{table*}[!t]
\caption{\textbf{T4+ operating points (descriptive detail of the main table).} For each budget $B\times$REF mean time, the $(r,q)$ chosen on one half of the images (listed for fold 0, fold 1; $^*$ no point met the budget on that fold, the cheapest was taken) and applied to the other half; accuracy, realised ms/REF, share of items sent to the full image, share escalated to the zoom. $^\dagger$ 351 items read before T4+ was specified (3B), excluded from H3a.}
\label{tab:t4plusops}
\centering\scriptsize
\begin{tabular}{llccccll}
\toprule
Model & Cell & $B$ & Acc.\ (\%) & ms/REF & REF call (\%) & Zoom (\%) & $(r,q)$ chosen\\
\midrule
Qwen2.5-VL-3B & HR-4K & 0.40 & 62.2 & 0.39 & 0.0 & 11.6 & (0.15, 0.00); (0.10, 0.00) \\
Qwen2.5-VL-3B & HR-4K & 0.50 & 62.2 & 0.39 & 0.0 & 11.6 & (0.15, 0.00); (0.10, 0.00) \\
Qwen2.5-VL-3B & HR-4K & 0.60 & 62.2 & 0.39 & 0.0 & 11.6 & (0.15, 0.00); (0.10, 0.00) \\
Qwen2.5-VL-3B & HR-8K & 0.40 & 56.9 & 0.40 & 0.0 & 10.8 & (0.05, 0.00); (0.15, 0.00) \\
Qwen2.5-VL-3B & HR-8K & 0.50 & 57.9 & 0.48 & 3.4 & 38.6 & (0.50, 0.25); (0.20, 0.25) \\
Qwen2.5-VL-3B & HR-8K & 0.60 & 57.4 & 0.49 & 4.6 & 38.6 & (0.50, 0.50); (0.20, 0.25) \\
Qwen2.5-VL-3B & HR-4K 160--319$^\dagger$ & 0.40 & 75.0 & 0.40 & 0.0 & 19.4 & (0.20, 0.00); (0.10, 0.00) \\
Qwen2.5-VL-3B & HR-4K 160--319$^\dagger$ & 0.50 & 78.8 & 0.46 & 4.4 & 31.2 & (0.35, 0.25); (0.20, 0.25) \\
Qwen2.5-VL-3B & HR-4K 160--319$^\dagger$ & 0.60 & 78.8 & 0.46 & 4.4 & 31.2 & (0.35, 0.25); (0.20, 0.25) \\
Qwen2.5-VL-3B & V*$^\dagger$ & 0.40 & 72.8 & 0.39 & 0.0 & 19.4 & (0.20, 0.00); (0.20, 0.00) \\
Qwen2.5-VL-3B & V*$^\dagger$ & 0.50 & 71.7 & 0.40 & 1.0 & 19.4 & (0.20, 0.00); (0.20, 0.25) \\
Qwen2.5-VL-3B & V*$^\dagger$ & 0.60 & 71.7 & 0.40 & 1.0 & 19.4 & (0.20, 0.00); (0.20, 0.25) \\
Qwen2.5-VL-7B & HR-4K & 0.40 & 66.6 & 0.39 & 0.0 & 10.2 & (0.10, 0.00); (0.10, 0.00) \\
Qwen2.5-VL-7B & HR-4K & 0.50 & 66.4 & 0.43 & 2.6 & 17.0 & (0.15, 0.00); (0.20, 0.50) \\
Qwen2.5-VL-7B & HR-4K & 0.60 & 66.4 & 0.43 & 2.6 & 17.0 & (0.15, 0.00); (0.20, 0.50) \\
Qwen2.5-VL-7B & HR-8K & 0.40 & 60.1 & 0.39 & 0.0 & 7.0 & (0.05, 0.00); (0.10, 0.00) \\
Qwen2.5-VL-7B & HR-8K & 0.50 & 61.5 & 0.44 & 1.5 & 25.4 & (0.30, 0.25); (0.20, 0.00) \\
Qwen2.5-VL-7B & HR-8K & 0.60 & 61.4 & 0.51 & 6.1 & 41.5 & (0.60, 0.50); (0.20, 0.00) \\
Qwen2.5-VL-7B & V* & 0.40 & 73.3 & 0.38 & 0.0 & 7.3 & (0.05, 0.00); (0.10, 0.00) \\
Qwen2.5-VL-7B & V* & 0.50 & 74.9 & 0.45 & 5.2 & 18.8 & (0.10, 0.50); (0.25, 0.50) \\
Qwen2.5-VL-7B & V* & 0.60 & 74.9 & 0.45 & 5.2 & 18.8 & (0.10, 0.50); (0.25, 0.50) \\
\bottomrule
\end{tabular}

\vspace{4pt}
\begin{tabular}{llc}
\toprule
Model & T4+ minus & $\Delta$ points [CI90], raw $p$ (descriptive; matched mean time)\\
\midrule
Qwen2.5-VL-3B & X$_0\to$REF cascade & +0.8 [$-$0.1, +1.9], 0.084 \\
Qwen2.5-VL-3B & FastV-25$\to$REF cascade & not evaluable \\
Qwen2.5-VL-3B & T4 & $-$0.2 [$-$0.8, +0.4], 0.705 \\
Qwen2.5-VL-3B & T4S (always call REF on unstable) & +0.6 [$-$0.3, +1.6], 0.130 \\
Qwen2.5-VL-3B & $c_0\to$REF, 351 read items$^\dagger$ & +4.2 [+0.8, +8.0], 0.020 \\
Qwen2.5-VL-7B & X$_0\to$REF cascade & +1.0 [$-$0.1, +2.3], 0.072 \\
Qwen2.5-VL-7B & FastV-25$\to$REF cascade & not evaluable \\
Qwen2.5-VL-7B & T4 & $-$0.3 [$-$1.0, +0.3], 0.796 \\
Qwen2.5-VL-7B & T4S (always call REF on unstable) & +1.2 [+0.0, +2.6], 0.046 \\
\bottomrule
\end{tabular}
\end{table*}

\subsection{Descriptive detail: the T4 curve, gate value and selective risk}\label{app:selrisk}
\begin{figure}[!t]
\centering
\includegraphics[width=\columnwidth]{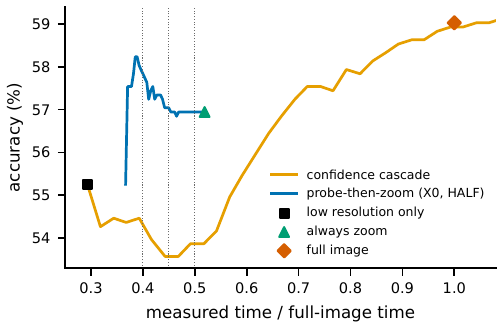}
\caption{\textbf{Accuracy against measured time} (Qwen2.5-VL-3B, HR-Bench). Thresholds are swept in sample, so the curves illustrate; dotted lines mark the budgets of \cref{tab:policy}.}
\label{fig:policy}
\end{figure}

Three descriptive items: the accuracy-against-time illustration of T4 and the confidence cascade (\cref{fig:policy}; S49 rows, in-sample thresholds), the gate-value table (\cref{tab:gatevalue}), and the selective-risk table (\cref{tab:selrisk}).
\begin{table}[!t]
\caption{\textbf{Does the gate matter? Same two answers, other ways to choose} (descriptive; Qwen2.5-VL-3B, \gvN{} HR-Bench rows, seen data). Accuracy (\%), median ms and $d=$ T4 $-$ row with CI90 and one-sided $p$; none of this is registered, and full notes are in \cref{app:maindetail}.}
\label{tab:gatevalue}
\centering\scriptsize
\setlength{\tabcolsep}{2.5pt}
\resizebox{\columnwidth}{!}{\begin{tabular}{lcccrc}
\toprule
Gate & Escal. & Acc. & ms & $d$ [CI90] & $p$\\
\midrule
\textbf{T4} (X$_0$ gate) & \gvQ\% & 57.1 & 929 & -- & -- \\
\midrule
Low resolution only (never escalate) & 0\% & 55.3 & 684 & -- & -- \\
Always zoom (no probe) & 100\% & 56.7 & 1{,}040 & +0.4 [+0.0, +0.8] & 0.060 \\
Random gate, same rate (no probe) & same & 56.0 & 847 & +1.2 [$-$0.1, +2.5] & 0.074 \\
Random gate, same rate, probe paid & same & 56.0 & 1{,}015 & +1.2 [$-$0.1, +2.5] & 0.074 \\
Random gate, same time as T4 & \gvRandTimeQ\% & 56.7 & 1{,}014 & +0.5 [+0.1, +0.9] & 0.028 \\
Confidence gate ($c_0$), same rate & same & 56.4 & 740 & +0.7 [$-$0.2, +1.7] & 0.123 \\
Confidence gate ($c_0$), same budget & \gvEscCzeroBudget\% & 56.7 & 1{,}027 & +0.4 [+0.0, +0.8] & 0.060 \\
Oracle gate, same count (bound) & same & 60.9 & 746 & $-$3.8 [$-$5.3, $-$2.4] & -- \\
\bottomrule
\end{tabular}}
\end{table}

\begin{table}[!t]
\caption{\textbf{Selective risk on the correctness label} (descriptive, stored rows, no test). Area under the risk--coverage curve (AURC: error rate among the most-confident items, averaged over coverages; lower is better), equal weight per benchmark. $c_0$ is confidence alone; the other scores add the named signal to $c_0$ (random-zoom stability, P(True), attended stability, teacher-forced X$_0$). Last column: focal signal $-$ $c_0$ (attended stability, X$_0$ on HR-Bench), CI90 from an image-cluster bootstrap. Qwen2.5-VL-7B and V* have no stored rows of this kind.}
\label{tab:selrisk}
\centering\scriptsize
\setlength{\tabcolsep}{2.5pt}
\resizebox{\columnwidth}{!}{\begin{tabular}{lccccc|c}
\toprule
Model (benchmarks) & $c_0$ & +RND & +P(True) & +ATT & X$_0$ & $\Delta$AURC [CI90]\\
\midrule
Qwen2.5-VL-3B (TextVQA, DocVQA, ChartQA, InfoVQA) & 0.121 & 0.120 & 0.117 & 0.112 & -- & $-$0.009 [$-$0.013, $-$0.005] \\
InternVL3-8B (TextVQA, DocVQA, InfoVQA) & 0.019 & 0.018 & -- & 0.013 & -- & $-$0.006 [$-$0.009, $-$0.002] \\
Gemma-3-4B (TextVQA, DocVQA, InfoVQA) & 0.243 & 0.227 & -- & 0.209 & -- & $-$0.033 [$-$0.042, $-$0.025] \\
Qwen2.5-VL-3B (HR-Bench 4K, 8K) & 0.237 & -- & -- & -- & 0.225 & $-$0.011 [$-$0.029, +0.005] \\
\bottomrule
\end{tabular}}
\end{table}

\textbf{Selective risk on correctness (descriptive).} The registered label is agreement with the full-image answer; a practitioner cares about correctness. On stored rows (\cref{tab:selrisk}), adding attended stability to confidence lowers the area under the risk--coverage curve relative to confidence alone on Qwen2.5-VL-3B, InternVL3-8B and Gemma-3-4B (CI90 excludes 0 in each) and relative to random zoom, whereas on HR-Bench X$_0$ is not separated from confidence (CI90 includes 0). No test is attached and there are no stored rows for 7B.
\subsection{The gate analysis: definitions and curve}\label{app:gate}
\textbf{Setting (descriptive; S53 rows, seen data, computed after S53).} The population is the \gvN{} HR-Bench rows of S53 (4K and 8K, equal weight, Qwen2.5-VL-3B) with T4 as registered in S49/S53 (2-fold image cross-fit, $B=0.45$, seed 42). Every comparator chooses between the same two answers, $a_0$ (R4) and $a_1$ (the attended zoom). \emph{Always zoom}: $a_1$ on every item, cost R4 plus zoom, no probe. \emph{Random gate at T4's rate}: each item escalates with probability $q=k/n$, $k$ T4's held-out escalation count in that set; accuracy is the exact expectation $y_0+q(y_1-y_0)$ per item, cost R4 $+\,q\cdot$zoom (a random gate needs no probe); the variant that also pays the probe has the same accuracy. \emph{Random gate at T4's time}: the $q'$ at which a probe-free random gate spends T4's mean time in that set. \emph{Confidence gate}: escalate the $k$ items with the lowest $c_0$ (the signal of the confidence cascade, escalating to the zoom instead of the full image; nothing is fitted), or a cross-fitted threshold that meets the same budget on its own, probe-free, cost. \emph{Oracle}: the $k$ items with the largest $y_1-y_0$, ties to items T4 escalated; it uses the label and bounds any gate at that count. $q$, $k$ and the oracle's selection are held fixed across bootstrap replicates (10{,}000, image clusters, seed 42, one shared resample). $p$ is one-sided, $(1+\#\{d^\ast\le0\})/(n_{\text{boot}}+1)$, with no multiplicity correction. A random gate's median ms is the median of per-item expected cost; only its mean is an exact expectation.
\begin{figure}[!t]
\centering
\includegraphics[width=0.6\columnwidth]{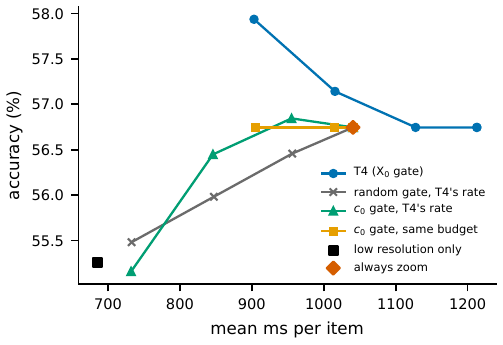}
\caption{\textbf{Accuracy against mean time for gates over budgets $B=0.35$--$0.60$ (descriptive; S53 rows, seen data).} T4's X$_0$ gate, a random gate at T4's escalation rate, a confidence ($c_0$) gate at that rate and a confidence gate meeting the same budget. $B=0.35$ is unreachable for T4; at $B\ge0.55$ T4 escalates every item and the gates coincide. Thresholds are cross-fitted by image; the in-sample curve of \cref{fig:policy} is a different picture. At $B=\gvLoB$ T4 is \gvLoDRand{} points above the random gate (CI90 \gvLoDRandCI, $p=\gvLoDRandP$) and \gvLoDCzero{} above the confidence gate at its rate (CI90 \gvLoDCzeroCI); at $B=\gvHiB$ the corresponding differences are \gvHiDRand{} (CI90 \gvHiDRandCI) and \gvHiDCzero{} (CI90 \gvHiDCzeroCI).}
\label{fig:gatecurve}
\end{figure}
\subsection{Disclosed looks, item reuse and the zoom family at matched time}\label{app:looks}
\textbf{Disclosed looks and item reuse (policy test).}

\begin{itemize}\setlength{\itemsep}{0pt}\setlength{\parskip}{0pt}\setlength{\topsep}{1pt}\setlength{\parsep}{0pt}
\item T4+ was specified after we read, outside the plan, the S57 outputs of 351 items of Qwen2.5-VL-3B (all V*, HR-4K rows 160--319; provisional H1 \lookHOneDelta{} points, $p=\lookHOneP$); they are excluded from H3a.
\item H1 and H2 were kept unchanged; their Holm family grew from $m=2$ to $m=4$ (H3a, H3b), which only makes them harder, and was kept at $m=4$.
\item The 1{,}440 H3a items had unread outputs but are not new: 984 (HR-4K rows 320--799, HR-8K 296--799) were used in S47/S49/S53 to choose $B$ and the zoom action, and a descriptive T4+ analysis of their S53 run (\cref{app:t4scope}) preceded the registered read.
\item The 456 rows 0--295 were never used for design; reported apart (\cref{sec:main57}).
\item H3b's rows overlap earlier 7B runs (S22, S29, S50).
\item An unplanned interim look at 960 of the 1{,}440 H3a items changed nothing, and nor did two at H3b (on 351 items, then on V*, HR-4K and 80 HR-8K items; \cref{app:plans}).
\end{itemize}
\textbf{The zoom family at matched time (descriptive; full text of the paragraph summarised in \cref{sec:main57}).} Between 0.4 and 0.5 of the full-image time (\cref{fig:main57}) the zoom family (always zoom at \ctAzMs$\times$REF, the mean of its HR-4K and HR-8K ratios on the H3a items; T4; T4+) is above the $c_0\to$REF cascade on HR-Bench for both models and on 3B V*. Exceptions at $B=0.50$ (\cref{tab:main57}): on 7B V* $c_0\to$REF (\cellCzeroSevenVstar) and X$_0\to$REF (\cellXzeroSevenVstar) beat every zoom row (\cellAzSevenVstar), and X$_0\to$REF beats them on 7B HR-4K (\cellXzeroSevenFour{} vs.\ \cellTpSevenFour) and 3B HR-4K (\cellXzeroThreeFour{} vs.\ \cellAzThreeFour). No pruning method has an operating point there (the cheapest is at \pruneMinThree$\times$REF on 3B and \pruneMinSeven$\times$ on 7B), nor does FastV-25$\to$REF. On the H3a items, T4+ minus X$_0\to$REF is \ctXzeroDelta{} points (CI90 \ctXzeroCI) and minus a random gate \ctRandDelta{} (CI90 \ctRandCI) at T4+'s realised time; FastV-25$\to$REF is not evaluable there (\cref{tab:rowsplit}).

\subsection{Policy context: pruning, ZoomEye, the zoom's share (descriptive)}\label{app:policydesc}
\textbf{Pruning, as context only.} FastV, VisionZip and SparseVLM were re-run on the same rows (\cref{app:s53}). The registered superiority test over 25\% pruning and the non-inferiority test against 50\% pruning both failed; T4 is within \ptHoneLo{} to \ptHoneHi{} points of 25\% pruning at \ptHoneTimeLo--\ptHoneTimeHi$\times$ its time, and 50\% pruning is \ptHtwoAbsLo{}--\ptHtwoAbsHi{} points more accurate (CIs contain 0) and slower. We draw no claim from this comparison. ZoomEye~\citep{shen2024zoomeye} is \frZEDiff{} points more accurate at \frZEx$\times$ T4's time; it is an accuracy-oriented method and outside the cascade setting.
\textbf{The zoom does most of the work (descriptive).} The whole gain over R4 comes from returning the zoom answer (\gvAccRfour\%, \gvAccZoom\% always zoom, \gvAccTFour\% T4). At T4's escalation rate a random gate reaches \gvAccRand\%, so T4 is \gvDRand{} points above it (CI90 \gvDRandCI), which we cannot separate from 0; at a low budget ($B=\gvLoB$) the gate separates from chance, \gvLoDRand{} points (CI90 \gvLoDRandCI; exploratory; \cref{app:gate}). A perfect gate would add \gvHead{} points.
\textbf{From AUROC to policy (descriptive).} X$_0$ ranks far better than stability (\xfDiff{} AUROC), yet the policy gain is small because the band in which a gate can matter is narrow (\cref{tab:gatevalue}). A perfect gate with T4's escalation count would reach \gvAccOracle\%, \gvHead{} points above T4 (CI90 \gvHeadCI); T4 closes about a quarter of the \gvAccRand\%-to-\gvAccOracle\% gap between a random gate and that oracle (\gvDRand{} of about 4.9 points), and a confidence gate at the same rate (\gvAccCzero\%) less than a tenth. Of the gain of the oracle over R4 (about 5.6 points), T4 recovers about a third (shares computed from the table values). Plainly: most of the gain comes from the zoom action, not from the gate; the gate's value shows only at low budget ($B=\gvLoB$: \gvLoDRand{} points over a random gate, CI90 \gvLoDRandCI, exploratory), and a policy gain from a better ranker needs more headroom than this benchmark offers. Registered hypotheses H1--H3b of \cref{sec:main57} test the policy against the confidence cascade, not the gate.

\subsection{Scope of T4+ by image type}\label{app:t4scope}
\begin{figure}[!t]
\centering
\IfFileExists{figures/t4plus_scope.pdf}{\includegraphics[width=0.8\columnwidth]{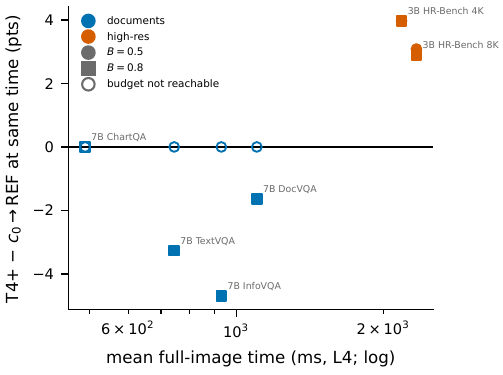}}{\fbox{\parbox{0.6\textwidth}{\centering\vspace{1.2em}\textcolor{gray}{pending: no t4plus-scope artifact}\vspace{1.2em}}}}
\caption{\textbf{T4+ minus the $c_0\to$REF cascade at the same mean time, against the full-image time (descriptive; seen data).} One pair of points per (model, benchmark); circles $B=0.5$, squares $B=0.8$; hollow: the budget is not reachable and T4+ falls back to its cheapest point. Full-image times belong to different models (3B for HR-Bench, 7B for documents).}
\label{fig:t4scope}
\end{figure}

\textbf{Descriptive, seen data.} \Cref{fig:t4scope} and \cref{tab:t4scope} place T4+ against the $c_0\to$REF cascade on the cells whose rows were read before: Qwen2.5-VL-3B on HR-Bench 4K/8K rows 296--799 (S53 cell~A) and Qwen2.5-VL-7B on the first 500 test items of TextVQA, DocVQA, ChartQA and InfoVQA (S53 cell~B). It was computed before the registered H3a read, on the S53 run of 984 items that H3a also uses (\cref{sec:protocol}). Nothing here is registered, the two models and the two image types are confounded, and the document cells are from a different run than the high-resolution cells. On the document cells the R4 pass plus the X$_0$ probe costs at least \tsDocProbeLo\% of a full image, so the lower budgets are not reachable there; on the HR-Bench cells it costs at most \tsHrProbeHi\%.
\begin{table*}[!t]
\caption{\textbf{Where T4+ sits against the confidence cascade, by image type (descriptive; seen data; not a registered test).} Per (model, benchmark): mean original image size (MP, as stored; the model caps its input at 3.2\,MP), mean full-image time on an L4 (ms) and its accuracy (\%), the R4 pass plus X$_0$ probe as a share of the full-image time, and $\Delta$ = T4+ $-$ the $c_0\to$REF cascade read at T4+'s realised mean time (percentage points), at budgets $B=0.5$ and $0.8$ of the full-image mean time. Brackets: the budget was not reachable (R4 plus probe already costs more), so T4+ falls back to its cheapest point and $\Delta$ is not a comparison at that budget. Next: T4+'s share of items sent to the full image at $B=0.8$ (\%), and the time (as a share of the full image) at which T4+ first reaches full-image accuracy minus one point over budgets 0.3--2.0 (``none'': never; ``--'': not in the artifact). Cross-fitted by image, as in the registered T4+; 3B rows are HR-Bench rows 296--799 (S53 cell~A), 7B rows are the first 500 test items of each document benchmark (S53 cell~B).}
\label{tab:t4scope}
\centering\footnotesize
\resizebox{\textwidth}{!}{\begin{tabular}{llllrrrrrrr}
\toprule
Model & Benchmark & Type & MP & REF ms & REF acc. & R4+probe/REF & $\Delta_{0.5}$ & $\Delta_{0.8}$ & REF calls & to REF$-1$pt\\
\midrule
3B & HR-Bench 4K & high-res & 13.5 & 2176 & 62.5 & 0.38 & +4.0 & +4.0 & 1 & none \\
3B & HR-Bench 8K & high-res & 39.6 & 2335 & 55.6 & 0.38 & +3.1 & +2.9 & 8 & 0.32 \\
7B & ChartQA & documents & 0.4 & 490 & 75.8 & 1.06 & (+0.0) & (+0.0) & 0 & none \\
7B & DocVQA & documents & 4.5 & 1100 & 95.2 & 0.72 & (+0.0) & $-$1.6 & 4 & none \\
7B & InfoVQA & documents & 4.4 & 931 & 78.2 & 0.72 & (+0.0) & $-$4.7 & 5 & none \\
7B & TextVQA & documents & 0.8 & 745 & 85.2 & 0.77 & (+0.0) & $-$3.3 & 1 & none \\
\bottomrule
\end{tabular}}
\end{table*}

\subsection{Study-level wording of the signal and T4 results}
\begin{table}[h]
\caption{\textbf{Registered families and the study-wide Bonferroni line} ($0.05/36=0.0014$). Decisive $p$: the largest Holm-adjusted $p$ among the hypotheses the paper relies on when the family's registered rule held, the smallest when it failed; ``---'': the family is decided by a counting or dominance rule with no $p$. ``Below'': the rule held and the decisive $p$ is below the line.}
\label{tab:families}
\centering\footnotesize
\begin{tabular}{llllll}
\toprule
Study & Hypotheses & Rule & Decisive $p$ & Below & Note\\
\midrule
S16 & C1, C2 & held & $<$0.001 & yes & C1; C2 (cost proxy) Holm 0.029, superseded by S27\\
S17 & G1--G3 & held & 0.001 & yes & 3B C1 replication\\
S18 & P1--P4 & held & --- & n/a & counting rule over benchmarks (P1, P2 pass)\\
S18b & H0, H1, H2 & held & 0.001 & yes & pooled H0\\
S21c & D1, D3 & held & 0.001 & yes & erasure, 7B\\
S22 & HR1--HR3 & failed & 0.855 & no & \\
S23 & S1 & failed & $<$0.001 & no & rule needs most cells\\
S25 & H25-1, H25-2 & failed & 1.000 & no & first hypothesis fails\\
S26 & S1, S2 & failed & 0.530 & no & \\
E1 & E1 & held & $<$0.001 & yes & $m=1$\\
E2 & D1, D3 & held & $<$0.001 & yes & erasure, 3B\\
E3 & E3-H & failed & 0.776 & no & $m=1$\\
S27 & F1, F2 & failed & 0.581 & no & \\
S29b & A, B, C1 & failed & 0.005 & no & Holm passes, magnitude rule fails\\
S30 & H30-1, H30-2 & failed & 1.000 & no & \\
P4 & T1--T3 & failed & 1.000 & no & phase-4 locked test\\
S36 & G1--G3 & failed & 1.000 & no & Gemma-3-4B\\
S37 & G1--G3 & failed & 1.000 & no & Gemma-3-12B\\
S43 & H-A--H-D & held & $<$0.001 & yes & H-B, H-C, H-D (H-A fails)\\
S44 & M1, M2, F1, F2 & held & $<$0.001 & yes & M2, F1\\
S45 & F3 & failed & 0.437 & no & $m=1$\\
S47 & H1, H2 & held & $<$0.001 & yes & \\
S48 & R2 & held & $<$0.001 & yes & $m=1$\\
S49 & Z1 & held & 0.011 & no & T4 ablation, $m=1$\\
S50 & P$+$, P$-$ & failed & 0.225 & no & P$+$ wrong, P$-$ right\\
S51 & B2 & held & --- & n/a & dominance rule, no $p$\\
S53 & H1, H2 ($\times3$) & failed & 1.000 & no & $m=6$\\
S57 & H1, H2, H3a, H3b & held & $\le$0.0004 & yes & H3a (bound $4p$); H1, H2, H3b do not pass Holm\\
S58 & RC1--RC4 & failed & 1.000 & no & \\
S58b & HG1, HG2 & failed & 1.000 & no & HG1 and HG2 fail (Holm $p=1$)\\
S59 & M1, M2 & held & 0.004 & no & both hold; M2 below the line, M1 not\\
S60 & V1, V2 & failed & 0.078 & no & test run despite the dev STOP\\
S61 & R1, R2 & failed & 1.000 & no & fails by construction; post hoc read not counted\\
S63 & R3 & failed & 0.200 & no & InternVL3-8B; fails the 3-pt margin; dev pilot GO\\
S66 & H66 & held & $<$0.001 & yes & Qwen2-VL-7B/2B, S64's unread test rows; $m=1$\\
S67 & A67, S67 & held & 0.035 & no & Qwen2-VL crop: action and signal; Holm $m=2$\\
\bottomrule
\end{tabular}
\end{table}

\textbf{Cross-study multiplicity.} \Cref{tab:families} lists all \mFam{} registered families, S16 to S67, with their decisive $p$ and the Bonferroni line \bonfThresh. \famSurviveN{} families have their claims below it (\famSurvive); \famFailN{} do not, including the T4-ablation test (S49, $p=\ziP$: Holm-significant within its study, not under the line) and the registered failures; \famNoPN{} (\famNoP) are decided by rules without a $p$\famPendTxt. We therefore treat S49 as one registered confirmation on one model; S50 then failed to replicate it on 7B. Of the claims that hold in S57 and S59, H3a (Holm $p=\hThreeAPHolm$) and M2 ($p=\mTwoPHolm$) are below the line and M1 ($p=\mOnePHolm$) is not.
\textbf{Reuse.} S16--S40 reuse test items across studies; S30, the phase-4 locked test, S43, S47 and S48 use items that no earlier study had run (the S43 pool comes from train splits of the benchmarks; \cref{app:plans}); S44 and S45 run other models on S43's items, and S49 re-reads the S47 rows. Later hypotheses were chosen knowing earlier results, so agreement between studies is not independent replication.

\textbf{The signal across models.}
\textbf{Registered test, S16 (test sides).} For 7B the confidence AUROC for agreement is \aurocTextVQAConf{} (TextVQA), \aurocDocVQAConf{} (DocVQA) and \aurocInfoVQAConf{} (InfoVQA); adding attended stability gives \aurocTextVQAAtt, \aurocDocVQAAtt{} and \aurocInfoVQAAtt. RND also helps, so the registered contrast is ATT$-$RND (\cref{tab:signal}): the rule passes for 7B (Holm $p$ \pCOneHolm; TextVQA \cOneTextVQA{} \cOneTextVQACI, DocVQA \cOneDocVQA, InfoVQA \cOneInfoVQA) and for 3B (Holm $p=$ \gOneThreeBHolm). \textbf{ChartQA fails} the 0.02 margin for every model (7B \cOneChartQA{} \cOneChartQACI) and stays in every pool. \textbf{InternVL3-8B fails} on TextVQA (\ivTextVQADelta{} \ivTextVQACI, $p=\ivTextVQAp$), while DocVQA (\cOneIvDocVQA) and InfoVQA (\cOneIvInfoVQA) clear it. The three S16/S17 models share a Qwen2.5 language model.

\textbf{Fresh items, three models (S43, S44, S48; registered).} The contrast is again positive on items no earlier study had run (\cref{tab:xmodel}, \cref{tab:fresh}). Qwen-3B (S43, \sbN{} items, mostly from train splits): \sbB{} \sbBCI{} pooled over four benchmarks (Holm $p=\sbBHolm$; TextVQA \sbBTextVQA, DocVQA \sbBDocVQA, InfoVQA \sbBInfoVQA, ChartQA \sbBChartQA). InternVL3-8B (S44 M2, \ivMN{} items): \ivM{} \ivMCI{}; DocVQA \ivMDocVQA{} and InfoVQA \ivMInfoVQA{} carry it, TextVQA is \ivMTextVQA.
Gemma-3-4B (S48, \grRN{} items): \grR{} \grRCI. This is a replication of a finding that S45 made post hoc: S45 had registered the \emph{correctness} label and failed (\gtF{} \gtFCI, $p=\gtFP$; DocVQA \gtFDoc), while the agreement label that S16 had used was \gtFAgree{} \gtFAgreeCI{} on the same items. We then registered that label on \grRN{} new items. Two earlier registered Gemma replications on HR-Bench and V* (S36, S37) failed all three hypotheses; they tested a crop-based pipeline on mostly square images, where a likely (untested) reason is that Gemma's full-image pass coincides with its low-resolution pass (\cref{app:old}). On text-rich items its pan-and-scan input is active for \grPan\% of items.
The reaction is also less specific on Gemma: a wrong $a_0$ flips \cmGemSpec{} more often under attended than random zoom, against \cmQwenSpec{} (Qwen-3B) and \cmIvlSpec{} (InternVL) (descriptive, same items). On the correctness label, attended stability adds to confidence by \sbD{} \sbDCI{} for Qwen-3B (S43 H-D, registered), \cmIvlCorr{} for InternVL and \grCorr{} for Gemma (descriptive).

\textbf{Against other uncertainty signals.}
\textbf{Registered on fresh items (S43 H-C).} Conf$_0$ plus stability under attended zoom exceeds the best of conf$_0$ plus P(True), semantic entropy (five samples), re-prompting with the same pixels, sampling consistency and conf$_0$ alone by \sbC{} \sbCCI{} AUROC for agreement with the full-image answer (Holm $p=\sbCHolm$). Attended stability exceeds each of them on \sbPTrueWin/4 benchmarks (random-zoom stability is slightly higher on ChartQA; descriptive).
\textbf{Earlier registered test on 7B (E1).} Re-prompting and sampling add at most \eOneCtlGainMax{} AUROC to confidence; attended stability exceeds the best control by \eOnePooled{} \eOnePooledCI{} (CI $>0$ on 4/4; \cref{app:signal}), and it beats the zoomed answer's own confidence in \confOneCellsPos/\confOneCellsN{} cells (descriptive). Temperature-scaled confidence is monotone in $c_0$ and has its AUROC.
\textbf{Where it is weaker.} On the correctness label the P(True) variant matches or exceeds attended stability on \sbPTrueCorrBeat{} of 4 benchmarks (DocVQA, InfoVQA; descriptive), and on ChartQA the registered explanation by question type failed (S43 H-A: lookup questions \sbA{} \sbACI, Holm $p=\sbAHolm$). ChartQA remains an unexplained exception.

\textbf{The policy against the cascade, pruning, ZoomEye and the category split.}
\textbf{Result (S49; registered, $m=1$).} On the \ziN{} fresh HR-Bench rows of S47, probe-then-zoom beats the confidence cascade at matched measured time by \ziDiff{} points (CI90 \ziCI; mean over budgets $0.40$, $0.45$, $0.50$; $p=\ziP$). The two policies' measured times agree within 0.02 at every budget (\cref{tab:policy}, \cref{fig:policy}). Against the full image it is \ziRefDiffLo{} to \ziRefDiffHi{} points (CIs contain 0) at \ziCostTLo--\ziCostTHi{} of its time; the full image averages \ziRef\%, R4 \ziRfour\%, always-zoom \ziAlways\% at \ziAlwaysCost.
The whole gain over R4 (\ziGainMin{} to \ziGainMax{} points) comes from returning $a_1$, and in this ablation (T4, no full-image branch) the full image contributes nothing. The probe escalates \ziZoomLoLo--\ziZoomLoHi\% of items at $B=0.40$ but \ziZoomHiLo--\ziZoomHiHi\% at $B=0.50$, where the policy is close to always-zoom; the gate can be judged only at the low budget, where it reaches \ziAccTLo\% against \ziAlways\% for always-zoom at \ziAlwaysCost{} of the time (descriptive, no test). Using K1 gives \ziKOneDiff{} \ziKOneCI{} ($p=\ziKOneP$, descriptive). The same test on Qwen2.5-VL-7B (S50, registered) is not significant (\spDiff{}, CI90 \spCI; \cref{app:s50}), so this gain is registered on one model.

\textbf{Against token pruning (S53; registered, Holm $m{=}6$).} FastV, VisionZip and SparseVLM at 25\% and 50\% of visual tokens were re-run with T4 on one L4 over \ptN{} HR-Bench rows (\cref{tab:prunet4}, \cref{app:s53}). The registered superiority test against 25\% pruning ($d=$ T4 $-$ method $>0$) is not significant for any of the three ($d$ from \ptHoneLo{} to \ptHoneHi{} points; Holm $p$ \ptHoneFastvP), and T4 takes \ptHoneTimeLo--\ptHoneTimeHi$\times$ their median time, so T4 is as accurate as 25\% pruning as far as this test can tell, at about half the time. No significant difference is not equivalence: the registered non-inferiority test (H2, margin 3 points) was run against 50\% pruning, and it fails ($d$ from \ptHtwoLo{} to \ptHtwoHi{} points; T4 takes \ptHtwoTimeLo--\ptHtwoTimeHi$\times$ their time). Pruning at 50\% is more accurate and slower.

\textbf{Against strong baselines (S51; registered B2).} \Cref{tab:fullres} adds a 12.8-MP full image (REF12) and ZoomEye~\citep{shen2024zoomeye} (official code at commit 645abce with its own defaults, Qwen2.5-VL-3B) to the same HR-Bench rows. ZoomEye ran on a frozen subset of \frNZE{} rows, chosen by a budget rule before any run (the first 27 rotation groups per window); 8 rows of 8K ran out of memory and are excluded and counted. Registered B2 asks whether any method is at least one point more accurate than T4 (CI90 above 0) in no more median time. None is, so T4 is not dominated; the same check on the six S53 pruning arms (descriptive) finds no dominating arm either. \emph{This is a statement about the accuracy--time plane, not an accuracy win}. ZoomEye is \frZEDiff{} points above T4 (CI90 \frZECI) at \frZEx$\times$ its median time, and REF12 is \frTwelveDiff{} above (CI90 \frTwelveCI, containing 0) at \frTwelveX$\times$. T4 recovers \frShareAll\% of the R4$\to$REF12 gap on all rows (point estimate), and \frShareSub\% on the ZoomEye subset (CI90 \frShareSubCI).
\emph{Timing caveat:} ZoomEye's per-item time is its group time divided by four, because ZoomEye's own protocol shares one search over the four option rotations; a standalone question takes a median of about \anZEAloneFour\,s (4K) and \anZEAloneEight\,s (8K), about \anZEAloneX$\times$ T4's time. The gap to T4 is therefore much larger for a single question than the table suggests.

\textbf{By HR-Bench category (S53 rows; descriptive, post hoc).} HR-Bench reports single-instance (FSP) and cross-instance (FCP) questions. We split the S53 rows by that official label after S53 was read, so \cref{tab:prunet4split} is descriptive: no threshold was registered and nothing is corrected for multiplicity. On the \ptSiN{} single-instance questions (\ptSiShare\% of rows, \ptSiClusters{} images) the zoom adds \ptSiDRfour{} points over the low-resolution pass (\ptSiAccRfour\% to \ptSiAccTFour\%; T4 $-$ R4, CI90 \ptSiDRfourCI, $p$ \ptSiDRfourP). T4 is within the interval of the full image ($d=$ \ptSiDRef, CI90 \ptSiDRefCI) and of every pruning arm ($d$ from \ptSiDPruneLo{} to \ptSiDPruneHi{}, all CIs contain 0) at a median \ptSiMsTFour{} ms, \ptSiXTFour$\times$ the full image's time. This is not a win over pruning: no interval excludes 0.
On the \ptCrN{} cross-instance questions (\ptCrShare\% of rows) one attended region does not help: always-zoom is \ptCrAccZoom\% against \ptCrAccRfour\% for R4 and T4 \ptCrAccTFour\%, and of the \ptCrEsc{} escalated questions the zoom fixes \ptCrFixed{} answers and breaks \ptCrBroken{} (single-instance: \ptSiEsc{} escalated, \ptSiFixed{} fixed, \ptSiBroken{} broken). Such questions need evidence from several regions; we name multi-region evidence as scope and future work, not as something T4 solves.

\section{Ledger of every candidate}\label{app:ledger}
\begin{longtable}{@{}rp{6.2cm}p{8.6cm}@{}}
\caption{\textbf{Ledger of every candidate tried} (including those that failed), in order. Each plan, with its decision rule, was frozen by a version-control commit
before its data were read, and each outcome was recorded in a later commit; commit identifiers are withheld for review (anonymised artifact bundle). Earlier merge-cascade gates (October) are not listed;
they were rejected by their own plans before this protocol existed. Bold rows are the registered test-side confirmations used for the claims.}
\label{tab:ledger}\\
\toprule
\# & Candidate & Outcome\\
\midrule
\endfirsthead
\toprule
\# & Candidate & Outcome\\
\midrule
\endhead
S1 & Peek smoke: linear probe on hidden states of the 576- and 64-token passes & STOP: $\Delta_4/\Delta_8$ negative on 3/3 benchmarks ($-0.022$ to $-0.044$) \\
S2 & Peek compare: cosine / relative change between the two passes & STOP at L$\in\{4,8\}$; positive control failed: inconclusive \\
S3 & Logit lens features of the 64-token pass & STOP: 1/3 benchmarks; positive control informative \\
S4 & Trained MLP gate on ~10k unlabeled pairs & never run \\
S5 & Question-guided escalation level (CDPruner 128) & pilot rule passed, below GO threshold; the authors stopped it \\
S6 & Incremental question-guided escalation & STOP: costlier than baseline on 3/3 ($\varepsilon=0.05$) \\
S7 & Accuracy-targeted cascade (keep more confident answer) & screening 0/3; oracle +3.4--5.6 pts above full, not selectable \\
S8 & Learned answer selector on hidden states & screening 0/3 \\
S9 & Qwen incremental escalation with original M-RoPE positions & not promising (below the 80\% stability bar) \\
S10 & Lattice $x\times y$ grids on Qwen & never run \\
S11 & Coarse-to-fine token pyramid on Qwen & not promising (low-res$\to$full: $-0.216$ MME, $-0.053$ TextVQA, $+0.249$ GQA) \\
S12 & Resolution pyramid (1/16, 1/4, full) & not promising: training-free 1/4-res$\to$full (VT-free) wins \\
S13 & Zoom-or-Widen ($\kappa$/$\rho$ diagnostics) & not promising (loss 0.064--0.075 $>$ 0.06) \\
S14 & Look-Closer Verification, fresh dev items & H-sig PASSES (dev); H-alg fails; post-hoc one-parameter VOI wins 4/4 (dev) \\
S15 & EAE vs.\ VOI selection rule & EAE does not beat VOI (0/4); VOI chosen \\
S16 & \textbf{VOI full study (C1, C2; test read once)} & C1 passes (3/4); C2 passes (+0.74 pts, Holm 0.029) under the original cost proxy only (attention prefill not counted, \S\ref{sec:method}); with it counted $-0.72$ pts; fused confirmation S27 $+0.18$ pts, n.s.; interim look, App.~\ref{app:plans} \\
S17 & VOI generalisation: 3B, InternVL3-8B, GQA, crop variant (VOI-CROP) & G1-3B passes; G1-InternVL, G2-3B, G2-InternVL fail (Holm $m{=}4$) \\
S18 & Mechanism P1--P4 & P1 pass, P2 pass (independent), P3 weak, P4 fails \\
S18b & Evidence coverage on OCR boxes & pooled H0 passes; within-selector H1, H2 fail \\
S19 & Evidence search: multiple regions, rollback (dev pilot) & no search policy beats VOI (dev); stopped \\
S20 & VOI-fast: parallel execution of the zoom step & F1, F2 fail; STOP \\
S21 & Causal zoom: blur$\div2$ in the zoomed region (= low-resolution detail level), registered K1/K2; robustness R1/R2 & \textbf{negative}: K1 fails on dev (TextVQA +0.018, DocVQA +0.007, InfoVQA +0.022; rule $\ge0.02$ on $\ge2/3$); test postponed, then superseded by S21b/S21c; R1 descriptive; R2 guarantee not reached \\
S21b & Dose-response, dev & strict rule 1/3; both misses stronger than predicted; ran S21c by decision \\
S21c & \textbf{Dose-response confirmation, test read once} & D1, D2, D3 all pass on 3/3 benchmarks (ATT vs.\ FILL); ATT$-$BLUR2 only +0.004 to +0.013 (descriptive) \\
S22 & High resolution vs.\ LookWise (7B, V*, HR-Bench) & HR1, HR2, HR3 fail (Holm $m{=}4$); stage-0 gate failed on HR-4K LW \\
S23 & Selective prediction with the stability score & fails (2/9 cells) \\
S24 & Stability-gated LookWise (exploration) & P-a, P-b, P-c hold on the data already seen \\
S25 & \textbf{VOI$\to$LookWise confirmation on MME-RealWorld-Lite} & H25-1 fails; H25-2 passes \\
S26 & Soft stability $s=\mathrm{sim}(a_1,a_0)$ & S1, S2 fail; binary kept \\
E1 & Uncertainty controls on test: re-prompt, sampling, temperature-scaled confidence (7B, $4\times500$) & E1-H passes: $\Delta$AUROC +0.051 [+0.039, +0.062]; CI $>0$ on 4/4 \\
E2 & Causal dose test on Qwen2.5-VL-3B ($3\times1{,}000$) & E2-H passes: D1 and D3 pass on 3/3 (Holm); dose-response descriptive pass \\
E3 & VOI vs.\ FastV, VisionZip, SparseVLM at 50\% of tokens (7B, $4\times500$) & E3-H \textbf{fails}: $-$0.42 pts [$-$2.11, +0.87]; not significant; equivalence not tested \\
S27 & \textbf{Fused-attention VOI on test with full cost} (attention read inside the low-resolution forward; 7B, $4\times500$, A100) & F1 \textbf{fails}: vs.\ the better cascade +0.18 pts [$-$0.47, +0.77]; F2 \textbf{fails}: vs.\ best pruning at 50\% $-$0.05 pts [$-$1.68, +1.18] (Holm $m{=}2$); synchronised ms/REF 1.27 at $B{=}0.5$ \\
S28 & Hybrid escalation (offline, exploratory): VOI or a pruned first pass escalating to a \emph{pruned} full image (FastV/VisionZip 50\%) instead of the full image; cross-fit on the stored $4\times500$ S16/E3 test outputs & no policy meets the pre-set criterion ($\ge+1$ pt over the best pruning at cost $\le0.6$, 90\% CI $>0$): best of 12 policies +0.34 pts at cost $\le0.6$; no confirmation run \\
S29 & VOI variants at full cost (offline, exploratory): A one threshold on high-resolution data, B two thresholds, C1 stop at zoom, C2 stop at zoom unless very unsure; replay of S16, S22, S25, S27 outputs & criterion ($\ge+1$ pt over max(VT-free, VOI), 90\% CI $>0$) met only on HR-Bench/V*: C1 +1.91, B +1.77, A +1.48 pts; not on 1-MP sets (C1 $-$1.90) or MME-RW-Lite (A $-$0.48); C2 negative everywhere \\
S29b & Replication of S29 on Qwen2.5-VL-3B (HR-Bench/V*; registered, Holm $m{=}3$; images seen with 7B) & rule \textbf{fails} on magnitude of R-A: A +0.77 ($<+1$; Holm 0.037); B +1.07 (Holm 0.037), C1 +1.94 (Holm 0.005) \\
S30 & \textbf{Confirmation of C1/VOI on new high-resolution data} (7B; XLRS-Bench-lite 1{,}500 stratified rows, 968 images; TreeBench 405 rows as scope check; Holm $m{=}2$) & H30-1 \textbf{fails}: C1 $-$0.24 pts [$-$1.42, +0.84]; H30-2 fails: VOI$-$VT-free $-$0.38; TreeBench C1 $-$2.06 \\
S31 & Multi-action escalation (offline, exploratory): keep $a_0$ / keep $a_1$ / pick the likelier / escalate (M1, M2, C1-pick, M2g); stored-attention inventory; latency replay & no configuration meets the criterion ($\ge+1$ pt over max(VT-free, VOI, C1)): best of 14 +0.25 pts; latency replay: equal token cost is not equal time \\
S32 & Value decomposition (offline, exploratory): exact split of VOI $-$ VT-free into ranking, overhead and residual; derived value-of-information gate (PV-V, PV-C1) and value-label calibration (PD) & diagnosis only; no derived policy meets the criterion on any of 22 scopes (best +0.05 pts) \\
S33 & Policy ceiling (offline, exploratory): optimistic in-sample ceiling of any calibrated policy on $(c_0,c_1,s)$, and stability-preserving policies & no policy meets the criterion; ceiling over max(VT-free, VOI, C1) only +0.54 pts on the 1-MP S16 test and +1.4 to +2.7 elsewhere ($\le\frac13$ of the oracle gap); best real policy +0.33 pts \\
S34 & Zero-cost signal analyses (descriptive, stored outputs): ChartQA global vs.\ lookup questions; location / detail / content split of the S21c and E2 arms; correctness label & ChartQA global questions $\Delta$+0.007 (CI $\ni0$), lookup +0.023; location share of ATT$-$RND 63--89\% (upper bound, blur$\div$2); on correctness, stability alone is below $c_0$ in 15/15 cells \\
S35 & Stability beside confidence on the correctness label (descriptive, cross-fit) & ATT$-$RND info gain +0.019 / +0.013 / +0.009 (7B / 3B / InternVL, CI $>0$); confident errors AUROC 0.60--0.62 (RND 0.51--0.54); Brier improves, ECE does not \\
P4-dev & Phase 4 dev: variants of C1 on HR-Bench/V* (7B, seen data, $\le8$ configurations): fused attention read, iterated zoom, region rule, native-resolution crop sub-images & dev choice C1[two crops] +1.04 pts (90\% CI [$-$1.27, +2.98], $p=0.26$) over max(VT-free, C1); crop always-zoom 73.7 vs.\ REF 70.8 at 0.75$\times$ the time (exploratory) \\
P4-test & \textbf{Locked test of the phase-4 choice} (7B; XLRS held-out, 539 rows / 399 images disjoint from S30; Holm $m{=}3$) & T1 \textbf{fails}: $-$2.72 pts [$-$5.84, $-$0.06]; T2 (cost band chosen on dev) $-$5.07; T3 crop vs.\ REF $-$6.12 [$-$10.07, $-$2.06]; crop changes 177 answers (+44/$-$65) \\
S36 & \textbf{Gemma-3-4B replication} (HR-Bench/V*; non-Qwen LLM; registered before any Gemma run; Holm $m{=}3$) & G1 \textbf{fails}: signal +0.007 AUROC [$-$0.038, +0.053]; G2 (attended vs.\ fixed halves) $-$1.60, G3 (vs.\ REF) $-$1.84 pts; REF 45.7, R4 42.8 \\
S37 & \textbf{Gemma-3-12B replication with a registered scope prediction} (HR-Bench 4K + V*; same hypotheses as S36, Holm $m{=}3$; prediction: G2, G3 $<+1$ pt if REF$-$R4 $<5$ pts, positive if $\ge5$) & G1--G3 \textbf{fail}: G1 +0.010 AUROC [$-$0.042, +0.061], G2 $-$1.16, G3 $-$0.98 pts (Holm 1.00); REF$-$R4 $=4.60<5$, so the registered prediction (no gain) \textbf{came true} \\
S38 & Trace of the algorithm (stored outputs, descriptive): target-box hit rate of the zoom region (V*, TreeBench), latency breakdown and estimated speed-ups, cascade break-even per data set & attended blocks hit the target on V* in 89.0\% (random 11.0\%); perfect selection worth $-$0.7 pts after difficulty adjustment; estimated speed-ups save $\le$0.28 of REF time (not run); break-even $s^\ast<1$ on 7/8 1-MP cells \\
S39 & Focus test before the crop and domain map (stored outputs, descriptive; definitions amended after a first look) & focus features separate crop-helps from crop-hurts at AUROC $\le$0.66; crop gain on HR-Bench single-object +21.0/+19.2 vs.\ cross-object +6.2/+1.8 pts; post-hoc rule 9/9 in sample, 5/9 leave-one-out \\
S40 & Causal knockout gate before the zoom: pilot on HR-Bench 4K dev (296 items) with a go/no-go threshold (AUROC $\ge$0.72) & \textbf{STOP}: AUROC of $\tau$ for crop-helps vs.\ crop-hurts 0.43; knocking out the attended region changes $a_0$ in 40.2\% of items vs.\ 0.3\% for a random region (descriptive) \\
S41 & Weak points of the cascade (offline, exploratory; seen data, pre-set criteria): probe-cost break-even, two-view consensus override, random second view & break-even probe cost $k^\ast=0.25/0.5/1/1$ of the measured cost (1-MP S16 / S27, HR 7B, HR 3B); a free probe adds only +1.9 / +1.7 pts on 1-MP sets; consensus override: dev +11.4 but test $-$2.2 pts, the other rules cost 1.14--1.41$\times$ REF; a random second view adds nothing beyond a permutation control (net $\le$$-$0.16 pts) \\
S42 & \textbf{Teacher-forced cross-view score X0}: one prefill, no decoding (3B; HR-4K dev, TextVQA dev; pilot with go/no-go gates) & G1 passes: X0 0.838 vs.\ $s$ 0.736 (+0.102 [+0.055, +0.152]); G2 fails: probe time 0.78 / 0.53 of the decoding probe (limit 0.70); an override rule keeps 56\% of the corrected answers \\
S43 & \textbf{Signal strengthening on fresh items} (3B, 1{,}800 items; H-A ChartQA explanation, H-B replication, H-C vs.\ P(True), semantic entropy, re-prompt, sampling, H-D complement on correctness; Holm $m{=}4$) & H-B +0.025, H-C +0.031, H-D +0.024 pass (Holm 0.0004); \textbf{H-A fails}: lookup questions $-$0.008 [$-$0.032, +0.013] \\
S44 & Family fix (Holm $m{=}4$): M2 C1 replication on InternVL3-8B, F1 attention-head filter for Gemma, F2 re-ask format noise, M1 in-cache vs.\ crop-as-image & M2 passes (+0.056 [+0.040, +0.072]); F1 passes (target hit rate 0.53 vs.\ 0.17); F2 fails after Holm (0.069); M1 not significant (Holm 0.33) \\
S45 & Gemma F3: head-selected zoom vs.\ random zoom on fresh items, correctness label (registered, $m{=}1$) & \textbf{fails}: +0.002 [$-$0.023, +0.026], $p=0.44$; on the agreement label +0.031 [+0.015, +0.048] (descriptive, post hoc) \\
S46 & Cheaper X0: first rectangle (K1) or half of the selected blocks (HALF); pilot with go/no-go gates (HR-8K, V*) & GO: K1 +0.047 [$-$0.013, +0.111] at 0.35 of the probe time, HALF +0.079 [+0.033, +0.127] at 0.50; an X0-only cascade that falls back to the full image did \emph{not} beat the confidence cascade at matched time (66.0\% at 0.53 vs.\ 68.1\% at 0.59; descriptive) \\
S47 & \textbf{Confirmation of cheap X0} (HALF; fresh HR-Bench 4K and 8K rows; Holm $m{=}2$) & H1 passes: +0.132 [+0.080, +0.184] (Holm 0.0002); H2 passes: probe time 0.50 / 0.48 of the decoding probe \\
S48 & \textbf{Gemma re-run on fresh items}: head-selected vs.\ random zoom on the agreement label (replication of a post-hoc finding of S45; $m{=}1$) & R2 passes: +0.039 [+0.024, +0.054] (2{,}100 items); correctness label +0.031 [+0.016, +0.047] (descriptive) \\
S49 & \textbf{Probe, then zoom if doubtful} vs.\ the confidence cascade at matched measured time (3B; HR-Bench rows of S47; $m{=}1$) & Z1 passes: +3.3 pts [+0.9, +5.8], $p=0.011$; vs.\ the full image $-$1.3 to $-$2.1 pts (CI contains 0) at 40--50\% of its time \\
S50 & \textbf{Prospective test of the scope index} (7B on HR-Bench 4K + 8K, 3B on DocVQA; P$+$: probe-then-zoom beats the cascade on 7B HR-Bench; P$-$: it does not on 3B DocVQA; $m{=}1$ each) & P$-$ \textbf{correct} (no gain on 3B DocVQA); P$+$ \textbf{wrong}: T4 $-$ VT-free +1.1 pts [$-$1.3, +3.5], $p=0.225$ (not significant; HR-4K +3.0, HR-8K +0.4); T4 $-$ full image $-$4.3 pts [$-$7.2, $-$1.3] at 0.40 of its time; re-measured $Q$ 1.87 / 0.70 vs.\ predicted 2.9 / 5.4 (HR-4K / 8K); X$_0-s$ AUROC +0.136 / +0.065 (descriptive) \\
S51 & \textbf{Full-resolution reference and ZoomEye} (3B, same HR rows; REF12 at 12.8 MP; ZoomEye official code on a frozen 208-row subset; B2: T4 is not dominated on the accuracy-time plane) & B2 \textbf{passes}; ZoomEye $-$ T4 +14.6 pts [+4.8, +24.0] at 41$\times$ median time (amortised; about 160$\times$ standalone); REF12 $-$ T4 +2.8 [$-$0.8, +6.4] at 10$\times$; REF12 $-$ REF +0.7 pts at 4.5$\times$ time \\
S53 & \textbf{T4 against FastV, VisionZip and SparseVLM on one GPU} (3B, HR-Bench 4K/8K rows 296--799, every arm re-run on one L4; H1: $d>0$ at 25\%, H2: $d>-3$ pts at 50\%, each with a time condition; Holm $m{=}6$; a descriptive cell B on four document benchmarks with 7B, outside the family, was run as well) & H1 \textbf{fails} (0 of 3 pass): T4 $-$ FastV / VisionZip / SparseVLM +0.7 / $-$0.1 / +1.6 pts at 25\% (CI90 contain 0; Holm $p$ 1.000), at 0.42--0.52 of their time; H2 \textbf{fails} (0 of 3 pass): $-$1.7 / $-$2.0 / $-$1.5 pts at 50\% (CI90 lower ends below the $-3$ margin), at 0.39--0.48 of their time; B2 passes (dominated by: none) \\
S54 & Native-resolution sub-image zoom under T4's X$_0$ gate (pilot, exploratory, S53 rows; GO rule fixed before any run) & \textbf{STOP} (partial: 5 of 14 shards, 360 of 1{,}008 rows, read once on 3 Dec): crop under the gate $+$4.2 over T4 but $-$2.5 vs.\ FastV-50 (rule: $\ge+1$); always-crop more accurate than always-zoom at higher time (\cref{app:croppilot}) \\
S57 & \textbf{Main benchmark table and T4+} (V*, HR-Bench 4K/8K in full, 3B and 7B, one L4; H1/H2: T4, H3a/H3b: T4+, each minus the $c_0\to$REF cascade at matched mean time; Holm $m{=}4$; amendments 10.1--10.9) & only H3a \textbf{passes} (3B, \hThreeADelta{} pts \hThreeACI, Holm $p$ \hThreeAPHolm); H3b (7B) \hThreeBDelta{} pts \hThreeBCI, raw $p$ \hThreeBP, Holm \hThreeBPHolm{}: does not pass; H1 \hOneDelta{} pts (Holm \hOnePHolm), H2 \hTwoDelta{} pts (Holm \hTwoPHolm): do not pass \\
S58 & Learn-then-Test risk control of deviation from the full-image answer (RC1--RC3: VOI vs.\ the cheapest confidence or prune cascade on 7B, 3B, InternVL3-8B; RC4: X$_0\to$REF vs.\ $c_0\to$REF on HR-Bench, 3B; Holm $m{=}4$; stored outputs) & \textbf{all four fail}: the challenger is costlier at the same certified $\varepsilon$; VOI cheaper only on DocVQA; T4 cannot certify $\varepsilon\le15\%$ \\
S58b & Learn-then-Test on the harm loss, T4+ vs.\ $c_0\to$REF (HG1 3B, HG2 7B; Bonferroni over 105 configurations; Holm $m{=}2$; registered after S58 failed; run only if H3a/H3b have $\Delta>0$ and raw $p<0.05$) & HG1 \textbf{fails}: $T=\gOneEst$ pts of REF time (T4+ costlier at the same certified $\varepsilon$); HG2 \textbf{fails}: $T=\gTwoEst$ pts (Holm $p=\gTwoPHolm$) \\
S59 & \textbf{T4+ against single-pass mid-resolution inference} (V*, HR-Bench 4K/8K, 3B and 7B; MID\_A 1.61 MP, MID\_B 1.32 MP; M1 3B, M2 7B: T4+ minus the single-pass curve at T4+'s matched mean time, $B\in\{0.4,0.5\}$; Holm $m{=}2$; registered after the 3B S57 read and before the 7B read; run on a Modal L4 after amendment 9.1, before any data) & M1 \textbf{holds}: \mOneDelta{} pts \mOneCI, Holm $p=\mOnePHolm$; M2 \textbf{holds}: \mTwoDelta{} pts \mTwoCI, Holm $p=\mTwoPHolm$; a single mid-resolution pass is barely above R4 \\
S60 & \textbf{Probe-chosen zoom regions} (T5: $X_0$ scores $K{=}4$ candidate rectangles in one batched prefill and the two lowest are zoomed; gate $x_{0,\min}$, variant T5m chosen on dev; V1 3B, V2 7B: T5m $-$ T4+ at matched time; Holm $m{=}2$; Modal L4; pre-written dev GO rule; test read despite the dev STOP, amendment 9.4) & dev GO rule \textbf{failed} on cost (probe \sxDevRatioThree/\sxDevRatioSeven$\times$ the $X_0$ probe, limit 1.5$\times$); test: V1 \textbf{fails} (\sxVOneDelta{} pts \sxVOneCI, Holm $p=\sxVOnePHolm$), V2 \textbf{fails} (\sxVTwoDelta{} pts \sxVTwoCI, raw $p=\sxVTwoP$, Holm $p=\sxVTwoPHolm$) \\
S61 & \textbf{Certified trust} (LTT, Hoeffding--Bentkus, fixed sequence over the acceptance rate; error among answers trusted at the first look $\le\varepsilon\in\{0.10,0.15,0.20\}$ with probability $0.9$; $X_0$ vs.\ $c_0$ coverage, R1 3B, R2 7B, margin 3 pts; Holm $m{=}2$; one question per image; loss chosen after S58 and S58b failed) & registered read \textbf{fails by construction} (the strictest grid point cannot reject; $\Delta$Cov $=0$, $p=1$); \textbf{post hoc} amendment 9.2 (sequence started at the first feasible point, counts only): $\Delta$Cov \rzDeltaThree{} / \rzDeltaSeven{} pts (3B / 7B), Holm $p=\rzPHolm$; validity of $X_0$ below nominal for 3B at $\varepsilon=0.20$ (\rzValThreeLast) \\
S62 & Fresh-data confirmation: T4+ vs.\ $c_0\to$REF at $B=0.5$ on \fcN{} unused ZoomBench questions (one hypothesis, 3B and 7B pooled; step 0: run only if power at $\Delta=2$ pts is $\ge\fcRule$) & \textbf{not run}: power \fcPowerTwo{} at $\Delta=2.0$ pts (SE \fcSE{}), \fcPowerOne{} at $\Delta=1.0$; no GPU used \\
S63 & \textbf{Certified trust on InternVL3-8B} (the S61 procedure, feasible start; V*, HR-Bench; dev pilot on V* and HR-4K rows 0--319 with a GO rule, dev result commit ebbac5f; then one registered test read on HR-4K rows 320--799 and HR-8K: R3, $X_0$ minus $c_0$ coverage, margin 3 pts, $m{=}1$; registered before any InternVL output on these sets was seen) & dev \textbf{GO} (AUROC $X_0$ \itDevX{} vs.\ $c_0$ \itDevC, $\Delta$Cov \itDevDelta{} pts); test R3 \textbf{fails}: $\Delta$Cov \itTestDelta{} pts \itTestCI, $p=\itTestP$ against the 3-pt margin; validity \itValLo--\itValHi{} for both selectors \\
S64 & \textbf{Qwen2-VL-7B and 2B on V*/HR-Bench} (never run before; random 30/70 image split; Q1: T4+ vs.\ $c_0\to$REF at $B=0.5$, pooled, $m{=}1$, dev GO if $\ge+1.0$ pt; Q2: certificate, dev GO if AUROC($X_0$)$-$AUROC($c_0$) $\ge0.02$; amendments 9.1 and 9.2 before any accuracy was read) & dev \textbf{STOP} for both, test not read for Q1/Q2 (read once by S66): Q1 \qvQOneDelta{} pts (\qvQOneCI), Q2 \qvQTwoDiff{} AUROC; no test, not a family \\
S65 & \textbf{ViCrop-style crop baseline} (V*, HR-Bench 4K/8K in full, 3B and 7B, one L4 VM per model with REF/R4/always-zoom anchors; planned descriptive comparisons C1--C5 against T4+ at matched time, wording rule fixed before the run; not a family) & \textbf{on par} at matched time: C1 \cbCOneThree{} (3B), \cbCOneSeven{} (7B); the crop buys \cbCTwoThree{} / \cbCTwoSeven{} points at more time (\cref{tab:cropbase}) \\
S66 & \textbf{Second-look stability on Qwen2-VL} (S64's unread test rows, 7B and 2B, V*/HR-Bench; H66: AUROC($c_0{+}s$)$-$AUROC($c_0$) for agreement with REF $>0$, mean of the two models, $m{=}1$; chosen after reading S64's dev rows, registered before its test rows were read) & \textbf{holds}: \qsDelta{} AUROC (CI90 \qsCI, $p=\qsP$); 7B \qsSevenD, 2B \qsTwoD \\
S67 & \textbf{Re-encoded crop on Qwen2-VL} (S64's test rows, 7B and 2B; A67: always crop minus R4 accuracy $>0$; S67: AUROC($c_0{+}s_{\text{crop}}$)$-$AUROC($c_0$) $>0$; Holm $m{=}2$; plan before any crop run on Qwen2-VL) & \textbf{both hold}: A67 \qcA{} pts (Holm $p=\qcAP$), S67 \qcS{} AUROC (Holm $p=\qcSP$); on the same rows the KV zoom gains \qcZoomGainSeven{} / \qcZoomGainTwo{} (descriptive) \\
Q & Scope index $Q$ of the zoom (offline, descriptive, seen data) & any threshold in (0.42, 1.35) separates the 2 measured positives from the 11 negatives; tested prospectively in S50 (one direction right, one wrong) \\
CM & Cross-model comparison on identical items (offline, descriptive) & ATT$-$RND flip$|$wrong +0.284 / +0.260 / +0.134 (Qwen-3B / InternVL / Gemma); REF$-$R4 gap 17.9 / 8.6 / 7.3 pts \\
RR & Ceilings of the closed directions (offline, descriptive, \$0; numbers in the plan record, not generated here) & four directions closed with a cause each: the cascade on 1-MP text-rich images (no room at appreciable cost), the zoom on remote-sensing sets (no signal separates helping from harming zooms), native-resolution crops (cost above the full image), and a post-zoom arbiter (ceiling exists, no signal reaches it) \\
F & ZoomEye gap decomposition and escalation to ZoomEye (offline, exploratory, \$0; stored S51 runs, seen data, unregistered grid) & REF $-$ T4 +10.7 [+4.6, +17.1], ZoomEye $-$ REF +4.0 [$-$4.7, +12.0]: about three quarters of the gap is resolution that REF already has; gap concentrated on multi-object questions (+25.0 pts, $n=84$); an X$_0$ gate beats random escalation (72.0\% at 0.34 of ZoomEye's time, +6.9 [+2.0, +11.8]); REF alone (71.1\%) dominates T4$\to$ZoomEye \\
G & Is a multi-object zoom action worth building? (offline, exploratory, \$0; stored runs, seen data; stop rule fixed before the numbers: gain $<+1$ pt) & \textbf{STOP}: 85\% of T4's errors are multi-object; buildable gain of label-free routing to REF +0.99 [$-$1.34, +3.49] (3B) and +1.59 [$-$0.50, +3.82] (7B), every CI contains 0 \\
ZB & ZoomBench pilot (exploratory, not registered; 150 MCQ items $\ge$3 MP, seed 42, Qwen2.5-VL-7B and InternVL3-8B, L4; GO rule fixed before the run) & GO rule met for the zoom (headroom \zbHeadroom{} pts, always-zoom recovers \zbRecovery\%); T4+ $-$ $c_0$ cascade at matched time \zbDeltaA{} / \zbDeltaB{} / \zbDeltaC{} pts at $B=0.4/0.5/0.6$: no sign of a win; descriptive, $n=150$ \\
T4pp & T4++ design pilot (exploratory, seen data, CPU; variants A, B, C against T4+; pre-written GO rule: HR-Bench $\ge-0.5$ pt, 7B V* $\ge+1.0$ pt) & B passes the rule formally (7B V* \tpVstarDelta{} pts) but the gain comes from $B=0.6$ (\tpVstarSix{} pts there, \tpVstarFour{} at $B=0.4$); stable-but-wrong items that REF answers correctly are only \tpRecLo--\tpRecHi\% of items; not adopted \\
\bottomrule
\end{longtable}

\textbf{Scope of the search protocol.} The search protocol (frozen before candidate S1's test was read) governed S1--S16: each candidate has its own plan and dev rule; only a candidate passing its dev rule gets one test run; the search stops at the first confirmed candidate; adding a candidate raises the Holm count $m$.
S16 was that confirmed candidate and was decided by its own registered rule (C1 and C2). The search therefore stopped at S16. Studies S17--S32, S41--S64 and E1--E3 are \emph{post-confirmation} studies: each was registered separately, with its own Holm family, to test generalisation, mechanism, robustness or baselines of the confirmed method, and none raises the $m$ of S16.
Two of them deviate from ``only a dev-passing candidate gets a test run'': S21 failed its dev rule and was not tested; S21c was run although its dev precursor S21b met its own strict rule on 1/3 benchmarks (decision recorded before data, \cref{app:plans}).
This ledger contains \nLedger{} rows. S53 is the registered comparison of T4 with three token-pruning methods on one GPU (S52 has no result and is not a row; nor are S55, a fresh MME-RealWorld test replaced by S57 before any run, and S56, signal controls planned but not run). S54 is an exploratory pilot that did not finish (5 of 14 shards before the VM was lost); its 360 rows were read once on 3 Dec, after a mock review asked for a crop baseline, and its pre-written rule stops it (\cref{app:croppilot}). S57 is the registered benchmark table (H1, H2, H3a, H3b; Holm $m=4$), S58 the registered risk-control family (RC1--RC4; Holm $m=4$) and S58b the harm-loss family (HG1, HG2; Holm $m=2$), S59 the single-pass mid-resolution comparison (M1, M2; Holm $m{=}2$), S60 the probe-chosen region test (V1, V2; Holm $m{=}2$), S61 the certified-trust test (R1, R2; Holm $m{=}2$) and S63 its InternVL3-8B counterpart (R3; $m{=}1$), each its own family (\cref{tab:families}). S62 is a fresh-data confirmation that its power rule stopped before any run: it has no test and is not a family. S63 is the InternVL3-8B certified-trust test (R3; Holm $m{=}1$), a family that failed; S64 (Qwen2-VL; Q1, Q2) stopped at its dev gates with the test side unread, so it has no test and is not a family. The pre-protocol merge-cascade gates (October) are not listed. Rows E1--E3 were registered together, before any code or run, to close gaps in the claims (uncertainty controls, a second model, pruning baselines), each its own Holm family ($m=1$, $3$ and $1$).
S27 was registered after an audit found the attention-prefill omission in the cost proxy, before any S27 run; it is the full-cost confirmation of the algorithm and fails (F1, F2). S28 is an offline exploration on test items already seen by S16 and E3 (cross-fit over images, no new GPU run), registered before any computation with a criterion for a confirmation run on unseen items; no policy met it, so no confirmation was run.
S29, S31, S32 and S33 are offline explorations of the same kind (seen data, criterion fixed before computation, every configuration reported). S29 met its criterion on HR-Bench/V* only, which led to the registered S29b (3B, Holm $m{=}3$) and S30 (new images, Holm $m{=}2$); S30 failed, and no configuration of S31--S33 met its criterion.
Phase 4 (native-resolution crops) was planned with a locked partition before any of its measurements: free development on HR-Bench/V* (P4-dev, $\le$8 configurations), and one registered test of one dev-chosen configuration on XLRS rows and images outside S30 (P4-test, Holm $m{=}3$), which failed. S34 and S35 are descriptive re-analyses of stored test outputs (no criterion, no test). S36 is a registered replication on a new model (Holm $m{=}3$), which failed; S37 repeats it on Gemma-3-12B with a registered prediction of its outcome (G1--G3 failed, the prediction held). S38 and S39 are descriptive analyses of stored outputs. S40 is a dev pilot with a go/no-go threshold, not a hypothesis test; it stopped. A plan for a stability gate as a plug-in for other zoom methods has no result and is not a ledger row.
S41 is an offline exploration with pre-set criteria; S42 and S46 are dev pilots with go/no-go thresholds; S43, S44, S45, S47, S48 and S49 are registered with their own Holm families ($m=4$, $4$, $1$, $2$, $1$, $1$). S45 failed; S48 repeats its comparison on the agreement label that S45 had examined post hoc. S49 was registered before the S47 numbers were seen and read on S47's rows. Rows Q, CM and RR are descriptive offline analyses of stored outputs (scope index, cross-model comparison, ceilings of closed directions). S50 is the registered prospective two-direction test of the scope index (P$-$ correct, P$+$ wrong), S51 the registered full-resolution and ZoomEye comparison (B2 passes, as a statement about time), S53 the registered comparison with token pruning on one GPU ($m=6$; H1 and H2 fail). Rows F and G are offline exploratory analyses of stored S50/S51 runs, with a pre-set stop rule in G; both read data already seen.

\section{Registered plans and amendments}\label{app:plans}
All dates are 2026. ``Test existed'' = whether test outputs of that study were present when the amendment was made. Commit identifiers are withheld for review (anonymised artifact bundle).
\textbf{Test-side reuse (S16--S40).} The S16 test side is shared. S18, S18b, S23, S26, R1/R2 and the similarity ablation compute new statistics on stored S16/S17 test outputs. S21c re-runs all arms on the first 1{,}000 S16 test items per benchmark.
E1, E3 and S27 use the first 500 (S27 re-runs its arms on A100). S28, S29, S31 and S32 replay stored outputs, and E2 uses the first 1{,}000 S17 test items of 3B. S29b reads 3B outputs of S22's images that had not been analysed for any cascade.
\textbf{S30 and the phase-4 locked test (P4-test, XLRS rows and images disjoint from S30's) are the only studies on images that no earlier study had seen}; S36 and S37 run new models on images seen with Qwen. Each registered statistic was frozen before it was first computed. Still, the studies share items and in places arms, so agreement between them is not independent replication.
Later hypotheses were also chosen knowing earlier results. Interim looks and post-dev amendments are flagged at each affected claim.
\textbf{Statistical practice in the area.} Of thirteen related efficient-VLM papers we checked (FastV, VisionZip, SparseVLM, PyramidDrop, DivPrune, CDPruner, ZoomEye, ViCrop, DyFo, VisionThink, HiDe, LookWise, and Tan et al.~\citep{chen2024fastv,visionzip2024,sparsevlm,pyramiddrop,divprune2025,cdpruner2025,shen2024zoomeye,zhang2025vicrop,dyfo2025,yang2025visionthink,hide2025,lookwise2026,tan2026confidence}), only Tan et al. report bootstrap confidence intervals and none applies a multiple-comparison correction; multiplicity is rarely corrected in NLP/ML evaluation generally (3 of 110 multi-dataset ACL 2017 papers; \citealt{dror2018hitchhiker}). Benchmark scores also vary across runs and data samples \citep{bouthillier2021accounting}. We pre-registered Holm \citep{holm1979} over the four S57 hypotheses; because family-wise correction becomes stringent as the family grows \citep{dror2018hitchhiker}, we also report, descriptively and post hoc, the $m=2$ family of the two T4+ hypotheses (\cref{app:limitsfull}).
\begin{itemize}\itemsep0pt
\item \textbf{S16} (main study; affects C1 in \cref{sec:signal} and C2 in \cref{app:old}). 19 Nov: hardware assignment per benchmark (before test data); DocVQA test split over two A100s (before any test analysis); \textbf{interim look}: descriptive look at 3 of 4 benchmarks while the fourth was running (``no rule/$\alpha$/feature/threshold may change'', none did); the C1 Holm family is always $m=4$ and a missing shard marks a run incomplete.
\textbf{Cost omission} (found by a later audit, after all S16 results): the attention used for block ranking is read by a separate eager prefill of the low-resolution sequence, counted in wall-clock but not in the token-cost proxy; the S22 plan (\S9) recorded the same practice. With the prefill counted (stored outputs, $\alpha$ re-matched on dev) C2 is \costSensDelta{} points instead of \cTwoPooled; the registered full-cost confirmation is S27 (\fusedFOne, not significant; \cref{app:old}).
\item \textbf{S17}. Test of 3B/InternVL/fullcrop capped at the first 2{,}000 items per benchmark (budget, before any run); all on L4 then A100 by availability; layers $[10,26)$ for 3B; InternVL mapping fixed before any real data. Two analyser fixes after seeing only refusal messages: per-model cap, run-order prefix check.
\item \textbf{S18}. P2 and P3 on 7B test were already visible in S16's report, so the independent tests were moved to the 3B/InternVL cells and 11 unseen cells (before any S17 test number).
\item \textbf{S18b} (affects the OCR-coverage claim in \cref{sec:mech}). After seeing dev of \emph{both} 7B and 3B (test not yet computed): ``missed'' redefined as coverage $<0.25$ and a pooled H0 added; Holm $m=3$. Result: pooled H0 passes, within-selector H1/H2 fail.
\item \textbf{S21} (blur$\div2$; affects \cref{sec:mech}). Registered K1: AUROC(ATT)$-$AUROC(BLUR2) $\ge0.02$ (Holm $m{=}3$) on $\ge2/3$ of TextVQA, DocVQA, InfoVQA; K2: answer-change contrast $\ge0.10$. Dev (4$\times$300 items): K1 \kOneDevTextVQA, \kOneDevDocVQA, \kOneDevInfoVQA{} (ChartQA \kOneDevChartQA), i.e.\ \kOneDevPass/3 at the margin; K2 on TextVQA only. Recorded as an exploratory negative for blur$\div2$; the test run was \textbf{postponed} before any S21 test number, then superseded by S21b/S21c, which include the same BLUR2 arm. The registered K1 at blur$\div2$ was therefore never tested on test; on S21c's test items it would read \attBlurTwoTextVQA, \attBlurTwoDocVQA, \attBlurTwoInfoVQA{} (descriptive, all below 0.02).
\item \textbf{S21b/S21c}. The S21b dev strict rule held on 1/3 benchmarks; S21c was nonetheless run by decision (recorded before data); GPU changed L4$\to$A100 before data.
\item \textbf{S22} (affects the high-resolution claims). Stage-0 measurement gate failed on HR-4K for our LookWise (2.9 points; tolerance 2). The decision to analyse its stage 1 anyway was recorded before any 7B number was read; sensitivity: $+2.875$ points added to LookWise on HR-4K (only makes HR1 harder). R4\_NATIVE added before any GPU code ran.
\item \textbf{S24/S25} (affects the gated-search result in \cref{app:highres}). S24 was exploratory on the S22 data after its totals were seen. S25: loader fix for two rows (before data); VMs reclaimed without data and rerun in 120-row shards; \textbf{interim look} at 600/1{,}919 rows without rule change.
\item \textbf{S26}. Similarity chosen on dev (normalised exact match, before test).
\item \textbf{R2}. Wording error corrected before data: ``smallest $\alpha$'' $\to$ largest $\alpha$ such that all smaller values satisfy the bound. Calibrator and $\alpha$ fit on the same dev (a known departure from the standard CRC recipe).
\item \textbf{E1--E3}. Registered before any code or run; implementation notes committed before any run, no rule changed afterwards. E2: Holm $m{=}3$ applied to D3 as well as D1 (stricter than S21c; the literal S21c reading agrees). E1: sampling-consistency score = share of samples equal to $a_0$; temperature scaling is monotone in confidence, so its AUROC equals that of confidence (registered as is). E3: the baselines' ``50\%'' real cost exceeds 0.5 on our scale, which favours them at $B=0.5$; \voi{} at 25\% is unreachable (cost floor) and reported at its floor, descriptively. E1 on A100, E2 on L4, E3 on A100; E1 and E2 pass, E3-H fails.
\item \textbf{S27} (fused-attention \voi{} on test, full cost; affects \cref{app:old}). Registered after the cost audit, before any run: calibrators and $\alpha$ taken unchanged from S16 dev; F1 vs.\ the two cascades, F2 vs.\ the pruning methods (Holm $m{=}2$); same 500 test items as E3, A100 (the same GPU type as E3, so wall-clock is comparable across the two; full-image answers identical in both runs). No amendment. Result: F1 \fusedFOne{} points \fusedFOneCI{} (Holm $p=\fusedFOneHolm$), F2 \fusedFTwo{} \fusedFTwoCI{} (Holm $p=\fusedFTwoHolm$); both fail. The prune-cascade arm reuses the S16 rows of the same items (its timing is therefore from the S16 run).
\item \textbf{S28} (hybrid escalation; offline, exploratory). Registered before any computation: on the stored S16 and E3 outputs of the same $4\times500$ test items, cross-fit over images (calibrate on one half, evaluate on the other), full cost; policies escalate to FastV/VisionZip at 50\% instead of (or before) the full image, or chain 25\%$\to$50\%$\to$full. Pre-set criterion for a confirmation run on unseen test items: $\ge+1$ point over the best pruning method at cost $\le0.6$, 90\% CI $>0$. No policy met it (best \hybBest{} points \hybBestCI{} at cost \hybBestCost), so no confirmation was run. No amendment.
\item \textbf{S29} (VOI variants at full cost; offline, exploratory; affects \cref{app:old}). Registered before any computation. Disclosed deviations recorded in the artifact: B, C1 and C2 were also computed on the S22 and S25 data, beyond the data sets the plan named for them (B: S16, S27; C: S16, S27, S22); and the dev choice for the S27 data uses S16 dev features of the separate-pass zoom as a proxy for the fused ones. The criterion uses a 90\% CI; \cref{tab:use} prints 95\% CIs.
\item \textbf{S29b} (3B replication). Amendment to the S29 plan, made after S29's result and before any 3B computation: same code, policies, cost and cross-fit; three one-sided hypotheses (A, B, C1), Holm $m{=}3$; success = A and one of B/C1 pass with point estimate $\ge+1$. The S22 3B outputs had been used only for the LookWise stage-0 gate. Result: all three pass Holm, the rule fails on the magnitude of A.
\item \textbf{S30} (confirmation on new high-resolution data; affects \cref{app:old}). Registered before any data were downloaded or run. Amendments, all before the full run and before any metric: (a) ``first 1{,}500 rows by index'' covered only 8 of 13 XLRS categories (the data are ordered by category), replaced by a deterministic sample stratified by category; (b) 60 ``counting with change detection'' rows have two images each and were excluded and counted (population 2{,}923 single-answer rows, 12 categories). Disclosure: the 20-row pipeline mock printed its accuracies to the log; they were not used, and the first 20 XLRS rows may lie in the stratified set. The registered mechanism (``the zoom brings native detail that REF lacks'') was wrong for C1 as implemented (zoom tokens come from the REF grid); this was recognised after the result and is stated in \cref{app:old}.
\item \textbf{S31} (multi-action escalation, region information, latency; offline, exploratory). Registered before any computation; XLRS-Bench and TreeBench were not touched, to keep them clean for S30. No amendment. The stored zoom arms keep only the chosen token indices (no per-block or per-layer attention scores), so region-selection alternatives could not be replayed; the latency figures are a replay of measured per-stage times, not new measurements.
\item \textbf{S32} (value decomposition and derived policies; offline, exploratory; affects \cref{app:old}). Registered before any computation (mathematical frame, measurements, policies P-VOI and P-$\Delta$, criterion as S29). No amendment. Every data set had been seen; the decomposition is descriptive and a positive policy would only be a candidate for unseen data.
\item \textbf{S33--S35} (offline; S33 exploratory, S34/S35 descriptive). Each written before its computation; no amendment. S34's question-class keyword lists were fixed before counting.
\item \textbf{Phase 4} (affects \cref{app:old}). The plan (data partition, metric, ablation ladder, single final test) was frozen before any phase-4 measurement. Amendments, all before any dev number unless stated: three pipeline smoke tests on 20 dev items led from per-block re-encoding (85\% agreement with C1) to crops encoded as separate images; by the authors' decision the primary metric became accuracy only and the registered ``measured time $<1\times$ REF'' condition was dropped; an 8-item dev smoke showed the first crop design copying $a_0$, and the crop was resized to the area of C1's zoom before the dev run. \textbf{After a partial dev look} (dev may be seen) the cost of fused-attention arms was corrected to omit the extra eager pass they do not run; both cost readings are recorded. The final test (T1--T3, the configuration, data and statistics) was registered after the dev result and before any test row was read; the T2 cost band was chosen after the dev look and is labelled as such. The locked set (\pTN{} rows) was smaller than planned because 884 otherwise valid rows share an image with S30; the rules were kept.
\item \textbf{S37} (Gemma-3-12B; affects \cref{app:old}). Registered, with the scope prediction, after the S36 result and before any 12B run; HR-Bench 8K dropped for budget in the plan itself. No amendment.
\item \textbf{S38, S39} (offline, descriptive). S38: no amendment. S39: written before any number; after a first run had shown numbers, the definition of $a_0$ (the cascade row's own low-resolution answer) and the three rule targets were made explicit, thresholds unchanged; all of S39 is therefore treated as post-hoc.
\item \textbf{S40} (knockout pilot, dev). Plan, argument and go/no-go threshold committed before the pilot; no amendment; decision STOP.
\item \textbf{S36} (Gemma-3-4B; affects \cref{app:old}). Registered before any Gemma run beyond an 8-item pipeline smoke; HR-Bench/V* had never been run with Gemma. No amendment. The first run failed on HR-8K/V* (the VM went offline before the data were cached); the missing windows were run on the same VM after a fix to the remote setup, and HR-4K was not re-run.
\item \textbf{S41} (offline, exploratory; affects \cref{sec:x0,sec:negative}). Pre-set criteria for L1 (break-even probe cost), L2 (consensus override) and L3 (random second view). A permutation control (shuffling the two extra bits within confidence bins) was added to L3 after the plan was committed and before any number was seen; with it the verdict is ``dead'', without it ``inconclusive'' (both reported). Both readings of L1 (all groups, and only groups where cost binds) are reported.
\item \textbf{S42} (affects \cref{sec:x0}). Dev pilot with go/no-go rules. The first platform (T4, FP16) failed its smoke test (the full-image answer overflowed in FP16), so no T4 number was used and all runs moved to L4 with bf16 before any pilot number. The probe times of the 12 smoke items were seen before the pilot (the G2 threshold was unchanged). G1 passed and G2 failed; by rule no larger run was opened, and the cheaper variants of S46 were planned instead.
\item \textbf{S43} (affects \cref{sec:rq1}). The plan's fresh-item rule found no unused evaluation rows, so before any number the fresh pools were taken from train splits (TextVQA train shards not used elsewhere, DocVQA train documents absent from validation, InfographicVQA train, ChartQA validation); the model may have seen these (limitation). The semantic-entropy reader was fixed to read the raw text field when the normalised answer was missing, before any number was printed. Holm $m=4$ over H-A..H-D; no hypothesis was changed.
\item \textbf{S44} (affects \cref{sec:rq1}). M2 (InternVL3-8B on S43's items) was added after the plan and before any number, raising Holm from $m=3$ to $4$; its statistic was defined as the equal-weight mean of per-benchmark C1 deltas, bootstrapped by image within benchmark. M1 reads the S42 pilot rows (HR-4K) rather than a new run. Gemma ran from a mirror with identical weight files (matching hashes).
\item \textbf{S45} (Gemma F3). Registered before any run; no amendment. Result: fail.
\item \textbf{S46} (affects \cref{sec:x0}). K1 and HALF were defined as subsets of the full probe's block zoom before any run. A first run was discarded because a warm container executed stale code (exit after 0.1 s); no result was read from it, and the per-job code check was added. An erratum records that the cascade table was populated (a reading script filtered the wrong key).
\item \textbf{S47} (affects \cref{sec:x0}). The cascade comparison (H3) was demoted to descriptive before any run, leaving Holm $m=2$ over H1 and H2; the bootstrap of cascade policies holds cross-fitted thresholds fixed.
\item \textbf{S48} (Gemma R2). Registered before any run on fresh items; the plan's title states that it replicates a post-hoc finding. No amendment.
\item \textbf{S50} (affects \cref{sec:rq2}). Registered before any 7B run: two predictions from the scope index (P$+$ on 7B HR-Bench, P$-$ on 3B DocVQA), the equal-weight cross-fitted test of S49 re-used unchanged, and the rule that the scope line improves only if both predictions hold. Cost approved before the runs. No amendment; result in \cref{sec:rq2}.
\item \textbf{S53} (affects \cref{sec:rq2}). Registered before any code or run: T4 against FastV, VisionZip and SparseVLM (25\% and 50\% of visual tokens) on the S47/S49/S51 HR-Bench rows with Qwen2.5-VL-3B, \emph{every} arm re-run in one Colab L4 session; H1 ($d>0$ at 25\%, T4's median time not above the method's) and H2 (non-inferiority $d>-3$ points at 50\%, T4's time at most $0.6\times$), Holm $m{=}6$, with the predictions and the reading of each outcome written beforehand. One amendment, made before any run : the bootstrap unit is the image cluster as in S51 (coarser, so more conservative), the one-sided $p$ carries the $+1$ correction, median times pool both sets, the cross-fit population is the full S47 confirm set, and the analysis refuses a Colab shard without a code pin. Result: H1 and H2 fail for all three methods, with the written prediction for H1 wrong; recorded as a negative result; S53 is its own Holm family ($m=6$) and is not in the cross-study count \mFam{}. A second cell on the four E3 benchmarks (7B) was registered as predictions only, outside the family; it was run (descriptive) and is the document data of \cref{app:t4scope}.
\item \textbf{S51} (affects \cref{sec:rq2}). Registered before any run: the 12.8-MP reference (REF12) on all \frN{} rows and ZoomEye (official code, defaults) on a frozen subset sized by a budget rule (first 27 rotation groups per window, \frNZE{} rows after exclusions); B2 (T4 not dominated) with its dominance rule. After the budget was set, the REF12 arm was topped up to cover every row. 2 groups (8 rows) of 8K ran out of memory on the 24-GB GPU and are excluded and counted. ZoomEye's time is its group time divided by four (its own shared search); the standalone time is reported separately. Analyses F and G were run afterwards on the stored rows and are exploratory.
\item \textbf{S49} (affects \cref{sec:rq2}). Written before S47 finished and before any S47 number was seen; read on S47's rows. Two implementation choices were recorded before any number: a budget that a policy cannot reach counts as a failure; the full-image-for-doubtful variant is descriptive only.
\item \textbf{S54} (native-resolution sub-image zoom under T4's gate; exploratory pilot on S53 rows; appendix only). Plan and GO rule (T4-crop $\ge$ T4 $+2$ points, $\ge$ FastV-50 $+1$, median time $\le0.6\times$ FastV-50) fixed before any run. Incomplete: 4 of 14 shards ran before the VM was lost; no outcome was read. Under S57 \S10.3 it no longer decides the zoom action.
\item \textbf{S57} (benchmark table and T4+; affects \cref{sec:rq2}). Plan 30 Nov, before any S57 number. \S10.1 (before any number): scope narrowed to V* and HR-Bench 4K/8K in full for 3B and 7B; MME-RealWorld-Lite and TreeBench dropped because earlier results (S25, S30) were unfavourable to the zoom. \S10.2: 7B smoke, mean (not median) time for the Pareto axis, FLOP note. \S10.3 (before any number): a cascade paper; ZoomEye and HiDe dropped; T4 frozen (X$_0$ HALF probe, attended zoom, rate-quantile thresholds by 2-fold image cross-fit); H1 (3B) and H2 (7B): T4 $-$ $c_0\to$REF at matched mean time, $B\in\{0.4,0.5,0.6\}$, piecewise-linear interpolation in ms, below a curve's cheapest point not evaluable ($p=1$), Holm $m=2$; descriptive X$_0\to$REF, FastV-25$\to$REF and random-gate comparisons; the crop arms removed. \S10.4 (1 Dec, after an unplanned look at the S57 outputs of 351 3B items, V* and HR-4K rows 160--319, including a provisional H1 table, \lookHOneDelta{} points, $p=\lookHOneP$, and probes of T4+ on those items; before any other item): T4+ defined, H3a (3B, those 351 items excluded) and H3b (7B), comparator read at T4+'s realised mean time, Holm $m=4$ with H1 and H2 (which only makes H1/H2 harder). \S10.5: an unplanned interim look at H3a on 960 of 1{,}440 items (\lookIntDelta{} points, CI90 \lookIntCI, $p=\lookIntP$, 2{,}000 replicates); nothing changed, no stopping rule. \S10.6: the 3B read. \S10.7: disclosure that 984 of the 1{,}440 H3a items (HR-4K rows 320--799, HR-8K rows 296--799) were run with the same model in S47/S49/S53 and used to choose $B$ and the zoom action, that H3b's rows overlap earlier 7B runs (S22, S29, S50), and that a descriptive T4+ analysis of the S53 run of those rows (\cref{app:t4scope}) was computed before the registered read; a descriptive split by row block was added (\cref{tab:rowsplit}). \S10.8 (1 Dec): two unplanned interim looks at H3b, the first on V* and HR-4K rows 0--159 (351 items; $\Delta=$ \lookBDelta, CI90 \lookBCI, $p=\lookBP$), the second, later, on V*, HR-4K and 80 HR-8K items; nothing changed, no stopping rule, the registered read stays the single read on the full data. \S10.9: the 7B read, once: H3b \hThreeBDelta{} points (CI90 \hThreeBCI, raw $p=\hThreeBP$, Holm $\hThreeBPHolm$, does not pass), H2 \hTwoDelta{} (raw $p=\hTwoP$, does not pass); Holm $m=4$ holds only H3a (Holm $p=\hThreeAPHolm$; H1 \hOnePHolm). The family was kept at $m=4$ rather than restricted to the T4+ hypotheses, a choice that would have been post hoc; the $m=2$ reading (H3b raw $p$ \hThreeBP{} below its Holm threshold 0.05) is descriptive and not a registered result.
\item \textbf{S58} (risk control; affects \cref{sec:risk}). Registered before any number: Learn-then-Test (Hoeffding--Bentkus, $\delta=0.1$) on stored outputs, RC1--RC4, Holm $m=4$, a REF floor for a policy that cannot certify $\varepsilon$. No amendment; all four fail.
\item \textbf{S58b} (harm loss; affects \cref{sec:risk}). Registered after S58 had failed and before any S57 item beyond the disclosed 351 was read: harm $h=\mathbf 1[\text{policy wrong, REF right}]$, T4+ vs.\ $c_0\to$REF, $\varepsilon\in\{2,5,10\}\%$, Bonferroni over T4+'s 105 configurations, Holm $m=2$ over HG1 and HG2, a family separate from S57 and S58; each runs only if its model's T4+ test has $\Delta>0$ and raw $p<0.05$. HG1 and HG2 fail (Holm $p=1$; HG2 ran because H3b had $\Delta>0$ and raw $p<0.05$); the family holds nothing.
\item \textbf{S59} (single-pass mid-resolution baseline; affects \cref{sec:main57}). Registered before any S59 data, after the 3B S57 results (and HG1) were read and before the registered 7B read: the objection that the zoom's advantage is only a resolution effect. Arms: MID\_A (REF with the pixel cap at 1{,}605{,}632, half of REF's) and MID\_B (1{,}317{,}120, 41\%; its cap was to be recalibrated from time alone if its smoke-run time fell outside 0.40--0.50$\times$REF, which it did not: 0.442), on V*, HR-Bench 4K and 8K rows 0--799 (1{,}791 items), 3B and 7B. M1 (3B) and M2 (7B): T4+ at its frozen S57 operating points minus the single-pass curve (R4, MID\_B, MID\_A, REF, piecewise-linear in mean time, no upper envelope) read at T4+'s mean time, $B\in\{0.4,0.5\}$, averaged over $B$ and benchmarks, all items, one-sided image-cluster bootstrap (10{,}000 replicates, seed 42), Holm $m=2$, margin 0; $B=0.6$ descriptive only. \textbf{Amendment 9.1}, before any data: Colab had no L4 left, so the arms ran on a Modal L4 (BF16, same code pin and definitions); the single-pass times are therefore Modal times and the T4+ and REF times are the Colab times of S57. A same-session anchor re-ran REF on the first 32 items of each benchmark on Modal (descriptive; registered statistic on raw times): Modal/Colab REF time \mAnchLo--\mAnchHi, score agreement \mAgree\%. Result: M1 \mOneDelta{} points (CI90 \mOneCI, Holm $p=\mOnePHolm$) and M2 \mTwoDelta{} (CI90 \mTwoCI, Holm $p=\mTwoPHolm$); both hold, M2 below the Bonferroni line and M1 not. The artifacts were read once.
\item \textbf{S60} (probe-chosen zoom regions; affects \cref{sec:policymodels}). Plan 2 Dec, before any T5 number: one new arm (four candidate rectangles, batched X$_0$ probe, zoom the two lowest), gates T5a and T5m only, a four-criterion dev GO rule, one held-out test read (V1 3B, V2 7B, T5 $-$ T4+ at matched time, Holm $m=2$, a family apart from S57--S59). \textbf{Amendments.} 9.1 (before any GPU number): T4+ uses S57's Colab times while T5 runs in a new session, so probe and zoom times are multiplied by a per-cell session factor, the base time is S57's R4 time, and the raw times are reported as a sensitivity. 9.2 (before any GPU number): Colab gave no L4 three times, so the runs moved to a Modal L4 with a \$15 cap (S59 had measured Modal/Colab times, unevenly across stages). 9.3 (after the first smoke, before any accuracy): the check that the batched probe equals the sequential one required every token's difference to be small; one token of one 3B item exceeded the limit with all answers matching, so the rule became ``median difference small and no item large'' (bf16 noise between batched and per-row matmuls; a position or mask error would shift every item); the batched probe is the method measured. 9.4 (after the dev read, before any test number): the dev GO rule failed on cost and the test was run anyway (\cref{app:voisearch}). 9.5: an interim look at the raw 7B test result while 3B was running; nothing changed. Result: V1 and V2 fail Holm; the artifacts were read once for the test.
\item \textbf{S61} (certified trust; affects \cref{sec:risk}). Plan 2 Dec, before any S61 number and after S58 and S58b had failed, on stored S57 outputs (CPU): Learn-then-Test, fixed-sequence over the acceptance rate, one question per image in calibration, X$_0$ against $c_0$ coverage (R1 3B, R2 7B, margin 3 points, Holm $m=2$). \textbf{Amendment 9.1} (before any number): file names only. \textbf{Amendment 9.2} (after the registered result, post hoc): the sequence starts at the first threshold able to reject; the registered read (R1, R2 fail, $\Delta$Cov $=0$) remains the registered result, and the corrected analysis is labelled post hoc wherever it appears (\cref{app:cert}).
\item \textbf{S62} (fresh-data confirmation; affects \cref{sec:limits}). Plan 2 Dec, before any run: one pooled hypothesis (T4+ $-$ $c_0\to$REF, $B=0.5$, \fcN{} unused ZoomBench questions), a CPU power check as step 0 with the rule ``run only if power at $\Delta=2.0$ is at least \fcRule''. Result: the rule stopped the study (power \fcPowerTwo; \cref{app:fresh}); no amendment, no GPU run.
\item \textbf{S63} (certified trust on InternVL3-8B; affects \cref{sec:risk,sec:when}). Plan 2 Dec (accbe08), before any InternVL3 output on V*/HR-Bench had been seen: audit-driven smoke rules, a dev pilot on V* and HR-4K rows 0--319 with a GO rule, then one registered test read (R3, $X_0$ minus $c_0$ coverage, margin 3 points, $m=1$) on HR-4K rows 320--799 and HR-8K. Dev GO (ebbac5f); test R3 fails (09a4b59). No amendment (section 9 of the plan is empty). \Cref{app:internvl}.
\item \textbf{S64} (Qwen2-VL confirmation; affects \cref{sec:when,sec:limits}). Plan 2 Dec (23168eb), before any Qwen2-VL run: random image split (30\% dev), smoke rules, dev GO rules for Q1 (T4+ against the cascade, $B=0.5$, pooled, $m=1$) and Q2 (certificate), the test read only for a hypothesis that passed dev. \textbf{Amendment 9.1} (93e0962; after the code, before any GPU run): the token-ratio smoke check. \textbf{Amendment 9.2} (ff69675; after the first 7B smoke, before any accuracy was read): a code bug in the verdict (REF time field) and the first-token check made descriptive. Result (ec04e4b): Q1 and Q2 both stop at dev, the test side is not read, S64 is not a family (\cref{app:qwen2vl}).
\item \textbf{Q} (scope index; descriptive). Computed after S49 on seen data; not registered; a descriptive account, not a predictive claim. The two predictions recorded in S50 (one right, one wrong) are reported in \cref{app:scopeq}.
\end{itemize}

\section{Escalation to ZoomEye by doubt (analysis F)}\label{app:cascadeze}
\begin{table}[h]
\caption{\textbf{Escalating to ZoomEye by doubt (analysis F; exploratory, seen data, unregistered grid).} The fraction $p$ of the \frNZE{} subset rows with the lowest X$_0$ goes from T4 to ZoomEye (2-fold image cross-fit). Accuracy (\%), difference to T4, mean time as a fraction of ZoomEye's (amortised time), and difference to a random choice of the same number of rows (1{,}000 permutations); CI90 by image-cluster bootstrap. ZoomEye alone: \frSubZE\%.}
\label{tab:cascadeze}
\centering\small
\begin{tabular}{lcccc}
\toprule
$p$ & Acc. & $-$ T4 [CI90] & $\times$ ZoomEye time & gate $-$ random [CI90]\\
\midrule
0.10 & 63.0 & +2.5 [$-$1.2, +6.1] & 0.125 & +1.0 [$-$2.3, +4.3] \\
0.20 & 67.7 & +7.2 [+1.4, +13.3] & 0.222 & +4.4 [$-$0.4, +9.4] \\
0.30 & 72.0 & +11.6 [+4.8, +18.4] & 0.337 & +6.9 [+2.0, +11.8] \\
0.40 & 73.5 & +13.0 [+5.8, +20.2] & 0.438 & +6.9 [+2.4, +11.5] \\
0.60 & 75.1 & +14.6 [+5.3, +23.8] & 0.658 & +5.4 [+2.2, +8.5] \\
\bottomrule
\end{tabular}
\end{table}

Analysis F is offline and exploratory (stored S51 rows, data already seen, no multiplicity correction). With X$_0$ as the gate the escalated rows reach ZoomEye's accuracy only at large $p$, and every accuracy CI is about $\pm10$ points on \frNZE{} rows. The full image alone (\anFRefAcc\% at \anFRefTime{} of ZoomEye's amortised time) beats the T4-based cascades on this subset. Separating ZoomEye from the full image (\anFZERef{} points) from 0 would take about four times the images.

\section{Implementation details}\label{app:impl}
\textbf{Models.} Qwen2.5-VL-7B-Instruct revision \texttt{cc594898\ldots} (28 layers; zoom attention layers $[8,20)$), 3B revision \texttt{66285546\ldots} (36 layers; $[10,26)$), InternVL3-8B-hf revision \texttt{259a3b64\ldots} (up to 12 tiles of 448~px plus thumbnail, 256 tokens per tile; attention layers $[8,20)$ of 28).
\texttt{transformers} 5.16.1, bf16, SDPA, batch 1, greedy decoding, Qwen-native prompt (question then a short-answer instruction), \texttt{max\_pixels}=1{,}003{,}520 (3{,}211{,}264 for high resolution).
\textbf{Attention read.} SDPA returns no attention weights, so the evaluated \voi{} recomputes the low-resolution prefill with eager attention to read question-to-image attention in the layer range; this pass is included in measured wall-clock but not in the token-cost proxy (\cref{sec:method}).
\textbf{Low-resolution pass.} Qwen: the image resized by $1/2$ per side, M-RoPE positions in the original frame. InternVL: halving a side does not lower the token count (tiles are chosen by aspect ratio), so the low pass is the layout with fewer tiles forced from the processor, chosen to minimise
$|\ln(\mathrm{tokens}/(N/4))|+|\ln(\text{layout aspect}/\text{image aspect})|$; in practice $0.23$--$0.33N$ tokens, with up to $\approx1.5\times$ image distortion, equally affecting all low-pass policies (VT-free, VOI, VOI-RND). Images that give a single tile are kept and counted.
\textbf{Zoom.} $4{\times}4$ token blocks of the full-image (REF) token grid, taken from a full-image vision-encoder pass at the same pixel cap as REF, so the zoom never exceeds REF detail (VOI-CROP, S22's VOI-NATIVE, the phase-4 crops and the S36/S37 Gemma crops are the only arms that crop the original image); for InternVL the question attention of a tile is distributed to blocks by overlap area and the zoom tokens are appended to the same KV cache with consecutive 1-D RoPE positions.
\textbf{Calibrators.} Logistic regression by IRLS, L2 $10^{-2}$, standardisation fixed on the calibration set; $\alpha$ grid 0.001--0.999 step 0.001, choose the dev cost nearest $B$ (ties to smaller $\alpha$).
\textbf{Baselines.} \emph{Prune-cascade}: the first pass keeps $N/4$ visual tokens chosen by a greedy facility-location selection on the cosine similarity of the vision-encoder output tokens (question-agnostic), then a calibrated confidence gate and fallback to the full image (the cascade shape of~\citet{tan2026confidence}, one parameter; their pruner differs). \emph{VT-free}: low-resolution first pass with the same gate. \emph{VOI-CROP}: the attended region cropped from the original image at native resolution (aspect capped), encoded as a new image, one greedy pass.
\textbf{High resolution.} LookWise is reimplemented in our stack; deviations from the public code are listed in the plan's \S9: closed pronoun list for the target filter; two crash paths fixed and counted; hook-based one-layer attention; target phrase search after the image only; prompts in VLMEval layout; and the attention layer. LookWise reads layer 22 of the 36-layer Qwen2.5-VL-3B (relative depth 0.61); for the 28-layer 7B we used layer 16 (0.57), one layer shallower than the proportional layer 17, fixed in the plan before any run and not tuned.
\textbf{Pruning baselines (E3).} See \cref{app:e3impl}.
\textbf{X$_0$, policy and Gemma (S41--S49).} X$_0$ is the length-normalised mean token log-probability of $a_0$, teacher-forced after the appended tokens, the re-read question and the answer prefix, in one prefill with no decoding. The appended tokens are the full-image tokens of the $4{\times}4$ blocks ranked by the attention read inside the low-resolution prefill; K1 keeps the first rectangle of the selected blocks and HALF the upper half by block score. The probe time is the median wall-clock from the end of R4 to the end of scoring (attention read, block selection, crop encoding, prefill), as a fraction of the probe that decodes $a_1$ from all selected tokens. The policy compares X$_0$ with a threshold chosen on one image fold, returns $a_0$ or the in-cache decoded $a_1$, and counts every pass of the item at its measured, synchronised time. Gemma-3-4B: the zoom arms add two attended crops as extra images (the four attention heads of the filter are fixed before the run); its full-image pass is its pan-and-scan input.

\textbf{Code and artifacts.} Every number in this paper is produced by one script from the study artifacts (JSON); each generated table records its source artifact. Repository paths and commit identifiers are withheld for review (anonymised artifact bundle).

\section{The earlier cascade study: what the stability signal did not buy (S16--S40)}\label{app:old}
This appendix keeps the study that preceded the policy of \cref{sec:rq2}: a calibrated cascade built on the stability signal, its variants, and why they did not pay. Its verdict (``no gain at full cost'') stands for those cascades.
\paragraph{The calibrated cascade (\voi).} A calibrated score $\hat p_0=\sigma(w_0^\top[\mathrm{logit}\,c_0,1])$ estimates $P(a_0=a_{\fullpass})$, and $a_0$ is returned if $\hat p_0\ge1-\alpha$.
Otherwise the zoom runs, and $a_1$ is returned if $\hat p_1=\sigma(w_1^\top[\mathrm{logit}\,c_0,\mathrm{logit}\,c_1,s,s\,\mathrm{logit}\,c_1,1])\ge1-\alpha$. In all other cases the full image is used.
Both models are fit by IRLS (L2 $10^{-2}$) on the dev side. A single $\alpha$ is chosen on dev so that dev cost matches a target $B$.
Variants (below) use two thresholds (B), never escalate after the zoom (C1, ``stop at zoom''), or choose among several actions (S31).
\textbf{Cost} is the number of tokens prefilled by all passes divided by the full-image prefill, $\sum_{\text{passes}}(k+T)/(N+T)$, with $T$ text tokens; a fallback to the full image adds 1.
\emph{Full cost} also charges the separate eager prefill that reads the attention (the fast kernel returns no weights), about one low-resolution pass (\eThreeFloorCostLo--\eThreeFloorCostHi).
The registered S16 study used an \emph{original} proxy that omitted this charge. We flag every number computed under that proxy. No method's vision-encoder cost is counted.
Latency is never inferred from cost; it is measured separately.
\textbf{On 1-MP images, no gain at full cost.} The registered cascade test (S16, C2) passed only under the original proxy (\cTwoPooled{}, Holm $p=\cTwoP$); with the attention prefill charged it is \costSensDelta{} \costSensCI.
The registered full-cost confirmation (S27) gives \fusedFOne{} \fusedFOneCI{} against the cascades and \fusedFTwo{} \fusedFTwoCI{} against the best pruning method at 50\%: \textbf{both fail}, and \voi-fused takes \latFusedHalf--\latFusedHi{} of the full-image time at batch 1 (\cref{app:algo}).
Neither two thresholds nor stopping at the zoom helps here or on MME-RealWorld-Lite (S29; \cref{tab:use}).

\textbf{On high-resolution images, gains on seen data that do not replicate.} On V*/HR-Bench (3.2\,MP cap) stopping at the zoom (C1) gained \vvCHr{} \vvCHrCI{} (7B, exploratory replay) and \vvCThree{} \vvCThreeCI{} in the registered 3B replication on the same images (S29b).
On new images the registered confirmation fails: on XLRS-Bench-lite (\hcN{} rows, \hcImg{} images) C1 gives \textbf{\hcC{} \hcCCI}, on TreeBench \hcTC{} (S30). The zoom's tokens come from the REF grid (\cref{sec:method}), so they cannot add detail that REF lacks.
Phase 4 therefore cropped the attended region from the \emph{original} image (two crops as extra images, \pDevCropScaleHr$\times$ REF's resolution). On seen HR-Bench/V* the crop reached \pDevCrop{} against \pDevRef{} for REF at \pDevCropMs$\times$ its time, but the locked test on held-out XLRS fails (cascade T1 \pTOne{} \pTOneCI; crop$-$REF \pTThree{} \pTThreeCI; \cref{app:usedetail}).

\begin{table}[!t]
\caption{\textbf{The second look across settings} (always-zoom accuracy, \%; equal-weight pools). Gap = REF$-$R4 (points). ATT = in-cache attended zoom (REF-grid tokens);
Crop = two native-resolution crop sub-images ($^\dagger$Gemma: two attended crops). Last column: cascade over max(VT-free, C1 or \voi), points, for C1 / the crop cascade
($^e$seen data: 7B exploratory, 3B registered S29b; the rest registered on new data or a new model, all fail; $^\ddagger$G3, crop$-$REF). The gap--outcome pattern was noticed after the earlier results; $^p$the one setting whose outcome was predicted from its gap before the run (\cref{app:old}).}
\label{tab:use2}
\centering\footnotesize
\setlength{\tabcolsep}{2pt}
\resizebox{\columnwidth}{!}{\begin{tabular}{lcccccc}
\toprule
Setting & REF & R4 & Gap & ATT & Crop & C1 / crop casc.\\
\midrule
HR/V*, Qwen-7B, dev$^e$ & 70.8 & 62.5 & 8.3 & 71.6 & 73.7 & +1.91 / +1.04 \\
HR/V*, Qwen-3B$^e$ & & & 5.3 & & & +1.94 / -- \\
XLRS, new (S30) & 43.1 & 40.0 & 3.1 & 40.8 & & $-$0.24 / -- \\
TreeBench, new (S30) & 41.0 & 38.5 & 2.5 & 37.0 & & $-$2.06 / -- \\
XLRS, locked (P4) & 52.5 & 50.3 & 2.2 & 51.0 & 46.4 & -- / $-$2.72 \\
HR/V*, Gemma-4B (S36) & 45.7 & 42.8 & 2.8 & & 43.8$^\dagger$ & -- / $-$1.84$^\ddagger$ \\
HR-4K/V*, Gemma-12B (S37)$^p$ & 52.7 & 48.1 & 4.6 & & 51.8$^\dagger$ & -- / $-$0.98$^\ddagger$ \\
\bottomrule
\end{tabular}}
\end{table}

\textbf{Other LLMs (S36, S37; registered).} With attended crops as extra images, Gemma-3-4B and Gemma-3-12B both fail all three hypotheses: stability does not beat random crops (G1 \gmOne{} and \gtOne{} AUROC), and attended crops beat neither two fixed halves (G2 \gmTwo{} and \gtTwo{} points) nor the full image (G3 \gmThree{} and \gtThree).

\textbf{Where the second look works (S39, descriptive).} The gains share one profile: a single small object, in a high-resolution natural image, whose detail the low-resolution pass lost, with a large full-vs-low-resolution gap.
On HR-Bench dev the crop beats the low-resolution answer by \dmSingleFour{} and \dmSingleEight{} points on single-object questions (4K/8K; gap \dmSingleFourH{} and \dmSingleEightH) but by only \dmCrossFour{} and \dmCrossEight{} on cross-object questions (gap \dmCrossFourH{} and \dmCrossEightH); on V*, attribute questions gain \dmVsAttr{} and relative-position questions \dmVsRel.
On XLRS and TreeBench it stays below REF (most TreeBench items annotate two or more targets). A rule fit post hoc to the \dmRuleN{} cascade results that differ from zero (gap $\ge$\dmRuleH{} points and REF accuracy $\le$\dmRuleRef\%) is right on all \dmRuleN{} in sample but on only \dmRuleLoo/\dmRuleN{} under leave-one-out, so it is weak.
Attention-focus features (top mass, entropy, peak) separate crop-helps from crop-hurts with AUROC at most \dmFocusBest, and a gate built on them is no better than always cropping (\dmGateVsAlways{} \dmGateVsAlwaysCI{} points).

\textbf{A registered scope prediction (S37; outcome only, not a predictive claim).} The pattern of \cref{tab:use2} suggested that the second look can only help where REF beats R4 by a wide margin. Before the Gemma-3-12B run we registered a prediction: if the pooled gap H is below \gtHThr{} points, G2 and G3 stay below $+1$ point; if it is at least \gtHThr, both are positive.
The run gave H${}={}$\gtH{} points, and G2 and G3 were \gtTwo{} and \gtThree{} points: \textbf{the prediction came true}. This was a test of the scope pattern on a setting it was not derived from, and it is weak in three ways. It confirms only the no-gain direction, which every earlier failure would also have predicted; H lies near the threshold (a threshold of \dmRuleH{} points, as in the post-hoc S39 rule, would have predicted a gain); and on V* alone (H${}={}$\gtHVstar) the crop is still \gtThreeVstar{} points below REF. The positive direction is untested.

\textbf{Selection is not the bottleneck (S38, descriptive).} On V* the attended blocks contain the annotated target in \rhAtt\% of items (random blocks: \rhRnd\%), although the median target covers only \rhMedTarget\% of the image; on TreeBench the rates are \rhTbAtt\% and \rhTbRnd\%.
A perfect selector would add \rhNaive{} points naively, but \rhAdj{} \rhAdjCI{} once item difficulty is controlled (gain over the low-resolution answer within hit and miss groups; \cref{tab:regionhit}). Relative attention (question over a generic prompt) raises the hit rate of the two crop rectangles from \rhKtwo\% to \rhRel\% and leaves accuracy at \rhAccKtwo\%.
Nor does the knockout help as a gate: whether hiding the region changes $a_0$ does not predict whether the crop helps (AUROC \koAuroc{} \koAurocCI; the pilot's go/no-go threshold was \koThr, so S40 stopped).

\textbf{Why the cascade gains nothing (S32, S38).} An exact decomposition of the cascade's accuracy (\cref{app:usedetail}) gives a break-even identity: stopping at the zoom beats VT-free at equal cost iff the gain of the accepted zoom answers exceeds the value of the full-image escalations given up to pay for the zooms.
The ratio $s^\ast$ of the two is below 1 on \beOneMpBelow{} of 8 1-MP cells (\beOneMpLo--\beOneMpHiBelow; on documents and charts the zoom's cost binds), above 1 on all six Qwen HR-Bench/V* cells (\beHrLo--\beHrHi), \beXlrs{} on XLRS, where the zoom gains only \beXlrsGross{} points, and 0 on TreeBench, where it loses (\beTbGross; \cref{tab:breakeven}).
The calibrator also discards the value information in stability, and no policy built to keep it meets its criterion (S31--S33). Equal token cost is not equal time at batch 1: the two-crop arm spends \ltShareCropVit\% of its time in the crop ViT and \ltShareZoomLlm\% in a zoom prefill that re-reads the low-resolution prefix. Reusing that prefix's KV, skipping $a_0$'s decoding and resizing on the GPU would save an \emph{estimated} \ltSaveDev{}--\ltSaveTest{} of the full-image time (not run; \cref{tab:latency_trace}).
Within this earlier study the signal's demonstrated value was predictive, not computational; \cref{sec:rq2} reports the policy built on the teacher-forced score that changes this verdict on high-resolution natural images.

\section{Further signal results: baselines and erasure (E1, S21c, E2)}\label{app:signal}
\begin{table}[!t]
\caption{\textbf{Uncertainty controls on test (E1; 7B, first 500 test items per benchmark; image clusters: TextVQA 322, DocVQA 136, ChartQA 250, InfoVQA 74).} AUROC for ``low-resolution answer = full-image answer''.
$^*$conf = sequence confidence of the low-resolution pass; temperature scaling (fit on dev, NLL) is monotone in it, so its AUROC is identical and it is \emph{not} a separate baseline;
+re-prompt = conf + stability of re-asking with the \emph{same} pixels; +sampling = conf + agreement of $k{=}3$ samples (temperature 0.7);
+ATT = conf + stability under attended zoom. $\Delta$ = ATT $-$ best of the three controls per benchmark, 95\% image-cluster CI
(10{,}000 resamples; best control: sampling on TextVQA, re-prompt on DocVQA, conf on ChartQA, conf on InfoVQA). Registered: pooled $\Delta>0$, passes. Not compared: P(True), semantic entropy, larger $k$.}
\label{tab:e1}
\centering\scriptsize
\setlength{\tabcolsep}{2.5pt}
\begin{tabular}{lccccc}
\toprule
Bench. & conf$^*$ & +re-prompt & +sampling & +ATT & $\Delta$ vs.\ best control [CI]\\
\midrule
TextVQA & 0.864 & 0.866 & 0.878 & \textbf{0.949} & +0.070 [+0.044, +0.100] \\
DocVQA & 0.876 & 0.879 & 0.872 & \textbf{0.934} & +0.055 [+0.034, +0.075] \\
ChartQA & 0.856 & 0.836 & 0.844 & \textbf{0.891} & +0.035 [+0.014, +0.057] \\
InfoVQA & 0.885 & 0.868 & 0.872 & \textbf{0.928} & +0.042 [+0.021, +0.064] \\
\midrule
Pooled & & & & & \textbf{+0.051} [+0.039, +0.062] \\
\bottomrule
\end{tabular}
\end{table}

\textbf{Re-asking or sampling the same pixels (E1; registered).} On 7B test (\cref{tab:e1}; first \eOneNItems{} test items per benchmark), we compare against re-prompting with the same pixels and against sampling consistency ($k{=}3$, temperature 0.7).
Temperature-scaled confidence ($T=\eOneTemp$, fit on dev~\citep{guo2017calibration}) is monotone in $c_0$ and therefore has exactly its AUROC.
Re-prompting and sampling add at most \eOneCtlGainMax{} AUROC to confidence. Attended-zoom stability beats the best of them by \eOnePooled{} \eOnePooledCI{} pooled ($p=\eOneP$), with CI $>0$ on every benchmark (smallest: ChartQA \eOneDeltaChartQA{} \eOneCIChartQA).
These controls are not cost-matched to the zoom (random zoom is).
\textbf{The zoomed answer's confidence is not the signal.} We also replace stability by the zoomed answer's confidence (conf$_0$+conf$_1$)
(descriptive, computed after the audit on stored test outputs; conf$_0$+conf$_1$ = logistic model of $[\mathrm{logit}\,c_0,\mathrm{logit}\,c_1]$ fit on dev). Adding $c_1$ to $c_0$ changes AUROC by at most \confOneGainMax; conf$_0$+$s_{\mathrm{ATT}}$ exceeds conf$_0$+conf$_1$ with CI $>0$ in \confOneCellsPos/\confOneCellsN{} cells (4-benchmark pool: 7B \confOnePooledSeven{} \confOnePooledSevenCI, 3B \confOnePooledThree, InternVL \confOnePooledIv). The information is in the \emph{agreement} of the two answers, not in the zoomed answer's confidence.\par

\noindent A related registered test (S23) asked whether stability helps to accept the \emph{zoomed} answer $a_1$. It fails (\selNPass/\selNCells{} cells), because $c_1$ already scores $a_1$ well. Stability's value lies in scoring $a_0$.
\begin{table*}[!t]
\caption{\textbf{Interventional test on two models (1{,}000 test items per benchmark, read once per model; 7B image clusters: TextVQA 641, DocVQA 278, InfoVQA 176; 3B: TextVQA 641, DocVQA 278, InfoVQA 176).} (i) End-point contrast: AUROC(ATT)$-$AUROC(FILL), where FILL
replaces the zoomed region's pixels by their mean colour while keeping token count, positions and region choice
(registered: $\ge0.02$; Holm $p$ over the three benchmarks). (ii) Dose-response: Spearman correlation between erasure level (ATT, BLUR2, BLUR4, BLUR8, FILL = 0..4) and
AUROC. (iii) P(answer changes to the full-image answer $\mid$ answer changes), ATT $-$ FILL (registered: $\ge0.10$).
Descriptive: FILL $-$ RND (not computed for 3B). 7B: all three registered hypotheses pass on 3/3 benchmarks. 3B (E2): D1 and D3 pass on 3/3 with Holm $p\le$~0.0007 (the E2 plan applies Holm $m{=}3$ to D3 as well, stricter than S21c); the dose-response is descriptive.}
\label{tab:dose}
\centering\footnotesize
\setlength{\tabcolsep}{3pt}
\begin{tabular}{lccccc}
\toprule
 & \multicolumn{2}{c}{End-point} & Dose-resp. & Answer change & FILL$-$RND\\
\cmidrule(lr){2-3}
Bench. & $\Delta$AUROC [CI] & Holm $p$ & $\rho$ [CI] & $\Delta$ [CI] & $\Delta$AUROC [CI]\\
\midrule
\multicolumn{6}{l}{\emph{Qwen2.5-VL-7B} (S21c)}\\
TextVQA & +0.061 [+0.043, +0.080] & 0.0003 & $-$1.00 [$-$1.00, $-$0.90] & +0.292 [+0.19, +0.40] & $-$0.006 [$-$0.019, +0.008] \\
DocVQA & +0.044 [+0.028, +0.062] & 0.0011 & $-$0.90 [$-$1.00, $-$0.60] & +0.328 [+0.20, +0.45] & $-$0.008 [$-$0.022, +0.008] \\
InfoVQA & +0.056 [+0.039, +0.076] & 0.0004 & $-$0.70 [$-$1.00, $-$0.60] & +0.304 [+0.22, +0.38] & $-$0.009 [$-$0.023, +0.004] \\
\midrule
\multicolumn{6}{l}{\emph{Qwen2.5-VL-3B} (E2; same intervention, second model)}\\
TextVQA & +0.045 [+0.029, +0.062] & 0.0007 & $-$1.00 [$-$1.00, $-$0.90] & +0.262 [+0.17, +0.35] & -- \\
DocVQA & +0.072 [+0.053, +0.093] & 0.0003 & $-$0.90 [$-$1.00, $-$0.70] & +0.322 [+0.23, +0.41] & -- \\
InfoVQA & +0.056 [+0.038, +0.077] & 0.0003 & $-$0.90 [$-$1.00, $-$0.60] & +0.215 [+0.16, +0.27] & -- \\
\bottomrule
\end{tabular}
\end{table*}

\begin{figure}[!t]
\centering
\includegraphics[width=\columnwidth]{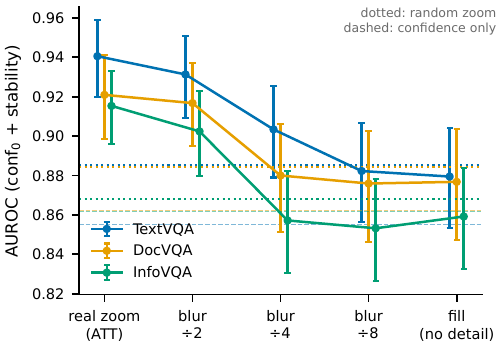}
\caption{\textbf{Dose-response (7B, test).} AUROC of confidence plus stability as the zoomed region's pixels are erased.
Dotted: random zoom; dashed: confidence alone.}
\label{fig:dose}
\end{figure}

If stability is informative because the zoom re-supplies the region's evidence, erasing that evidence should erase the signal.
\textbf{S21c (registered; 7B, first 1{,}000 test items per benchmark, read once).} Token count, positions and region choice are kept fixed, and only the pixels change. The arms are \textsc{blur}$\div2,\div4,\div8$ and \textsc{fill} (mean colour, no content).
In \cref{fig:dose} and \cref{tab:dose}, AUROC(ATT)$-$AUROC(\textsc{fill}) is \dOneTextVQA, \dOneDocVQA{} and \dOneInfoVQA{} (Holm $p\le\dOneHolmMax$ on 3/3), and AUROC falls with erasure in rank (Spearman $\rho=$ \rhoTextVQA, \rhoDocVQA, \rhoInfoVQA).
P(new answer = full-image answer $\mid$ changed) is higher under ATT than under \textsc{fill} by \dThreeTextVQA, \dThreeDocVQA{} and \dThreeInfoVQA. \textsc{fill}$-$\rnd{} is \fillRndTextVQA, \fillRndDocVQA{} and \fillRndInfoVQA{} (CIs contain 0).
\textbf{Replication on 3B (E2; registered).} On the first \eTwoN{} 3B test items, ATT$-$\textsc{fill} is \eTwoDOneTextVQA, \eTwoDOneDocVQA{} and \eTwoDOneInfoVQA, and the answer-change contrast is \eTwoDThreeTextVQA, \eTwoDThreeDocVQA{} and \eTwoDThreeInfoVQA{} (Holm $p\le\eTwoHolmMax$ on 3/3).

\textbf{What this shows, and what it does not.} Erasing the region's content (\textsc{fill}) brings the signal down to the random-zoom level on two models. On 3B, \textsc{fill} is 0.2--1.8 AUROC points below random zoom.
\textbf{Location, detail, content} (S34, descriptive; \cref{tab:ldc}). On the same items we split ATT$-$RND into \emph{location} (\textsc{blur}$\div2-$RND: the chosen region re-presented with only the detail of the low-resolution pass) and \emph{detail} (ATT$-$\textsc{blur}$\div2$). Location is \locShareLo--\locShareHi\% of the total on both models (\locLo--\locHi{} AUROC), detail \detLo--\detHi{}, and the \emph{content} contrast ATT$-$\textsc{fill} is \contLo--\contHi.
The location share is an \emph{upper bound}: blur$\div2$ still shows the region's coarse content, and at blur$\div4$ the location term falls to \locFourLo{} to \locFourHi. The registered test at exactly the blur$\div2$ level (S21) failed on dev (\cref{app:plans}).
We therefore claim that the signal depends on the region's visual content being re-presented, mostly at the detail the model already had. We do not claim that it depends on restored high-resolution detail. The curve is also not strictly monotone (\cref{app:mech}).
We did not run the intervention on InternVL3-8B or ChartQA.
Correlational checks support the same reading. When the answer changes, it changes to the full-image answer more often under ATT than RND (S18: \pOneTextVQA, \pOneDocVQA, \pOneInfoVQA; ChartQA \pOneChartQA{} misses the bar).
OCR-box coverage does not by itself explain the advantage (S18b, \cref{app:mech}).
\textbf{Knockout of the attended region (S40 pilot; 7B, \koN{} HR-Bench 4K dev items; descriptive).} Without any zoom, we hide the low-resolution tokens of the attended blocks from every text query (an additive $-\infty$ mask in every layer, kept while decoding; the tokens stay in the cache and no position moves) and re-answer.
The answer changes in \koTau\% of items (\koNTau/\koN), against \koTauRnd\% (\koNTauRnd/\koN) when as many random blocks are hidden. The low-resolution answer thus depends on the very region the zoom re-supplies, which is the premise of the signal.
The items were seen during design and the run was a pilot, so this is descriptive evidence on one benchmark and one model.

\section{Details of S41--S49}\label{app:newdetail}
\begin{table}[!t]
\caption{\textbf{Probe-cost break-even (S41; offline, exploratory, seen data).} Accuracy of the better of the calibrated cascade and stop-at-zoom minus the confidence cascade, at matched cost, mean over budgets, points, when the zoom pass costs a fraction $k$ of its measured cost ($k=1$: as measured; $k=0$: free). $^\dagger$criterion met ($\ge+1$ point, CI90 lower end $>0$); $k^\ast$ is the largest $k$ that meets it.
Only the S16 and S27 rows are informative about cost: the two high-resolution rows pass already at $k=1$, on seen data whose gain did not replicate on new remote-sensing images.}
\label{tab:probecost}
\centering\scriptsize
\setlength{\tabcolsep}{3pt}
\begin{tabular}{lccccc}
\toprule
Group & $k{=}1$ & $0.5$ & $0.25$ & $0$ & $k^\ast$\\
\midrule
1-MP text-rich, original-proxy cascade (S16) & $-$0.5 & +0.6 & +1.1$^\dagger$ & +1.9$^\dagger$ & 0.25 \\
1-MP text-rich, fused attention (S27) & +0.7 & +1.2$^\dagger$ & +1.5$^\dagger$ & +1.7$^\dagger$ & 0.5 \\
HR-Bench/V*, Qwen-7B & +3.5$^\dagger$ & +4.7$^\dagger$ & +4.9$^\dagger$ & +4.8$^\dagger$ & 1 \\
HR-Bench/V*, Qwen-3B & +2.9$^\dagger$ & +3.5$^\dagger$ & +3.7$^\dagger$ & +3.8$^\dagger$ & 1 \\
\bottomrule
\end{tabular}
\end{table}

\textbf{S41 (exploratory; seen data; pre-set criteria).} \emph{L1, probe cost} (\cref{tab:probecost}): scaling the cost of the zoom pass by $k$ leaves accuracy unchanged and re-chooses the thresholds; the criterion was met at $k^\ast=\pbKstarSixteen/\pbKstarFused/\pbKstarHrSeven/\pbKstarHrThree$ of the measured cost (S16 / S27 / HR 7B / HR 3B). Read literally this is ``promising'' on 3 of 4 groups; read as the plan's own caveat requires (only the 1-MP sets inform about cost), the margin is small. Estimated savings from the stored latency trace give $k\approx\pbKTime$ by time and $\pbKTok$ by tokens with prefix reuse (estimates).
\emph{L2, consensus override}: the rule chosen on dev (override $a_0$ by the crop answer unless a second view agrees, with a margin) kept the dev gain (\cnDevGain{} points) but not on held-out remote-sensing images (\cnTestDelta{} \cnTestCI); the other rules cost \cnCostLo--\cnCostHi$\times$ the full image. A second view does filter harmful overrides: on dev, the second view agrees with the crop on \cnFixAgree\% of corrected items and \cnBrokeAgree\% of broken ones, but it costs a whole pass.
\emph{L3, random second view}: adding two further state bits (stability of a random zoom, agreement of the attended and random zooms) raises the in-sample ceiling by up to \svIncMax{} points, but shuffling the same bits within confidence bins raises it by \svPermLo{} to \svPermHi{}; the net gain over the strongest permutation is at most \svNetMax{} points on all five groups.
\begin{table}[!t]
\caption{\textbf{Per-benchmark $\Delta$AUROC on fresh items, agreement label} (ATT$-$RND, point estimates). Qwen-3B: S43 (items per benchmark in the second column; ChartQA has 600); InternVL3-8B: S44 M2 (400 per benchmark); Gemma-3-4B: S48 (700 per benchmark). The registered statistic of each study is the equal-weight mean over its benchmarks; InternVL TextVQA ($p=\ivTextVQAp$ in S16) and Qwen ChartQA stay near zero.}
\label{tab:fresh}
\centering\scriptsize
\setlength{\tabcolsep}{4pt}
\begin{tabular}{lcccc}
\toprule
Benchmark & $n$ (Qwen) & Qwen-3B & InternVL3-8B & Gemma-3-4B\\
\midrule
TextVQA & 400 & +0.048 & +0.006 & +0.013 \\
DocVQA & 400 & +0.029 & +0.098 & +0.062 \\
ChartQA & 600 & $-$0.002 & -- & -- \\
InfoVQA & 400 & +0.025 & +0.063 & +0.041 \\
\bottomrule
\end{tabular}
\end{table}

\textbf{S43 and S44 details.} P(True) is a forward pass with the prompt ``Proposed answer: $a_0$. Is the proposed answer correct? (A) True (B) False'' and the normalised probability of A; semantic entropy is the entropy of the distribution of exact-match answer classes over $\{a_0\}$ and five samples (for short VQA answers an NLI clusterer would add little). The ChartQA question-type split reuses the S34 keyword rule unchanged; on lookup questions ATT$-$RND is \sbA{} \sbACI. For Gemma, an attention-head filter (the four heads that concentrate most on the target box on half of V*, chosen on that half and evaluated on the other) raises the target hit rate from \gfHitCur{} to \gfHit{} (F1, Holm $p=\gfFOneHolm$); attended stability beats the previous crop rule by \grHeadVsRule{} AUROC (S48, descriptive). F2 (re-asking with a duplicated or sentence-free question) shows format noise is real but F2 fails after Holm ($p=\gfFTwoHolm$). M1 (in-cache zoom vs.\ crop as a separate image, Qwen-3B HR-4K, 63 images) is in the expected direction (AUROC \gfMOneAuc{} vs.\ \gfMOneAucCrop) and not significant (Holm $p=\gfMOneHolm$).
\textbf{S47 and S49 details.} Fresh rows are rows 296--799 of HR-Bench 4K and 8K (504 each; 126 questions $\times$ four option rotations); the S42 and S46 pilots used earlier rows and V*. For S47 the X$_0$ cascade against the confidence cascade was demoted to descriptive before any run (\xfHDiff{} points, $p=\xfHP$); S49 then asks the question with the in-cache zoom answer in place of the full image. Policy thresholds are cross-fitted by image (two folds, seed 42); an unreachable budget would have counted as a failure, and none occurred.
\textbf{Cross-family comparison on the same items (descriptive).} On the 1{,}200 fresh items of S43 the REF$-$R4 gap is \cmQwenHead{} (Qwen-3B), \cmIvlHead{} (InternVL) and \cmGemHead{} points (Gemma). The attended region is reached in all three models (Gemma's head-selected crops overlap Qwen's attended region \cmGemLift$\times$ more than chance, against \cmGemLiftRnd$\times$ for random crops), but Gemma reacts to any extra crop: its wrong answers flip \cmGemSpec{} more often under attended than random zoom, against \cmQwenSpec{} and \cmIvlSpec{}. Its ranking with the correctness label gains \cmGemCorr{} \cmGemCorrCI{} on these items.
\textbf{Negative-result lessons that shaped S42--S49.} (i)~Compute the ceiling on existing data before proposing an improvement of the ranking. (ii)~Measure the cost components before choosing what to cut. (iii)~Check the label on the target data (does the full image differ from the low-resolution pass?). (iv)~A pilot only designs; a conclusion needs a registered run on new data with controls. (v)~Always include a permutation control when computing an in-sample ceiling. These rules led to S47 and S49 being registered on fresh rows before their numbers were seen.
\textbf{Closed directions and why.} (a) Cascade on 1-MP text-rich images: the confidence cascade already saturates at a low escalation share and the zoom costs about as much as the full image there. (b) The zoom on XLRS and TreeBench: the oracle ceiling over the two answers beats a random-zoom control by little, and neither confidence nor stability separates helping from harming zooms. (c) Native-resolution crops: more than the full image's cost for fewer correct answers. (d) A post-zoom arbiter that overrides $a_0$ by the crop answer when it is more likely: the arbiter keeps only \tfFixedKept\% of the corrections while cutting \tfBrokenCut\% of the harms, and ends at the always-crop accuracy. These ceilings are descriptive and their numbers are kept in the plan records.

\section{The cascade at matched cost: S16, S27, E3, VOI-CROP, ablations}\label{app:algo}
\begin{table*}[!t]
\caption{\textbf{Accuracy at matched visual-token cost} (test accuracy, \%; columns at target cost $B=0.5$ of the full-image prefill under the \emph{original} cost proxy, which does not count VOI's separate attention prefill, \S\ref{sec:method}; $\alpha$ is set on dev, so realised test cost is
within 8.6 points of the target for every method at every $B\in\{0.5,\dots,0.8\}$, see Table~\ref{tab:algo_full}). \emph{Prune-cascade} = confidence cascade whose first pass keeps $N/4$ pruned
tokens (style of~\citet{tan2026confidence}); \emph{VT-free} = training-free low-resolution first pass followed by the full
image (VisionThink-style, no RL). The last column is the registered statistic: VOI $-$ best baseline
(the better of VT-free and prune-cascade \emph{on test}, per benchmark and budget, which is conservative for VOI), averaged over $B\in\{0.5,0.6,0.7,0.8\}$, in accuracy points with 95\%
image-cluster CI. Registered threshold $+0.5$ pts on the 4-benchmark pool; passed for 7B only (CI lower end $+0.49$, just below the margin), and only under the original proxy: with the attention prefill counted it is \costSensDelta{} points, and the registered fused-attention confirmation at full cost (S27) gives \fusedFOne{} points \fusedFOneCI, not significant (\S\ref{app:algo}).
\textbf{Positive but sub-threshold} for 3B and InternVL (CI $>0$, point estimate below $+0.5$): reported as a negative for generality of the algorithm.
Single-pass pruning baselines (FastV, VisionZip, SparseVLM) are compared in Table~\ref{tab:e3} (experiment E3), where the registered test fails.}
\label{tab:algo}
\centering\footnotesize
\begin{tabular}{llcccc r}
\toprule
Model & Benchmark & Full image & Prune-cascade & VT-free & \textbf{VOI} & $\Delta$ vs.\ best baseline (pts) [95\% CI]\\
\midrule
Qwen2.5-VL-7B & TextVQA & 84.8 & 82.5 & 82.7 & \textbf{83.5} & +0.52 [+0.11, +0.70] \\
 & DocVQA & 94.3 & 80.8 & 91.1 & \textbf{91.9} & +0.37 [+0.14, +0.60] \\
 & ChartQA & 86.4 & 72.5 & 79.3 & \textbf{79.1} & $-$0.08 [$-$0.40, +0.23] \\
 & InfoVQA & 79.2 & 55.6 & 65.1 & \textbf{68.0} & +2.15 [+1.41, +2.90] \\
& \emph{pooled} & & & & & \textbf{+0.74} [+0.49, +0.95] (Holm $p$=0.029) \\
\midrule
Qwen2.5-VL-3B & TextVQA & 80.5 & 75.5 & 76.8 & \textbf{78.4} & +0.82 [+0.44, +1.20] \\
 & DocVQA & 91.6 & 77.2 & 86.3 & \textbf{87.0} & +0.36 [$-$0.02, +0.73] \\
 & ChartQA & 83.1 & 70.1 & 73.8 & \textbf{72.5} & $-$0.72 [$-$1.15, $-$0.31] \\
 & InfoVQA & 72.3 & 51.8 & 56.4 & \textbf{58.0} & +0.96 [+0.09, +1.80] \\
& \emph{pooled} & & & & & \textbf{+0.36} [+0.08, +0.63] \\
\midrule
InternVL3-8B & TextVQA & 82.2 & 77.9 & 82.0 & \textbf{82.1} & +0.15 [$-$0.06, +0.35] \\
 & DocVQA & 92.1 & 71.4 & 89.1 & \textbf{89.7} & +0.46 [$-$0.06, +1.00] \\
 & ChartQA & 85.9 & 78.2 & 84.7 & \textbf{84.7} & $-$0.20 [$-$0.36, $-$0.04] \\
 & InfoVQA & 74.3 & 58.4 & 66.1 & \textbf{66.1} & +0.42 [+0.23, +0.62] \\
& \emph{pooled} & & & & & \textbf{+0.21} [+0.05, +0.37] \\
\bottomrule
\end{tabular}
\end{table*}

We compare accuracy at matched cost $B\in\{0.5,0.6,0.7,0.8\}$ of the full-image prefill (\cref{tab:algo}). The registered statistic (S16) is the equal-weight 4-benchmark pool of \voi{} minus the better of VT-free and the prune-cascade, averaged over $B$; threshold $+0.5$ points.
\textbf{Original cost proxy (S16, registered).} 7B gives \cTwoPooled{} points \cTwoPooledCI{} (Holm $p=\cTwoP$): it passes, but the CI's lower end is just below the margin, the result would not survive a cross-study correction (\cref{sec:protocol}), and the proxy omits \voi's attention prefill. The gain is concentrated on InfoVQA (\cTwoInfoVQA) and nil on ChartQA (\cTwoChartQA).
For 3B and InternVL the differences are \cTwoThree{} \cTwoThreeCI{} and \cTwoIv{} \cTwoIvCI{} points: CI $>0$, but point estimates below the $+0.5$ threshold, so the generalisation criterion fails for both even under the proxy.
\textbf{Corrected cost.} Every zoomed item also pays the separate attention prefill (\cref{sec:method}).
\textbf{Full-cost sensitivity} (descriptive, computed after the audit on the stored S16 test outputs): charging one extra low-resolution prefill to every zoomed item and re-choosing $\alpha$ on dev to the same targets, the registered C2 statistic becomes \costSensDelta{} points \costSensCI{} against the better cascade baseline (TextVQA \costSensTextVQA, DocVQA \costSensDocVQA, ChartQA \costSensChartQA, InfoVQA \costSensInfoVQA). Under full cost the registered gain is \emph{not} obtained; \voi{} is below the better cascade. The E3 contrast against pruning becomes \costSensEThree{} points \costSensEThreeCI.\par

\noindent\textbf{Fused attention at full cost (S27; registered, fails).} Reading the attention from the low-resolution forward itself removes the extra pass but is a different selector (its zoom blocks equal the separate pass's in only \fusedBlocks\% of items; zoomed answers agree in \fusedZoomAgreeLo--\fusedZoomAgreeHi\%), so it was tested on its own, with S16's calibrators and $\alpha$ unchanged, on the 500 E3 items per benchmark, every arm on one GPU type (\cref{tab:fused}).
F1 is \fusedFOne{} points \fusedFOneCI{} ($p=\fusedFOneP$, Holm \fusedFOneHolm); F2 is \fusedFTwo{} points \fusedFTwoCI{} ($p=\fusedFTwoP$). Per benchmark, F2 is \fusedFTwoDocVQA{} (DocVQA), \fusedFTwoChartQA{} (ChartQA, at realised cost \fusedCostHalfChartQA), \fusedFTwoInfoVQA{} (InfoVQA) and \fusedFTwoTextVQA{} (TextVQA). At each pruning method's realised cost (descriptive) \voi-fused is ahead on DocVQA (\fusedVabcLoDocVQA{} to \fusedVabcHiDocVQA), ChartQA (\fusedVabcLoChartQA{} to \fusedVabcHiChartQA, two of three not cost-matched) and InfoVQA (\fusedVabcLoInfoVQA{} to \fusedVabcHiInfoVQA) and behind on TextVQA (\fusedVabcLoTextVQA{} to \fusedVabcHiTextVQA).
\textbf{Latency (synchronised).} \Cref{tab:latency}: \voi-fused runs at \latFusedHalf--\latFusedHi{} of the full-image time (above 1 in \latFusedAbove/\latFusedCells{} benchmark--budget cells); removing the separate pass saves almost nothing (\latEZeroHalf{} $\to$ \latFusedHalf{} at $B{=}0.5$); VT-free is at \latVtHalf--\latVtHi, and pruning at \latPruneLo--\latPruneHi. Earlier per-cell timings give \msVoiThreeLo--\msVoiThreeHi{} for 3B and \msVoiIvLo--\msVoiIvHi{} for InternVL; parallelising the zoom step (S20) recovers only $\approx$\vfPct\%.
\begin{table}[!t]
\caption{\textbf{Fused-attention VOI at full cost (S27, registered; 7B, first 500 test items per benchmark, every arm on A100).} The attention is read inside the low-resolution forward (no extra pass);
calibrators and $\alpha$ unchanged from S16 dev. F1: VOI-fused $-$ max(VT-free, prune-cascade) at matched full cost, points, mean over $B\in\{0.5,\dots,0.8\}$ [95\% CI].
F2: VOI-fused at $B{=}0.5$ (accuracy \%, realised cost) $-$ best pruning method at 50\% of tokens (E3 rows, same items). Last column (descriptive): VOI-fused with $\alpha$ re-chosen on dev to each pruning method's realised cost, min\,/\,max of the difference over FastV, VisionZip, SparseVLM; $^\ddagger$on ChartQA VOI-fused overshoots the FastV/VisionZip cost (\fusedChartCostFastV{} vs.\ \fusedChartTargetFastV), so those two are not matched.}
\label{tab:fused}
\centering\footnotesize
\setlength{\tabcolsep}{2.5pt}
\resizebox{\columnwidth}{!}{\begin{tabular}{lccccc}
\toprule
 & F1 (pts) & \multicolumn{3}{c}{F2: VOI-fused@0.5 vs.\ best pruning@50\%} & at base cost\\
\cmidrule(lr){3-5}
Bench. & [95\% CI] & VOI (cost) & best & $\Delta$ & $\Delta$ min/max\\
\midrule
TextVQA & $-$0.7 [$-$2.2, +0.3] & 83.0 (0.49) & 85.2 FastV & $-$2.2 & $-$3.4\,/\,$-$1.1 \\
DocVQA & +0.3 [$-$0.7, +1.2] & 92.3 (0.50) & 91.5 VisionZip & +0.8 & +1.2\,/\,+5.3 \\
ChartQA & +0.1 [$-$0.8, +0.8] & 68.2 (0.60) & 66.6 FastV & +1.6 & +4.4\,/\,+5.8$^\ddagger$ \\
InfoVQA & +1.0 [$-$0.7, +2.7] & 67.4 (0.52) & 67.8 FastV & $-$0.4 & +0.5\,/\,+3.2 \\
\midrule
Pool & +0.18 [$-$0.47, +0.77] & \multicolumn{3}{r}{$-$0.05 [$-$1.68, +1.18]} & \\
 & $p=0.29$ & \multicolumn{3}{r}{$p=0.60$} & \\
\bottomrule
\end{tabular}}
\end{table}

\begin{table}[!t]
\caption{\textbf{Synchronised wall-clock relative to the full image} (ms/REF, batch 1; 7B; the same 4$\times$500 test items; every arm on NVIDIA A100-SXM4-40GB; mean over the four benchmarks of the per-benchmark ratio; full-image time \latRefMsLo--\latRefMsHi{} ms per item, full-image answers identical in the two runs).
Cascades at target cost $B$ (columns); pruning at a fixed fraction of visual tokens. $^\dagger$Prune-cascade timing comes from the earlier S16 run (A100 for TextVQA and DocVQA, L4 for ChartQA and InfoVQA), not from the synchronised run.}
\label{tab:latency}
\centering\footnotesize
\setlength{\tabcolsep}{3pt}
\begin{tabular}{lcccc}
\toprule
Method & $B{=}0.5$ & 0.6 & 0.7 & 0.8\\
\midrule
Full image (REF) & 1.00 & 1.00 & 1.00 & 1.00 \\
VT-free (low-res $\to$ full) & 1.06 & 1.17 & 1.27 & 1.37 \\
Prune-cascade$^\dagger$ & 0.99 & 1.05 & 1.11 & 1.17 \\
VOI, separate attention pass (S16 $\alpha$) & 1.29 & 1.49 & 1.64 & 1.80 \\
VOI, separate pass, $\alpha$ re-matched & 1.18 & 1.31 & 1.46 & 1.58 \\
\textbf{VOI-fused} & 1.27 & 1.45 & 1.59 & 1.73 \\
\midrule
Token pruning (E3) & \multicolumn{2}{c}{25\%} & \multicolumn{2}{c}{50\%}\\
FastV & \multicolumn{2}{c}{0.90} & \multicolumn{2}{c}{0.93} \\
VisionZip & \multicolumn{2}{c}{0.91} & \multicolumn{2}{c}{0.95} \\
SparseVLM & \multicolumn{2}{c}{0.90} & \multicolumn{2}{c}{0.93} \\
\bottomrule
\end{tabular}
\end{table}

\textbf{VOI vs.\ single-pass token pruning (E3; registered, failed).} \Cref{tab:e3} (\cref{app:e3impl}) compares \voi{} (separate attention pass, original proxy) with FastV, VisionZip and SparseVLM, re-implemented in the same stack at one untuned operating point each (500 test items per benchmark; SparseVLM \emph{without} token recycling).
The registered hypothesis was superiority at $B=0.5$ against the best of the three at 50\% of visual tokens, pooled. It fails: \eThreeDelta{} points \eThreeCI, $p=\eThreeP$ (\costSensEThree{} with the attention prefill counted; S27's F2 is the full-cost version). Equivalence was not tested, so we make no parity claim.
Per benchmark, \voi$-$best is \eThreeDeltaDocVQA{} (DocVQA, vs.\ \eThreeBestDocVQA), \eThreeDeltaInfoVQA{} (InfoVQA), \eThreeDeltaChartQA{} (ChartQA) and \eThreeDeltaTextVQA{} (TextVQA). Realised costs differ (pruning \eThreePruneFlopLo--\eThreePruneFlopHi{} by FLOPs, \voi{} \eThreeVoiCostLo--\eThreeVoiCostHi{} by the original proxy; \cref{tab:e3_matched}).
\emph{Aggressive budgets (descriptive).} \voi{} cannot go below its low-resolution pass (\eThreeFloorCostLo--\eThreeFloorCostHi); the comparable pruning budget is 25\% (real token cost \eThreeLowBaseCostLo--\eThreeLowBaseCostHi). There it is above the best pruning method by \eThreeLowDocVQA{} (DocVQA), \eThreeLowInfoVQA{} (InfoVQA) and \eThreeLowChartQA{} (ChartQA) points and \eThreeLowTextVQA{} on TextVQA (pooled \eThreeLowPooled{} \eThreeLowCI). At the floor the cascade is essentially the half-resolution pass alone, so this advantage belongs to downscaling versus pruning on dense documents (VT-free has the same first pass), \textbf{not} to the stability signal.
\textbf{VOI-CROP} (original proxy). Re-encoding the attended region as a new image gives a stronger signal on three benchmarks but costs \cropCostLo--\cropCostHi{} of a full prefill per crop (zoom-in-cache: \attCostLo--\attCostHi), and loses at matched cost on \cropVoiWorse/4 benchmarks (\cref{tab:crop}).
\textbf{Hybrid escalation (S28).} Escalating to a \emph{pruned} full image instead (best of \hybNPol{} policies \hybBest{} points at cost $\le$\hybBestCost, criterion $+1$) did not help.
\textbf{Zoom steps ($T_{\max}$, S19).} With $T_{\max}>1$ the zoom tries further disjoint regions with rollback, each step costing a further \attCostLo--\attCostHi{}. In a dev pilot of 400 items every sequential or parallel multi-region policy is below $T_{\max}=1$ on every benchmark (\cref{tab:tmax}); regions 2--4 rescue about as many failures as random regions. No test-side $T_{\max}$ study was run.

\section{Using the signal on high-resolution data: S29--S40}\label{app:usedetail}
\begin{table}[!t]
\caption{\textbf{Using the signal at full cost} (every pass counted, including the attention read; accuracy points, mean over target costs $B$; 1-MP sets $B\in\{0.5,\dots,0.8\}$, others $\{0.4,0.55,0.7\}$).
A = one-threshold \voi{} $-$ VT-free; B = two thresholds; C1 = stop at zoom (never escalate after the zoom); B and C1 are $-$ max(VT-free, \voi). 95\% image-cluster CI for C1.
expl.\ = exploratory replay of seen data (S29); reg.\ = pre-registered. $^\S$S29b: new model, images seen with 7B. $^\P$S30 scope check (not a gate). Bold: the pre-registered confirmation on unseen images (S30, H30-1), which fails.}
\label{tab:use}
\centering\footnotesize
\setlength{\tabcolsep}{2.5pt}
\resizebox{\columnwidth}{!}{\begin{tabular}{llccc}
\toprule
Data & & A & B & C1 [95\% CI]\\
\midrule
1-MP sets, S16 test (7B) & expl. & $-$0.71 & $-$0.37 & $-$1.90 [$-$2.49, $-$1.38] \\
1-MP sets, S27 items (7B, fused) & expl. & +0.42 & +0.50 & $-$2.85 [$-$4.35, $-$1.57] \\
MME-RW-Lite (7B) & expl. & $-$0.48 & $-$0.22 & $-$0.43 [$-$2.23, +1.07] \\
\midrule
HR-Bench 4K/8K + V* (7B) & expl. & +1.48 & +1.77 & +1.91 [+0.47, +3.06] \\
HR-Bench 4K/8K + V* (3B) & reg.$^\S$ & +0.77 & +1.07 & +1.94 [+0.63, +3.04] \\
\midrule
\textbf{XLRS-Bench-lite (7B, new)} & \textbf{reg.} & $-$0.38 & $-$0.36 & $-$0.24 [$-$1.42, +0.84] \\
TreeBench (7B, new) & reg.$^\P$ & $-$0.58 & $-$0.58 & $-$2.06 [$-$4.56, +0.16] \\
\bottomrule
\end{tabular}}
\end{table}

\begin{table}[!t]
\caption{\textbf{Single-arm accuracy on high-resolution data} (7B, \texttt{max\_pixels} 3.2\,MP, \%). REF = full image; R4 = low-resolution pass; ATT/RND = R4 plus attended/random zoom tokens (taken from the REF grid). Gap = REF $-$ R4; Zoom gain = ATT $-$ R4 (points).
$^\ast$Three-decimal values from the study record; the artifact stores REF only.}
\label{tab:raw_hr}
\centering\footnotesize
\setlength{\tabcolsep}{3pt}
\begin{tabular}{lcccccc}
\toprule
Data & REF & R4 & ATT & RND & Gap & Zoom gain\\
\midrule
V* (S22) & 77.5 & 69.6 & 78.5 & 72.3 & 7.9 & +8.9 \\
HR-Bench 4K (S22) & 70.9 & 61.3 & 70.8 & 66.5 & 9.6 & +9.5 \\
HR-Bench 8K (S22) & 64.1 & 56.8 & 65.6 & 60.2 & 7.4 & +8.9 \\
XLRS-Bench-lite (S30)$^\ast$ & 43.1 & 40.0 & 40.8 & 40.5 & 3.1 & +0.8 \\
TreeBench (S30)$^\ast$ & 41.0 & 38.5 & 37.0 & 39.0 & 2.5 & $-$1.5 \\
\bottomrule
\end{tabular}
\end{table}

\begin{table}[!t]
\caption{\textbf{Multi-action escalation policies (S31; exploratory replay of seen data, full cost).} Points: policy $-$ max(VT-free, \voi, C1), mean over $B$; in parentheses: $-$ C1. Pre-set criterion: $\ge+1$ point with 90\% CI $>0$ and not below C1 elsewhere; no configuration meets it. Bottom: latency replay from measured per-stage times (estimate, not a new measurement), realised token cost / ms per full-image pass, at $B{=}0.5$ (S16 test) and $B{=}0.55$ (HR-Bench, 7B).}
\label{tab:algo31}
\centering\footnotesize
\setlength{\tabcolsep}{2pt}
\begin{tabular}{lcccc}
\toprule
Policy & S16 test & S27 items & HR 7B & HR 3B\\
\midrule
M1 (rules: keep $a_1$ / pick / escalate) & $-$0.76 (+1.30) & $-$0.06 (+3.02) & $-$0.82 ($-$0.70) & $-$1.08 ($-$1.08) \\
M2 (cost-sensitive, per-action logistic) & $-$0.57 (+1.49) & +0.25 (+3.33) & $-$0.34 ($-$0.23) & $-$1.12 ($-$1.12) \\
C1-pick (C1, pick the likelier answer) & $-$2.43 ($-$0.37) & $-$2.79 (+0.29) & $-$1.02 ($-$0.90) & $-$0.65 ($-$0.65) \\
M2g (M2 + zoom-region geometry) & -- & -- & $-$0.58 ($-$0.46) & $-$0.88 ($-$0.88) \\
\midrule
 & \multicolumn{2}{c}{S16 test, $B{=}0.5$: cost / ms} & \multicolumn{2}{c}{HR 7B, $B{=}0.55$: cost / ms}\\
VT-free & \multicolumn{2}{c}{0.51 / 0.93} & \multicolumn{2}{c}{0.55 / 0.78} \\
VOI & \multicolumn{2}{c}{0.50 / 1.02} & \multicolumn{2}{c}{0.54 / 0.88} \\
C1 & \multicolumn{2}{c}{0.51 / 1.15} & \multicolumn{2}{c}{0.55 / 1.18} \\
M1 & \multicolumn{2}{c}{0.51 / 1.03} & \multicolumn{2}{c}{0.56 / 1.05} \\
M2 & \multicolumn{2}{c}{0.51 / 1.09} & \multicolumn{2}{c}{0.56 / 1.11} \\
\bottomrule
\end{tabular}
\end{table}

\textbf{S29 (7B).} The replay met S29's criterion ($\ge+1$ point, 90\% CI $>0$) on V*/HR-Bench only: C1 \vvCHr{} \vvCHrCI, B \vvBHr, A \vvAHr. Per benchmark, C1 $-$ max(VT-free, \voi) is \vvCFourK{} (HR-4K), \vvCEightK{} (HR-8K) and \vvCVstar{} (V*): the gain comes from HR-Bench, whose 4K images are crops of the 8K ones (same 800 questions, 177/151 distinct images). C2 (stop at zoom unless $\hat p_1$ is very low) is negative on every data set. On the S16 test side C1 is \vvCSixteen{} and B \vvBSixteen.
\textbf{S29b (3B, registered).} C1 \vvCThree{} \vvCThreeCI{} (Holm \vvHolmC); the rule failed only on the magnitude of A (\vvAThree{} $<+1$). Per benchmark, C1 is \vvCThreeFourK{} (HR-4K), \vvCThreeEightK{} (HR-8K), \vvCThreeVstar{} (V*); Holm $p$: A \vvHolmA, B \vvHolmB, C1 \vvHolmC; A \vvAThree{} \vvAThreeCI.
\textbf{S30.} The registered prediction was that the gain grows with the gap between original resolution and the REF pixel cap. H30-1 (C1 $-$ max(VT-free, \voi)) $p=\hcCp$ (Holm \hcHolmOne); H30-2 (\voi$-$VT-free) \hcA{} \hcACI; B \hcB; TreeBench A \hcTA, B \hcTB. The scope prediction P30 (TreeBench smaller than XLRS) holds in sign but is moot, as neither is positive. Single-arm accuracies (\cref{tab:raw_hr}) show why: on XLRS-Bench-lite the 7B model is at \rawXRef{} with the full image and \rawXLow{} at low resolution, and the attended zoom adds little (\rawXAtt; random \rawXRnd). The AUROC of the signal on the S30 data is not stored in the artifact and is not reported.
\textbf{S31.} No multi-action policy beats max(VT-free, \voi, C1) anywhere (\cref{tab:algo31}; best \aiBestName{} \aiBest{}, 90\% CI \aiBestCI; worst \aiWorst). M1 and M2 beat C1 on the 1-MP sets, where C1 is weak, and lose to it on HR-Bench. On the S27 items, the measured always-zoom path costs \szMeasLo--\szMeasHi{} of the full-image time; a single-prefill implementation is estimated at \szEstLo--\szEstHi{} (estimate, not measured), still above 1.
\textbf{S32.} \Cref{tab:pvoi} lists every derived policy. The value-label calibrator ranks the value label well (AUROC \vdAucDcalHRSeven{} on HR 7B), but fitting the cascade on it (PD) still loses to max(VT-free, \voi, C1) on every group, and the value gate (PV-V, PV-C1) is at best \pvBest{} (\pvBestName, 90\% CI \pvBestCI). The residual of the identity is the difference between VT-free's escalation curve, computed on all items, and its realised cross-fitted accuracy.
\begin{table}[!t]
\caption{\textbf{Where \voi's accuracy goes} (S32, exploratory, full cost, points, mean over $B$). Headroom $=E[y_{\mathrm{REF}}-y_0]$; fix-share $=P(\mathrm{fix})/P(a_0\ne a_{\mathrm{REF}})$.
$\Delta=\mathrm{acc}_{\voi}-\mathrm{acc}_{\text{VT-free}}=\text{rank}+\text{over}+\text{resid}$ exactly, with rank $=$ select $+$ zoom.}
\label{tab:decomp}
\centering\footnotesize
\setlength{\tabcolsep}{2pt}
\resizebox{\columnwidth}{!}{\begin{tabular}{lcccccccc}
\toprule
Data & head & fix-sh. & $\Delta$ & rank & select & zoom & over & resid\\
\midrule
HR-Bench+V* 7B & 8.3 & 0.59 & +1.5 & +3.6 & $-$1.3 & +4.9 & $-$1.9 & $-$0.2 \\
HR-Bench+V* 3B & 5.3 & 0.48 & +0.8 & +2.6 & $-$0.8 & +3.4 & $-$1.7 & $-$0.1 \\
XLRS-Bench-lite & 3.1 & 0.40 & $-$0.4 & $-$0.0 & $-$0.1 & +0.1 & $-$0.4 & +0.1 \\
TreeBench & 2.5 & 0.35 & $-$0.6 & $-$0.7 & $-$0.7 & +0.0 & +0.2 & $-$0.2 \\
1-MP, S16 test & 12.9 & 0.61 & $-$0.7 & +2.4 & $-$1.2 & +3.5 & $-$3.1 & +0.0 \\
1-MP, S27 (fused) & 13.1 & 0.60 & +0.4 & +1.6 & $-$1.7 & +3.3 & $-$1.2 & $-$0.0 \\
\bottomrule
\end{tabular}}
\end{table}

\begin{table}[!t]
\caption{\textbf{Policies derived from the decomposition} (S32; exploratory replay of seen data, full cost). Policy $-$ max(VT-free, \voi, C1), points, mean over $B$. The value gate zooms only at intermediate $c_0$ and sends low-$c_0$ items to the full image without zooming; PD fits both calibrators on the value label ($\Delta>0$) instead of agreement. Criterion as S29 ($\ge+1$ point, 90\% CI $>0$); met on none of the \pvNScopes{} scopes (6 groups, 16 single data sets).}
\label{tab:pvoi}
\centering\footnotesize
\setlength{\tabcolsep}{3pt}
\begin{tabular}{lcccccc}
\toprule
Policy & HR 7B & HR 3B & XLRS & TreeBench & S16 & S27\\
\midrule
PV-V (value gate, then \voi) & $-$2.06 & $-$1.93 & $-$0.04 & +0.00 & $-$0.02 & $-$0.20 \\
PV-C1 (value gate, then C1) & $-$0.41 & $-$0.75 & $-$0.38 & $-$0.49 & $-$0.01 & +0.05 \\
PD (value-label calibrators) & $-$0.72 & $-$0.70 & $-$0.53 & $-$0.41 & $-$1.07 & $-$0.64 \\
\bottomrule
\end{tabular}
\end{table}

\textbf{S33.} An optimistic in-sample ceiling of any calibrated policy on $(c_0,c_1,s)$ is only +0.54 points over max(VT-free, \voi, C1) on the 1-MP S16 test and +1.4 to +2.7 elsewhere, at most a third of the oracle gap, and the best real policy reaches +0.33 (plan record; exploratory). Most of the oracle gap needs information that none of these scores contains.
\textbf{Phase 4 details.} \Cref{tab:p4_detail} lists every dev arm. The dev-chosen cascade was \pDevCasc{} points over max(VT-free, C1) ($p=\pDevCascP$; in-cache zoom \pDevAtt{} at \pDevAttMs$\times$ REF's time). On the locked test, T2 (a cost band $\{0.7,0.8,0.9\}$ chosen on dev) gives \pTTwo{} \pTTwoCI. The crops are two rectangles around the attended blocks, each of the area of C1's zoom, cut from the original image and encoded as extra images at native resolution ($\le$1{,}024 tokens), with a text cue that image 2 enlarges part of image 1; the attention is read inside the low-resolution prefill (blocks agree with the separate eager read in 96\% of smoke items). The iterated zoom (ITER, stop when two answers agree) and a relative-attention region rule were below the two-crop arm on dev. On the locked test, the in-cache zoom changes \pTAttChg{} answers (+\pTAttGain/$-$\pTAttLost) and the crop \pTChg{} (+\pTGain/$-$\pTLost); the crops are \pTCropScale$\times$ REF's resolution and the crop arm runs at \pTCropMs$\times$ REF's time. Per category (\cref{tab:xlrs_cat}; post-hoc), the crop is below REF in every category (object properties \xcatObjPro, land use \xcatLanUse, counting \xcatCou, spatial relations \xcatObjSpa, complex reasoning \xcatComRea{} points).
\textbf{S36 details.} REF is Gemma's pan-and-scan input, the low-resolution pass its 256-token global thumbnail; zoom arms add crops as extra images (K1 one attended crop, K2 two, RND two random, PS2 two fixed halves; K2 prefills \gmKtwoCost$\times$ REF's visual tokens), with the attention read from the global layers. Pooled accuracy: REF \gmRef, R4 \gmRfour, K1 \gmKone, K2 \gmKtwo, RND \gmRnd, PS2 \gmPs{} (\cref{tab:p4_detail}). G1 \gmOne{} \gmOneCI, G2 \gmTwo{} \gmTwoCI, G3 \gmThree{} \gmThreeCI{} (Holm $p$ \gmOneHolm, \gmTwoHolm, \gmThreeHolm).
\begin{table}[!t]
\caption{\textbf{Phase-4 dev (Qwen2.5-VL-7B, HR-Bench/V*, seen data) and the S36 Gemma-3-4B and S37 Gemma-3-12B runs} (always-zoom accuracy, \%; A100). Qwen: RND/ATT = random/attended in-cache zoom, ITER = iterated zoom,
Crop1/Crop2 = one/two native-resolution crop sub-images; ms = synchronised time per full-image time (ATT / Crop2). Gemma: RND = two random crops, ATT = two attended crops (K2),
$^\ast$two fixed halves (PS2), $^\ddagger$one attended crop (K1); ms for K2.}
\label{tab:p4_detail}
\centering\footnotesize
\setlength{\tabcolsep}{2pt}
\begin{tabular}{llcccccccc}
\toprule
Model & Bench. & REF & R4 & RND & ATT & ITER & Crop1 & Crop2 & ms/REF\\
\midrule
Qwen-7B dev & V* & 77.5 & 69.6 & 72.3 & 78.5 & 74.9 & 77.0 & 79.1 & 1.26 / 0.66 \\
Qwen-7B dev & HR-4K & 70.9 & 61.3 & 66.5 & 70.8 & 66.6 & 73.0 & 74.9 & 1.34 / 0.79 \\
Qwen-7B dev & HR-8K & 64.1 & 56.8 & 60.2 & 65.6 & 62.4 & 68.5 & 67.2 & 1.49 / 0.78 \\
Qwen-7B dev & pool & 70.8 & 62.5 & 66.3 & 71.6 & 68.0 & 72.8 & 73.7 & 1.37 / 0.75 \\
\midrule
Gemma-3-4B & V* & 44.0 & 40.3 & 40.3 & 40.8 & 44.5$^\ast$ & 43.5$^\ddagger$ & -- & 2.01 \\
Gemma-3-4B & HR-4K & 47.8 & 48.2 & 47.6 & 46.6 & 48.4$^\ast$ & 46.9$^\ddagger$ & -- & 1.84 \\
Gemma-3-4B & HR-8K & 45.2 & 39.9 & 43.9 & 44.0 & 43.4$^\ast$ & 45.4$^\ddagger$ & -- & 0.88 \\
Gemma-3-4B & pool & 45.7 & 42.8 & 43.9 & 43.8 & 45.4$^\ast$ & 45.2$^\ddagger$ & -- & 1.37 \\
\midrule
Gemma-3-12B & V* & 52.4 & 42.4 & 45.5 & 50.3 & 51.8$^\ast$ & 48.2$^\ddagger$ & -- & 1.76 \\
Gemma-3-12B & HR-4K & 53.1 & 53.9 & 53.2 & 53.2 & 54.0$^\ast$ & 53.1$^\ddagger$ & -- & 2.09 \\
Gemma-3-12B & pool & 52.7 & 48.1 & 49.4 & 51.8 & 52.9$^\ast$ & 50.6$^\ddagger$ & -- & 1.90 \\
\bottomrule
\end{tabular}
\end{table}

\begin{table}[!t]
\caption{\textbf{Locked XLRS test per category} (7B, always-zoom arms, accuracy \%; \emph{post-hoc, descriptive}, computed after the registered result from the stored per-item outputs; no test).
Crop = two native-resolution crop sub-images (R4\_CROP2\_K2); ATT = in-cache attended zoom. Last column: crop $-$ REF (points).}
\label{tab:xlrs_cat}
\centering\footnotesize
\setlength{\tabcolsep}{2.5pt}
\begin{tabular}{lrccccc}
\toprule
Category & $n$ & REF & R4 & ATT & Crop & Crop$-$REF\\
\midrule
Object properties & 232 & 47.4 & 41.4 & 44.0 & 40.5 & $-$6.9 \\
Land use classification & 97 & 75.3 & 70.1 & 74.2 & 73.2 & $-$2.1 \\
Counting & 77 & 41.6 & 41.6 & 40.3 & 31.2 & $-$10.4 \\
Object spatial relationship & 75 & 42.7 & 50.7 & 46.7 & 38.7 & $-$4.0 \\
Complex reasoning & 58 & 62.1 & 63.8 & 60.3 & 55.2 & $-$6.9 \\
\midrule
all & 539 & 52.5 & 50.3 & 51.0 & 46.4 & $-$6.1 \\
\bottomrule
\end{tabular}
\end{table}

\textbf{The exact decomposition (S32, exploratory).} Let $\Delta=y_{\mathrm{REF}}-y_0$ be the value of escalating an item (full-image minus low-resolution score), and $G_T(q)$ the gain of VT-free when it escalates the fraction $q$ of items with the lowest $\hat p_0$. If \voi{} escalates $q_V$ items and VT-free $q_T$ at the same cost, then $\Delta_{\mathrm{acc}}=\mathrm{acc}_{\voi}-\mathrm{acc}_{\text{VT-free}}$ splits exactly as
\[ \Delta_{\mathrm{acc}}=\underbrace{G_{\voi}{-}G_T(q_V)}_{\text{rank}}+\underbrace{G_T(q_V){-}G_T(q_T)}_{\text{over}}+\text{resid}, \]
with rank $=$ select $+$ zoom. Here select compares \voi's routing to the full image with confidence at the same $q$, zoom is the value of the accepted zoom answers, over is the value of the escalations given up to pay for the zooms, and resid ($|\cdot|\le\vdResidMax$ points) is the gap between VT-free's curve and its realised folds (\cref{tab:decomp}). Three findings follow.
(1)~\emph{The ranking gain is the zoomed answer, not the routing.} zoom is \vdZoomgainHRSeven{} (HR 7B) and \vdZoomgainSix{} (S16). select is negative in every group with a gain (\vdSelectHRSeven, \vdSelectSix, \vdSelectTwSev), so \voi{} routes items to the full image \emph{worse} than confidence alone.
On the value label ($\Delta>0$, HR 7B), raw stability has AUROC \vdAucStabHRSeven{} against \vdAucConfHRSeven{} for $c_0$, but the agreement-fitted $\hat p_1$ has only \vdAucVoiHRSeven. The calibrator throws away the value information.
(2)~\emph{On 1-MP sets the signal costs more than it gains.} Headroom is large (\vdHeadSix{} and \vdHeadTwSev{} points) and rank is positive (\vdRankSix, \vdRankTwSev), but over is \vdOverSix{} and \vdOverTwSev.
(3)~\emph{On XLRS/TreeBench the loss is headroom.} Headroom is \vdHeadXL{} and \vdHeadTB{} points. The zoomed answer beats the full image on only \vdZgtRefXL\%/\vdZgtRefTB\% of items and is worse on \vdZltRefXL\%/\vdZltRefTB\%.
Policies derived from this decomposition do not meet the criterion on any of \pvNScopes{} scopes (exploratory; best \pvBest; \cref{tab:pvoi}). These are a value-of-information gate that sends low-confidence items straight to the full image, and calibrators fit on the value label. Neither do multi-action policies (S31, best \aiBest) or escalation to a pruned image (S28).
Two structural limits remain. The zoom is bounded by REF. And at batch 1 the second look is sequential, so equal token cost is not equal time: in a replay of measured stage times on HR-Bench, C1 at cost \lrCCost{} takes \lrCMs{} of the full-image time, VT-free \lrVtMs{} (S31 below).
\begin{table}[!t]
\caption{\textbf{Cascade break-even per data set (S38; C1 vs.\ VT-free at matched cost; stored outputs; descriptive).} By the exact identity of S32, C1 beats VT-free iff its gross zoom gain (accepted zoom answers over the low-resolution answers, plus residual)
exceeds the overhead (the value of the full-image escalations given up to pay for the zooms), i.e.\ iff $s^\ast=\text{gross}/\text{overhead}>1$. H = REF$-$R4; all in points. Binding: the term that keeps $s^\ast$ below 1.}
\label{tab:breakeven}
\centering\footnotesize
\setlength{\tabcolsep}{3pt}
\begin{tabular}{lcccccc}
\toprule
Set & H & Gross & Overhead & C1$-$VT-free & $s^\ast$ & Binding\\
\midrule
TextVQA (S16) & 7.7 & +6.1 & $-$6.5 & $-$0.4 & 0.93 & overhead \\
DocVQA (S16) & 9.0 & +5.2 & $-$7.1 & $-$1.8 & 0.74 & overhead \\
ChartQA (S16) & 13.2 & +4.9 & $-$9.3 & $-$4.3 & 0.53 & overhead \\
InfoVQA (S16) & 21.7 & +11.2 & $-$12.2 & $-$1.0 & 0.92 & overhead \\
TextVQA (S27) & 7.3 & +6.9 & $-$5.7 & +1.3 & 1.22 & -- \\
DocVQA (S27) & 9.8 & +5.2 & $-$7.9 & $-$2.7 & 0.66 & overhead \\
ChartQA (S27) & 13.8 & +3.6 & $-$8.8 & $-$5.2 & 0.41 & overhead \\
InfoVQA (S27) & 21.4 & +11.0 & $-$13.6 & $-$2.6 & 0.81 & overhead \\
\midrule
V* (7B) & 7.9 & +7.9 & $-$7.5 & +0.3 & 1.05 & -- \\
HR-4K (7B) & 9.6 & +8.0 & $-$3.8 & +4.2 & 2.10 & -- \\
HR-8K (7B) & 7.4 & +6.9 & $-$1.2 & +5.7 & 5.53 & -- \\
V* (3B) & 5.8 & +8.6 & $-$5.4 & +3.1 & 1.58 & -- \\
HR-4K (3B) & 5.9 & +3.5 & $-$2.0 & +1.5 & 1.73 & -- \\
HR-8K (3B) & 4.2 & +5.4 & $-$1.3 & +4.1 & 4.06 & -- \\
\midrule
XLRS (S30) & 3.1 & +0.9 & $-$1.1 & $-$0.2 & 0.78 & overhead \\
TreeBench (S30) & 2.5 & $-$1.4 & $-$0.7 & $-$2.1 & 0.00 & zoom gain $<0$ \\
\bottomrule
\end{tabular}
\end{table}

\textbf{Break-even (S38).} \Cref{tab:breakeven} evaluates the identity of \cref{app:old} per data set for C1 against VT-free; its terms are those of S32. On the 1-MP cells the gross zoom gain is \beOneMpGrossLo--\beOneMpGrossHi{} points but the displaced escalations cost \beOneMpOverLo--\beOneMpOverHi; on Qwen HR-Bench/V* they cost \beHrOverLo--\beHrOverHi, less than the gross gain in every cell.
\textbf{S37 details.} Same arms, prompts and statistics as S36, on Gemma-3-12B-it (\gtN{} items, A100). Pooled accuracy: REF \gtRef, R4 \gtRfour, K1 \gtKone, K2 \gtKtwo, RND \gtRnd, PS2 \gtPs{} (\cref{tab:p4_detail}); K2 prefills \gtKtwoCost$\times$ REF's visual tokens. G1 \gtOne{} \gtOneCI, G2 \gtTwo{} \gtTwoCI, G3 \gtThree{} \gtThreeCI{} (Holm $p$ \gtOneHolm, \gtTwoHolm, \gtThreeHolm). The gap H is \gtHFourK{} on HR-Bench 4K and \gtHVstar{} on V* (pooled \gtH); G3 is \gtThreeFourK{} and \gtThreeVstar{} points on the two.
\begin{table}[!t]
\caption{\textbf{Does the zoom region contain the target? (S38; Qwen2.5-VL-7B; stored outputs; descriptive.)} Hit = the region covers $\ge$50\% of every annotated target box (\%). Acc = accuracy of the arm; hit / miss = accuracy within each group.
$\Delta^\ast=(1-h)(\mathrm{acc}_{\mathrm{hit}}-\mathrm{acc}_{\mathrm{miss}})$ is the naive value of a perfect selector (points), confounded by item difficulty; $\Delta_{\mathrm{adj}}$ replaces accuracy by the gain over the low-resolution answer within each group (points, 95\% image-cluster CI).
V*: phase-4 dev arms (seen data; R4 69.6\%, REF 77.5\%); TreeBench: S30 arms (R4 38.5\%, REF 41.0\%).}
\label{tab:regionhit}
\centering\footnotesize
\setlength{\tabcolsep}{3pt}
\begin{tabular}{llccccc}
\toprule
Set & Region & Hit & Acc & Acc hit / miss & $\Delta^\ast$ & $\Delta_{\mathrm{adj}}$\\
\midrule
V* & random blocks (RND) & 11.0 & 72.3 & 85.7 / 70.6 & +13.5 & +21.2 [+5.6, +39.7] \\
V* & attended blocks (ATT) & 89.0 & 78.5 & 81.2 / 57.1 & +2.6 & $-$0.7 [$-$2.6, +0.9] \\
V* & iterated zoom (ITER) & 92.1 & 74.9 & 79.0 / 26.7 & +4.1 & +0.4 [+0.0, +1.0] \\
V* & one crop rectangle & 64.9 & 77.0 & 89.5 / 53.7 & +12.6 & +3.2 [$-$1.1, +7.6] \\
V* & two crop rectangles & 74.9 & 79.1 & 86.0 / 58.3 & +7.0 & +0.4 [$-$3.6, +4.3] \\
V* & two rect., relative attn. & 80.1 & 79.1 & 83.7 / 60.5 & +4.6 & +1.0 [$-$2.6, +4.7] \\
\midrule
TreeBench & random blocks (RND) & 1.5 & 39.0 & 50.0 / 38.8 & +11.0 & $-$0.5 [$-$2.2, +1.2] \\
TreeBench & attended blocks (ATT) & 41.5 & 37.0 & 39.3 / 35.4 & +2.2 & +0.3 [$-$2.5, +3.0] \\
\bottomrule
\end{tabular}
\end{table}

\textbf{S38: region hit rate.} A region hits when it covers at least half of every annotated target box (V* and TreeBench provide boxes). The attended blocks cover \rhRegion\% of the image on average, so the IoU with a target of median size \rhMedTarget\% is tiny by construction; the hit rate is the relevant measure. Within the hit and miss groups, attended-zoom accuracy is \rhAccHit\% and \rhAccMiss\%, but most of that difference is item difficulty, which the low-resolution answer already shows; the adjusted value of perfect selection is \rhAdj{} \rhAdjCI{} points for the attended blocks and \rhAdjKtwo{} \rhAdjKtwoCI{} for the two crop rectangles (naive \rhNaive{} and \rhNaiveKtwo). Drawing rectangles around the blocks loses hits (\rhAtt\% $\to$ \rhKone\% for one rectangle, \rhKtwo\% for two). Replayed on the stored multi-layer attention of the same items, relative attention raises the two-rectangle hit rate from \rhRepMean\% to \rhRepRel\% (\rhRepGain{} \rhRepGainCI{} points). On TreeBench the adjusted value is \rhTbAdj{} points.
\begin{table}[!t]
\caption{\textbf{Where the time of the two-crop arm goes, and what could be saved (S38; A100, batch 1).} Top: share (\%) of the measured, synchronised time per stage, mean over benchmarks (dev: HR-Bench 4K/8K, V*; test: locked XLRS).
Bottom: \emph{estimated} saving in units of the full-image time, from a linear model fitted to the measured stages under stated assumptions; none of these was run. The measured always-crop time is \ltKtwoDev{} (dev) and \ltKtwoTest{} (test) of the full-image time.
$^\ast$Changes the method (fewer crop tokens) and therefore its accuracy.}
\label{tab:latency_trace}
\centering\footnotesize
\setlength{\tabcolsep}{3pt}
\begin{tabular}{lcc}
\toprule
Stage (measured share, \%) & dev & test\\
\midrule
CPU prepare + resize & 13 & 23 \\
low-resolution ViT & 20 & 15 \\
low-resolution prefill & 17 & 13 \\
decode $a_0$ & 5 & 4 \\
crop ViT & 21 & 26 \\
zoom prefill (re-prefills the low-res.\ prefix) & 18 & 15 \\
decode $a_1$ & 5 & 4 \\
\midrule
Candidate speed-up (estimated saving, $\times$REF) & dev & test\\
\midrule
reuse the low-res.\ prefix KV in the zoom pass & 0.06 & 0.05 \\
skip decoding $a_0$ for zoomed items & 0.04 & 0.03 \\
resize the low-res.\ image on the GPU & 0.08 & 0.14 \\
cut and resize the crops on the GPU & 0.03 & 0.07 \\
overlap crop ViT with $a_0$ decoding & 0.02 & 0.02 \\
crop budget 256 instead of $\le$1{,}024 tokens$^\ast$ & 0.16 & 0.16 \\
\textbf{KV reuse + skip $a_0$ + GPU resize + GPU crops} & 0.20 & 0.28 \\
\bottomrule
\end{tabular}
\end{table}

\textbf{S38: latency.} \Cref{tab:latency_trace} splits the measured time of the two-crop arm. CPU decoding and resizing of the original image is \ltShareCpu\% of the time on HR-Bench/V* and \ltShareCpuTest\% on the larger XLRS images. The candidate speed-ups were not implemented; their savings are model estimates (reusing the prefix KV alone: \ltSaveKv{} of REF time), and a speed-up counts only once a synchronised run measures it.
\textbf{S39 details.} Labels: crop-helps ($a_0$ wrong, crop answer right; \dmHelp{} items) and crop-hurts (the reverse; \dmHurt) on HR-Bench/V* dev. Eleven focus features of the stored attention (raw and relative) plus $c_0$: the best is \dmFocusBest{} \dmFocusBestCI{} (direction chosen after the fact, so optimistic); a cross-fitted logistic gate over all of them reaches \dmFocusGate. Per-category crop gains over R4 (95\% CI): HR-4K single \dmSingleFour{} \dmSingleFourCI, cross \dmCrossFour{} \dmCrossFourCI; HR-8K single \dmSingleEight{} \dmSingleEightCI, cross \dmCrossEight{} \dmCrossEightCI; V* attributes \dmVsAttr{} \dmVsAttrCI, relative position \dmVsRel{} \dmVsRelCI. The crop also beats REF on single-object questions (\dmSingleFourRef{} and \dmSingleEightRef{} points). The rule search used single thresholds and pairs on gap, REF accuracy, target size and hit rate; the best single condition (REF accuracy $\le$\dmRuleRef\%) is right on \dmRuleOneIn/\dmRuleN{} in sample and \dmRuleOneLoo/\dmRuleN{} under leave-one-out. With $\le$20 rows, all seen, none of these rules is a finding.
\textbf{S40 details.} Plan and threshold were fixed before the pilot: go on if AUROC($\tau$ or $\tau{+}c_0$) for crop-helps vs.\ crop-hurts is $\ge$\koThr{} and $\ge0.05$ above the best S39 focus feature. On the \koN{} items (\koHelp{} helps, \koHurt{} hurts), $\tau$ is \koTauHelp\% among helps and \koTauHurt\% among hurts (AUROC \koAuroc; $c_0$ \koCzero). Cropping only when $\tau=1$ gives \koGate\% against \koAlways\% for always cropping (\koGateDelta{} \koGateDeltaCI{} points). The probe costs \koMs{} ms per item. The masked tokens can still influence the other image tokens, which were computed before the mask; the knockout therefore removes direct access from the question, not all of the region's information.

\section{Pruning baselines: implementation and deviations (E3)}\label{app:e3impl}
FastV, VisionZip and SparseVLM were re-implemented in our Qwen2.5-VL-7B stack following the public code and recorded in the plan before any run.
Common to all: same model revision, prompt, greedy decoding and batch 1 as the VOI runs; visual tokens are pruned \emph{inside} the prefill, text tokens are never pruned, and kept tokens retain their original M-RoPE positions; one operating point per method and budget (25\%, 50\%), no sweep over the method's own hyper-parameters.
Unit tests on a tiny model check that the selected tokens equal an independently computed top-$k$, that pruned-cache logits match a mask-based reference, and that keeping 100\% reproduces the full-image output.
\textbf{FastV.} $K{=}2$; the score is the head-averaged attention of the last prompt token at layer index 1, following the released code rather than the paper's wording (mean attention received from all tokens); the model has 28 layers (LLaVA: 32); attention is recomputed in float32 from the layer's queries and keys; the last token is the newline after the assistant tag.
\textbf{VisionZip.} Follows the Qwen2.5-VL file of the public repository: ``dominant'' tokens by attention received at the last ViT block (no CLS token exists), ``contextual'' tokens = target token plus the mean of the tokens assigned to it by key cosine. The released code keeps $0.65N{+}0.05N$ tokens; we fix the total to the budget and keep the code's $13{:}1$ dominant-to-contextual ratio (the paper's LLaVA split is about $5.4{:}1$). Its ViT attention requires an extra hooked encode, which is included in the timed arm.
\textbf{SparseVLM.} Question-text raters from the input embeddings and progressive pruning at layers $(2,5,13)$ (the relative depth of $\{2,6,15\}$ of 32), with the count schedule of the released code ($[300,200,110]/576$) scaled so that the layer-averaged number of visual tokens equals the budget. \textbf{Token recycling is not implemented} (the full method merges part of the pruned tokens into new ones), so our SparseVLM row understates the full method; the paper's adaptive ratio is replaced by the code's constants; original position ids are kept.
\textbf{Costs.} Token cost is the paper's definition, $(k_{\text{final}}{+}T)/(N{+}T)$; FLOP cost sums over layers the tokens each layer sees (exact for FastV and SparseVLM). The ``25\%/50\%'' of SparseVLM is a layer average, hence its low last-layer token cost in \cref{tab:e3}. These notes are summarised from the plan's implementation record and are not generated by the table script.
\begin{table*}[!t]
\caption{\textbf{VOI vs.\ training-free token pruning (E3; Qwen2.5-VL-7B, first 500 test items per benchmark).} Accuracy (\%), LLM-prefill cost relative
to the full image by token count (as elsewhere in the paper; vision encoder not counted) and by FLOPs (tokens seen per layer, summed; for VOI equal to its token cost), and wall-clock relative to the full image (ms/REF).
Left (\emph{registered}): pruning keeps 50\% of visual tokens; VOI at $B{=}0.5$ ($\alpha$ set on dev, so realised test cost differs, e.g.\ ChartQA \eThreeVoiCostChart{}). Right (\emph{descriptive}): pruning keeps 25\%; VOI cannot go below its low-resolution pass, so it is shown at its cost floor ($\alpha\approx1$).
Pruning costs exceed the nominal fraction (text tokens, early layers); SparseVLM's token cost counts the last layer only. ms/REF: every arm on A100 and the same items; VOI's from the synchronised S27 run (same $\alpha$, separate attention pass; \cref{tab:latency}); no synchronised timing exists for VOI at its floor. SparseVLM has no token recycling (\cref{app:e3impl}). The VOI rows are the earlier confidence cascade that escalates to the full image, not T4; T4 is compared with the same three methods in \cref{tab:prunet4} (S53).}
\label{tab:e3}
\centering\footnotesize
\setlength{\tabcolsep}{4pt}
\begin{tabular}{lcccccccc}
\toprule
 & \multicolumn{4}{c}{Registered: 50\% / $B{=}0.5$} & \multicolumn{4}{c}{Descriptive: 25\% / VOI at floor}\\
\cmidrule(lr){2-5}\cmidrule(lr){6-9}
Method & Acc. & Cost (tok.) & Cost (FLOP) & ms/REF & Acc. & Cost (tok.) & Cost (FLOP) & ms/REF\\
\midrule
\multicolumn{9}{l}{\textbf{TextVQA} \;(500 test items, 322 images; full image 85.1; VOI accuracy from the A100 run of S16)}\\
FastV & 85.2 & 0.52 & 0.55 & 0.91 & 83.1 & 0.28 & 0.33 & 0.89 \\
VisionZip & 84.3 & 0.52 & 0.52 & 0.93 & 79.9 & 0.28 & 0.28 & 0.89 \\
SparseVLM & 83.9 & 0.33 & 0.52 & 0.93 & 80.3 & 0.14 & 0.28 & 0.90 \\
\textbf{VOI} & \textbf{83.1} & \textbf{0.50} & \textbf{0.50} & \textbf{1.20} & \textbf{77.9} & \textbf{0.29} & \textbf{0.29} & \textbf{--} \\
\midrule
\multicolumn{9}{l}{\textbf{DocVQA} \;(500 test items, 136 images; full image 95.4; VOI accuracy from the A100 run of S16)}\\
FastV & 90.3 & 0.52 & 0.55 & 0.93 & 68.3 & 0.27 & 0.33 & 0.87 \\
VisionZip & 91.5 & 0.52 & 0.52 & 0.95 & 76.2 & 0.27 & 0.27 & 0.90 \\
SparseVLM & 83.8 & 0.32 & 0.52 & 0.92 & 56.7 & 0.14 & 0.27 & 0.88 \\
\textbf{VOI} & \textbf{91.7} & \textbf{0.49} & \textbf{0.49} & \textbf{1.22} & \textbf{86.2} & \textbf{0.28} & \textbf{0.28} & \textbf{--} \\
\midrule
\multicolumn{9}{l}{\textbf{ChartQA} \;(500 test items, 250 images; full image 76.2; VOI accuracy from the L4 run of S16)}\\
FastV & 66.6 & 0.56 & 0.59 & 0.96 & 50.4 & 0.34 & 0.38 & 0.95 \\
VisionZip & 66.2 & 0.56 & 0.56 & 0.96 & 55.2 & 0.34 & 0.34 & 0.94 \\
SparseVLM & 58.8 & 0.38 & 0.56 & 0.97 & 39.2 & 0.21 & 0.34 & 0.96 \\
\textbf{VOI} & \textbf{66.4} & \textbf{0.59} & \textbf{0.59} & \textbf{1.47} & \textbf{61.4} & \textbf{0.35} & \textbf{0.35} & \textbf{--} \\
\midrule
\multicolumn{9}{l}{\textbf{InfoVQA} \;(500 test items, 74 images; full image 77.7; VOI accuracy from the L4 run of S16)}\\
FastV & 67.8 & 0.52 & 0.55 & 0.93 & 45.7 & 0.28 & 0.33 & 0.88 \\
VisionZip & 65.1 & 0.52 & 0.52 & 0.95 & 43.3 & 0.28 & 0.28 & 0.90 \\
SparseVLM & 59.1 & 0.33 & 0.52 & 0.92 & 36.5 & 0.14 & 0.28 & 0.88 \\
\textbf{VOI} & \textbf{68.2} & \textbf{0.52} & \textbf{0.52} & \textbf{1.29} & \textbf{56.4} & \textbf{0.30} & \textbf{0.30} & \textbf{--} \\
\bottomrule
\end{tabular}
\end{table*}

\begin{table}[h]
\caption{E3, descriptive: VOI with $\alpha$ re-chosen on dev so that its test token cost matches each pruning method's \emph{realised} token cost at the 50\% setting
(7B, 500 test items per benchmark; original cost proxy). $^\ddagger$VOI cannot be matched closely (ChartQA: its realised cost is well above the baseline's), so that row is not a matched comparison.
VOI accuracy for ChartQA and InfoVQA comes from L4 runs, the baselines from A100.}
\label{tab:e3_matched}
\centering\footnotesize
\setlength{\tabcolsep}{3pt}
\begin{tabular}{llccccc}
\toprule
Bench. & Baseline & Acc. & cost & VOI acc. & VOI cost & VOI$-$base (pts)\\
\midrule
TextVQA & FastV & 85.2 & 0.52 & 83.3 & 0.52 & $-$1.9 \\
 & VisionZip & 84.3 & 0.52 & 83.3 & 0.52 & $-$1.0 \\
 & SparseVLM & 83.9 & 0.33 & 80.5 & 0.33 & $-$3.4 \\
\midrule
DocVQA & FastV & 90.3 & 0.52 & 92.4 & 0.50 & +2.1 \\
 & VisionZip & 91.5 & 0.52 & 92.4 & 0.50 & +0.9 \\
 & SparseVLM & 83.8 & 0.32 & 89.3 & 0.32 & +5.5 \\
\midrule
ChartQA & FastV & 66.6 & 0.56 & 70.0 & 0.71$^\ddagger$ & +3.4 \\
 & VisionZip & 66.2 & 0.56 & 70.0 & 0.71$^\ddagger$ & +3.8 \\
 & SparseVLM & 58.8 & 0.38 & 63.4 & 0.41 & +4.6 \\
\midrule
InfoVQA & FastV & 67.8 & 0.52 & 68.7 & 0.54 & +0.9 \\
 & VisionZip & 65.1 & 0.52 & 68.7 & 0.54 & +3.6 \\
 & SparseVLM & 59.1 & 0.33 & 59.4 & 0.34 & +0.3 \\
\bottomrule
\end{tabular}
\end{table}

\subsection{S53: protocol and implementation}\label{app:s53}
\textbf{Rows and model.} Qwen2.5-VL-3B, bf16, batch 1, greedy decoding; prompt and scoring as in S47. HR-Bench 4K and 8K, rows 296--799 of each (1{,}008 questions in 252 rotation groups; \ptN{} analysed, none excluded), the rows of S47, S49 and S51. The bootstrap unit is the image: each image cluster is a union of whole rotation groups, as in S51.
\textbf{Arms.} The S47 confirm set (full image at 3.2~MP, R4 and the probe variants), from which T4 and VT-free are computed by the cross-fitted thresholds of S49 ($B{=}0.45$, thresholds fitted on all confirm rows), and six pruning arms: FastV, VisionZip and SparseVLM each at 25\% and 50\% of visual tokens. The pruning arms reuse E3's implementation unchanged (\cref{app:e3impl}), including its recorded deviations (SparseVLM has no token recycling). One operating point per method and level; no tuning of the methods' own parameters.
\textbf{Timing.} End-to-end milliseconds per question, CUDA-synchronised, model load excluded; T4's time is the sum of the passes it runs (S49's accounting). VisionZip's time includes its extra hooked encode. Median times pool the items of both sets.
\textbf{Environment.} All arms ran on NVIDIA L4 GPUs (Colab; at most two machines, resumable shards split at whole rotation groups, every shard stamped with one code pin; the analysis refuses a shard without a pin or a second GPU type). This is not the software stack of the Modal runs of S47/S49/S51, which is why REF and T4 were re-run rather than reused; the drift of their median time and accuracy between the two sessions is reported (descriptive, no gate).
\textbf{Analysis.} One-sided $p=(1+\#\{d^\ast\le m\})/(n_{\text{boot}}+1)$ with $m=0$ (H1) or $-0.03$ (H2), \ptNBoot{} replicates, seed 42, one shared resample for all methods and the two sets with equal weight; Holm over the six $p$ at $\alpha=0.05$. The reading of the analysis (bootstrap unit, the $+1$ correction, pooled medians, the population of the cross-fit) was fixed in an amendment made before any run (\cref{app:plans}). Descriptive: B2 applied to every method (\ptBTwo; dominated by: \ptDominated), token cost as in E3.
\begin{table*}[!t]
\caption{\textbf{T4 against training-free token pruning on one GPU (S53; registered H1/H2, Holm $m{=}6$; Qwen2.5-VL-3B, L4, batch 1).} Accuracy (\%) on the \ptN{} HR-Bench 4K/8K rows (equal weight); median wall-clock per item, and relative to the full image (REF); token cost as in E3 (\cref{tab:e3}; LLM prefill only). Every arm was re-run in one L4 session. $d=$ T4 $-$ method in points, CI90 by image-cluster bootstrap (\ptNBoot{} resamples); Holm $p$ over the six tests. A test passes only if its Holm $p<0.05$ \emph{and} its time condition holds; ``fail (time)'' means accuracy holds and time does not. VisionZip's time includes its extra hooked encode.}
\label{tab:prunet4}
\centering\footnotesize
\setlength{\tabcolsep}{4pt}
\begin{tabular}{lccccccc}
\toprule
Method & Acc. & Median ms & ms/REF & Cost (tok.) & $d$ [CI90] & Holm $p$ & Verdict\\
\midrule
R4 & 55.3 & 684 & 0.30 & -- & -- & -- & -- \\
\textbf{T4 (probe-then-zoom)} & 57.1 & 929 & 0.41 & -- & -- & -- & -- \\
VT-free & 54.1 & 691 & 0.31 & -- & -- & -- & -- \\
REF & 59.0 & 2{,}248 & 1.00 & 1 & -- & -- & -- \\
\midrule
\multicolumn{8}{l}{\emph{25\% of visual tokens (H1: $d>0$, time $\le$ the method's)}}\\
FastV & 56.4 & 1{,}814 & 0.81 & 0.26 & +0.7 [$-$2.7, +4.1] & 1.000 & fail (acc.) \\
VisionZip & 57.2 & 2{,}226 & 0.99 & 0.26 & $-$0.1 [$-$3.4, +3.2] & 1.000 & fail (acc.) \\
SparseVLM & 55.6 & 1{,}790 & 0.80 & 0.13 & +1.6 [$-$1.5, +4.8] & 1.000 & fail (acc.) \\
\midrule
\multicolumn{8}{l}{\emph{50\% of visual tokens (H2: $d>-3$ pts, time $\le0.6\times$ the method's)}}\\
FastV & 58.8 & 1{,}943 & 0.86 & 0.51 & $-$1.7 [$-$4.9, +1.6] & 1.000 & fail (acc.) \\
VisionZip & 59.1 & 2{,}370 & 1.05 & 0.51 & $-$2.0 [$-$5.2, +1.2] & 1.000 & fail (acc.) \\
SparseVLM & 58.6 & 1{,}934 & 0.86 & 0.31 & $-$1.5 [$-$4.8, +1.9] & 1.000 & fail (acc.) \\
\bottomrule
\end{tabular}
\end{table*}

\textbf{Not part of this result.} A second cell (the four E3 benchmarks, Qwen2.5-VL-7B, 500 items each) was registered as predictions only, outside the Holm family. It was run on the same L4 setup; it is descriptive and its rows are the document cells of \cref{app:t4scope}, where T4 has no operating point below $0.6\times$REF.

\section{Full per-cell tables}\label{app:full}
\begin{table}[!t]
\caption{\textbf{Similarity function $s=\mathrm{sim}(a_1,a_0)$} (7B test, mean over TextVQA/DocVQA/ChartQA/InfoVQA; descriptive, run
after the registered test; the indicator was fixed beforehand). AUROC of conf$_0$+$s_{\mathrm{ATT}}$, its gain over random zoom, and VOI accuracy
averaged over $B\in\{0.5,\dots,0.8\}$. All functions give positive gain; accuracy differs by only 0.04 points. The registered test of a normalised soft score \emph{failed}: $\Delta$AUROC $-$0.004; accuracy +0.01 pts.}
\label{tab:ablation}
\centering\footnotesize
\begin{tabular}{lccc}
\toprule
$s$ & AUROC & $\Delta$AUROC & VOI acc.\ (\%)\\
\midrule
indicator & 0.932 & +0.043 & 82.73 \\
exact match & 0.928 & +0.041 & 82.74 \\
token F1 & 0.927 & +0.040 & 82.74 \\
ANLS & 0.917 & +0.033 & 82.77 \\
sentence emb. & 0.914 & +0.029 & 82.75 \\
\bottomrule
\end{tabular}
\end{table}

\begin{table}[h]
\caption{\textbf{Number of zoom steps $T_{\max}$ (dev only).} Dev-side pilot (7B; 150 DocVQA, 150 InfoVQA, 100 TextVQA dev items;
\emph{not} a registered test): accuracy difference in points vs.\ VOI with $T_{\max}=1$ at matched cost (mean over $B\in[0.5,0.8]$, cross-fit
on dev). Every search variant is worse. Regions 2--4 rescued about as many failures as random regions (DocVQA 9/26 vs.\ 7/26; InfoVQA 6/20 vs.\ 4/20).
$T_{\max}$ on the test side is experiment E4 and has not been run.}
\label{tab:tmax}
\centering\footnotesize
\resizebox{\columnwidth}{!}{\begin{tabular}{lccc}
\toprule
Policy vs.\ VOI & DocVQA & InfoVQA & TextVQA\\
\midrule
SEQ-2 (T$_{\max}$=2) & $-$0.59 & $-$0.21 & $-$1.54 \\
SEQ-3 (T$_{\max}$=3) & $-$1.05 & $-$0.37 & -- \\
PAR-2 (2 parallel regions) & $-$1.33 & $-$1.44 & $-$0.58 \\
PAR-4 (4 parallel regions) & $-$3.17 & $-$2.16 & -- \\
HYB (2$\times$2) & $-$2.92 & $-$2.07 & $-$0.66 \\
\bottomrule
\end{tabular}}
\end{table}

\begin{table}[!t]
\caption{\textbf{Dev-side uncertainty controls (400 fresh dev items per benchmark, 7B; \emph{not} a test result).} AUROC for
``low-res answer = full-image answer'': confidence alone; conf + stability under \emph{re-prompting} (same pixels), under
$k{=}3$ \emph{sampling}; under random zoom (RND); under least-attended zoom (LOWATT); and under attended zoom (ATT). The registered
dev rule (ATT beats the best control by $\ge0.02$ on $\ge2$ benchmarks incl.\ TextVQA) passed; ChartQA gap is $+0.011$, CI contains 0.
Re-prompting and sampling stay within 0.021 of confidence alone on every benchmark, while ATT adds 0.03--0.11. The test-side version of these controls (with temperature-scaled confidence) is Table~\ref{tab:e1} (experiment E1).}
\label{tab:controls}
\centering\footnotesize
\setlength{\tabcolsep}{3.5pt}
\resizebox{\columnwidth}{!}{\begin{tabular}{lcccccc}
\toprule
Bench. & conf & +reprompt & +sampling & +RND & +LOWATT & +ATT\\
\midrule
TextVQA & 0.805 & 0.799 & 0.792 & 0.817 & 0.811 & \textbf{0.913} \\
DocVQA & 0.872 & 0.871 & 0.870 & 0.904 & 0.892 & \textbf{0.943} \\
ChartQA & 0.928 & 0.935 & 0.922 & 0.947 & 0.937 & \textbf{0.958} \\
InfoVQA & 0.879 & 0.858 & 0.872 & 0.874 & 0.873 & \textbf{0.940} \\
\bottomrule
\end{tabular}}
\end{table}

\begin{table}[h]
\caption{Full version of Table~\ref{tab:signal}: test items $n$, image clusters, raw one-sided bootstrap $p$ against the
0.02 margin for the registered benchmarks (all benchmarks) and Holm-adjusted $p$ (family of four per model).}
\label{tab:signal_full}
\centering\footnotesize
\resizebox{\columnwidth}{!}{\begin{tabular}{llrrccccrr}
\toprule
Model & Bench. & $n$ & imgs & conf$_0$ & +RND & +ATT & $\Delta$ & $p$ & Holm $p$\\
\midrule
Qwen2.5-VL-7B & TextVQA & 3499 & 2222 & 0.856 & 0.888 & 0.938 & +0.051 & $<$0.001 & $<$0.001 \\
 & DocVQA & 3839 & 920 & 0.850 & 0.867 & 0.927 & +0.060 & $<$0.001 & $<$0.001 \\
 & ChartQA & 1774 & 1073 & 0.913 & 0.921 & 0.935 & +0.013 & 0.956 & 0.956 \\
 & InfoVQA & 1951 & 346 & 0.869 & 0.879 & 0.927 & +0.048 & $<$0.001 & $<$0.001 \\
 & GQA & 3410 & 277 & 0.869 & 0.885 & 0.913 & +0.028 & 0.046 & -- \\
\midrule
Qwen2.5-VL-3B & TextVQA & 2000 & 1271 & 0.865 & 0.886 & 0.925 & +0.039 & $<$0.001 & $<$0.001 \\
 & DocVQA & 2000 & 503 & 0.863 & 0.883 & 0.935 & +0.052 & $<$0.001 & $<$0.001 \\
 & ChartQA & 1774 & 1073 & 0.907 & 0.916 & 0.918 & +0.002 & 1.000 & 1.000 \\
 & InfoVQA & 1951 & 346 & 0.855 & 0.863 & 0.898 & +0.034 & 0.015 & 0.029 \\
 & GQA & 2000 & 272 & 0.821 & 0.841 & 0.877 & +0.035 & 0.010 & -- \\
\midrule
InternVL3-8B & TextVQA & 2000 & 1271 & 0.908 & 0.914 & 0.933 & +0.019 & 0.563 & 1.000 \\
 & DocVQA & 2000 & 503 & 0.806 & 0.837 & 0.905 & +0.067 & $<$0.001 & $<$0.001 \\
 & ChartQA & 1774 & 1073 & 0.931 & 0.934 & 0.937 & +0.002 & 0.999 & 1.000 \\
 & InfoVQA & 1951 & 346 & 0.815 & 0.826 & 0.865 & +0.039 & 0.005 & 0.014 \\
 & GQA & 2000 & 272 & 0.863 & 0.876 & 0.898 & +0.022 & 0.426 & -- \\
\bottomrule
\end{tabular}}
\end{table}

\begin{longtable}{llcrrrrrrr}
\caption{Per-benchmark, per-budget test results behind Table~\ref{tab:algo}: accuracy (\%) of the full image, the prune-cascade,
VT-free and VOI at each target cost $B$; VOI's realised test cost; measured wall-clock
per item relative to the full-image pass (ms/REF, synchronized, batch 1) for VOI and VT-free.}
\label{tab:algo_full}\\
\toprule
Model & Bench. & $B$ & Full & Prune & VT-free & VOI & VOI cost & VOI ms/REF & VT ms/REF\\
\midrule
\endfirsthead
\toprule
Model & Bench. & $B$ & Full & Prune & VT-free & VOI & VOI cost & VOI ms/REF & VT ms/REF\\
\midrule
\endhead
Qwen2.5-VL-7B & TextVQA & 0.5 & 84.8 & 82.5 & 82.7 & 83.5 & 0.51 & 1.22 & 0.99 \\
 &  & 0.6 & 84.8 & 83.3 & 83.6 & 83.9 & 0.61 & 1.38 & 1.09 \\
 &  & 0.7 & 84.8 & 83.9 & 83.9 & 84.6 & 0.72 & 1.54 & 1.17 \\
 &  & 0.8 & 84.8 & 84.2 & 84.2 & 84.7 & 0.81 & 1.66 & 1.27 \\
 & DocVQA & 0.5 & 94.3 & 80.8 & 91.1 & 91.9 & 0.52 & 1.27 & 1.00 \\
 &  & 0.6 & 94.3 & 82.7 & 92.2 & 92.6 & 0.61 & 1.42 & 1.12 \\
 &  & 0.7 & 94.3 & 85.1 & 92.8 & 93.1 & 0.70 & 1.55 & 1.21 \\
 &  & 0.8 & 94.3 & 87.2 & 93.3 & 93.3 & 0.81 & 1.70 & 1.31 \\
 & ChartQA & 0.5 & 86.4 & 72.5 & 79.3 & 79.1 & 0.52 & 1.11 & 0.97 \\
 &  & 0.6 & 86.4 & 76.4 & 82.1 & 82.2 & 0.64 & 1.29 & 1.06 \\
 &  & 0.7 & 86.4 & 78.7 & 83.6 & 83.3 & 0.73 & 1.41 & 1.15 \\
 &  & 0.8 & 86.4 & 81.3 & 84.6 & 84.5 & 0.83 & 1.54 & 1.23 \\
 & InfoVQA & 0.5 & 79.2 & 55.6 & 65.1 & 68.0 & 0.47 & 0.96 & 0.77 \\
 &  & 0.6 & 79.2 & 59.1 & 68.0 & 71.4 & 0.57 & 1.12 & 0.85 \\
 &  & 0.7 & 79.2 & 61.9 & 71.8 & 72.9 & 0.65 & 1.23 & 0.96 \\
 &  & 0.8 & 79.2 & 65.9 & 73.7 & 74.9 & 0.76 & 1.35 & 1.05 \\
\midrule
Qwen2.5-VL-3B & TextVQA & 0.5 & 80.5 & 75.5 & 76.8 & 78.4 & 0.53 & 1.07 & 0.84 \\
 &  & 0.6 & 80.5 & 76.6 & 78.1 & 79.2 & 0.63 & 1.20 & 0.95 \\
 &  & 0.7 & 80.5 & 77.8 & 79.1 & 79.5 & 0.74 & 1.35 & 1.04 \\
 &  & 0.8 & 80.5 & 78.3 & 79.7 & 79.8 & 0.84 & 1.48 & 1.16 \\
 & DocVQA & 0.5 & 91.6 & 77.2 & 86.3 & 87.0 & 0.51 & 1.04 & 0.84 \\
 &  & 0.6 & 91.6 & 79.6 & 88.1 & 88.5 & 0.60 & 1.19 & 0.93 \\
 &  & 0.7 & 91.6 & 82.5 & 89.4 & 89.7 & 0.72 & 1.34 & 1.05 \\
 &  & 0.8 & 91.6 & 84.7 & 90.2 & 90.2 & 0.82 & 1.46 & 1.14 \\
 & ChartQA & 0.5 & 83.1 & 70.1 & 73.8 & 72.5 & 0.53 & 1.16 & 1.02 \\
 &  & 0.6 & 83.1 & 72.7 & 77.0 & 76.8 & 0.63 & 1.33 & 1.10 \\
 &  & 0.7 & 83.1 & 75.6 & 79.9 & 79.0 & 0.74 & 1.49 & 1.21 \\
 &  & 0.8 & 83.1 & 77.3 & 81.1 & 80.7 & 0.84 & 1.61 & 1.29 \\
 & InfoVQA & 0.5 & 72.3 & 51.8 & 56.4 & 58.0 & 0.49 & 1.34 & 1.07 \\
 &  & 0.6 & 72.3 & 55.4 & 60.6 & 62.3 & 0.60 & 1.53 & 1.18 \\
 &  & 0.7 & 72.3 & 58.9 & 64.0 & 64.5 & 0.69 & 1.68 & 1.28 \\
 &  & 0.8 & 72.3 & 61.8 & 66.8 & 66.8 & 0.78 & 1.79 & 1.38 \\
\midrule
InternVL3-8B & TextVQA & 0.5 & 82.2 & 77.9 & 82.0 & 82.1 & 0.49 & 0.76 & 0.64 \\
 &  & 0.6 & 82.2 & 79.5 & 82.1 & 82.4 & 0.59 & 0.90 & 0.74 \\
 &  & 0.7 & 82.2 & 80.6 & 82.3 & 82.5 & 0.69 & 1.03 & 0.85 \\
 &  & 0.8 & 82.2 & 81.4 & 82.3 & 82.4 & 0.81 & 1.19 & 0.97 \\
 & DocVQA & 0.5 & 92.1 & 71.4 & 89.1 & 89.7 & 0.51 & 1.25 & 0.92 \\
 &  & 0.6 & 92.1 & 75.4 & 89.9 & 90.3 & 0.61 & 1.42 & 1.01 \\
 &  & 0.7 & 92.1 & 78.2 & 90.6 & 90.8 & 0.71 & 1.53 & 1.13 \\
 &  & 0.8 & 92.1 & 81.2 & 90.7 & 91.3 & 0.81 & 1.63 & 1.22 \\
 & ChartQA & 0.5 & 85.9 & 78.2 & 84.7 & 84.7 & 0.50 & 0.94 & 0.88 \\
 &  & 0.6 & 85.9 & 80.6 & 85.5 & 85.1 & 0.59 & 1.10 & 0.98 \\
 &  & 0.7 & 85.9 & 82.0 & 85.9 & 85.4 & 0.68 & 1.25 & 1.07 \\
 &  & 0.8 & 85.9 & 83.7 & 86.0 & 86.0 & 0.80 & 1.42 & 1.17 \\
 & InfoVQA & 0.5 & 74.3 & 58.4 & 66.1 & 66.1 & 0.58 & 0.70 & 0.70 \\
 &  & 0.6 & 74.3 & 58.6 & 66.5 & 66.8 & 0.60 & 0.74 & 0.72 \\
 &  & 0.7 & 74.3 & 61.2 & 68.4 & 68.8 & 0.69 & 0.92 & 0.81 \\
 &  & 0.8 & 74.3 & 63.8 & 70.0 & 70.9 & 0.77 & 1.08 & 0.92 \\
\bottomrule
\end{longtable}

\begin{table}[h]
\caption{VOI against a crop-based variant (VOI-CROP; our construction, not CIM) that crops the attended region at native resolution as a \emph{new} image
(7B, test, same cost matching and statistic as Table~\ref{tab:algo}). CROP's stability signal is
stronger than ATT's on three of four benchmarks (rightmost column: $\Delta$AUROC CROP$-$ATT), but each crop pass costs
far more prefill; token cost is relative to the full-image prefill.}
\label{tab:crop}
\centering\footnotesize
\resizebox{\columnwidth}{!}{\begin{tabular}{lcccc}
\toprule
Benchmark & VOI-CROP $-$ VOI (pts) [95\% CI] & zoom cost (ATT) & crop cost & $\Delta$AUROC \\
\midrule
TextVQA & $-$0.59 [$-$1.06, $-$0.13] & 0.17 & 0.72 & +0.018 \\
DocVQA & $-$0.79 [$-$1.26, $-$0.31] & 0.16 & 0.97 & +0.056 \\
ChartQA & $-$1.96 [$-$2.61, $-$1.33] & 0.21 & 0.65 & $-$0.007 \\
InfoVQA & $-$1.32 [$-$2.35, $-$0.31] & 0.17 & 0.87 & +0.032 \\
\bottomrule
\end{tabular}}
\end{table}

\section{Mechanism details (S18, S18b, S21, S21b, S21c, S34)}\label{app:mech}
\begin{table}[!t]
\caption{\textbf{Location, detail and content components of the signal} (test, first 1{,}000 items per benchmark, descriptive, S34). Total = AUROC(ATT)$-$AUROC(RND);
location = BLUR$\div$2$-$RND; detail = ATT$-$BLUR$\div$2 (location + detail = total); content = ATT$-$FILL. Share = location / total (\%). Because blur$\div$2 still carries the
low-resolution content of the region, ``location'' is an \emph{upper bound} on what the choice of region alone contributes; the last column recomputes it with blur$\div$4.
95\% image-cluster CIs.}
\label{tab:ldc}
\centering\footnotesize
\setlength{\tabcolsep}{2pt}
\begin{tabular}{llcccccc}
\toprule
Model & Bench. & Total & Location & Detail & Content & Share & Loc.\ (blur$\div$4)\\
\midrule
7B (S21c) & TextVQA & +0.055 & +0.046 [+0.028, +0.066] & +0.009 [+0.002, +0.018] & +0.061 [+0.043, +0.080] & 83 & +0.018 \\
 & DocVQA & +0.037 & +0.032 [+0.017, +0.049] & +0.004 [$-$0.005, +0.013] & +0.044 [+0.028, +0.062] & 89 & $-$0.004 \\
 & InfoVQA & +0.047 & +0.034 [+0.017, +0.052] & +0.013 [+0.002, +0.026] & +0.056 [+0.038, +0.075] & 73 & $-$0.011 \\
3B (E2) & TextVQA & +0.043 & +0.035 [+0.020, +0.052] & +0.008 [$-$0.002, +0.017] & +0.045 [+0.029, +0.062] & 83 & +0.021 \\
 & DocVQA & +0.056 & +0.036 [+0.020, +0.053] & +0.020 [+0.010, +0.030] & +0.072 [+0.053, +0.092] & 65 & $-$0.009 \\
 & InfoVQA & +0.038 & +0.024 [+0.007, +0.042] & +0.014 [+0.004, +0.025] & +0.056 [+0.038, +0.077] & 63 & $-$0.014 \\
\bottomrule
\end{tabular}
\end{table}

\begin{table}[!t]
\caption{\textbf{ChartQA: global versus lookup questions} (7B test, descriptive, S34). A question is \emph{global} if it matches any of seven keyword families
(comparison, difference, sum, average, trend, extremum, count), fixed before counting; otherwise \emph{lookup}. $\Delta$ = AUROC(ATT)$-$AUROC(RND) with 95\% image-cluster CI;
$a_0{\ne}$REF and change rates in \%; P(REF$\mid$chg) = share of changed answers that move to the full-image answer. TextVQA has no question text in the local cache.}
\label{tab:chartqa_q}
\centering\footnotesize
\setlength{\tabcolsep}{2.5pt}
\begin{tabular}{llrcccc}
\toprule
Bench. & Class & $n$ & $\Delta$AUROC & $a_0{\ne}$REF & chg ATT/RND & P(REF$\mid$chg) ATT/RND\\
\midrule
ChartQA & all & 1774 & +0.013 [+0.006, +0.021] & 32.4 & 23.4 / 18.3 & 0.40 / 0.33 \\
 & global & 1035 & +0.007 [$-$0.003, +0.016] & 36.5 & 26.0 / 21.4 & 0.37 / 0.29 \\
 & lookup & 739 & +0.023 [+0.010, +0.038] & 26.7 & 19.8 / 13.9 & 0.45 / 0.44 \\
\midrule
DocVQA & all & 3839 & +0.060 [+0.050, +0.070] & 25.2 & 19.7 / 11.5 & 0.69 / 0.34 \\
 & global & 536 & +0.034 [+0.018, +0.051] & 30.0 & 21.5 / 12.5 & 0.59 / 0.27 \\
 & lookup & 3303 & +0.065 [+0.053, +0.077] & 24.5 & 19.5 / 11.3 & 0.70 / 0.36 \\
\midrule
InfoVQA & all & 1951 & +0.048 [+0.037, +0.060] & 47.3 & 38.9 / 22.8 & 0.53 / 0.27 \\
 & global & 884 & +0.044 [+0.029, +0.061] & 50.5 & 42.5 / 24.8 & 0.49 / 0.25 \\
 & lookup & 1067 & +0.051 [+0.034, +0.069] & 44.7 & 35.8 / 21.2 & 0.58 / 0.29 \\
\midrule
TextVQA & all & 3499 & +0.051 [+0.041, +0.062] & 23.4 & 19.5 / 12.8 & 0.66 / 0.47 \\
\bottomrule
\end{tabular}
\end{table}

\begin{table}[h]
\caption{Per-arm detail of the confirmation run (test, 1{,}000 items each). AUROC of conf$_0$ + stability for the label ``low-res answer
= full-image answer'', number of items whose answer changed after zoom, P(answer = full-image answer $\mid$ changed), and share of
answers identical to the real attended-zoom answer. Strictly monotone AUROC across the five dose levels holds only for TextVQA
(on DocVQA and InfoVQA the AUROC is flat from BLUR4 on: BLUR8 and FILL differ by 0.001 and 0.006, and on InfoVQA FILL is above both BLUR4 and BLUR8; all inside the CIs); P(correct$\mid$changed) is not monotone on any benchmark.
These violations are why the registered statistics are the rank correlation (D2) and the end-point contrasts (D1, D3).}
\label{tab:dose_full}
\centering\footnotesize
\resizebox{\columnwidth}{!}{\begin{tabular}{llcrcc}
\toprule
Bench. & Arm & AUROC [95\% CI] & $n_\mathrm{chg}$ & P(= REF $\mid$ chg) & share = ATT\\
\midrule
TextVQA & ATT & 0.941 [0.920, 0.959] & 192 & 0.68 & 1.00 \\
 & BLUR2 & 0.931 [0.909, 0.951] & 184 & 0.56 & 0.91 \\
 & BLUR4 & 0.903 [0.879, 0.925] & 137 & 0.44 & 0.85 \\
 & BLUR8 & 0.882 [0.856, 0.907] & 117 & 0.36 & 0.83 \\
 & FILL & 0.879 [0.854, 0.904] & 105 & 0.39 & 0.82 \\
 & RND & 0.886 [0.859, 0.910] & 127 & 0.47 & 0.86 \\
\midrule
DocVQA & ATT & 0.921 [0.898, 0.941] & 190 & 0.67 & 1.00 \\
 & BLUR2 & 0.917 [0.895, 0.937] & 192 & 0.56 & 0.92 \\
 & BLUR4 & 0.880 [0.851, 0.906] & 138 & 0.35 & 0.83 \\
 & BLUR8 & 0.876 [0.846, 0.902] & 79 & 0.30 & 0.81 \\
 & FILL & 0.877 [0.847, 0.904] & 88 & 0.34 & 0.81 \\
 & RND & 0.884 [0.857, 0.909] & 121 & 0.41 & 0.83 \\
\midrule
InfoVQA & ATT & 0.915 [0.896, 0.933] & 403 & 0.51 & 1.00 \\
 & BLUR2 & 0.902 [0.880, 0.923] & 366 & 0.42 & 0.78 \\
 & BLUR4 & 0.857 [0.830, 0.882] & 214 & 0.20 & 0.62 \\
 & BLUR8 & 0.853 [0.826, 0.878] & 167 & 0.19 & 0.60 \\
 & FILL & 0.859 [0.832, 0.884] & 162 & 0.21 & 0.59 \\
 & RND & 0.868 [0.842, 0.893] & 232 & 0.24 & 0.61 \\
\bottomrule
\end{tabular}}
\end{table}

\begin{table}[h]
\caption{Dev dose-response (S21b, 300 dev items per benchmark, 7B; exploratory). AUROC of conf$_0$ + stability for each erasure level
and for random zoom, and the Spearman correlation between erasure level and AUROC. The registered ``clear'' rule (monotone AUROC \emph{and}
$|$FILL$-$RND$|<0.01$) held on 1/3 benchmarks, i.e.\ it did \emph{not} license S21c by its letter; S21c was run by explicit decision because both misses
went in the stronger direction (FILL below RND, one BLUR4/BLUR8 inversion on InfoVQA).}
\label{tab:dose_dev}
\centering\footnotesize
\resizebox{\columnwidth}{!}{\begin{tabular}{lccccccc}
\toprule
Bench. & ATT & BLUR2 & BLUR4 & BLUR8 & FILL & RND & $\rho$\\
\midrule
TextVQA & 0.958 & 0.939 & 0.922 & 0.916 & 0.904 & 0.918 & $-$1.00 \\
DocVQA & 0.965 & 0.958 & 0.935 & 0.925 & 0.924 & 0.933 & $-$1.00 \\
InfoVQA & 0.929 & 0.907 & 0.874 & 0.882 & 0.877 & 0.887 & $-$0.70 \\
\bottomrule
\end{tabular}}
\end{table}

\begin{table}[h]
\caption{Mechanism predictions of \S\ref{sec:mech}, 7B test. \textbf{P1} (registered): among items whose answer changes after zoom,
P(new answer = full-image answer) under ATT vs.\ RND; passes if the difference is $\ge0.10$ with CI $>0$ on $\ge3/4$ benchmarks
(3/4 pass; ChartQA fails). $^\dagger$GQA outside the rule.
\textbf{P4} (registered, \emph{fails}): AUROC gain of ATT over RND is larger for compact (CROP box small) than scattered regions,
shown as compact$-$scattered $\Delta\Delta$AUROC; passes on 1/4 (counts: compact/scattered items;
TextVQA/DocVQA use the first 2{,}000 items where boxes exist).}
\label{tab:mech}
\centering\footnotesize
\resizebox{\columnwidth}{!}{\begin{tabular}{lcccc}
\toprule
\multicolumn{5}{l}{\textbf{P1: P(new answer = REF $\mid$ changed)}}\\
Bench. & ATT & RND & $\Delta$ [95\% CI] & rule\\
\midrule
TextVQA & 0.66 & 0.47 & +0.190 [+0.143, +0.238] & yes \\
DocVQA & 0.69 & 0.34 & +0.344 [+0.294, +0.393] & yes \\
ChartQA & 0.40 & 0.33 & +0.067 [+0.015, +0.120] & no \\
InfoVQA & 0.53 & 0.27 & +0.266 [+0.214, +0.317] & yes \\
GQA$^\dagger$ & 0.61 & 0.50 & +0.106 [+0.045, +0.169] & yes \\
\midrule
\multicolumn{5}{l}{\textbf{P4: compact vs.\ scattered regions}}\\
Bench. & $n_c/n_s$ & compact$-$scattered & rule & \\
\midrule
TextVQA & 1001/999 & $-$0.024 & no & \\
DocVQA & 1002/998 & $-$0.028 & no & \\
ChartQA & 910/864 & +0.004 & yes & \\
InfoVQA & 976/975 & $-$0.003 & no & \\
\bottomrule
\end{tabular}}
\end{table}

\begin{table}[h]
\caption{P2 (registered; independent for 3B and InternVL, already seen for 7B): P(answer $\ne$ REF $\mid$ stable) under RND minus under ATT.
CI $>0$ on 4/4 benchmarks for every model: ``stable'' under random zoom is less often right than ``stable'' under attended zoom.}
\label{tab:p2}
\centering\scriptsize
\resizebox{\columnwidth}{!}{\begin{tabular}{lcc}
\toprule
Model & RND$-$ATT, by benchmark & rule\\
\midrule
Qwen2.5-VL-7B & TextVQA +0.071, DocVQA +0.084, ChartQA +0.046, InfoVQA +0.157 & yes \\
Qwen2.5-VL-3B & TextVQA +0.072, DocVQA +0.103, ChartQA +0.018, InfoVQA +0.116 & yes \\
InternVL3-8B & TextVQA +0.034, DocVQA +0.078, ChartQA +0.010, InfoVQA +0.070 & yes \\
\bottomrule
\end{tabular}}
\end{table}

\textbf{Evidence coverage (S18b).} On TextVQA test (7B), \covN{} of \covNAll{} items have the answer among OCR words. ATT covers the answer box in \covAttShare\% of events and RND in \covRndShare\%. When ATT changes the answer, the new answer is the full-image answer with probability \covPOneCov{} if it covers the box, \covPOneMiss{} if it misses.
The gap between ATT-covered and ATT-missed items is \covAttDelta{} \covAttCI{} (not significant), so the OCR box does not fully explain the ATT advantage; the context around the answer (labels, subject of the question) may matter.
\textbf{ChartQA (S34, descriptive).} The signal fails the registered margin on ChartQA for all models although the full-vs-low accuracy gap is large there. \Cref{tab:chartqa_q} shows where: on global questions the attended zoom is no better than a random one (\szcCqGlobal{} \szcCqGlobalCI), and when the answer changes it moves to the full-image answer in only \szcCqPRef{} of cases on ChartQA overall, against \szcOthPRefLo--\szcOthPRefHi{} on the other three benchmarks. The zoom covers the same share of the image (13--14\%) on all four, so the failure is not a smaller zoom; global questions need many marks, which one region does not contain.

\section{High resolution, LookWise, stability-gated search (S22, S24, S25)}\label{app:highres}
\begin{figure}[h]
\centering
\includegraphics[width=0.9\textwidth]{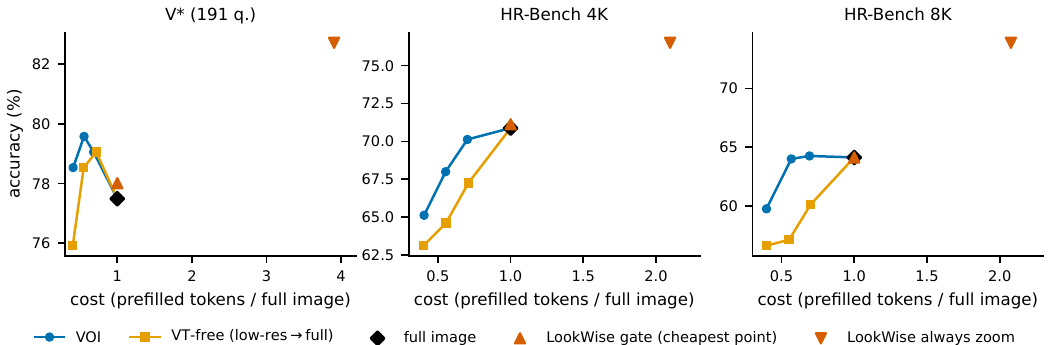}
\caption{\textbf{Accuracy vs.\ cost on high-resolution benchmarks} (7B; \texttt{max\_pixels}=3.2M; cross-fit by image; original cost proxy). VOI and VT-free are swept over target cost $0.4$--$0.7$ and fall back to the full image
(cost 1). LookWise's own gate cannot go below cost 1 (its first step is a full-image pass): the cheapest point (triangle up) and always-zoom (triangle down). Descriptive; the registered test failed (\cref{app:algo}).}
\label{fig:highres}
\end{figure}
At cost 0.55 / 0.70, \voi{} reaches \hrVoiLoFourK{} / \hrVoiHiFourK{} on HR-4K against \hrRefFourK{} for the full image, and on HR-8K \hrVoiLoEightK{} at 0.55 against \hrVtLoEightK{} for VT-free. LookWise-always-zoom \emph{exceeds} the full image (HR-4K \hrLwAlwaysFourK, 8K \hrLwAlwaysEightK) at about 2.1$\times$ the cost.
Our LookWise reimplementation is 2.9 points below the published number on HR-4K (stage-0 gate failed, \cref{tab:stage0}). Wall-clock of \voi{} on these images is \hrTwoMs{} \hrTwoCI{} of the full pass (HR2, fails).
\textbf{S22 (registered, fails).} The registered test against our LookWise reimplementation fails (\hrOneVoi{} points \hrOneVoiCI; not cost-matched, and the reimplementation failed its own reproduction gate). VOI-NATIVE, the one arm that zooms with a crop of the \emph{original} image (long side capped at 1{,}344\,px, appended in cache), is \hrOneNative{} points against the better of VT-free and LookWise.
\textbf{Gated search (S24, S25).} A stability gate in front of LookWise helped on data already seen (S24), but its registered confirmation on MME-RealWorld-Lite (S25) failed its first hypothesis (\gcPb{} points \gcPbCI) because always-zoom LookWise is below the full image there.
\begin{figure}[h]
\centering
\includegraphics[width=0.55\textwidth]{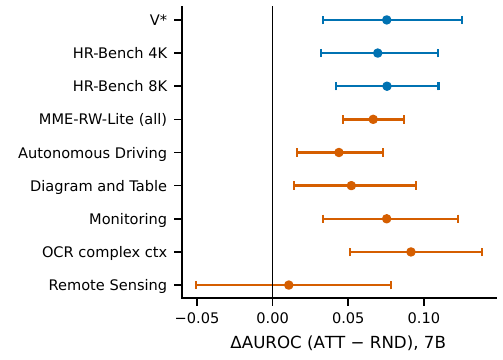}
\caption{$\Delta$AUROC (ATT$-$RND) with 95\% CIs, 7B, descriptive (no registered C1 rule on these sets): high-resolution data (blue; V*, HR-Bench) and MME-RealWorld-Lite (red; all rows and five domains; the MME benchmark was registered in S25 for a different hypothesis).
Remote sensing is the one domain whose CI contains 0.}
\label{fig:signal2}
\end{figure}
\begin{table}[h]
\caption{Stage-0 measurement gate of the high-resolution study (3B model; tolerance $\pm2$ points). Our full-image reference matches the published
LookWise baseline on both HR-Bench sets; our LookWise reimplementation matches on 8K but is 2.9 points below on 4K (fails the gate). The
study was analysed anyway by explicit decision (see \S\ref{app:highres}); a sensitivity analysis adds $+2.875$ points to LookWise on 4K.}
\label{tab:stage0}
\centering\footnotesize
\resizebox{\columnwidth}{!}{\begin{tabular}{lcccccc}
\toprule
 & Ref (ours) & Ref (pub.) & gate & LW (ours) & LW (pub.) & gate\\
\midrule
HR-4K & 67.1 & 67.5 & pass & 70.4 & 73.25 & fail \\
HR-8K & 59.5 & 58.88 & pass & 69.6 & 70.0 & pass \\
V* (advisory) & 70.2 & 75.9 & fail & 78.0 & -- & n/a \\
\bottomrule
\end{tabular}}
\end{table}

\begin{table}[h]
\caption{High-resolution results behind Fig.~\ref{fig:highres} (7B, \texttt{max\_pixels}=3{,}211{,}264, cross-fit on two image halves):
accuracy (\%) / realised cost (prefilled tokens / full-image tokens) per target cost $B$. LW = our reimplementation of LookWise's gate
(its cheapest operating point is one full-image pass, cost 1.0, whatever the threshold). VOI-NATIVE zooms with a native-resolution crop.
HR-Bench = row-mean accuracy over 800 rows (200 questions $\times$ 4 option permutations); V* has 191 questions.}
\label{tab:highres_full}
\centering\scriptsize
\setlength{\tabcolsep}{3pt}
\resizebox{\columnwidth}{!}{\begin{tabular}{llcllll}
\toprule
Data & $B$ & Full & VT-free & VOI & VOI-NATIVE & LW\\
\midrule
V* & 0.4 & 77.5 & 75.9 / 0.40 & 78.5 / 0.41 & 75.4 / 0.40 & 78.0 / 1.00 \\
 & 0.55 & 77.5 & 78.5 / 0.55 & 79.6 / 0.55 & 76.4 / 0.55 & 78.0 / 1.00 \\
 & 0.7 & 77.5 & 79.1 / 0.72 & 79.1 / 0.68 & 77.0 / 0.68 & 78.0 / 1.00 \\
\midrule
HR-Bench 4K & 0.4 & 70.9 & 63.1 / 0.40 & 65.1 / 0.41 & 63.5 / 0.40 & 71.1 / 1.00 \\
 & 0.55 & 70.9 & 64.6 / 0.56 & 68.0 / 0.55 & 64.8 / 0.58 & 71.1 / 1.00 \\
 & 0.7 & 70.9 & 67.2 / 0.71 & 70.1 / 0.70 & 65.8 / 0.72 & 71.1 / 1.00 \\
\midrule
HR-Bench 8K & 0.4 & 64.1 & 56.6 / 0.40 & 59.8 / 0.40 & 56.9 / 0.40 & 64.1 / 1.00 \\
 & 0.55 & 64.1 & 57.1 / 0.55 & 64.0 / 0.57 & 56.8 / 0.53 & 64.1 / 1.00 \\
 & 0.7 & 64.1 & 60.1 / 0.70 & 64.2 / 0.69 & 58.8 / 0.69 & 64.1 / 1.00 \\
\bottomrule
\end{tabular}}
\end{table}

\begin{table}[h]
\caption{Stability-gated search (S24, exploration on the S22 data; pooled over V*, HR-4K, HR-8K, 7B, cross-fit). Accuracy (\%) at cost $C$ of
LookWise's own confidence gate (LW-$\tau$), VOI (falls back to the full image), VT$\to$LW (low-res pass, then LookWise, no stability
step) and VOI$\to$LW. The registered confirmation on a new benchmark (Table~\ref{tab:mmrw}, S25) \emph{failed} H25-1 (VOI$\to$LW $-$ LW-$\tau$:
$-$3.3 pts [$-$5.1, $-$1.5]) and passed H25-2 (VOI$\to$LW $-$ VT$\to$LW: +1.6 pts [+0.5, +2.7]).}
\label{tab:gated}
\centering\footnotesize
\resizebox{\columnwidth}{!}{\begin{tabular}{lcccc}
\toprule
$C$ & LW-$\tau$ & VOI & VT$\to$LW & VOI$\to$LW\\
\midrule
1.0 & 71.1 & 70.9 & 71.8 & 75.4 \\
1.25 & 73.8 & 70.5 & 73.8 & 77.5 \\
1.5 & 77.5 & 70.7 & 75.5 & 78.3 \\
\bottomrule
\end{tabular}}
\end{table}

\begin{table}[h]
\caption{MME-RealWorld-Lite (7B; 1{,}919 rows, read once; confirmation S25). Accuracy (\%) by domain of the full image, VOI at cost $\approx1.0$, and
LookWise forced to always zoom (cost $\approx4\times$); and $\Delta$AUROC (ATT$-$RND) with 95\% CI. On this benchmark always-zoom LookWise is
\emph{not} better than the full image, which is why escalating to it does not help (\S\ref{sec:limits}).}
\label{tab:mmrw}
\centering\scriptsize
\setlength{\tabcolsep}{3pt}
\resizebox{\columnwidth}{!}{\begin{tabular}{lrcccc}
\toprule
Domain & rows & Full & VOI & LW-always & $\Delta$AUROC [CI]\\
\midrule
Autonomous Driving & 750 & 25.2 & 25.2 & 29.7 & +0.044 [+0.016, +0.073] \\
Diagram and Table & 200 & 77.5 & 77.5 & 72.5 & +0.052 [+0.014, +0.095] \\
Monitoring & 469 & 22.8 & 22.8 & 28.6 & +0.075 [+0.033, +0.123] \\
OCR with Complex Context & 350 & 86.0 & 85.4 & 83.7 & +0.091 [+0.051, +0.138] \\
Remote Sensing & 150 & 40.7 & 40.0 & 35.3 & +0.011 [$-$0.051, +0.078] \\
\bottomrule
\end{tabular}}
\end{table}

\section{Robustness and negative results}\label{app:robust}
\begin{table}[!t]
\caption{\textbf{Correctness label} ($a_0$ correct, score $\ge0.5$; test; descriptive, S34/S35). Left: AUROC of each score alone (S34). Right (S35, two-fold image cross-fit):
info gain = AUROC(logistic[$c_0,s_{\textsc{att}}$])$-$AUROC(logistic[$c_0,s_{\textsc{rnd}}$]); conf.\ err.\ = AUROC of $s$ (ATT / RND) for the correctness label among the 30\% of items with the highest $c_0$;
$\Delta$Brier and $\Delta$ECE (10 bins) of logistic[$c_0,s_{\textsc{att}}$] minus calibrated $c_0$ (negative = better). Pooled = equal-weight mean over the five benchmarks.}
\label{tab:corr}
\centering\footnotesize
\setlength{\tabcolsep}{2pt}
\begin{tabular}{llccccccc}
\toprule
Model & Bench. & $c_0$ & $s_{\textsc{att}}$ & $s_{\textsc{rnd}}$ & info gain & conf.\ err.\ & $\Delta$Brier & $\Delta$ECE\\
\midrule
Qwen2.5-VL-7B & TextVQA & 0.841 & 0.802 & 0.692 & +0.033 & 0.70 / 0.53 & $-$0.023 & $-$0.016 \\
 & DocVQA & 0.787 & 0.764 & 0.676 & +0.028 & 0.65 / 0.54 & $-$0.006 & 0.001 \\
 & ChartQA & 0.834 & 0.731 & 0.692 & +0.007 & 0.59 / 0.50 & $-$0.009 & 0.013 \\
 & InfoVQA & 0.780 & 0.731 & 0.632 & +0.025 & 0.64 / 0.53 & $-$0.013 & 0.003 \\
 & GQA & 0.800 & 0.595 & 0.558 & +0.002 & 0.50 / 0.50 & $-$0.001 & $-$0.005 \\
 & \emph{pooled} & & & & +0.019 & 0.62 / 0.52 & $-$0.010 & $-$0.001 \\
\midrule
Qwen2.5-VL-3B & TextVQA & 0.866 & 0.785 & 0.687 & +0.027 & 0.65 / 0.53 & $-$0.021 & 0.010 \\
 & DocVQA & 0.801 & 0.742 & 0.672 & +0.018 & 0.71 / 0.56 & $-$0.007 & 0.005 \\
 & ChartQA & 0.842 & 0.692 & 0.682 & +0.006 & 0.50 / 0.54 & $-$0.003 & $-$0.006 \\
 & InfoVQA & 0.789 & 0.694 & 0.646 & +0.012 & 0.64 / 0.55 & $-$0.006 & $-$0.002 \\
 & GQA & 0.774 & 0.596 & 0.564 & +0.003 & 0.50 / 0.52 & $-$0.001 & 0.003 \\
 & \emph{pooled} & & & & +0.013 & 0.60 / 0.54 & $-$0.008 & 0.002 \\
\midrule
InternVL3-8B & TextVQA & 0.876 & 0.729 & 0.653 & +0.012 & 0.50 / 0.50 & $-$0.006 & $-$0.005 \\
 & DocVQA & 0.760 & 0.754 & 0.696 & +0.011 & 0.71 / 0.51 & $-$0.007 & 0.007 \\
 & ChartQA & 0.850 & 0.626 & 0.604 & +0.003 & 0.70 / 0.50 & $-$0.000 & 0.002 \\
 & InfoVQA & 0.789 & 0.718 & 0.641 & +0.022 & 0.62 / 0.50 & $-$0.008 & $-$0.019 \\
 & GQA & 0.755 & 0.574 & 0.557 & $-$0.005 & 0.52 / 0.52 & 0.000 & $-$0.011 \\
 & \emph{pooled} & & & & +0.009 & 0.61 / 0.51 & $-$0.004 & $-$0.005 \\
\bottomrule
\end{tabular}
\end{table}

\begin{table}[h]
\caption{R1 (descriptive): the registered contrast with the label \emph{correctness}. $\Delta$ (ATT$-$RND, conf$_0$ + stability as in \cref{tab:signal}; stability added to confidence, not alone; see \cref{tab:corr}) with label
``answer equals full-image answer'' (as in Table~\ref{tab:signal}) and with label ``answer is correct''
(score $\ge0.5$).}
\label{tab:r1}
\centering\footnotesize
\resizebox{\columnwidth}{!}{\begin{tabular}{llccc}
\toprule
Model & Bench. & $\Delta$ (label = REF) & $\Delta$ (label = correct) [95\% CI] & CI $>0$\\
\midrule
Qwen2.5-VL-7B & TextVQA & +0.051 & +0.038 [+0.029, +0.048] & yes \\
 & DocVQA & +0.060 & +0.028 [+0.014, +0.042] & yes \\
 & ChartQA & +0.013 & +0.005 [$-$0.004, +0.014] & no \\
 & InfoVQA & +0.048 & +0.028 [+0.015, +0.041] & yes \\
 & GQA & +0.028 & +0.006 [+0.002, +0.011] & yes \\
\midrule
Qwen2.5-VL-3B & TextVQA & +0.039 & +0.028 [+0.018, +0.039] & yes \\
 & DocVQA & +0.052 & +0.021 [+0.005, +0.037] & yes \\
 & ChartQA & +0.002 & $-$0.002 [$-$0.012, +0.007] & no \\
 & InfoVQA & +0.034 & +0.010 [$-$0.003, +0.024] & no \\
 & GQA & +0.035 & +0.003 [$-$0.004, +0.011] & no \\
\midrule
InternVL3-8B & TextVQA & +0.019 & +0.013 [+0.005, +0.021] & yes \\
 & DocVQA & +0.067 & +0.038 [+0.018, +0.060] & yes \\
 & ChartQA & +0.002 & +0.004 [$-$0.005, +0.014] & no \\
 & InfoVQA & +0.039 & +0.028 [+0.014, +0.043] & yes \\
 & GQA & +0.022 & $-$0.000 [$-$0.008, +0.008] & no \\
\bottomrule
\end{tabular}}
\end{table}

\begin{table}[h]
\caption{R2 (descriptive): conformal-style risk control on dev, applied to test. Number of
(benchmark) cells, out of five per model, whose test risk (rate of returning an answer different from the
full-image answer) is $\le\varepsilon$. The guarantee is \emph{not} reached.}
\label{tab:r2}
\centering\footnotesize
\resizebox{\columnwidth}{!}{\begin{tabular}{lcccc}
\toprule
& \multicolumn{2}{c}{$\varepsilon=0.02$} & \multicolumn{2}{c}{$\varepsilon=0.05$}\\
\cmidrule(lr){2-3}\cmidrule(lr){4-5}
Model & VOI & VT-free & VOI & VT-free\\
\midrule
Qwen2.5-VL-7B & 2/5 & 1/5 & 2/5 & 1/5 \\
Qwen2.5-VL-3B & 3/5 & 5/5 & 5/5 & 5/5 \\
InternVL3-8B & 3/5 & 4/5 & 4/5 & 2/5 \\
\bottomrule
\end{tabular}}
\end{table}

\begin{table}[h]
\caption{Registered test S26 (pre-registered, 4-benchmark pool; chosen similarity = normalised exact match, picked on dev).
S1: AUROC(soft ATT) $-$ AUROC(binary ATT). S2: accuracy of VOI-soft $-$ VOI-binary at matched cost. Only 7B was in the registered decision;
3B and InternVL are descriptive. Neither hypothesis holds.}
\label{tab:soft}
\centering\footnotesize
\resizebox{\columnwidth}{!}{\begin{tabular}{lcc}
\toprule
Model & S1 $\Delta$AUROC [95\% CI] & S2 $\Delta$accuracy [95\% CI]\\
\midrule
Qwen2.5-VL-7B & $-$0.0035 [$-$0.0048, $-$0.0024] & +0.0001 [$-$0.0001, +0.0003] \\
Qwen2.5-VL-3B & $-$0.0024 [$-$0.0039, $-$0.0012] & $-$0.0001 [$-$0.0004, +0.0002] \\
InternVL3-8B & $-$0.0022 [$-$0.0037, $-$0.0008] & $-$0.0000 [$-$0.0004, +0.0003] \\
\bottomrule
\end{tabular}}
\end{table}

\begin{table}[h]
\caption{Selective prediction (S23, registered, \emph{fails}): $\Delta$AURC = AURC(confidence-only score) $-$ AURC(VOI score) for the zoomed answer;
positive favours the stability score. $^*$ = passes Holm. Only 2/9 cells pass (rule: $\ge6/9$).}
\label{tab:sel}
\centering\footnotesize
\resizebox{\columnwidth}{!}{\begin{tabular}{lccc}
\toprule
Model & TextVQA & DocVQA & InfoVQA\\
\midrule
Qwen2.5-VL-7B & +0.0011$^*$ & +0.0012 & $-$0.0006 \\
Qwen2.5-VL-3B & $-$0.0005 & +0.0017 & $-$0.0022 \\
InternVL3-8B & +0.0005 & +0.0077$^*$ & +0.0014 \\
\bottomrule
\end{tabular}}
\end{table}

\textbf{Similarity (descriptive, after the registered test).} All five similarity functions give a positive signal gain (\cref{tab:ablation}); the order is indicator ($\Delta=\simCOneInd$) $>$ normalised exact match $>$ F1 $>$ ANLS $>$ embedding (\simCOneEmb), and downstream \voi{} accuracy differs by only \simAccRangePts{} points.
The registered test of a normalised soft score (S26) \textbf{failed}: $\Delta$AUROC \softSOne{} \softSOneCI, accuracy \softSTwo{} \softSTwoCI; 3B and InternVL agree (\softSOneThree, \softSOneIv). A likely reason: normalisation maps answers that differ only in surface form to ``stable'', and such surface changes after zoom are themselves predictive of disagreement with the full image.
\textbf{Risk control (R2).} A conformal-style bound calibrated on dev holds on test in \rTwoVoiTwo/15 (risk 0.02) and \rTwoVoiFive/15 (0.05) cells for \voi, against \rTwoVtTwo/15 and \rTwoVtFive/15 for VT-free; for 7B the excess over $\varepsilon$ reaches \rTwoSevenWorstExcess{} points.
\textbf{Selective prediction (S23).} For scoring the \emph{zoomed} answer, the confidence of that answer already carries nearly all the information; stability adds little (\selNPass/\selNCells{} cells pass). The value of stability is in scoring the low-resolution answer.
\textbf{VOI-fast (S20).} Reading the question attention from the same SDPA forward (instead of a separate eager pass) selected the same blocks in only \vfBlocksSame\% of items, and parallel execution brought ms/ref from \vfEZero{} to \vfETwo{} at $B=0.7$ (CI lower end \vfETwoLo). The final answer agreed with the sequential implementation in \vfFinalSame\% of items at $B=0.7$ (the low-resolution answer $a_0$ in \vfAZeroSame\%). Both registered criteria fail.

\section{Hardware and compute}\label{app:compute}
Runs used Colab A100-40GB and L4 GPUs (one GPU type per model$\times$benchmark cell so that wall-clock ratios are comparable within a cell only) and Modal A100 for part of the exploratory work. Compute figures are the plans' estimates, not billed or measured totals (billing records were not used): S16 $\approx$150 compute units (about 20--22 GPU-hours); S17 $\approx$190; S21c $\approx$7--9; S22 $\approx$60--75; S25 $\approx$40; E1--E3 $\approx$50--55 planned (E1 and E3 on A100, E2 on L4); S27 $\approx$10--12 (A100); S28, S29, S29b and S31--S35 CPU only (replays of stored outputs); S30 $\approx$12--18 planned (A100); phase 4, S36 and the S40 pilot ran on A100 (no estimate recorded in their plans); S37 $\approx$14 planned (A100); S38 and S39 CPU only; S42--S48 ran on L4 GPUs (bf16, batch 1, timings measured there); S53 on one Colab L4, about 13 compute units for the registered cell (ceiling 60); S41, S49, the scope index and the cross-model comparison are CPU analyses of stored outputs.

\end{document}